%% file: main.tex
\pdftrailerid{}
\documentclass[10pt,twocolumn,letterpaper]{article}

\usepackage{preprint}
\input{preamble}
\usepackage{float}

\definecolor{linkblue}{rgb}{0.21,0.49,0.74}
\usepackage[pagebackref,breaklinks,colorlinks,allcolors=linkblue]{hyperref}

\title{HealthRouter: Routing Each Image to the Right Collection of Expert Models}

\author{Hamza Jasim \quad Zangir Iklassov \quad Yutong Xie \quad Ian Reid\\
Mohamed bin Zayed University of Artificial Intelligence (MBZUAI), Abu Dhabi, UAE}

\makeatletter
\newcommand{\supppart}[2]{\par\addvspace{1.5ex}\noindent\phantomsection\addcontentsline{toc}{section}{#1}%
  \colorbox{linkblue!12}{\parbox{\dimexpr\linewidth-2\fboxsep\relax}{\large\bfseries #1}}\par\nobreak\vspace{0.6ex}%
  \noindent{\small #2}\par\nobreak\addvspace{1ex}\@afterheading}
\makeatother

\renewcommand{\supptext}[2]{\cref{#1}}
\begin{document}
\maketitle
\input{sections/abstract}

\maintexttrue
\input{sections/introduction}
\input{sections/related_work}
\input{sections/method}
\input{sections/setup}
\input{sections/results}

\input{sections/limitations}
\input{sections/conclusion}

\clearpage
\input{sections/llm_usage}

{
    \small
    \bibliographystyle{ieeenat_fullname}
    \bibliography{references}
}

\makeappendixtitle
\maintextfalse
\appendix
\renewcommand{\topfraction}{0.92}
\renewcommand{\bottomfraction}{0.8}
\renewcommand{\textfraction}{0.06}
\renewcommand{\floatpagefraction}{0.85}
\renewcommand{\dbltopfraction}{0.92}
\renewcommand{\dblfloatpagefraction}{0.85}
\setcounter{totalnumber}{6}
\setcounter{topnumber}{4}
\setcounter{dbltopnumber}{4}
\renewcommand{\thesection}{S\arabic{section}}
\renewcommand{\thetable}{S\arabic{table}}
\renewcommand{\thefigure}{S\arabic{figure}}
\setcounter{table}{0}\setcounter{figure}{0}
\supppart{Part A: HealthRouter --- results reported in the paper}{\cref{sec:supp_router_overview,sec:supp_router_details,sec:supp_router_results}. Post-plan analyses: \cref{sec:supp_postplan} (placed at the end so that no appendix number changes).}
\input{sections/supp_router_overview}
\input{sections/supp_router_details}
\input{sections/supp_router_results}
\supppart{Part B: Earlier evaluation suite --- context only, not the paper's results}{The numbers of the paper are those of Part~A (\cref{sec:supp_router_overview,sec:supp_router_details,sec:supp_router_results,sec:supp_postplan}); where Part~B differs, Part~A is primary. Part~B is the earlier benchmark that built the candidate pool, kept for context; tables of its superseded protocols say so in their captions.}
\input{sections/supp_benchmark_method}
\input{sections/supp_benchmark_results}
\input{sections/supp_benchmark_discussion}
\input{sections/supp_overview}
\input{sections/supp_matched_grid}
\input{sections/supp_resolution}
\input{sections/supp_finetune}

\input{sections/supp_dispatch}
\input{sections/supp_abstention}
\input{sections/app_grid}
\input{sections/app_cascade}
\input{sections/app_datasets}
\input{sections/app_models}
\input{sections/app_statistics}
\input{sections/app_full_results}
\input{sections/app_router}
\input{sections/app_specialists}
\input{sections/app_comparisons}
\input{sections/app_reproducibility}
\input{sections/app_ethics}
\input{sections/app_failures}
\input{sections/supp_postplan}
\end{document}

%% file: preamble.tex
\usepackage{amsfonts}
\usepackage{pifont}
\newcommand{\yes}{\ding{51}}
\newcommand{\no}{\ding{55}}
\newcommand{\partialmark}{$\pm$}
\usepackage{array}
\usepackage{multirow}
\usepackage{microtype}
\usepackage{url}
\usepackage{enumitem}
\usepackage{algorithm}
\usepackage{algpseudocode}
\setlist[itemize]{leftmargin=1.2em,topsep=2pt,itemsep=1pt,parsep=0pt}
\graphicspath{{./}{./figures/}}
\input{numbers}
\newif\ifmaintext
\newcommand{\score}[1]{\ifmaintext\ifcsname hrtwo@#1\endcsname\csname hrtwo@#1\endcsname\else\csname hrnum@#1\endcsname\fi\else\csname hrnum@#1\endcsname\fi}
\newcommand{\pct}[1]{\csname hrnum@#1\endcsname}
\newcommand{\ci}[1]{\csname hrci@#1\endcsname}
\newcommand{\supptext}[2]{supplementary #2}
\newcommand{\ivsize}{\fontsize{6.5pt}{7.5pt}\selectfont}

\definecolor{dgreen}{rgb}{0.0,0.50,0.25}
\definecolor{dred}{rgb}{0.75,0.10,0.10}
\usepackage{colortbl}
\definecolor{hrshade}{rgb}{0.90,0.94,0.98}

%% file: numbers.tex
\expandafter\def\csname hrnum@hr_macro\endcsname{0.880}
\expandafter\def\csname hrci@hr_macro\endcsname{[0.869, 0.891]}
\expandafter\def\csname hrtwo@hr_macro\endcsname{0.88}
\expandafter\def\csname hrnum@d_soft_moe\endcsname{0.011}
\expandafter\def\csname hrci@d_soft_moe\endcsname{[0.005, 0.016]}
\expandafter\def\csname hrtwo@d_soft_moe\endcsname{0.01}
\expandafter\def\csname hrnum@d_sparse_moe\endcsname{0.015}
\expandafter\def\csname hrci@d_sparse_moe\endcsname{[0.009, 0.022]}
\expandafter\def\csname hrtwo@d_sparse_moe\endcsname{0.02}
\expandafter\def\csname hrnum@d_knora_u\endcsname{0.038}
\expandafter\def\csname hrci@d_knora_u\endcsname{[0.028, 0.049]}
\expandafter\def\csname hrtwo@d_knora_u\endcsname{0.04}
\expandafter\def\csname hrnum@d_meta_des\endcsname{0.057}
\expandafter\def\csname hrci@d_meta_des\endcsname{[0.046, 0.068]}
\expandafter\def\csname hrtwo@d_meta_des\endcsname{0.06}
\expandafter\def\csname hrnum@d_knora_e\endcsname{0.074}
\expandafter\def\csname hrci@d_knora_e\endcsname{[0.062, 0.087]}
\expandafter\def\csname hrtwo@d_knora_e\endcsname{0.07}
\expandafter\def\csname hrnum@d_stacking\endcsname{0.006}
\expandafter\def\csname hrci@d_stacking\endcsname{[0.000, 0.012]}
\expandafter\def\csname hrtwo@d_stacking\endcsname{0.01}
\expandafter\def\csname hrnum@d_knn\endcsname{0.003}
\expandafter\def\csname hrci@d_knn\endcsname{[\ensuremath{-}0.001, 0.009]}
\expandafter\def\csname hrtwo@d_knn\endcsname{0.00}
\expandafter\def\csname hrnum@d_uniform\endcsname{0.013}
\expandafter\def\csname hrci@d_uniform\endcsname{[0.006, 0.019]}
\expandafter\def\csname hrtwo@d_uniform\endcsname{0.01}
\expandafter\def\csname hrnum@d_greedy\endcsname{0.005}
\expandafter\def\csname hrci@d_greedy\endcsname{[0.001, 0.010]}
\expandafter\def\csname hrtwo@d_greedy\endcsname{0.01}
\expandafter\def\csname hrnum@d_modality\endcsname{0.010}
\expandafter\def\csname hrci@d_modality\endcsname{[0.003, 0.017]}
\expandafter\def\csname hrtwo@d_modality\endcsname{0.01}
\expandafter\def\csname hrnum@d_modality_oof\endcsname{0.007}
\expandafter\def\csname hrci@d_modality_oof\endcsname{[0.002, 0.012]}
\expandafter\def\csname hrtwo@d_modality_oof\endcsname{0.01}
\expandafter\def\csname hrnum@d_routellm\endcsname{0.010}
\expandafter\def\csname hrci@d_routellm\endcsname{[0.004, 0.017]}
\expandafter\def\csname hrtwo@d_routellm\endcsname{0.01}
\expandafter\def\csname hrnum@d_routerbench\endcsname{0.012}
\expandafter\def\csname hrci@d_routerbench\endcsname{[0.005, 0.019]}
\expandafter\def\csname hrtwo@d_routerbench\endcsname{0.01}
\expandafter\def\csname hrnum@d_logme\endcsname{0.013}
\expandafter\def\csname hrci@d_logme\endcsname{[0.006, 0.020]}
\expandafter\def\csname hrtwo@d_logme\endcsname{0.01}
\expandafter\def\csname hrnum@bs_task_gap\endcsname{0.017}
\expandafter\def\csname hrci@bs_task_gap\endcsname{[0.010, 0.025]}
\expandafter\def\csname hrtwo@bs_task_gap\endcsname{0.02}
\expandafter\def\csname hrnum@d_best_overall\endcsname{0.048}
\expandafter\def\csname hrci@d_best_overall\endcsname{[0.038, 0.058]}
\expandafter\def\csname hrtwo@d_best_overall\endcsname{0.05}
\expandafter\def\csname hrnum@d_harness\endcsname{0.003}
\expandafter\def\csname hrci@d_harness\endcsname{[\ensuremath{-}0.002, 0.007]}
\expandafter\def\csname hrtwo@d_harness\endcsname{0.00}
\expandafter\def\csname hrnum@h_uniform\endcsname{0.010}
\expandafter\def\csname hrci@h_uniform\endcsname{[0.004, 0.016]}
\expandafter\def\csname hrtwo@h_uniform\endcsname{0.01}
\expandafter\def\csname hrnum@h_stacking\endcsname{0.003}
\expandafter\def\csname hrci@h_stacking\endcsname{[\ensuremath{-}0.003, 0.009]}
\expandafter\def\csname hrtwo@h_stacking\endcsname{0.00}
\expandafter\def\csname hrnum@h_soft_moe\endcsname{0.008}
\expandafter\def\csname hrci@h_soft_moe\endcsname{[0.003, 0.014]}
\expandafter\def\csname hrtwo@h_soft_moe\endcsname{0.01}
\expandafter\def\csname hrnum@h_greedy\endcsname{0.003}
\expandafter\def\csname hrci@h_greedy\endcsname{[\ensuremath{-}0.003, 0.008]}
\expandafter\def\csname hrtwo@h_greedy\endcsname{0.00}
\expandafter\def\csname hrnum@harness_macro\endcsname{0.877}
\expandafter\def\csname hrci@harness_macro\endcsname{[0.866, 0.889]}
\expandafter\def\csname hrtwo@harness_macro\endcsname{0.88}
\expandafter\def\csname hrnum@harness_calls\endcsname{1.81}
\expandafter\def\csname hrnum@hr_calls\endcsname{2.55}
\expandafter\def\csname hrnum@harness_fewer_calls\endcsname{82\%}
\expandafter\def\csname hrnum@harness_less_time\endcsname{77.5\%}
\expandafter\def\csname hrnum@harness_ms\endcsname{42.7}
\expandafter\def\csname hrnum@uniform_ms\endcsname{190.1}
\expandafter\def\csname hrnum@hr_ms\endcsname{59.9}
\expandafter\def\csname hrnum@router_ms\endcsname{6.1}
\expandafter\def\csname hrnum@costmin\endcsname{6.1}
\expandafter\def\csname hrnum@costmax\endcsname{41.1}
\expandafter\def\csname hrnum@harness_one_model\endcsname{56\%}
\expandafter\def\csname hrnum@oracle_macro\endcsname{0.980}
\expandafter\def\csname hrtwo@oracle_macro\endcsname{0.98}
\expandafter\def\csname hrnum@m_abl_feat_biomedclip\endcsname{0.878}
\expandafter\def\csname hrci@m_abl_feat_biomedclip\endcsname{[0.866, 0.889]}
\expandafter\def\csname hrtwo@m_abl_feat_biomedclip\endcsname{0.88}
\expandafter\def\csname hrnum@calls_abl_feat_biomedclip\endcsname{2.44}
\expandafter\def\csname hrnum@ms_abl_feat_biomedclip\endcsname{59}
\expandafter\def\csname hrnum@d_abl_feat_biomedclip\endcsname{0.002}
\expandafter\def\csname hrci@d_abl_feat_biomedclip\endcsname{[\ensuremath{-}0.003, 0.008]}
\expandafter\def\csname hrtwo@d_abl_feat_biomedclip\endcsname{0.00}
\expandafter\def\csname hrnum@a_d_abl_feat_biomedclip\endcsname{0.002}
\expandafter\def\csname hrtwo@a_d_abl_feat_biomedclip\endcsname{0.00}
\expandafter\def\csname hrnum@m_abl_feat_dinov2_large\endcsname{0.871}
\expandafter\def\csname hrci@m_abl_feat_dinov2_large\endcsname{[0.859, 0.883]}
\expandafter\def\csname hrtwo@m_abl_feat_dinov2_large\endcsname{0.87}
\expandafter\def\csname hrnum@calls_abl_feat_dinov2_large\endcsname{2.84}
\expandafter\def\csname hrnum@ms_abl_feat_dinov2_large\endcsname{66}
\expandafter\def\csname hrnum@d_abl_feat_dinov2_large\endcsname{0.009}
\expandafter\def\csname hrci@d_abl_feat_dinov2_large\endcsname{[0.004, 0.014]}
\expandafter\def\csname hrtwo@d_abl_feat_dinov2_large\endcsname{0.01}
\expandafter\def\csname hrnum@a_d_abl_feat_dinov2_large\endcsname{0.009}
\expandafter\def\csname hrtwo@a_d_abl_feat_dinov2_large\endcsname{0.01}
\expandafter\def\csname hrnum@m_abl_feat_task_id\endcsname{0.875}
\expandafter\def\csname hrci@m_abl_feat_task_id\endcsname{[0.863, 0.887]}
\expandafter\def\csname hrtwo@m_abl_feat_task_id\endcsname{0.88}
\expandafter\def\csname hrnum@calls_abl_feat_task_id\endcsname{2.62}
\expandafter\def\csname hrnum@ms_abl_feat_task_id\endcsname{61}
\expandafter\def\csname hrnum@d_abl_feat_task_id\endcsname{0.005}
\expandafter\def\csname hrci@d_abl_feat_task_id\endcsname{[0.000, 0.010]}
\expandafter\def\csname hrtwo@d_abl_feat_task_id\endcsname{0.00}
\expandafter\def\csname hrnum@a_d_abl_feat_task_id\endcsname{0.005}
\expandafter\def\csname hrtwo@a_d_abl_feat_task_id\endcsname{0.00}
\expandafter\def\csname hrnum@m_abl_geometric_fusion\endcsname{0.879}
\expandafter\def\csname hrci@m_abl_geometric_fusion\endcsname{[0.868, 0.890]}
\expandafter\def\csname hrtwo@m_abl_geometric_fusion\endcsname{0.88}
\expandafter\def\csname hrnum@calls_abl_geometric_fusion\endcsname{2.44}
\expandafter\def\csname hrnum@ms_abl_geometric_fusion\endcsname{58}
\expandafter\def\csname hrnum@d_abl_geometric_fusion\endcsname{0.001}
\expandafter\def\csname hrci@d_abl_geometric_fusion\endcsname{[\ensuremath{-}0.001, 0.002]}
\expandafter\def\csname hrtwo@d_abl_geometric_fusion\endcsname{0.00}
\expandafter\def\csname hrnum@a_d_abl_geometric_fusion\endcsname{0.001}
\expandafter\def\csname hrtwo@a_d_abl_geometric_fusion\endcsname{0.00}
\expandafter\def\csname hrnum@m_abl_picks1\endcsname{0.875}
\expandafter\def\csname hrci@m_abl_picks1\endcsname{[0.865, 0.886]}
\expandafter\def\csname hrtwo@m_abl_picks1\endcsname{0.88}
\expandafter\def\csname hrnum@calls_abl_picks1\endcsname{1.61}
\expandafter\def\csname hrnum@ms_abl_picks1\endcsname{40}
\expandafter\def\csname hrnum@d_abl_picks1\endcsname{0.004}
\expandafter\def\csname hrci@d_abl_picks1\endcsname{[0.001, 0.008]}
\expandafter\def\csname hrtwo@d_abl_picks1\endcsname{0.00}
\expandafter\def\csname hrnum@a_d_abl_picks1\endcsname{0.004}
\expandafter\def\csname hrtwo@a_d_abl_picks1\endcsname{0.00}
\expandafter\def\csname hrnum@m_abl_picks3\endcsname{0.881}
\expandafter\def\csname hrci@m_abl_picks3\endcsname{[0.870, 0.892]}
\expandafter\def\csname hrtwo@m_abl_picks3\endcsname{0.88}
\expandafter\def\csname hrnum@calls_abl_picks3\endcsname{2.94}
\expandafter\def\csname hrnum@ms_abl_picks3\endcsname{68}
\expandafter\def\csname hrnum@d_abl_picks3\endcsname{\ensuremath{-}0.002}
\expandafter\def\csname hrci@d_abl_picks3\endcsname{[\ensuremath{-}0.003, 0.000]}
\expandafter\def\csname hrtwo@d_abl_picks3\endcsname{0.00}
\expandafter\def\csname hrnum@a_d_abl_picks3\endcsname{0.002}
\expandafter\def\csname hrtwo@a_d_abl_picks3\endcsname{0.00}
\expandafter\def\csname hrnum@m_abl_size1\endcsname{0.878}
\expandafter\def\csname hrci@m_abl_size1\endcsname{[0.867, 0.889]}
\expandafter\def\csname hrtwo@m_abl_size1\endcsname{0.88}
\expandafter\def\csname hrnum@calls_abl_size1\endcsname{3.00}
\expandafter\def\csname hrnum@ms_abl_size1\endcsname{69}
\expandafter\def\csname hrnum@d_abl_size1\endcsname{0.002}
\expandafter\def\csname hrci@d_abl_size1\endcsname{[\ensuremath{-}0.002, 0.006]}
\expandafter\def\csname hrtwo@d_abl_size1\endcsname{0.00}
\expandafter\def\csname hrnum@a_d_abl_size1\endcsname{0.002}
\expandafter\def\csname hrtwo@a_d_abl_size1\endcsname{0.00}
\expandafter\def\csname hrnum@m_abl_size2\endcsname{0.876}
\expandafter\def\csname hrci@m_abl_size2\endcsname{[0.865, 0.887]}
\expandafter\def\csname hrtwo@m_abl_size2\endcsname{0.88}
\expandafter\def\csname hrnum@calls_abl_size2\endcsname{2.48}
\expandafter\def\csname hrnum@ms_abl_size2\endcsname{58}
\expandafter\def\csname hrnum@d_abl_size2\endcsname{0.004}
\expandafter\def\csname hrci@d_abl_size2\endcsname{[0.002, 0.007]}
\expandafter\def\csname hrtwo@d_abl_size2\endcsname{0.00}
\expandafter\def\csname hrnum@a_d_abl_size2\endcsname{0.004}
\expandafter\def\csname hrtwo@a_d_abl_size2\endcsname{0.00}
\expandafter\def\csname hrnum@m_abl_size3\endcsname{0.879}
\expandafter\def\csname hrci@m_abl_size3\endcsname{[0.868, 0.890]}
\expandafter\def\csname hrtwo@m_abl_size3\endcsname{0.88}
\expandafter\def\csname hrnum@calls_abl_size3\endcsname{2.73}
\expandafter\def\csname hrnum@ms_abl_size3\endcsname{64}
\expandafter\def\csname hrnum@d_abl_size3\endcsname{0.001}
\expandafter\def\csname hrci@d_abl_size3\endcsname{[\ensuremath{-}0.002, 0.003]}
\expandafter\def\csname hrtwo@d_abl_size3\endcsname{0.00}
\expandafter\def\csname hrnum@a_d_abl_size3\endcsname{0.001}
\expandafter\def\csname hrtwo@a_d_abl_size3\endcsname{0.00}
\expandafter\def\csname hrnum@m_abl_size4\endcsname{0.879}
\expandafter\def\csname hrci@m_abl_size4\endcsname{[0.868, 0.890]}
\expandafter\def\csname hrtwo@m_abl_size4\endcsname{0.88}
\expandafter\def\csname hrnum@calls_abl_size4\endcsname{2.87}
\expandafter\def\csname hrnum@ms_abl_size4\endcsname{67}
\expandafter\def\csname hrnum@d_abl_size4\endcsname{0.001}
\expandafter\def\csname hrci@d_abl_size4\endcsname{[\ensuremath{-}0.003, 0.004]}
\expandafter\def\csname hrtwo@d_abl_size4\endcsname{0.00}
\expandafter\def\csname hrnum@a_d_abl_size4\endcsname{0.001}
\expandafter\def\csname hrtwo@a_d_abl_size4\endcsname{0.00}
\expandafter\def\csname hrnum@m_cost_lam0.05\endcsname{0.879}
\expandafter\def\csname hrci@m_cost_lam0.05\endcsname{[0.868, 0.890]}
\expandafter\def\csname hrtwo@m_cost_lam0.05\endcsname{0.88}
\expandafter\def\csname hrnum@calls_cost_lam0.05\endcsname{2.71}
\expandafter\def\csname hrnum@ms_cost_lam0.05\endcsname{62}
\expandafter\def\csname hrnum@d_cost_lam0.05\endcsname{0.000}
\expandafter\def\csname hrci@d_cost_lam0.05\endcsname{[\ensuremath{-}0.002, 0.003]}
\expandafter\def\csname hrtwo@d_cost_lam0.05\endcsname{0.00}
\expandafter\def\csname hrnum@a_d_cost_lam0.05\endcsname{0.000}
\expandafter\def\csname hrtwo@a_d_cost_lam0.05\endcsname{0.00}
\expandafter\def\csname hrnum@m_cost_lam0.1\endcsname{0.879}
\expandafter\def\csname hrci@m_cost_lam0.1\endcsname{[0.868, 0.890]}
\expandafter\def\csname hrtwo@m_cost_lam0.1\endcsname{0.88}
\expandafter\def\csname hrnum@calls_cost_lam0.1\endcsname{2.46}
\expandafter\def\csname hrnum@ms_cost_lam0.1\endcsname{56}
\expandafter\def\csname hrnum@d_cost_lam0.1\endcsname{0.001}
\expandafter\def\csname hrci@d_cost_lam0.1\endcsname{[\ensuremath{-}0.001, 0.003]}
\expandafter\def\csname hrtwo@d_cost_lam0.1\endcsname{0.00}
\expandafter\def\csname hrnum@a_d_cost_lam0.1\endcsname{0.001}
\expandafter\def\csname hrtwo@a_d_cost_lam0.1\endcsname{0.00}
\expandafter\def\csname hrnum@m_cost_lam0.2\endcsname{0.878}
\expandafter\def\csname hrci@m_cost_lam0.2\endcsname{[0.867, 0.889]}
\expandafter\def\csname hrtwo@m_cost_lam0.2\endcsname{0.88}
\expandafter\def\csname hrnum@calls_cost_lam0.2\endcsname{2.51}
\expandafter\def\csname hrnum@ms_cost_lam0.2\endcsname{54}
\expandafter\def\csname hrnum@d_cost_lam0.2\endcsname{0.001}
\expandafter\def\csname hrci@d_cost_lam0.2\endcsname{[\ensuremath{-}0.002, 0.004]}
\expandafter\def\csname hrtwo@d_cost_lam0.2\endcsname{0.00}
\expandafter\def\csname hrnum@a_d_cost_lam0.2\endcsname{0.001}
\expandafter\def\csname hrtwo@a_d_cost_lam0.2\endcsname{0.00}
\expandafter\def\csname hrnum@m_cost_lam0.5\endcsname{0.876}
\expandafter\def\csname hrci@m_cost_lam0.5\endcsname{[0.865, 0.887]}
\expandafter\def\csname hrtwo@m_cost_lam0.5\endcsname{0.88}
\expandafter\def\csname hrnum@calls_cost_lam0.5\endcsname{2.31}
\expandafter\def\csname hrnum@ms_cost_lam0.5\endcsname{47}
\expandafter\def\csname hrnum@d_cost_lam0.5\endcsname{0.004}
\expandafter\def\csname hrci@d_cost_lam0.5\endcsname{[0.000, 0.008]}
\expandafter\def\csname hrtwo@d_cost_lam0.5\endcsname{0.00}
\expandafter\def\csname hrnum@a_d_cost_lam0.5\endcsname{0.004}
\expandafter\def\csname hrtwo@a_d_cost_lam0.5\endcsname{0.00}
\expandafter\def\csname hrnum@m_cost_lam1.0\endcsname{0.873}
\expandafter\def\csname hrci@m_cost_lam1.0\endcsname{[0.862, 0.884]}
\expandafter\def\csname hrtwo@m_cost_lam1.0\endcsname{0.87}
\expandafter\def\csname hrnum@calls_cost_lam1.0\endcsname{1.95}
\expandafter\def\csname hrnum@ms_cost_lam1.0\endcsname{40}
\expandafter\def\csname hrnum@d_cost_lam1.0\endcsname{0.007}
\expandafter\def\csname hrci@d_cost_lam1.0\endcsname{[0.003, 0.011]}
\expandafter\def\csname hrtwo@d_cost_lam1.0\endcsname{0.01}
\expandafter\def\csname hrnum@a_d_cost_lam1.0\endcsname{0.007}
\expandafter\def\csname hrtwo@a_d_cost_lam1.0\endcsname{0.01}
\expandafter\def\csname hrnum@m_cost_lam2.0\endcsname{0.873}
\expandafter\def\csname hrci@m_cost_lam2.0\endcsname{[0.862, 0.884]}
\expandafter\def\csname hrtwo@m_cost_lam2.0\endcsname{0.87}
\expandafter\def\csname hrnum@calls_cost_lam2.0\endcsname{1.96}
\expandafter\def\csname hrnum@ms_cost_lam2.0\endcsname{37}
\expandafter\def\csname hrnum@d_cost_lam2.0\endcsname{0.007}
\expandafter\def\csname hrci@d_cost_lam2.0\endcsname{[0.003, 0.011]}
\expandafter\def\csname hrtwo@d_cost_lam2.0\endcsname{0.01}
\expandafter\def\csname hrnum@a_d_cost_lam2.0\endcsname{0.007}
\expandafter\def\csname hrtwo@a_d_cost_lam2.0\endcsname{0.01}
\expandafter\def\csname hrnum@m_harness_fallback\endcsname{0.877}
\expandafter\def\csname hrci@m_harness_fallback\endcsname{[0.865, 0.888]}
\expandafter\def\csname hrtwo@m_harness_fallback\endcsname{0.88}
\expandafter\def\csname hrnum@calls_harness_fallback\endcsname{2.12}
\expandafter\def\csname hrnum@ms_harness_fallback\endcsname{48}
\expandafter\def\csname hrnum@d_harness_fallback\endcsname{0.003}
\expandafter\def\csname hrci@d_harness_fallback\endcsname{[\ensuremath{-}0.002, 0.007]}
\expandafter\def\csname hrtwo@d_harness_fallback\endcsname{0.00}
\expandafter\def\csname hrnum@a_d_harness_fallback\endcsname{0.003}
\expandafter\def\csname hrtwo@a_d_harness_fallback\endcsname{0.00}
\expandafter\def\csname hrnum@m_harness_theta0.5\endcsname{0.871}
\expandafter\def\csname hrci@m_harness_theta0.5\endcsname{[0.859, 0.881]}
\expandafter\def\csname hrtwo@m_harness_theta0.5\endcsname{0.87}
\expandafter\def\csname hrnum@calls_harness_theta0.5\endcsname{1.04}
\expandafter\def\csname hrnum@ms_harness_theta0.5\endcsname{28}
\expandafter\def\csname hrnum@d_harness_theta0.5\endcsname{0.009}
\expandafter\def\csname hrci@d_harness_theta0.5\endcsname{[0.004, 0.014]}
\expandafter\def\csname hrtwo@d_harness_theta0.5\endcsname{0.01}
\expandafter\def\csname hrnum@a_d_harness_theta0.5\endcsname{0.009}
\expandafter\def\csname hrtwo@a_d_harness_theta0.5\endcsname{0.01}
\expandafter\def\csname hrnum@m_harness_theta0.6\endcsname{0.873}
\expandafter\def\csname hrci@m_harness_theta0.6\endcsname{[0.862, 0.884]}
\expandafter\def\csname hrtwo@m_harness_theta0.6\endcsname{0.87}
\expandafter\def\csname hrnum@calls_harness_theta0.6\endcsname{1.28}
\expandafter\def\csname hrnum@ms_harness_theta0.6\endcsname{32}
\expandafter\def\csname hrnum@d_harness_theta0.6\endcsname{0.006}
\expandafter\def\csname hrci@d_harness_theta0.6\endcsname{[0.002, 0.011]}
\expandafter\def\csname hrtwo@d_harness_theta0.6\endcsname{0.01}
\expandafter\def\csname hrnum@a_d_harness_theta0.6\endcsname{0.006}
\expandafter\def\csname hrtwo@a_d_harness_theta0.6\endcsname{0.01}
\expandafter\def\csname hrnum@m_harness_theta0.7\endcsname{0.874}
\expandafter\def\csname hrci@m_harness_theta0.7\endcsname{[0.862, 0.885]}
\expandafter\def\csname hrtwo@m_harness_theta0.7\endcsname{0.87}
\expandafter\def\csname hrnum@calls_harness_theta0.7\endcsname{1.50}
\expandafter\def\csname hrnum@ms_harness_theta0.7\endcsname{36}
\expandafter\def\csname hrnum@d_harness_theta0.7\endcsname{0.006}
\expandafter\def\csname hrci@d_harness_theta0.7\endcsname{[0.001, 0.011]}
\expandafter\def\csname hrtwo@d_harness_theta0.7\endcsname{0.01}
\expandafter\def\csname hrnum@a_d_harness_theta0.7\endcsname{0.006}
\expandafter\def\csname hrtwo@a_d_harness_theta0.7\endcsname{0.01}
\expandafter\def\csname hrnum@m_harness_theta0.8\endcsname{0.875}
\expandafter\def\csname hrci@m_harness_theta0.8\endcsname{[0.864, 0.887]}
\expandafter\def\csname hrtwo@m_harness_theta0.8\endcsname{0.88}
\expandafter\def\csname hrnum@calls_harness_theta0.8\endcsname{1.64}
\expandafter\def\csname hrnum@ms_harness_theta0.8\endcsname{39}
\expandafter\def\csname hrnum@d_harness_theta0.8\endcsname{0.004}
\expandafter\def\csname hrci@d_harness_theta0.8\endcsname{[0.000, 0.009]}
\expandafter\def\csname hrtwo@d_harness_theta0.8\endcsname{0.00}
\expandafter\def\csname hrnum@a_d_harness_theta0.8\endcsname{0.004}
\expandafter\def\csname hrtwo@a_d_harness_theta0.8\endcsname{0.00}
\expandafter\def\csname hrnum@m_harness_theta0.9\endcsname{0.879}
\expandafter\def\csname hrci@m_harness_theta0.9\endcsname{[0.867, 0.891]}
\expandafter\def\csname hrtwo@m_harness_theta0.9\endcsname{0.88}
\expandafter\def\csname hrnum@calls_harness_theta0.9\endcsname{1.92}
\expandafter\def\csname hrnum@ms_harness_theta0.9\endcsname{45}
\expandafter\def\csname hrnum@d_harness_theta0.9\endcsname{0.001}
\expandafter\def\csname hrci@d_harness_theta0.9\endcsname{[\ensuremath{-}0.004, 0.005]}
\expandafter\def\csname hrtwo@d_harness_theta0.9\endcsname{0.00}
\expandafter\def\csname hrnum@a_d_harness_theta0.9\endcsname{0.001}
\expandafter\def\csname hrtwo@a_d_harness_theta0.9\endcsname{0.00}
\expandafter\def\csname hrnum@m_harness_theta0.95\endcsname{0.879}
\expandafter\def\csname hrci@m_harness_theta0.95\endcsname{[0.867, 0.890]}
\expandafter\def\csname hrtwo@m_harness_theta0.95\endcsname{0.88}
\expandafter\def\csname hrnum@calls_harness_theta0.95\endcsname{2.12}
\expandafter\def\csname hrnum@ms_harness_theta0.95\endcsname{49}
\expandafter\def\csname hrnum@d_harness_theta0.95\endcsname{0.001}
\expandafter\def\csname hrci@d_harness_theta0.95\endcsname{[\ensuremath{-}0.004, 0.006]}
\expandafter\def\csname hrtwo@d_harness_theta0.95\endcsname{0.00}
\expandafter\def\csname hrnum@a_d_harness_theta0.95\endcsname{0.001}
\expandafter\def\csname hrtwo@a_d_harness_theta0.95\endcsname{0.00}
\expandafter\def\csname hrnum@m_harness_theta0.99\endcsname{0.877}
\expandafter\def\csname hrci@m_harness_theta0.99\endcsname{[0.865, 0.889]}
\expandafter\def\csname hrtwo@m_harness_theta0.99\endcsname{0.88}
\expandafter\def\csname hrnum@calls_harness_theta0.99\endcsname{2.59}
\expandafter\def\csname hrnum@ms_harness_theta0.99\endcsname{59}
\expandafter\def\csname hrnum@d_harness_theta0.99\endcsname{0.003}
\expandafter\def\csname hrci@d_harness_theta0.99\endcsname{[\ensuremath{-}0.002, 0.008]}
\expandafter\def\csname hrtwo@d_harness_theta0.99\endcsname{0.00}
\expandafter\def\csname hrnum@a_d_harness_theta0.99\endcsname{0.003}
\expandafter\def\csname hrtwo@a_d_harness_theta0.99\endcsname{0.00}
\expandafter\def\csname hrnum@m_harness_theta1.01\endcsname{0.877}
\expandafter\def\csname hrci@m_harness_theta1.01\endcsname{[0.865, 0.888]}
\expandafter\def\csname hrtwo@m_harness_theta1.01\endcsname{0.88}
\expandafter\def\csname hrnum@calls_harness_theta1.01\endcsname{3.13}
\expandafter\def\csname hrnum@ms_harness_theta1.01\endcsname{70}
\expandafter\def\csname hrnum@d_harness_theta1.01\endcsname{0.003}
\expandafter\def\csname hrci@d_harness_theta1.01\endcsname{[\ensuremath{-}0.002, 0.009]}
\expandafter\def\csname hrtwo@d_harness_theta1.01\endcsname{0.00}
\expandafter\def\csname hrnum@a_d_harness_theta1.01\endcsname{0.003}
\expandafter\def\csname hrtwo@a_d_harness_theta1.01\endcsname{0.00}
\expandafter\def\csname hrnum@m_healthrouter_fallback\endcsname{0.880}
\expandafter\def\csname hrci@m_healthrouter_fallback\endcsname{[0.869, 0.891]}
\expandafter\def\csname hrtwo@m_healthrouter_fallback\endcsname{0.88}
\expandafter\def\csname hrnum@calls_healthrouter_fallback\endcsname{2.69}
\expandafter\def\csname hrnum@ms_healthrouter_fallback\endcsname{62}
\expandafter\def\csname hrnum@d_healthrouter_fallback\endcsname{0.000}
\expandafter\def\csname hrci@d_healthrouter_fallback\endcsname{[0.000, 0.000]}
\expandafter\def\csname hrtwo@d_healthrouter_fallback\endcsname{0.00}
\expandafter\def\csname hrnum@a_d_healthrouter_fallback\endcsname{0.000}
\expandafter\def\csname hrtwo@a_d_healthrouter_fallback\endcsname{0.00}
\expandafter\def\csname hrnum@m_hr_candidate_mlp\endcsname{0.869}
\expandafter\def\csname hrci@m_hr_candidate_mlp\endcsname{[0.858, 0.881]}
\expandafter\def\csname hrtwo@m_hr_candidate_mlp\endcsname{0.87}
\expandafter\def\csname hrnum@calls_hr_candidate_mlp\endcsname{4.60}
\expandafter\def\csname hrnum@ms_hr_candidate_mlp\endcsname{96}
\expandafter\def\csname hrnum@d_hr_candidate_mlp\endcsname{0.010}
\expandafter\def\csname hrci@d_hr_candidate_mlp\endcsname{[0.004, 0.017]}
\expandafter\def\csname hrtwo@d_hr_candidate_mlp\endcsname{0.01}
\expandafter\def\csname hrnum@a_d_hr_candidate_mlp\endcsname{0.010}
\expandafter\def\csname hrtwo@a_d_hr_candidate_mlp\endcsname{0.01}
\expandafter\def\csname hrnum@m_hr_collection_mlp\endcsname{0.853}
\expandafter\def\csname hrci@m_hr_collection_mlp\endcsname{[0.841, 0.864]}
\expandafter\def\csname hrtwo@m_hr_collection_mlp\endcsname{0.85}
\expandafter\def\csname hrnum@calls_hr_collection_mlp\endcsname{2.50}
\expandafter\def\csname hrnum@ms_hr_collection_mlp\endcsname{56}
\expandafter\def\csname hrnum@d_hr_collection_mlp\endcsname{0.027}
\expandafter\def\csname hrci@d_hr_collection_mlp\endcsname{[0.020, 0.035]}
\expandafter\def\csname hrtwo@d_hr_collection_mlp\endcsname{0.03}
\expandafter\def\csname hrnum@a_d_hr_collection_mlp\endcsname{0.027}
\expandafter\def\csname hrtwo@a_d_hr_collection_mlp\endcsname{0.03}
\expandafter\def\csname hrnum@harness_one_chest_xray\endcsname{68\%}
\expandafter\def\csname hrnum@harness_one_pathology\endcsname{87\%}
\expandafter\def\csname hrnum@harness_one_fundus\endcsname{52\%}
\expandafter\def\csname hrnum@harness_one_mammography\endcsname{17\%}
\expandafter\def\csname hrnum@bs_task_macro\endcsname{0.863}
\expandafter\def\csname hrtwo@bs_task_macro\endcsname{0.86}
\expandafter\def\csname hrnum@n_collections\endcsname{175}
\expandafter\def\csname hrnum@hr_chest_xray\endcsname{0.972}
\expandafter\def\csname hrci@hr_chest_xray\endcsname{[0.961, 0.981]}
\expandafter\def\csname hrtwo@hr_chest_xray\endcsname{0.97}
\expandafter\def\csname hrnum@d_greedy_ensemble_selection_chest_xray\endcsname{0.003}
\expandafter\def\csname hrci@d_greedy_ensemble_selection_chest_xray\endcsname{[0.000, 0.007]}
\expandafter\def\csname hrtwo@d_greedy_ensemble_selection_chest_xray\endcsname{0.00}
\expandafter\def\csname hrnum@a_d_greedy_ensemble_selection_chest_xray\endcsname{0.003}
\expandafter\def\csname hrtwo@a_d_greedy_ensemble_selection_chest_xray\endcsname{0.00}
\expandafter\def\csname hrnum@d_stacking_chest_xray\endcsname{0.004}
\expandafter\def\csname hrci@d_stacking_chest_xray\endcsname{[\ensuremath{-}0.001, 0.009]}
\expandafter\def\csname hrtwo@d_stacking_chest_xray\endcsname{0.00}
\expandafter\def\csname hrnum@a_d_stacking_chest_xray\endcsname{0.004}
\expandafter\def\csname hrtwo@a_d_stacking_chest_xray\endcsname{0.00}
\expandafter\def\csname hrnum@d_uniform_ensemble_chest_xray\endcsname{0.021}
\expandafter\def\csname hrci@d_uniform_ensemble_chest_xray\endcsname{[0.011, 0.031]}
\expandafter\def\csname hrtwo@d_uniform_ensemble_chest_xray\endcsname{0.02}
\expandafter\def\csname hrnum@a_d_uniform_ensemble_chest_xray\endcsname{0.021}
\expandafter\def\csname hrtwo@a_d_uniform_ensemble_chest_xray\endcsname{0.02}
\expandafter\def\csname hrnum@d_soft_moe_chest_xray\endcsname{0.010}
\expandafter\def\csname hrci@d_soft_moe_chest_xray\endcsname{[0.006, 0.016]}
\expandafter\def\csname hrtwo@d_soft_moe_chest_xray\endcsname{0.01}
\expandafter\def\csname hrnum@a_d_soft_moe_chest_xray\endcsname{0.010}
\expandafter\def\csname hrtwo@a_d_soft_moe_chest_xray\endcsname{0.01}
\expandafter\def\csname hrnum@d_healthrouter_harness_chest_xray\endcsname{0.010}
\expandafter\def\csname hrci@d_healthrouter_harness_chest_xray\endcsname{[0.006, 0.015]}
\expandafter\def\csname hrtwo@d_healthrouter_harness_chest_xray\endcsname{0.01}
\expandafter\def\csname hrnum@a_d_healthrouter_harness_chest_xray\endcsname{0.010}
\expandafter\def\csname hrtwo@a_d_healthrouter_harness_chest_xray\endcsname{0.01}
\expandafter\def\csname hrnum@d_modality_router_supervised_oof_chest_xray\endcsname{0.008}
\expandafter\def\csname hrci@d_modality_router_supervised_oof_chest_xray\endcsname{[0.003, 0.014]}
\expandafter\def\csname hrtwo@d_modality_router_supervised_oof_chest_xray\endcsname{0.01}
\expandafter\def\csname hrnum@a_d_modality_router_supervised_oof_chest_xray\endcsname{0.008}
\expandafter\def\csname hrtwo@a_d_modality_router_supervised_oof_chest_xray\endcsname{0.01}
\expandafter\def\csname hrnum@hr_pathology\endcsname{0.988}
\expandafter\def\csname hrci@hr_pathology\endcsname{[0.984, 0.992]}
\expandafter\def\csname hrtwo@hr_pathology\endcsname{0.99}
\expandafter\def\csname hrnum@d_greedy_ensemble_selection_pathology\endcsname{\ensuremath{-}0.001}
\expandafter\def\csname hrci@d_greedy_ensemble_selection_pathology\endcsname{[\ensuremath{-}0.002, 0.000]}
\expandafter\def\csname hrtwo@d_greedy_ensemble_selection_pathology\endcsname{0.00}
\expandafter\def\csname hrnum@a_d_greedy_ensemble_selection_pathology\endcsname{0.001}
\expandafter\def\csname hrtwo@a_d_greedy_ensemble_selection_pathology\endcsname{0.00}
\expandafter\def\csname hrnum@d_stacking_pathology\endcsname{\ensuremath{-}0.001}
\expandafter\def\csname hrci@d_stacking_pathology\endcsname{[\ensuremath{-}0.002, 0.000]}
\expandafter\def\csname hrtwo@d_stacking_pathology\endcsname{0.00}
\expandafter\def\csname hrnum@a_d_stacking_pathology\endcsname{0.001}
\expandafter\def\csname hrtwo@a_d_stacking_pathology\endcsname{0.00}
\expandafter\def\csname hrnum@d_uniform_ensemble_pathology\endcsname{0.011}
\expandafter\def\csname hrci@d_uniform_ensemble_pathology\endcsname{[0.007, 0.014]}
\expandafter\def\csname hrtwo@d_uniform_ensemble_pathology\endcsname{0.01}
\expandafter\def\csname hrnum@a_d_uniform_ensemble_pathology\endcsname{0.011}
\expandafter\def\csname hrtwo@a_d_uniform_ensemble_pathology\endcsname{0.01}
\expandafter\def\csname hrnum@d_soft_moe_pathology\endcsname{0.000}
\expandafter\def\csname hrci@d_soft_moe_pathology\endcsname{[\ensuremath{-}0.001, 0.001]}
\expandafter\def\csname hrtwo@d_soft_moe_pathology\endcsname{0.00}
\expandafter\def\csname hrnum@a_d_soft_moe_pathology\endcsname{0.000}
\expandafter\def\csname hrtwo@a_d_soft_moe_pathology\endcsname{0.00}
\expandafter\def\csname hrnum@d_healthrouter_harness_pathology\endcsname{0.002}
\expandafter\def\csname hrci@d_healthrouter_harness_pathology\endcsname{[0.001, 0.003]}
\expandafter\def\csname hrtwo@d_healthrouter_harness_pathology\endcsname{0.00}
\expandafter\def\csname hrnum@a_d_healthrouter_harness_pathology\endcsname{0.002}
\expandafter\def\csname hrtwo@a_d_healthrouter_harness_pathology\endcsname{0.00}
\expandafter\def\csname hrnum@d_modality_router_supervised_oof_pathology\endcsname{0.002}
\expandafter\def\csname hrci@d_modality_router_supervised_oof_pathology\endcsname{[0.001, 0.004]}
\expandafter\def\csname hrtwo@d_modality_router_supervised_oof_pathology\endcsname{0.00}
\expandafter\def\csname hrnum@a_d_modality_router_supervised_oof_pathology\endcsname{0.002}
\expandafter\def\csname hrtwo@a_d_modality_router_supervised_oof_pathology\endcsname{0.00}
\expandafter\def\csname hrnum@hr_fundus\endcsname{0.857}
\expandafter\def\csname hrci@hr_fundus\endcsname{[0.832, 0.880]}
\expandafter\def\csname hrtwo@hr_fundus\endcsname{0.86}
\expandafter\def\csname hrnum@d_greedy_ensemble_selection_fundus\endcsname{0.004}
\expandafter\def\csname hrci@d_greedy_ensemble_selection_fundus\endcsname{[\ensuremath{-}0.008, 0.017]}
\expandafter\def\csname hrtwo@d_greedy_ensemble_selection_fundus\endcsname{0.00}
\expandafter\def\csname hrnum@a_d_greedy_ensemble_selection_fundus\endcsname{0.004}
\expandafter\def\csname hrtwo@a_d_greedy_ensemble_selection_fundus\endcsname{0.00}
\expandafter\def\csname hrnum@d_stacking_fundus\endcsname{0.017}
\expandafter\def\csname hrci@d_stacking_fundus\endcsname{[0.002, 0.034]}
\expandafter\def\csname hrtwo@d_stacking_fundus\endcsname{0.02}
\expandafter\def\csname hrnum@a_d_stacking_fundus\endcsname{0.017}
\expandafter\def\csname hrtwo@a_d_stacking_fundus\endcsname{0.02}
\expandafter\def\csname hrnum@d_uniform_ensemble_fundus\endcsname{0.023}
\expandafter\def\csname hrci@d_uniform_ensemble_fundus\endcsname{[0.005, 0.042]}
\expandafter\def\csname hrtwo@d_uniform_ensemble_fundus\endcsname{0.02}
\expandafter\def\csname hrnum@a_d_uniform_ensemble_fundus\endcsname{0.023}
\expandafter\def\csname hrtwo@a_d_uniform_ensemble_fundus\endcsname{0.02}
\expandafter\def\csname hrnum@d_soft_moe_fundus\endcsname{0.009}
\expandafter\def\csname hrci@d_soft_moe_fundus\endcsname{[\ensuremath{-}0.004, 0.022]}
\expandafter\def\csname hrtwo@d_soft_moe_fundus\endcsname{0.01}
\expandafter\def\csname hrnum@a_d_soft_moe_fundus\endcsname{0.009}
\expandafter\def\csname hrtwo@a_d_soft_moe_fundus\endcsname{0.01}
\expandafter\def\csname hrnum@d_healthrouter_harness_fundus\endcsname{0.004}
\expandafter\def\csname hrci@d_healthrouter_harness_fundus\endcsname{[\ensuremath{-}0.008, 0.016]}
\expandafter\def\csname hrtwo@d_healthrouter_harness_fundus\endcsname{0.00}
\expandafter\def\csname hrnum@a_d_healthrouter_harness_fundus\endcsname{0.004}
\expandafter\def\csname hrtwo@a_d_healthrouter_harness_fundus\endcsname{0.00}
\expandafter\def\csname hrnum@d_modality_router_supervised_oof_fundus\endcsname{\ensuremath{-}0.001}
\expandafter\def\csname hrci@d_modality_router_supervised_oof_fundus\endcsname{[\ensuremath{-}0.014, 0.012]}
\expandafter\def\csname hrtwo@d_modality_router_supervised_oof_fundus\endcsname{0.00}
\expandafter\def\csname hrnum@a_d_modality_router_supervised_oof_fundus\endcsname{0.001}
\expandafter\def\csname hrtwo@a_d_modality_router_supervised_oof_fundus\endcsname{0.00}
\expandafter\def\csname hrnum@hr_mammography\endcsname{0.703}
\expandafter\def\csname hrci@hr_mammography\endcsname{[0.667, 0.737]}
\expandafter\def\csname hrtwo@hr_mammography\endcsname{0.70}
\expandafter\def\csname hrnum@d_greedy_ensemble_selection_mammography\endcsname{0.015}
\expandafter\def\csname hrci@d_greedy_ensemble_selection_mammography\endcsname{[0.000, 0.029]}
\expandafter\def\csname hrtwo@d_greedy_ensemble_selection_mammography\endcsname{0.01}
\expandafter\def\csname hrnum@a_d_greedy_ensemble_selection_mammography\endcsname{0.015}
\expandafter\def\csname hrtwo@a_d_greedy_ensemble_selection_mammography\endcsname{0.01}
\expandafter\def\csname hrnum@d_stacking_mammography\endcsname{0.002}
\expandafter\def\csname hrci@d_stacking_mammography\endcsname{[\ensuremath{-}0.015, 0.018]}
\expandafter\def\csname hrtwo@d_stacking_mammography\endcsname{0.00}
\expandafter\def\csname hrnum@a_d_stacking_mammography\endcsname{0.002}
\expandafter\def\csname hrtwo@a_d_stacking_mammography\endcsname{0.00}
\expandafter\def\csname hrnum@d_uniform_ensemble_mammography\endcsname{\ensuremath{-}0.004}
\expandafter\def\csname hrci@d_uniform_ensemble_mammography\endcsname{[\ensuremath{-}0.021, 0.013]}
\expandafter\def\csname hrtwo@d_uniform_ensemble_mammography\endcsname{0.00}
\expandafter\def\csname hrnum@a_d_uniform_ensemble_mammography\endcsname{0.004}
\expandafter\def\csname hrtwo@a_d_uniform_ensemble_mammography\endcsname{0.00}
\expandafter\def\csname hrnum@d_soft_moe_mammography\endcsname{0.023}
\expandafter\def\csname hrci@d_soft_moe_mammography\endcsname{[0.006, 0.039]}
\expandafter\def\csname hrtwo@d_soft_moe_mammography\endcsname{0.02}
\expandafter\def\csname hrnum@a_d_soft_moe_mammography\endcsname{0.023}
\expandafter\def\csname hrtwo@a_d_soft_moe_mammography\endcsname{0.02}
\expandafter\def\csname hrnum@d_healthrouter_harness_mammography\endcsname{\ensuremath{-}0.005}
\expandafter\def\csname hrci@d_healthrouter_harness_mammography\endcsname{[\ensuremath{-}0.017, 0.008]}
\expandafter\def\csname hrtwo@d_healthrouter_harness_mammography\endcsname{0.00}
\expandafter\def\csname hrnum@a_d_healthrouter_harness_mammography\endcsname{0.005}
\expandafter\def\csname hrtwo@a_d_healthrouter_harness_mammography\endcsname{0.00}
\expandafter\def\csname hrnum@d_modality_router_supervised_oof_mammography\endcsname{0.019}
\expandafter\def\csname hrci@d_modality_router_supervised_oof_mammography\endcsname{[0.004, 0.035]}
\expandafter\def\csname hrtwo@d_modality_router_supervised_oof_mammography\endcsname{0.02}
\expandafter\def\csname hrnum@a_d_modality_router_supervised_oof_mammography\endcsname{0.019}
\expandafter\def\csname hrtwo@a_d_modality_router_supervised_oof_mammography\endcsname{0.02}
\expandafter\def\csname hrnum@n_external\endcsname{2{,}050}
\expandafter\def\csname hrnum@ext_n_methods_standard\endcsname{20}
\expandafter\def\csname hrnum@ext_rank_hr_standard\endcsname{6}
\expandafter\def\csname hrnum@ext_rank_harness_standard\endcsname{12}
\expandafter\def\csname hrnum@ext_hr_fundus_standard\endcsname{0.659}
\expandafter\def\csname hrtwo@ext_hr_fundus_standard\endcsname{0.66}
\expandafter\def\csname hrnum@ext_healthrouter_harness_standard\endcsname{0.755}
\expandafter\def\csname hrci@ext_healthrouter_harness_standard\endcsname{[0.733, 0.779]}
\expandafter\def\csname hrtwo@ext_healthrouter_harness_standard\endcsname{0.76}
\expandafter\def\csname hrnum@ext_healthrouter_fallback_standard\endcsname{0.768}
\expandafter\def\csname hrci@ext_healthrouter_fallback_standard\endcsname{[0.746, 0.789]}
\expandafter\def\csname hrtwo@ext_healthrouter_fallback_standard\endcsname{0.77}
\expandafter\def\csname hrnum@ext_harness_fallback_standard\endcsname{0.755}
\expandafter\def\csname hrci@ext_harness_fallback_standard\endcsname{[0.733, 0.779]}
\expandafter\def\csname hrtwo@ext_harness_fallback_standard\endcsname{0.76}
\expandafter\def\csname hrnum@ext_uniform_ensemble_standard\endcsname{0.757}
\expandafter\def\csname hrci@ext_uniform_ensemble_standard\endcsname{[0.734, 0.779]}
\expandafter\def\csname hrtwo@ext_uniform_ensemble_standard\endcsname{0.76}
\expandafter\def\csname hrnum@ext_stacking_standard\endcsname{0.773}
\expandafter\def\csname hrci@ext_stacking_standard\endcsname{[0.752, 0.793]}
\expandafter\def\csname hrtwo@ext_stacking_standard\endcsname{0.77}
\expandafter\def\csname hrnum@ext_soft_moe_standard\endcsname{0.748}
\expandafter\def\csname hrci@ext_soft_moe_standard\endcsname{[0.725, 0.770]}
\expandafter\def\csname hrtwo@ext_soft_moe_standard\endcsname{0.75}
\expandafter\def\csname hrnum@ext_sparse_topk_moe_standard\endcsname{0.757}
\expandafter\def\csname hrci@ext_sparse_topk_moe_standard\endcsname{[0.733, 0.780]}
\expandafter\def\csname hrtwo@ext_sparse_topk_moe_standard\endcsname{0.76}
\expandafter\def\csname hrnum@ext_best_single_per_task_standard\endcsname{0.780}
\expandafter\def\csname hrci@ext_best_single_per_task_standard\endcsname{[0.758, 0.800]}
\expandafter\def\csname hrtwo@ext_best_single_per_task_standard\endcsname{0.78}
\expandafter\def\csname hrnum@ext_hr_standard\endcsname{0.768}
\expandafter\def\csname hrtwo@ext_hr_standard\endcsname{0.77}
\expandafter\def\csname hrnum@ext_d_soft_moe_standard\endcsname{0.020}
\expandafter\def\csname hrci@ext_d_soft_moe_standard\endcsname{[0.002, 0.037]}
\expandafter\def\csname hrtwo@ext_d_soft_moe_standard\endcsname{0.02}
\expandafter\def\csname hrnum@a_ext_d_soft_moe_standard\endcsname{0.020}
\expandafter\def\csname hrtwo@a_ext_d_soft_moe_standard\endcsname{0.02}
\expandafter\def\csname hrnum@ext_d_sparse_topk_moe_standard\endcsname{0.010}
\expandafter\def\csname hrci@ext_d_sparse_topk_moe_standard\endcsname{[\ensuremath{-}0.009, 0.031]}
\expandafter\def\csname hrtwo@ext_d_sparse_topk_moe_standard\endcsname{0.01}
\expandafter\def\csname hrnum@a_ext_d_sparse_topk_moe_standard\endcsname{0.010}
\expandafter\def\csname hrtwo@a_ext_d_sparse_topk_moe_standard\endcsname{0.01}
\expandafter\def\csname hrnum@ext_d_stacking_standard\endcsname{\ensuremath{-}0.005}
\expandafter\def\csname hrci@ext_d_stacking_standard\endcsname{[\ensuremath{-}0.023, 0.014]}
\expandafter\def\csname hrtwo@ext_d_stacking_standard\endcsname{\ensuremath{-}0.01}
\expandafter\def\csname hrnum@a_ext_d_stacking_standard\endcsname{0.005}
\expandafter\def\csname hrtwo@a_ext_d_stacking_standard\endcsname{0.01}
\expandafter\def\csname hrnum@ext_d_uniform_ensemble_standard\endcsname{0.010}
\expandafter\def\csname hrci@ext_d_uniform_ensemble_standard\endcsname{[\ensuremath{-}0.008, 0.030]}
\expandafter\def\csname hrtwo@ext_d_uniform_ensemble_standard\endcsname{0.01}
\expandafter\def\csname hrnum@a_ext_d_uniform_ensemble_standard\endcsname{0.010}
\expandafter\def\csname hrtwo@a_ext_d_uniform_ensemble_standard\endcsname{0.01}
\expandafter\def\csname hrnum@ext_d_modality_router_zeroshot_biomedclip_standard\endcsname{0.015}
\expandafter\def\csname hrci@ext_d_modality_router_zeroshot_biomedclip_standard\endcsname{[\ensuremath{-}0.005, 0.036]}
\expandafter\def\csname hrtwo@ext_d_modality_router_zeroshot_biomedclip_standard\endcsname{0.02}
\expandafter\def\csname hrnum@a_ext_d_modality_router_zeroshot_biomedclip_standard\endcsname{0.015}
\expandafter\def\csname hrtwo@a_ext_d_modality_router_zeroshot_biomedclip_standard\endcsname{0.02}
\expandafter\def\csname hrnum@ext_d_knora_u_standard\endcsname{0.011}
\expandafter\def\csname hrci@ext_d_knora_u_standard\endcsname{[\ensuremath{-}0.010, 0.032]}
\expandafter\def\csname hrtwo@ext_d_knora_u_standard\endcsname{0.01}
\expandafter\def\csname hrnum@a_ext_d_knora_u_standard\endcsname{0.011}
\expandafter\def\csname hrtwo@a_ext_d_knora_u_standard\endcsname{0.01}
\expandafter\def\csname hrnum@ext_d_healthrouter_harness_standard\endcsname{0.012}
\expandafter\def\csname hrci@ext_d_healthrouter_harness_standard\endcsname{[\ensuremath{-}0.002, 0.026]}
\expandafter\def\csname hrtwo@ext_d_healthrouter_harness_standard\endcsname{0.01}
\expandafter\def\csname hrnum@a_ext_d_healthrouter_harness_standard\endcsname{0.012}
\expandafter\def\csname hrtwo@a_ext_d_healthrouter_harness_standard\endcsname{0.01}
\expandafter\def\csname hrnum@ext_d_modality_router_supervised_standard\endcsname{0.014}
\expandafter\def\csname hrci@ext_d_modality_router_supervised_standard\endcsname{[\ensuremath{-}0.007, 0.035]}
\expandafter\def\csname hrtwo@ext_d_modality_router_supervised_standard\endcsname{0.01}
\expandafter\def\csname hrnum@a_ext_d_modality_router_supervised_standard\endcsname{0.014}
\expandafter\def\csname hrtwo@a_ext_d_modality_router_supervised_standard\endcsname{0.01}
\expandafter\def\csname hrnum@ext_d_best_single_per_task_standard\endcsname{\ensuremath{-}0.012}
\expandafter\def\csname hrci@ext_d_best_single_per_task_standard\endcsname{[\ensuremath{-}0.035, 0.010]}
\expandafter\def\csname hrtwo@ext_d_best_single_per_task_standard\endcsname{\ensuremath{-}0.01}
\expandafter\def\csname hrnum@a_ext_d_best_single_per_task_standard\endcsname{0.012}
\expandafter\def\csname hrtwo@a_ext_d_best_single_per_task_standard\endcsname{0.01}
\expandafter\def\csname hrnum@ext_d_greedy_ensemble_selection_standard\endcsname{\ensuremath{-}0.007}
\expandafter\def\csname hrci@ext_d_greedy_ensemble_selection_standard\endcsname{[\ensuremath{-}0.023, 0.009]}
\expandafter\def\csname hrtwo@ext_d_greedy_ensemble_selection_standard\endcsname{\ensuremath{-}0.01}
\expandafter\def\csname hrnum@a_ext_d_greedy_ensemble_selection_standard\endcsname{0.007}
\expandafter\def\csname hrtwo@a_ext_d_greedy_ensemble_selection_standard\endcsname{0.01}
\expandafter\def\csname hrnum@ext_d_modality_router_supervised_oof_standard\endcsname{\ensuremath{-}0.011}
\expandafter\def\csname hrci@ext_d_modality_router_supervised_oof_standard\endcsname{[\ensuremath{-}0.028, 0.007]}
\expandafter\def\csname hrtwo@ext_d_modality_router_supervised_oof_standard\endcsname{\ensuremath{-}0.01}
\expandafter\def\csname hrnum@a_ext_d_modality_router_supervised_oof_standard\endcsname{0.011}
\expandafter\def\csname hrtwo@a_ext_d_modality_router_supervised_oof_standard\endcsname{0.01}
\expandafter\def\csname hrnum@ext_d_healthrouter_fallback_standard\endcsname{0.000}
\expandafter\def\csname hrci@ext_d_healthrouter_fallback_standard\endcsname{[\ensuremath{-}0.001, 0.001]}
\expandafter\def\csname hrtwo@ext_d_healthrouter_fallback_standard\endcsname{0.00}
\expandafter\def\csname hrnum@a_ext_d_healthrouter_fallback_standard\endcsname{0.000}
\expandafter\def\csname hrtwo@a_ext_d_healthrouter_fallback_standard\endcsname{0.00}
\expandafter\def\csname hrnum@ext_d_harness_fallback_standard\endcsname{0.012}
\expandafter\def\csname hrci@ext_d_harness_fallback_standard\endcsname{[\ensuremath{-}0.002, 0.026]}
\expandafter\def\csname hrtwo@ext_d_harness_fallback_standard\endcsname{0.01}
\expandafter\def\csname hrnum@a_ext_d_harness_fallback_standard\endcsname{0.012}
\expandafter\def\csname hrtwo@a_ext_d_harness_fallback_standard\endcsname{0.01}
\expandafter\def\csname hrnum@ext_n_methods_grayscale\endcsname{20}
\expandafter\def\csname hrnum@ext_rank_hr_grayscale\endcsname{6}
\expandafter\def\csname hrnum@ext_rank_harness_grayscale\endcsname{3}
\expandafter\def\csname hrnum@ext_hr_fundus_grayscale\endcsname{0.488}
\expandafter\def\csname hrtwo@ext_hr_fundus_grayscale\endcsname{0.49}
\expandafter\def\csname hrnum@ext_healthrouter_harness_grayscale\endcsname{0.728}
\expandafter\def\csname hrci@ext_healthrouter_harness_grayscale\endcsname{[0.705, 0.751]}
\expandafter\def\csname hrtwo@ext_healthrouter_harness_grayscale\endcsname{0.73}
\expandafter\def\csname hrnum@ext_healthrouter_fallback_grayscale\endcsname{0.723}
\expandafter\def\csname hrci@ext_healthrouter_fallback_grayscale\endcsname{[0.700, 0.746]}
\expandafter\def\csname hrtwo@ext_healthrouter_fallback_grayscale\endcsname{0.72}
\expandafter\def\csname hrnum@ext_harness_fallback_grayscale\endcsname{0.727}
\expandafter\def\csname hrci@ext_harness_fallback_grayscale\endcsname{[0.704, 0.749]}
\expandafter\def\csname hrtwo@ext_harness_fallback_grayscale\endcsname{0.73}
\expandafter\def\csname hrnum@ext_uniform_ensemble_grayscale\endcsname{0.691}
\expandafter\def\csname hrci@ext_uniform_ensemble_grayscale\endcsname{[0.668, 0.713]}
\expandafter\def\csname hrtwo@ext_uniform_ensemble_grayscale\endcsname{0.69}
\expandafter\def\csname hrnum@ext_stacking_grayscale\endcsname{0.753}
\expandafter\def\csname hrci@ext_stacking_grayscale\endcsname{[0.732, 0.773]}
\expandafter\def\csname hrtwo@ext_stacking_grayscale\endcsname{0.75}
\expandafter\def\csname hrnum@ext_soft_moe_grayscale\endcsname{0.699}
\expandafter\def\csname hrci@ext_soft_moe_grayscale\endcsname{[0.675, 0.722]}
\expandafter\def\csname hrtwo@ext_soft_moe_grayscale\endcsname{0.70}
\expandafter\def\csname hrnum@ext_sparse_topk_moe_grayscale\endcsname{0.694}
\expandafter\def\csname hrci@ext_sparse_topk_moe_grayscale\endcsname{[0.669, 0.718]}
\expandafter\def\csname hrtwo@ext_sparse_topk_moe_grayscale\endcsname{0.69}
\expandafter\def\csname hrnum@ext_best_single_per_task_grayscale\endcsname{0.775}
\expandafter\def\csname hrci@ext_best_single_per_task_grayscale\endcsname{[0.753, 0.795]}
\expandafter\def\csname hrtwo@ext_best_single_per_task_grayscale\endcsname{0.77}
\expandafter\def\csname hrnum@ext_hr_grayscale\endcsname{0.724}
\expandafter\def\csname hrtwo@ext_hr_grayscale\endcsname{0.72}
\expandafter\def\csname hrnum@ext_d_soft_moe_grayscale\endcsname{0.025}
\expandafter\def\csname hrci@ext_d_soft_moe_grayscale\endcsname{[0.003, 0.048]}
\expandafter\def\csname hrtwo@ext_d_soft_moe_grayscale\endcsname{0.03}
\expandafter\def\csname hrnum@a_ext_d_soft_moe_grayscale\endcsname{0.025}
\expandafter\def\csname hrtwo@a_ext_d_soft_moe_grayscale\endcsname{0.03}
\expandafter\def\csname hrnum@ext_d_sparse_topk_moe_grayscale\endcsname{0.031}
\expandafter\def\csname hrci@ext_d_sparse_topk_moe_grayscale\endcsname{[0.008, 0.055]}
\expandafter\def\csname hrtwo@ext_d_sparse_topk_moe_grayscale\endcsname{0.03}
\expandafter\def\csname hrnum@a_ext_d_sparse_topk_moe_grayscale\endcsname{0.031}
\expandafter\def\csname hrtwo@a_ext_d_sparse_topk_moe_grayscale\endcsname{0.03}
\expandafter\def\csname hrnum@ext_d_stacking_grayscale\endcsname{\ensuremath{-}0.028}
\expandafter\def\csname hrci@ext_d_stacking_grayscale\endcsname{[\ensuremath{-}0.050, \ensuremath{-}0.007]}
\expandafter\def\csname hrtwo@ext_d_stacking_grayscale\endcsname{\ensuremath{-}0.03}
\expandafter\def\csname hrnum@a_ext_d_stacking_grayscale\endcsname{0.028}
\expandafter\def\csname hrtwo@a_ext_d_stacking_grayscale\endcsname{0.03}
\expandafter\def\csname hrnum@ext_d_uniform_ensemble_grayscale\endcsname{0.034}
\expandafter\def\csname hrci@ext_d_uniform_ensemble_grayscale\endcsname{[0.010, 0.057]}
\expandafter\def\csname hrtwo@ext_d_uniform_ensemble_grayscale\endcsname{0.03}
\expandafter\def\csname hrnum@a_ext_d_uniform_ensemble_grayscale\endcsname{0.034}
\expandafter\def\csname hrtwo@a_ext_d_uniform_ensemble_grayscale\endcsname{0.03}
\expandafter\def\csname hrnum@ext_d_modality_router_zeroshot_biomedclip_grayscale\endcsname{0.001}
\expandafter\def\csname hrci@ext_d_modality_router_zeroshot_biomedclip_grayscale\endcsname{[\ensuremath{-}0.023, 0.026]}
\expandafter\def\csname hrtwo@ext_d_modality_router_zeroshot_biomedclip_grayscale\endcsname{0.00}
\expandafter\def\csname hrnum@a_ext_d_modality_router_zeroshot_biomedclip_grayscale\endcsname{0.001}
\expandafter\def\csname hrtwo@a_ext_d_modality_router_zeroshot_biomedclip_grayscale\endcsname{0.00}
\expandafter\def\csname hrnum@ext_d_knora_u_grayscale\endcsname{0.021}
\expandafter\def\csname hrci@ext_d_knora_u_grayscale\endcsname{[\ensuremath{-}0.004, 0.044]}
\expandafter\def\csname hrtwo@ext_d_knora_u_grayscale\endcsname{0.02}
\expandafter\def\csname hrnum@a_ext_d_knora_u_grayscale\endcsname{0.021}
\expandafter\def\csname hrtwo@a_ext_d_knora_u_grayscale\endcsname{0.02}
\expandafter\def\csname hrnum@ext_d_healthrouter_harness_grayscale\endcsname{\ensuremath{-}0.004}
\expandafter\def\csname hrci@ext_d_healthrouter_harness_grayscale\endcsname{[\ensuremath{-}0.021, 0.012]}
\expandafter\def\csname hrtwo@ext_d_healthrouter_harness_grayscale\endcsname{0.00}
\expandafter\def\csname hrnum@a_ext_d_healthrouter_harness_grayscale\endcsname{0.004}
\expandafter\def\csname hrtwo@a_ext_d_healthrouter_harness_grayscale\endcsname{0.00}
\expandafter\def\csname hrnum@ext_d_modality_router_supervised_grayscale\endcsname{\ensuremath{-}0.002}
\expandafter\def\csname hrci@ext_d_modality_router_supervised_grayscale\endcsname{[\ensuremath{-}0.026, 0.024]}
\expandafter\def\csname hrtwo@ext_d_modality_router_supervised_grayscale\endcsname{0.00}
\expandafter\def\csname hrnum@a_ext_d_modality_router_supervised_grayscale\endcsname{0.002}
\expandafter\def\csname hrtwo@a_ext_d_modality_router_supervised_grayscale\endcsname{0.00}
\expandafter\def\csname hrnum@ext_d_best_single_per_task_grayscale\endcsname{\ensuremath{-}0.051}
\expandafter\def\csname hrci@ext_d_best_single_per_task_grayscale\endcsname{[\ensuremath{-}0.074, \ensuremath{-}0.026]}
\expandafter\def\csname hrtwo@ext_d_best_single_per_task_grayscale\endcsname{\ensuremath{-}0.05}
\expandafter\def\csname hrnum@a_ext_d_best_single_per_task_grayscale\endcsname{0.051}
\expandafter\def\csname hrtwo@a_ext_d_best_single_per_task_grayscale\endcsname{0.05}
\expandafter\def\csname hrnum@ext_d_greedy_ensemble_selection_grayscale\endcsname{0.076}
\expandafter\def\csname hrci@ext_d_greedy_ensemble_selection_grayscale\endcsname{[0.052, 0.100]}
\expandafter\def\csname hrtwo@ext_d_greedy_ensemble_selection_grayscale\endcsname{0.08}
\expandafter\def\csname hrnum@a_ext_d_greedy_ensemble_selection_grayscale\endcsname{0.076}
\expandafter\def\csname hrtwo@a_ext_d_greedy_ensemble_selection_grayscale\endcsname{0.08}
\expandafter\def\csname hrnum@ext_d_modality_router_supervised_oof_grayscale\endcsname{0.035}
\expandafter\def\csname hrci@ext_d_modality_router_supervised_oof_grayscale\endcsname{[0.011, 0.058]}
\expandafter\def\csname hrtwo@ext_d_modality_router_supervised_oof_grayscale\endcsname{0.04}
\expandafter\def\csname hrnum@a_ext_d_modality_router_supervised_oof_grayscale\endcsname{0.035}
\expandafter\def\csname hrtwo@a_ext_d_modality_router_supervised_oof_grayscale\endcsname{0.04}
\expandafter\def\csname hrnum@ext_d_healthrouter_fallback_grayscale\endcsname{0.001}
\expandafter\def\csname hrci@ext_d_healthrouter_fallback_grayscale\endcsname{[0.000, 0.003]}
\expandafter\def\csname hrtwo@ext_d_healthrouter_fallback_grayscale\endcsname{0.00}
\expandafter\def\csname hrnum@a_ext_d_healthrouter_fallback_grayscale\endcsname{0.001}
\expandafter\def\csname hrtwo@a_ext_d_healthrouter_fallback_grayscale\endcsname{0.00}
\expandafter\def\csname hrnum@ext_d_harness_fallback_grayscale\endcsname{\ensuremath{-}0.003}
\expandafter\def\csname hrci@ext_d_harness_fallback_grayscale\endcsname{[\ensuremath{-}0.019, 0.013]}
\expandafter\def\csname hrtwo@ext_d_harness_fallback_grayscale\endcsname{0.00}
\expandafter\def\csname hrnum@a_ext_d_harness_fallback_grayscale\endcsname{0.003}
\expandafter\def\csname hrtwo@a_ext_d_harness_fallback_grayscale\endcsname{0.00}
\expandafter\def\csname hrnum@ext_n_methods_blur\endcsname{20}
\expandafter\def\csname hrnum@ext_rank_hr_blur\endcsname{11}
\expandafter\def\csname hrnum@ext_rank_harness_blur\endcsname{14}
\expandafter\def\csname hrnum@ext_hr_fundus_blur\endcsname{0.463}
\expandafter\def\csname hrtwo@ext_hr_fundus_blur\endcsname{0.46}
\expandafter\def\csname hrnum@ext_healthrouter_harness_blur\endcsname{0.680}
\expandafter\def\csname hrci@ext_healthrouter_harness_blur\endcsname{[0.650, 0.711]}
\expandafter\def\csname hrtwo@ext_healthrouter_harness_blur\endcsname{0.68}
\expandafter\def\csname hrnum@ext_healthrouter_fallback_blur\endcsname{0.702}
\expandafter\def\csname hrci@ext_healthrouter_fallback_blur\endcsname{[0.674, 0.729]}
\expandafter\def\csname hrtwo@ext_healthrouter_fallback_blur\endcsname{0.70}
\expandafter\def\csname hrnum@ext_harness_fallback_blur\endcsname{0.692}
\expandafter\def\csname hrci@ext_harness_fallback_blur\endcsname{[0.666, 0.719]}
\expandafter\def\csname hrtwo@ext_harness_fallback_blur\endcsname{0.69}
\expandafter\def\csname hrnum@ext_uniform_ensemble_blur\endcsname{0.721}
\expandafter\def\csname hrci@ext_uniform_ensemble_blur\endcsname{[0.696, 0.746]}
\expandafter\def\csname hrtwo@ext_uniform_ensemble_blur\endcsname{0.72}
\expandafter\def\csname hrnum@ext_stacking_blur\endcsname{0.707}
\expandafter\def\csname hrci@ext_stacking_blur\endcsname{[0.679, 0.734]}
\expandafter\def\csname hrtwo@ext_stacking_blur\endcsname{0.71}
\expandafter\def\csname hrnum@ext_soft_moe_blur\endcsname{0.679}
\expandafter\def\csname hrci@ext_soft_moe_blur\endcsname{[0.650, 0.707]}
\expandafter\def\csname hrtwo@ext_soft_moe_blur\endcsname{0.68}
\expandafter\def\csname hrnum@ext_sparse_topk_moe_blur\endcsname{0.681}
\expandafter\def\csname hrci@ext_sparse_topk_moe_blur\endcsname{[0.653, 0.710]}
\expandafter\def\csname hrtwo@ext_sparse_topk_moe_blur\endcsname{0.68}
\expandafter\def\csname hrnum@ext_best_single_per_task_blur\endcsname{0.731}
\expandafter\def\csname hrci@ext_best_single_per_task_blur\endcsname{[0.705, 0.756]}
\expandafter\def\csname hrtwo@ext_best_single_per_task_blur\endcsname{0.73}
\expandafter\def\csname hrnum@ext_hr_blur\endcsname{0.691}
\expandafter\def\csname hrtwo@ext_hr_blur\endcsname{0.69}
\expandafter\def\csname hrnum@ext_d_soft_moe_blur\endcsname{0.012}
\expandafter\def\csname hrci@ext_d_soft_moe_blur\endcsname{[\ensuremath{-}0.013, 0.035]}
\expandafter\def\csname hrtwo@ext_d_soft_moe_blur\endcsname{0.01}
\expandafter\def\csname hrnum@a_ext_d_soft_moe_blur\endcsname{0.012}
\expandafter\def\csname hrtwo@a_ext_d_soft_moe_blur\endcsname{0.01}
\expandafter\def\csname hrnum@ext_d_sparse_topk_moe_blur\endcsname{0.010}
\expandafter\def\csname hrci@ext_d_sparse_topk_moe_blur\endcsname{[\ensuremath{-}0.018, 0.037]}
\expandafter\def\csname hrtwo@ext_d_sparse_topk_moe_blur\endcsname{0.01}
\expandafter\def\csname hrnum@a_ext_d_sparse_topk_moe_blur\endcsname{0.010}
\expandafter\def\csname hrtwo@a_ext_d_sparse_topk_moe_blur\endcsname{0.01}
\expandafter\def\csname hrnum@ext_d_stacking_blur\endcsname{\ensuremath{-}0.016}
\expandafter\def\csname hrci@ext_d_stacking_blur\endcsname{[\ensuremath{-}0.041, 0.008]}
\expandafter\def\csname hrtwo@ext_d_stacking_blur\endcsname{\ensuremath{-}0.02}
\expandafter\def\csname hrnum@a_ext_d_stacking_blur\endcsname{0.016}
\expandafter\def\csname hrtwo@a_ext_d_stacking_blur\endcsname{0.02}
\expandafter\def\csname hrnum@ext_d_uniform_ensemble_blur\endcsname{\ensuremath{-}0.030}
\expandafter\def\csname hrci@ext_d_uniform_ensemble_blur\endcsname{[\ensuremath{-}0.055, \ensuremath{-}0.004]}
\expandafter\def\csname hrtwo@ext_d_uniform_ensemble_blur\endcsname{\ensuremath{-}0.03}
\expandafter\def\csname hrnum@a_ext_d_uniform_ensemble_blur\endcsname{0.030}
\expandafter\def\csname hrtwo@a_ext_d_uniform_ensemble_blur\endcsname{0.03}
\expandafter\def\csname hrnum@ext_d_modality_router_zeroshot_biomedclip_blur\endcsname{\ensuremath{-}0.026}
\expandafter\def\csname hrci@ext_d_modality_router_zeroshot_biomedclip_blur\endcsname{[\ensuremath{-}0.051, \ensuremath{-}0.001]}
\expandafter\def\csname hrtwo@ext_d_modality_router_zeroshot_biomedclip_blur\endcsname{\ensuremath{-}0.03}
\expandafter\def\csname hrnum@a_ext_d_modality_router_zeroshot_biomedclip_blur\endcsname{0.026}
\expandafter\def\csname hrtwo@a_ext_d_modality_router_zeroshot_biomedclip_blur\endcsname{0.03}
\expandafter\def\csname hrnum@ext_d_knora_u_blur\endcsname{\ensuremath{-}0.025}
\expandafter\def\csname hrci@ext_d_knora_u_blur\endcsname{[\ensuremath{-}0.049, 0.001]}
\expandafter\def\csname hrtwo@ext_d_knora_u_blur\endcsname{\ensuremath{-}0.02}
\expandafter\def\csname hrnum@a_ext_d_knora_u_blur\endcsname{0.025}
\expandafter\def\csname hrtwo@a_ext_d_knora_u_blur\endcsname{0.02}
\expandafter\def\csname hrnum@ext_d_healthrouter_harness_blur\endcsname{0.011}
\expandafter\def\csname hrci@ext_d_healthrouter_harness_blur\endcsname{[\ensuremath{-}0.010, 0.031]}
\expandafter\def\csname hrtwo@ext_d_healthrouter_harness_blur\endcsname{0.01}
\expandafter\def\csname hrnum@a_ext_d_healthrouter_harness_blur\endcsname{0.011}
\expandafter\def\csname hrtwo@a_ext_d_healthrouter_harness_blur\endcsname{0.01}
\expandafter\def\csname hrnum@ext_d_modality_router_supervised_blur\endcsname{\ensuremath{-}0.024}
\expandafter\def\csname hrci@ext_d_modality_router_supervised_blur\endcsname{[\ensuremath{-}0.050, 0.004]}
\expandafter\def\csname hrtwo@ext_d_modality_router_supervised_blur\endcsname{\ensuremath{-}0.02}
\expandafter\def\csname hrnum@a_ext_d_modality_router_supervised_blur\endcsname{0.024}
\expandafter\def\csname hrtwo@a_ext_d_modality_router_supervised_blur\endcsname{0.02}
\expandafter\def\csname hrnum@ext_d_best_single_per_task_blur\endcsname{\ensuremath{-}0.040}
\expandafter\def\csname hrci@ext_d_best_single_per_task_blur\endcsname{[\ensuremath{-}0.067, \ensuremath{-}0.013]}
\expandafter\def\csname hrtwo@ext_d_best_single_per_task_blur\endcsname{\ensuremath{-}0.04}
\expandafter\def\csname hrnum@a_ext_d_best_single_per_task_blur\endcsname{0.040}
\expandafter\def\csname hrtwo@a_ext_d_best_single_per_task_blur\endcsname{0.04}
\expandafter\def\csname hrnum@ext_d_greedy_ensemble_selection_blur\endcsname{\ensuremath{-}0.037}
\expandafter\def\csname hrci@ext_d_greedy_ensemble_selection_blur\endcsname{[\ensuremath{-}0.056, \ensuremath{-}0.018]}
\expandafter\def\csname hrtwo@ext_d_greedy_ensemble_selection_blur\endcsname{\ensuremath{-}0.04}
\expandafter\def\csname hrnum@a_ext_d_greedy_ensemble_selection_blur\endcsname{0.037}
\expandafter\def\csname hrtwo@a_ext_d_greedy_ensemble_selection_blur\endcsname{0.04}
\expandafter\def\csname hrnum@ext_d_modality_router_supervised_oof_blur\endcsname{\ensuremath{-}0.041}
\expandafter\def\csname hrci@ext_d_modality_router_supervised_oof_blur\endcsname{[\ensuremath{-}0.063, \ensuremath{-}0.018]}
\expandafter\def\csname hrtwo@ext_d_modality_router_supervised_oof_blur\endcsname{\ensuremath{-}0.04}
\expandafter\def\csname hrnum@a_ext_d_modality_router_supervised_oof_blur\endcsname{0.041}
\expandafter\def\csname hrtwo@a_ext_d_modality_router_supervised_oof_blur\endcsname{0.04}
\expandafter\def\csname hrnum@ext_d_healthrouter_fallback_blur\endcsname{\ensuremath{-}0.011}
\expandafter\def\csname hrci@ext_d_healthrouter_fallback_blur\endcsname{[\ensuremath{-}0.029, 0.006]}
\expandafter\def\csname hrtwo@ext_d_healthrouter_fallback_blur\endcsname{\ensuremath{-}0.01}
\expandafter\def\csname hrnum@a_ext_d_healthrouter_fallback_blur\endcsname{0.011}
\expandafter\def\csname hrtwo@a_ext_d_healthrouter_fallback_blur\endcsname{0.01}
\expandafter\def\csname hrnum@ext_d_harness_fallback_blur\endcsname{\ensuremath{-}0.001}
\expandafter\def\csname hrci@ext_d_harness_fallback_blur\endcsname{[\ensuremath{-}0.024, 0.022]}
\expandafter\def\csname hrtwo@ext_d_harness_fallback_blur\endcsname{0.00}
\expandafter\def\csname hrnum@a_ext_d_harness_fallback_blur\endcsname{0.001}
\expandafter\def\csname hrtwo@a_ext_d_harness_fallback_blur\endcsname{0.00}
\expandafter\def\csname hrnum@ext_n_methods_low_resolution\endcsname{20}
\expandafter\def\csname hrnum@ext_rank_hr_low_resolution\endcsname{11}
\expandafter\def\csname hrnum@ext_rank_harness_low_resolution\endcsname{13}
\expandafter\def\csname hrnum@ext_hr_fundus_low_resolution\endcsname{0.420}
\expandafter\def\csname hrtwo@ext_hr_fundus_low_resolution\endcsname{0.42}
\expandafter\def\csname hrnum@ext_healthrouter_harness_low_resolution\endcsname{0.652}
\expandafter\def\csname hrci@ext_healthrouter_harness_low_resolution\endcsname{[0.620, 0.683]}
\expandafter\def\csname hrtwo@ext_healthrouter_harness_low_resolution\endcsname{0.65}
\expandafter\def\csname hrnum@ext_healthrouter_fallback_low_resolution\endcsname{0.690}
\expandafter\def\csname hrci@ext_healthrouter_fallback_low_resolution\endcsname{[0.664, 0.717]}
\expandafter\def\csname hrtwo@ext_healthrouter_fallback_low_resolution\endcsname{0.69}
\expandafter\def\csname hrnum@ext_harness_fallback_low_resolution\endcsname{0.684}
\expandafter\def\csname hrci@ext_harness_fallback_low_resolution\endcsname{[0.658, 0.711]}
\expandafter\def\csname hrtwo@ext_harness_fallback_low_resolution\endcsname{0.68}
\expandafter\def\csname hrnum@ext_uniform_ensemble_low_resolution\endcsname{0.708}
\expandafter\def\csname hrci@ext_uniform_ensemble_low_resolution\endcsname{[0.682, 0.734]}
\expandafter\def\csname hrtwo@ext_uniform_ensemble_low_resolution\endcsname{0.71}
\expandafter\def\csname hrnum@ext_stacking_low_resolution\endcsname{0.691}
\expandafter\def\csname hrci@ext_stacking_low_resolution\endcsname{[0.662, 0.719]}
\expandafter\def\csname hrtwo@ext_stacking_low_resolution\endcsname{0.69}
\expandafter\def\csname hrnum@ext_soft_moe_low_resolution\endcsname{0.657}
\expandafter\def\csname hrci@ext_soft_moe_low_resolution\endcsname{[0.626, 0.689]}
\expandafter\def\csname hrtwo@ext_soft_moe_low_resolution\endcsname{0.66}
\expandafter\def\csname hrnum@ext_sparse_topk_moe_low_resolution\endcsname{0.651}
\expandafter\def\csname hrci@ext_sparse_topk_moe_low_resolution\endcsname{[0.620, 0.684]}
\expandafter\def\csname hrtwo@ext_sparse_topk_moe_low_resolution\endcsname{0.65}
\expandafter\def\csname hrnum@ext_best_single_per_task_low_resolution\endcsname{0.672}
\expandafter\def\csname hrci@ext_best_single_per_task_low_resolution\endcsname{[0.641, 0.703]}
\expandafter\def\csname hrtwo@ext_best_single_per_task_low_resolution\endcsname{0.67}
\expandafter\def\csname hrnum@ext_hr_low_resolution\endcsname{0.660}
\expandafter\def\csname hrtwo@ext_hr_low_resolution\endcsname{0.66}
\expandafter\def\csname hrnum@ext_d_soft_moe_low_resolution\endcsname{0.003}
\expandafter\def\csname hrci@ext_d_soft_moe_low_resolution\endcsname{[\ensuremath{-}0.023, 0.028]}
\expandafter\def\csname hrtwo@ext_d_soft_moe_low_resolution\endcsname{0.00}
\expandafter\def\csname hrnum@a_ext_d_soft_moe_low_resolution\endcsname{0.003}
\expandafter\def\csname hrtwo@a_ext_d_soft_moe_low_resolution\endcsname{0.00}
\expandafter\def\csname hrnum@ext_d_sparse_topk_moe_low_resolution\endcsname{0.009}
\expandafter\def\csname hrci@ext_d_sparse_topk_moe_low_resolution\endcsname{[\ensuremath{-}0.018, 0.036]}
\expandafter\def\csname hrtwo@ext_d_sparse_topk_moe_low_resolution\endcsname{0.01}
\expandafter\def\csname hrnum@a_ext_d_sparse_topk_moe_low_resolution\endcsname{0.009}
\expandafter\def\csname hrtwo@a_ext_d_sparse_topk_moe_low_resolution\endcsname{0.01}
\expandafter\def\csname hrnum@ext_d_stacking_low_resolution\endcsname{\ensuremath{-}0.031}
\expandafter\def\csname hrci@ext_d_stacking_low_resolution\endcsname{[\ensuremath{-}0.059, \ensuremath{-}0.001]}
\expandafter\def\csname hrtwo@ext_d_stacking_low_resolution\endcsname{\ensuremath{-}0.03}
\expandafter\def\csname hrnum@a_ext_d_stacking_low_resolution\endcsname{0.031}
\expandafter\def\csname hrtwo@a_ext_d_stacking_low_resolution\endcsname{0.03}
\expandafter\def\csname hrnum@ext_d_uniform_ensemble_low_resolution\endcsname{\ensuremath{-}0.049}
\expandafter\def\csname hrci@ext_d_uniform_ensemble_low_resolution\endcsname{[\ensuremath{-}0.077, \ensuremath{-}0.021]}
\expandafter\def\csname hrtwo@ext_d_uniform_ensemble_low_resolution\endcsname{\ensuremath{-}0.05}
\expandafter\def\csname hrnum@a_ext_d_uniform_ensemble_low_resolution\endcsname{0.049}
\expandafter\def\csname hrtwo@a_ext_d_uniform_ensemble_low_resolution\endcsname{0.05}
\expandafter\def\csname hrnum@ext_d_modality_router_zeroshot_biomedclip_low_resolution\endcsname{\ensuremath{-}0.025}
\expandafter\def\csname hrci@ext_d_modality_router_zeroshot_biomedclip_low_resolution\endcsname{[\ensuremath{-}0.052, 0.002]}
\expandafter\def\csname hrtwo@ext_d_modality_router_zeroshot_biomedclip_low_resolution\endcsname{\ensuremath{-}0.02}
\expandafter\def\csname hrnum@a_ext_d_modality_router_zeroshot_biomedclip_low_resolution\endcsname{0.025}
\expandafter\def\csname hrtwo@a_ext_d_modality_router_zeroshot_biomedclip_low_resolution\endcsname{0.02}
\expandafter\def\csname hrnum@ext_d_knora_u_low_resolution\endcsname{\ensuremath{-}0.022}
\expandafter\def\csname hrci@ext_d_knora_u_low_resolution\endcsname{[\ensuremath{-}0.051, 0.009]}
\expandafter\def\csname hrtwo@ext_d_knora_u_low_resolution\endcsname{\ensuremath{-}0.02}
\expandafter\def\csname hrnum@a_ext_d_knora_u_low_resolution\endcsname{0.022}
\expandafter\def\csname hrtwo@a_ext_d_knora_u_low_resolution\endcsname{0.02}
\expandafter\def\csname hrnum@ext_d_healthrouter_harness_low_resolution\endcsname{0.007}
\expandafter\def\csname hrci@ext_d_healthrouter_harness_low_resolution\endcsname{[\ensuremath{-}0.018, 0.033]}
\expandafter\def\csname hrtwo@ext_d_healthrouter_harness_low_resolution\endcsname{0.01}
\expandafter\def\csname hrnum@a_ext_d_healthrouter_harness_low_resolution\endcsname{0.007}
\expandafter\def\csname hrtwo@a_ext_d_healthrouter_harness_low_resolution\endcsname{0.01}
\expandafter\def\csname hrnum@ext_d_modality_router_supervised_low_resolution\endcsname{\ensuremath{-}0.032}
\expandafter\def\csname hrci@ext_d_modality_router_supervised_low_resolution\endcsname{[\ensuremath{-}0.064, 0.000]}
\expandafter\def\csname hrtwo@ext_d_modality_router_supervised_low_resolution\endcsname{\ensuremath{-}0.03}
\expandafter\def\csname hrnum@a_ext_d_modality_router_supervised_low_resolution\endcsname{0.032}
\expandafter\def\csname hrtwo@a_ext_d_modality_router_supervised_low_resolution\endcsname{0.03}
\expandafter\def\csname hrnum@ext_d_best_single_per_task_low_resolution\endcsname{\ensuremath{-}0.013}
\expandafter\def\csname hrci@ext_d_best_single_per_task_low_resolution\endcsname{[\ensuremath{-}0.041, 0.016]}
\expandafter\def\csname hrtwo@ext_d_best_single_per_task_low_resolution\endcsname{\ensuremath{-}0.01}
\expandafter\def\csname hrnum@a_ext_d_best_single_per_task_low_resolution\endcsname{0.013}
\expandafter\def\csname hrtwo@a_ext_d_best_single_per_task_low_resolution\endcsname{0.01}
\expandafter\def\csname hrnum@ext_d_greedy_ensemble_selection_low_resolution\endcsname{\ensuremath{-}0.009}
\expandafter\def\csname hrci@ext_d_greedy_ensemble_selection_low_resolution\endcsname{[\ensuremath{-}0.030, 0.013]}
\expandafter\def\csname hrtwo@ext_d_greedy_ensemble_selection_low_resolution\endcsname{\ensuremath{-}0.01}
\expandafter\def\csname hrnum@a_ext_d_greedy_ensemble_selection_low_resolution\endcsname{0.009}
\expandafter\def\csname hrtwo@a_ext_d_greedy_ensemble_selection_low_resolution\endcsname{0.01}
\expandafter\def\csname hrnum@ext_d_modality_router_supervised_oof_low_resolution\endcsname{\ensuremath{-}0.031}
\expandafter\def\csname hrci@ext_d_modality_router_supervised_oof_low_resolution\endcsname{[\ensuremath{-}0.057, \ensuremath{-}0.006]}
\expandafter\def\csname hrtwo@ext_d_modality_router_supervised_oof_low_resolution\endcsname{\ensuremath{-}0.03}
\expandafter\def\csname hrnum@a_ext_d_modality_router_supervised_oof_low_resolution\endcsname{0.031}
\expandafter\def\csname hrtwo@a_ext_d_modality_router_supervised_oof_low_resolution\endcsname{0.03}
\expandafter\def\csname hrnum@ext_d_healthrouter_fallback_low_resolution\endcsname{\ensuremath{-}0.030}
\expandafter\def\csname hrci@ext_d_healthrouter_fallback_low_resolution\endcsname{[\ensuremath{-}0.053, \ensuremath{-}0.009]}
\expandafter\def\csname hrtwo@ext_d_healthrouter_fallback_low_resolution\endcsname{\ensuremath{-}0.03}
\expandafter\def\csname hrnum@a_ext_d_healthrouter_fallback_low_resolution\endcsname{0.030}
\expandafter\def\csname hrtwo@a_ext_d_healthrouter_fallback_low_resolution\endcsname{0.03}
\expandafter\def\csname hrnum@ext_d_harness_fallback_low_resolution\endcsname{\ensuremath{-}0.025}
\expandafter\def\csname hrci@ext_d_harness_fallback_low_resolution\endcsname{[\ensuremath{-}0.053, 0.002]}
\expandafter\def\csname hrtwo@ext_d_harness_fallback_low_resolution\endcsname{\ensuremath{-}0.02}
\expandafter\def\csname hrnum@a_ext_d_harness_fallback_low_resolution\endcsname{0.025}
\expandafter\def\csname hrtwo@a_ext_d_harness_fallback_low_resolution\endcsname{0.02}
\expandafter\def\csname hrnum@ext_n_methods_jpeg\endcsname{20}
\expandafter\def\csname hrnum@ext_rank_hr_jpeg\endcsname{12}
\expandafter\def\csname hrnum@ext_rank_harness_jpeg\endcsname{17}
\expandafter\def\csname hrnum@ext_hr_fundus_jpeg\endcsname{0.205}
\expandafter\def\csname hrtwo@ext_hr_fundus_jpeg\endcsname{0.21}
\expandafter\def\csname hrnum@ext_healthrouter_harness_jpeg\endcsname{0.535}
\expandafter\def\csname hrci@ext_healthrouter_harness_jpeg\endcsname{[0.499, 0.572]}
\expandafter\def\csname hrtwo@ext_healthrouter_harness_jpeg\endcsname{0.54}
\expandafter\def\csname hrnum@ext_healthrouter_fallback_jpeg\endcsname{0.616}
\expandafter\def\csname hrci@ext_healthrouter_fallback_jpeg\endcsname{[0.584, 0.647]}
\expandafter\def\csname hrtwo@ext_healthrouter_fallback_jpeg\endcsname{0.62}
\expandafter\def\csname hrnum@ext_harness_fallback_jpeg\endcsname{0.582}
\expandafter\def\csname hrci@ext_harness_fallback_jpeg\endcsname{[0.551, 0.615]}
\expandafter\def\csname hrtwo@ext_harness_fallback_jpeg\endcsname{0.58}
\expandafter\def\csname hrnum@ext_uniform_ensemble_jpeg\endcsname{0.673}
\expandafter\def\csname hrci@ext_uniform_ensemble_jpeg\endcsname{[0.642, 0.702]}
\expandafter\def\csname hrtwo@ext_uniform_ensemble_jpeg\endcsname{0.67}
\expandafter\def\csname hrnum@ext_stacking_jpeg\endcsname{0.577}
\expandafter\def\csname hrci@ext_stacking_jpeg\endcsname{[0.546, 0.607]}
\expandafter\def\csname hrtwo@ext_stacking_jpeg\endcsname{0.58}
\expandafter\def\csname hrnum@ext_soft_moe_jpeg\endcsname{0.531}
\expandafter\def\csname hrci@ext_soft_moe_jpeg\endcsname{[0.496, 0.563]}
\expandafter\def\csname hrtwo@ext_soft_moe_jpeg\endcsname{0.53}
\expandafter\def\csname hrnum@ext_sparse_topk_moe_jpeg\endcsname{0.567}
\expandafter\def\csname hrci@ext_sparse_topk_moe_jpeg\endcsname{[0.540, 0.595]}
\expandafter\def\csname hrtwo@ext_sparse_topk_moe_jpeg\endcsname{0.57}
\expandafter\def\csname hrnum@ext_best_single_per_task_jpeg\endcsname{0.633}
\expandafter\def\csname hrci@ext_best_single_per_task_jpeg\endcsname{[0.600, 0.665]}
\expandafter\def\csname hrtwo@ext_best_single_per_task_jpeg\endcsname{0.63}
\expandafter\def\csname hrnum@ext_hr_jpeg\endcsname{0.579}
\expandafter\def\csname hrtwo@ext_hr_jpeg\endcsname{0.58}
\expandafter\def\csname hrnum@ext_d_soft_moe_jpeg\endcsname{0.049}
\expandafter\def\csname hrci@ext_d_soft_moe_jpeg\endcsname{[0.013, 0.084]}
\expandafter\def\csname hrtwo@ext_d_soft_moe_jpeg\endcsname{0.05}
\expandafter\def\csname hrnum@a_ext_d_soft_moe_jpeg\endcsname{0.049}
\expandafter\def\csname hrtwo@a_ext_d_soft_moe_jpeg\endcsname{0.05}
\expandafter\def\csname hrnum@ext_d_sparse_topk_moe_jpeg\endcsname{0.012}
\expandafter\def\csname hrci@ext_d_sparse_topk_moe_jpeg\endcsname{[\ensuremath{-}0.024, 0.049]}
\expandafter\def\csname hrtwo@ext_d_sparse_topk_moe_jpeg\endcsname{0.01}
\expandafter\def\csname hrnum@a_ext_d_sparse_topk_moe_jpeg\endcsname{0.012}
\expandafter\def\csname hrtwo@a_ext_d_sparse_topk_moe_jpeg\endcsname{0.01}
\expandafter\def\csname hrnum@ext_d_stacking_jpeg\endcsname{0.002}
\expandafter\def\csname hrci@ext_d_stacking_jpeg\endcsname{[\ensuremath{-}0.030, 0.037]}
\expandafter\def\csname hrtwo@ext_d_stacking_jpeg\endcsname{0.00}
\expandafter\def\csname hrnum@a_ext_d_stacking_jpeg\endcsname{0.002}
\expandafter\def\csname hrtwo@a_ext_d_stacking_jpeg\endcsname{0.00}
\expandafter\def\csname hrnum@ext_d_uniform_ensemble_jpeg\endcsname{\ensuremath{-}0.093}
\expandafter\def\csname hrci@ext_d_uniform_ensemble_jpeg\endcsname{[\ensuremath{-}0.128, \ensuremath{-}0.058]}
\expandafter\def\csname hrtwo@ext_d_uniform_ensemble_jpeg\endcsname{\ensuremath{-}0.09}
\expandafter\def\csname hrnum@a_ext_d_uniform_ensemble_jpeg\endcsname{0.093}
\expandafter\def\csname hrtwo@a_ext_d_uniform_ensemble_jpeg\endcsname{0.09}
\expandafter\def\csname hrnum@ext_d_modality_router_zeroshot_biomedclip_jpeg\endcsname{\ensuremath{-}0.064}
\expandafter\def\csname hrci@ext_d_modality_router_zeroshot_biomedclip_jpeg\endcsname{[\ensuremath{-}0.100, \ensuremath{-}0.028]}
\expandafter\def\csname hrtwo@ext_d_modality_router_zeroshot_biomedclip_jpeg\endcsname{\ensuremath{-}0.06}
\expandafter\def\csname hrnum@a_ext_d_modality_router_zeroshot_biomedclip_jpeg\endcsname{0.064}
\expandafter\def\csname hrtwo@a_ext_d_modality_router_zeroshot_biomedclip_jpeg\endcsname{0.06}
\expandafter\def\csname hrnum@ext_d_knora_u_jpeg\endcsname{\ensuremath{-}0.061}
\expandafter\def\csname hrci@ext_d_knora_u_jpeg\endcsname{[\ensuremath{-}0.100, \ensuremath{-}0.023]}
\expandafter\def\csname hrtwo@ext_d_knora_u_jpeg\endcsname{\ensuremath{-}0.06}
\expandafter\def\csname hrnum@a_ext_d_knora_u_jpeg\endcsname{0.061}
\expandafter\def\csname hrtwo@a_ext_d_knora_u_jpeg\endcsname{0.06}
\expandafter\def\csname hrnum@ext_d_healthrouter_harness_jpeg\endcsname{0.044}
\expandafter\def\csname hrci@ext_d_healthrouter_harness_jpeg\endcsname{[0.016, 0.073]}
\expandafter\def\csname hrtwo@ext_d_healthrouter_harness_jpeg\endcsname{0.04}
\expandafter\def\csname hrnum@a_ext_d_healthrouter_harness_jpeg\endcsname{0.044}
\expandafter\def\csname hrtwo@a_ext_d_healthrouter_harness_jpeg\endcsname{0.04}
\expandafter\def\csname hrnum@ext_d_modality_router_supervised_jpeg\endcsname{\ensuremath{-}0.048}
\expandafter\def\csname hrci@ext_d_modality_router_supervised_jpeg\endcsname{[\ensuremath{-}0.095, \ensuremath{-}0.002]}
\expandafter\def\csname hrtwo@ext_d_modality_router_supervised_jpeg\endcsname{\ensuremath{-}0.05}
\expandafter\def\csname hrnum@a_ext_d_modality_router_supervised_jpeg\endcsname{0.048}
\expandafter\def\csname hrtwo@a_ext_d_modality_router_supervised_jpeg\endcsname{0.05}
\expandafter\def\csname hrnum@ext_d_best_single_per_task_jpeg\endcsname{\ensuremath{-}0.053}
\expandafter\def\csname hrci@ext_d_best_single_per_task_jpeg\endcsname{[\ensuremath{-}0.090, \ensuremath{-}0.017]}
\expandafter\def\csname hrtwo@ext_d_best_single_per_task_jpeg\endcsname{\ensuremath{-}0.05}
\expandafter\def\csname hrnum@a_ext_d_best_single_per_task_jpeg\endcsname{0.053}
\expandafter\def\csname hrtwo@a_ext_d_best_single_per_task_jpeg\endcsname{0.05}
\expandafter\def\csname hrnum@ext_d_greedy_ensemble_selection_jpeg\endcsname{\ensuremath{-}0.077}
\expandafter\def\csname hrci@ext_d_greedy_ensemble_selection_jpeg\endcsname{[\ensuremath{-}0.108, \ensuremath{-}0.045]}
\expandafter\def\csname hrtwo@ext_d_greedy_ensemble_selection_jpeg\endcsname{\ensuremath{-}0.08}
\expandafter\def\csname hrnum@a_ext_d_greedy_ensemble_selection_jpeg\endcsname{0.077}
\expandafter\def\csname hrtwo@a_ext_d_greedy_ensemble_selection_jpeg\endcsname{0.08}
\expandafter\def\csname hrnum@ext_d_modality_router_supervised_oof_jpeg\endcsname{\ensuremath{-}0.059}
\expandafter\def\csname hrci@ext_d_modality_router_supervised_oof_jpeg\endcsname{[\ensuremath{-}0.098, \ensuremath{-}0.019]}
\expandafter\def\csname hrtwo@ext_d_modality_router_supervised_oof_jpeg\endcsname{\ensuremath{-}0.06}
\expandafter\def\csname hrnum@a_ext_d_modality_router_supervised_oof_jpeg\endcsname{0.059}
\expandafter\def\csname hrtwo@a_ext_d_modality_router_supervised_oof_jpeg\endcsname{0.06}
\expandafter\def\csname hrnum@ext_d_healthrouter_fallback_jpeg\endcsname{\ensuremath{-}0.036}
\expandafter\def\csname hrci@ext_d_healthrouter_fallback_jpeg\endcsname{[\ensuremath{-}0.064, \ensuremath{-}0.008]}
\expandafter\def\csname hrtwo@ext_d_healthrouter_fallback_jpeg\endcsname{\ensuremath{-}0.04}
\expandafter\def\csname hrnum@a_ext_d_healthrouter_fallback_jpeg\endcsname{0.036}
\expandafter\def\csname hrtwo@a_ext_d_healthrouter_fallback_jpeg\endcsname{0.04}
\expandafter\def\csname hrnum@ext_d_harness_fallback_jpeg\endcsname{\ensuremath{-}0.003}
\expandafter\def\csname hrci@ext_d_harness_fallback_jpeg\endcsname{[\ensuremath{-}0.040, 0.032]}
\expandafter\def\csname hrtwo@ext_d_harness_fallback_jpeg\endcsname{0.00}
\expandafter\def\csname hrnum@a_ext_d_harness_fallback_jpeg\endcsname{0.003}
\expandafter\def\csname hrtwo@a_ext_d_harness_fallback_jpeg\endcsname{0.00}
\expandafter\def\csname hrnum@flag_standard_chest_xray\endcsname{0\%}
\expandafter\def\csname hrnum@flag_standard_pathology\endcsname{10\%}
\expandafter\def\csname hrnum@flag_standard_fundus\endcsname{0\%}
\expandafter\def\csname hrnum@flag_standard_mammography\endcsname{5\%}
\expandafter\def\csname hrnum@flag_standard_all\endcsname{6\%}
\expandafter\def\csname hrnum@flag_grayscale_chest_xray\endcsname{0\%}
\expandafter\def\csname hrnum@flag_grayscale_pathology\endcsname{76\%}
\expandafter\def\csname hrnum@flag_grayscale_fundus\endcsname{1\%}
\expandafter\def\csname hrnum@flag_grayscale_mammography\endcsname{5\%}
\expandafter\def\csname hrnum@flag_grayscale_all\endcsname{38\%}
\expandafter\def\csname hrnum@flag_blur_chest_xray\endcsname{99\%}
\expandafter\def\csname hrnum@flag_blur_pathology\endcsname{13\%}
\expandafter\def\csname hrnum@flag_blur_fundus\endcsname{2\%}
\expandafter\def\csname hrnum@flag_blur_mammography\endcsname{77\%}
\expandafter\def\csname hrnum@flag_blur_all\endcsname{29\%}
\expandafter\def\csname hrnum@flag_low_resolution_chest_xray\endcsname{100\%}
\expandafter\def\csname hrnum@flag_low_resolution_pathology\endcsname{14\%}
\expandafter\def\csname hrnum@flag_low_resolution_fundus\endcsname{3\%}
\expandafter\def\csname hrnum@flag_low_resolution_mammography\endcsname{95\%}
\expandafter\def\csname hrnum@flag_low_resolution_all\endcsname{33\%}
\expandafter\def\csname hrnum@flag_jpeg_chest_xray\endcsname{100\%}
\expandafter\def\csname hrnum@flag_jpeg_pathology\endcsname{28\%}
\expandafter\def\csname hrnum@flag_jpeg_fundus\endcsname{8\%}
\expandafter\def\csname hrnum@flag_jpeg_mammography\endcsname{99\%}
\expandafter\def\csname hrnum@flag_jpeg_all\endcsname{42\%}
\expandafter\def\csname hrnum@gen_best_single_overall\endcsname{0.843}
\expandafter\def\csname hrci@gen_best_single_overall\endcsname{[0.834, 0.852]}
\expandafter\def\csname hrtwo@gen_best_single_overall\endcsname{0.84}
\expandafter\def\csname hrnum@gen_best_single_per_task\endcsname{0.865}
\expandafter\def\csname hrci@gen_best_single_per_task\endcsname{[0.858, 0.873]}
\expandafter\def\csname hrtwo@gen_best_single_per_task\endcsname{0.87}
\expandafter\def\csname hrnum@gen_best_single_per_task_oof\endcsname{0.864}
\expandafter\def\csname hrci@gen_best_single_per_task_oof\endcsname{[0.856, 0.872]}
\expandafter\def\csname hrtwo@gen_best_single_per_task_oof\endcsname{0.86}
\expandafter\def\csname hrnum@gen_greedy_ensemble_selection\endcsname{0.881}
\expandafter\def\csname hrci@gen_greedy_ensemble_selection\endcsname{[0.873, 0.889]}
\expandafter\def\csname hrtwo@gen_greedy_ensemble_selection\endcsname{0.88}
\expandafter\def\csname hrnum@gen_healthrouter\endcsname{0.884}
\expandafter\def\csname hrci@gen_healthrouter\endcsname{[0.876, 0.892]}
\expandafter\def\csname hrtwo@gen_healthrouter\endcsname{0.88}
\expandafter\def\csname hrnum@gen_healthrouter_harness\endcsname{0.880}
\expandafter\def\csname hrci@gen_healthrouter_harness\endcsname{[0.871, 0.888]}
\expandafter\def\csname hrtwo@gen_healthrouter_harness\endcsname{0.88}
\expandafter\def\csname hrnum@gen_knn_router\endcsname{0.881}
\expandafter\def\csname hrci@gen_knn_router\endcsname{[0.873, 0.889]}
\expandafter\def\csname hrtwo@gen_knn_router\endcsname{0.88}
\expandafter\def\csname hrnum@gen_knora_e\endcsname{0.824}
\expandafter\def\csname hrci@gen_knora_e\endcsname{[0.815, 0.832]}
\expandafter\def\csname hrtwo@gen_knora_e\endcsname{0.82}
\expandafter\def\csname hrnum@gen_knora_u\endcsname{0.855}
\expandafter\def\csname hrci@gen_knora_u\endcsname{[0.846, 0.863]}
\expandafter\def\csname hrtwo@gen_knora_u\endcsname{0.85}
\expandafter\def\csname hrnum@gen_logme_selection\endcsname{0.878}
\expandafter\def\csname hrci@gen_logme_selection\endcsname{[0.870, 0.886]}
\expandafter\def\csname hrtwo@gen_logme_selection\endcsname{0.88}
\expandafter\def\csname hrnum@gen_meta_des\endcsname{0.840}
\expandafter\def\csname hrci@gen_meta_des\endcsname{[0.831, 0.848]}
\expandafter\def\csname hrtwo@gen_meta_des\endcsname{0.84}
\expandafter\def\csname hrnum@gen_modality_router_supervised\endcsname{0.878}
\expandafter\def\csname hrci@gen_modality_router_supervised\endcsname{[0.870, 0.887]}
\expandafter\def\csname hrtwo@gen_modality_router_supervised\endcsname{0.88}
\expandafter\def\csname hrnum@gen_modality_router_supervised_oof\endcsname{0.881}
\expandafter\def\csname hrci@gen_modality_router_supervised_oof\endcsname{[0.873, 0.889]}
\expandafter\def\csname hrtwo@gen_modality_router_supervised_oof\endcsname{0.88}
\expandafter\def\csname hrnum@gen_modality_router_zeroshot_biomedclip\endcsname{0.877}
\expandafter\def\csname hrci@gen_modality_router_zeroshot_biomedclip\endcsname{[0.869, 0.886]}
\expandafter\def\csname hrtwo@gen_modality_router_zeroshot_biomedclip\endcsname{0.88}
\expandafter\def\csname hrnum@gen_oracle_single\endcsname{0.973}
\expandafter\def\csname hrci@gen_oracle_single\endcsname{[0.969, 0.977]}
\expandafter\def\csname hrtwo@gen_oracle_single\endcsname{0.97}
\expandafter\def\csname hrnum@gen_routellm_mf\endcsname{0.878}
\expandafter\def\csname hrci@gen_routellm_mf\endcsname{[0.869, 0.887]}
\expandafter\def\csname hrtwo@gen_routellm_mf\endcsname{0.88}
\expandafter\def\csname hrnum@gen_routerbench_mlp\endcsname{0.877}
\expandafter\def\csname hrci@gen_routerbench_mlp\endcsname{[0.868, 0.885]}
\expandafter\def\csname hrtwo@gen_routerbench_mlp\endcsname{0.88}
\expandafter\def\csname hrnum@gen_soft_moe\endcsname{0.875}
\expandafter\def\csname hrci@gen_soft_moe\endcsname{[0.867, 0.882]}
\expandafter\def\csname hrtwo@gen_soft_moe\endcsname{0.87}
\expandafter\def\csname hrnum@gen_sparse_topk_moe\endcsname{0.869}
\expandafter\def\csname hrci@gen_sparse_topk_moe\endcsname{[0.861, 0.877]}
\expandafter\def\csname hrtwo@gen_sparse_topk_moe\endcsname{0.87}
\expandafter\def\csname hrnum@gen_stacking\endcsname{0.879}
\expandafter\def\csname hrci@gen_stacking\endcsname{[0.871, 0.887]}
\expandafter\def\csname hrtwo@gen_stacking\endcsname{0.88}
\expandafter\def\csname hrnum@gen_uniform_ensemble\endcsname{0.875}
\expandafter\def\csname hrci@gen_uniform_ensemble\endcsname{[0.867, 0.884]}
\expandafter\def\csname hrtwo@gen_uniform_ensemble\endcsname{0.88}
\expandafter\def\csname hrnum@gen_d_best_single_overall\endcsname{0.041}
\expandafter\def\csname hrci@gen_d_best_single_overall\endcsname{[0.034, 0.048]}
\expandafter\def\csname hrtwo@gen_d_best_single_overall\endcsname{0.04}
\expandafter\def\csname hrnum@a_gen_d_best_single_overall\endcsname{0.041}
\expandafter\def\csname hrtwo@a_gen_d_best_single_overall\endcsname{0.04}
\expandafter\def\csname hrnum@gen_d_best_single_overall_eurosat\endcsname{0.022}
\expandafter\def\csname hrci@gen_d_best_single_overall_eurosat\endcsname{[0.016, 0.029]}
\expandafter\def\csname hrtwo@gen_d_best_single_overall_eurosat\endcsname{0.02}
\expandafter\def\csname hrnum@a_gen_d_best_single_overall_eurosat\endcsname{0.022}
\expandafter\def\csname hrtwo@a_gen_d_best_single_overall_eurosat\endcsname{0.02}
\expandafter\def\csname hrnum@gen_d_best_single_overall_dtd\endcsname{0.031}
\expandafter\def\csname hrci@gen_d_best_single_overall_dtd\endcsname{[0.022, 0.039]}
\expandafter\def\csname hrtwo@gen_d_best_single_overall_dtd\endcsname{0.03}
\expandafter\def\csname hrnum@a_gen_d_best_single_overall_dtd\endcsname{0.031}
\expandafter\def\csname hrtwo@a_gen_d_best_single_overall_dtd\endcsname{0.03}
\expandafter\def\csname hrnum@gen_d_best_single_per_task\endcsname{0.019}
\expandafter\def\csname hrci@gen_d_best_single_per_task\endcsname{[0.014, 0.024]}
\expandafter\def\csname hrtwo@gen_d_best_single_per_task\endcsname{0.02}
\expandafter\def\csname hrnum@a_gen_d_best_single_per_task\endcsname{0.019}
\expandafter\def\csname hrtwo@a_gen_d_best_single_per_task\endcsname{0.02}
\expandafter\def\csname hrnum@gen_d_best_single_per_task_eurosat\endcsname{0.024}
\expandafter\def\csname hrci@gen_d_best_single_per_task_eurosat\endcsname{[0.018, 0.030]}
\expandafter\def\csname hrtwo@gen_d_best_single_per_task_eurosat\endcsname{0.02}
\expandafter\def\csname hrnum@a_gen_d_best_single_per_task_eurosat\endcsname{0.024}
\expandafter\def\csname hrtwo@a_gen_d_best_single_per_task_eurosat\endcsname{0.02}
\expandafter\def\csname hrnum@gen_d_best_single_per_task_dtd\endcsname{0.021}
\expandafter\def\csname hrci@gen_d_best_single_per_task_dtd\endcsname{[0.014, 0.028]}
\expandafter\def\csname hrtwo@gen_d_best_single_per_task_dtd\endcsname{0.02}
\expandafter\def\csname hrnum@a_gen_d_best_single_per_task_dtd\endcsname{0.021}
\expandafter\def\csname hrtwo@a_gen_d_best_single_per_task_dtd\endcsname{0.02}
\expandafter\def\csname hrnum@gen_d_best_single_per_task_oof\endcsname{0.020}
\expandafter\def\csname hrci@gen_d_best_single_per_task_oof\endcsname{[0.016, 0.025]}
\expandafter\def\csname hrtwo@gen_d_best_single_per_task_oof\endcsname{0.02}
\expandafter\def\csname hrnum@a_gen_d_best_single_per_task_oof\endcsname{0.020}
\expandafter\def\csname hrtwo@a_gen_d_best_single_per_task_oof\endcsname{0.02}
\expandafter\def\csname hrnum@gen_d_best_single_per_task_oof_eurosat\endcsname{0.020}
\expandafter\def\csname hrci@gen_d_best_single_per_task_oof_eurosat\endcsname{[0.014, 0.026]}
\expandafter\def\csname hrtwo@gen_d_best_single_per_task_oof_eurosat\endcsname{0.02}
\expandafter\def\csname hrnum@a_gen_d_best_single_per_task_oof_eurosat\endcsname{0.020}
\expandafter\def\csname hrtwo@a_gen_d_best_single_per_task_oof_eurosat\endcsname{0.02}
\expandafter\def\csname hrnum@gen_d_best_single_per_task_oof_dtd\endcsname{0.014}
\expandafter\def\csname hrci@gen_d_best_single_per_task_oof_dtd\endcsname{[0.007, 0.021]}
\expandafter\def\csname hrtwo@gen_d_best_single_per_task_oof_dtd\endcsname{0.01}
\expandafter\def\csname hrnum@a_gen_d_best_single_per_task_oof_dtd\endcsname{0.014}
\expandafter\def\csname hrtwo@a_gen_d_best_single_per_task_oof_dtd\endcsname{0.01}
\expandafter\def\csname hrnum@gen_d_greedy_ensemble_selection\endcsname{0.003}
\expandafter\def\csname hrci@gen_d_greedy_ensemble_selection\endcsname{[0.000, 0.006]}
\expandafter\def\csname hrtwo@gen_d_greedy_ensemble_selection\endcsname{0.00}
\expandafter\def\csname hrnum@a_gen_d_greedy_ensemble_selection\endcsname{0.003}
\expandafter\def\csname hrtwo@a_gen_d_greedy_ensemble_selection\endcsname{0.00}
\expandafter\def\csname hrnum@gen_d_greedy_ensemble_selection_eurosat\endcsname{0.000}
\expandafter\def\csname hrci@gen_d_greedy_ensemble_selection_eurosat\endcsname{[\ensuremath{-}0.005, 0.005]}
\expandafter\def\csname hrtwo@gen_d_greedy_ensemble_selection_eurosat\endcsname{0.00}
\expandafter\def\csname hrnum@a_gen_d_greedy_ensemble_selection_eurosat\endcsname{0.000}
\expandafter\def\csname hrtwo@a_gen_d_greedy_ensemble_selection_eurosat\endcsname{0.00}
\expandafter\def\csname hrnum@gen_d_greedy_ensemble_selection_dtd\endcsname{\ensuremath{-}0.003}
\expandafter\def\csname hrci@gen_d_greedy_ensemble_selection_dtd\endcsname{[\ensuremath{-}0.008, 0.002]}
\expandafter\def\csname hrtwo@gen_d_greedy_ensemble_selection_dtd\endcsname{0.00}
\expandafter\def\csname hrnum@a_gen_d_greedy_ensemble_selection_dtd\endcsname{0.003}
\expandafter\def\csname hrtwo@a_gen_d_greedy_ensemble_selection_dtd\endcsname{0.00}
\expandafter\def\csname hrnum@gen_d_healthrouter_harness\endcsname{0.004}
\expandafter\def\csname hrci@gen_d_healthrouter_harness\endcsname{[0.001, 0.008]}
\expandafter\def\csname hrtwo@gen_d_healthrouter_harness\endcsname{0.00}
\expandafter\def\csname hrnum@a_gen_d_healthrouter_harness\endcsname{0.004}
\expandafter\def\csname hrtwo@a_gen_d_healthrouter_harness\endcsname{0.00}
\expandafter\def\csname hrnum@gen_d_healthrouter_harness_eurosat\endcsname{0.002}
\expandafter\def\csname hrci@gen_d_healthrouter_harness_eurosat\endcsname{[\ensuremath{-}0.002, 0.006]}
\expandafter\def\csname hrtwo@gen_d_healthrouter_harness_eurosat\endcsname{0.00}
\expandafter\def\csname hrnum@a_gen_d_healthrouter_harness_eurosat\endcsname{0.002}
\expandafter\def\csname hrtwo@a_gen_d_healthrouter_harness_eurosat\endcsname{0.00}
\expandafter\def\csname hrnum@gen_d_healthrouter_harness_dtd\endcsname{\ensuremath{-}0.002}
\expandafter\def\csname hrci@gen_d_healthrouter_harness_dtd\endcsname{[\ensuremath{-}0.007, 0.003]}
\expandafter\def\csname hrtwo@gen_d_healthrouter_harness_dtd\endcsname{0.00}
\expandafter\def\csname hrnum@a_gen_d_healthrouter_harness_dtd\endcsname{0.002}
\expandafter\def\csname hrtwo@a_gen_d_healthrouter_harness_dtd\endcsname{0.00}
\expandafter\def\csname hrnum@gen_d_knn_router\endcsname{0.003}
\expandafter\def\csname hrci@gen_d_knn_router\endcsname{[0.000, 0.006]}
\expandafter\def\csname hrtwo@gen_d_knn_router\endcsname{0.00}
\expandafter\def\csname hrnum@a_gen_d_knn_router\endcsname{0.003}
\expandafter\def\csname hrtwo@a_gen_d_knn_router\endcsname{0.00}
\expandafter\def\csname hrnum@gen_d_knn_router_eurosat\endcsname{0.001}
\expandafter\def\csname hrci@gen_d_knn_router_eurosat\endcsname{[\ensuremath{-}0.003, 0.005]}
\expandafter\def\csname hrtwo@gen_d_knn_router_eurosat\endcsname{0.00}
\expandafter\def\csname hrnum@a_gen_d_knn_router_eurosat\endcsname{0.001}
\expandafter\def\csname hrtwo@a_gen_d_knn_router_eurosat\endcsname{0.00}
\expandafter\def\csname hrnum@gen_d_knn_router_dtd\endcsname{\ensuremath{-}0.002}
\expandafter\def\csname hrci@gen_d_knn_router_dtd\endcsname{[\ensuremath{-}0.007, 0.004]}
\expandafter\def\csname hrtwo@gen_d_knn_router_dtd\endcsname{0.00}
\expandafter\def\csname hrnum@a_gen_d_knn_router_dtd\endcsname{0.002}
\expandafter\def\csname hrtwo@a_gen_d_knn_router_dtd\endcsname{0.00}
\expandafter\def\csname hrnum@gen_d_knora_e\endcsname{0.060}
\expandafter\def\csname hrci@gen_d_knora_e\endcsname{[0.052, 0.069]}
\expandafter\def\csname hrtwo@gen_d_knora_e\endcsname{0.06}
\expandafter\def\csname hrnum@a_gen_d_knora_e\endcsname{0.060}
\expandafter\def\csname hrtwo@a_gen_d_knora_e\endcsname{0.06}
\expandafter\def\csname hrnum@gen_d_knora_e_eurosat\endcsname{0.015}
\expandafter\def\csname hrci@gen_d_knora_e_eurosat\endcsname{[0.009, 0.021]}
\expandafter\def\csname hrtwo@gen_d_knora_e_eurosat\endcsname{0.02}
\expandafter\def\csname hrnum@a_gen_d_knora_e_eurosat\endcsname{0.015}
\expandafter\def\csname hrtwo@a_gen_d_knora_e_eurosat\endcsname{0.02}
\expandafter\def\csname hrnum@gen_d_knora_e_dtd\endcsname{0.053}
\expandafter\def\csname hrci@gen_d_knora_e_dtd\endcsname{[0.044, 0.061]}
\expandafter\def\csname hrtwo@gen_d_knora_e_dtd\endcsname{0.05}
\expandafter\def\csname hrnum@a_gen_d_knora_e_dtd\endcsname{0.053}
\expandafter\def\csname hrtwo@a_gen_d_knora_e_dtd\endcsname{0.05}
\expandafter\def\csname hrnum@gen_d_knora_u\endcsname{0.030}
\expandafter\def\csname hrci@gen_d_knora_u\endcsname{[0.022, 0.037]}
\expandafter\def\csname hrtwo@gen_d_knora_u\endcsname{0.03}
\expandafter\def\csname hrnum@a_gen_d_knora_u\endcsname{0.030}
\expandafter\def\csname hrtwo@a_gen_d_knora_u\endcsname{0.03}
\expandafter\def\csname hrnum@gen_d_knora_u_eurosat\endcsname{0.003}
\expandafter\def\csname hrci@gen_d_knora_u_eurosat\endcsname{[\ensuremath{-}0.003, 0.008]}
\expandafter\def\csname hrtwo@gen_d_knora_u_eurosat\endcsname{0.00}
\expandafter\def\csname hrnum@a_gen_d_knora_u_eurosat\endcsname{0.003}
\expandafter\def\csname hrtwo@a_gen_d_knora_u_eurosat\endcsname{0.00}
\expandafter\def\csname hrnum@gen_d_knora_u_dtd\endcsname{0.017}
\expandafter\def\csname hrci@gen_d_knora_u_dtd\endcsname{[0.009, 0.025]}
\expandafter\def\csname hrtwo@gen_d_knora_u_dtd\endcsname{0.02}
\expandafter\def\csname hrnum@a_gen_d_knora_u_dtd\endcsname{0.017}
\expandafter\def\csname hrtwo@a_gen_d_knora_u_dtd\endcsname{0.02}
\expandafter\def\csname hrnum@gen_d_logme_selection\endcsname{0.007}
\expandafter\def\csname hrci@gen_d_logme_selection\endcsname{[0.002, 0.011]}
\expandafter\def\csname hrtwo@gen_d_logme_selection\endcsname{0.01}
\expandafter\def\csname hrnum@a_gen_d_logme_selection\endcsname{0.007}
\expandafter\def\csname hrtwo@a_gen_d_logme_selection\endcsname{0.01}
\expandafter\def\csname hrnum@gen_d_logme_selection_eurosat\endcsname{0.004}
\expandafter\def\csname hrci@gen_d_logme_selection_eurosat\endcsname{[\ensuremath{-}0.003, 0.009]}
\expandafter\def\csname hrtwo@gen_d_logme_selection_eurosat\endcsname{0.00}
\expandafter\def\csname hrnum@a_gen_d_logme_selection_eurosat\endcsname{0.004}
\expandafter\def\csname hrtwo@a_gen_d_logme_selection_eurosat\endcsname{0.00}
\expandafter\def\csname hrnum@gen_d_logme_selection_dtd\endcsname{\ensuremath{-}0.004}
\expandafter\def\csname hrci@gen_d_logme_selection_dtd\endcsname{[\ensuremath{-}0.009, 0.002]}
\expandafter\def\csname hrtwo@gen_d_logme_selection_dtd\endcsname{0.00}
\expandafter\def\csname hrnum@a_gen_d_logme_selection_dtd\endcsname{0.004}
\expandafter\def\csname hrtwo@a_gen_d_logme_selection_dtd\endcsname{0.00}
\expandafter\def\csname hrnum@gen_d_meta_des\endcsname{0.045}
\expandafter\def\csname hrci@gen_d_meta_des\endcsname{[0.037, 0.053]}
\expandafter\def\csname hrtwo@gen_d_meta_des\endcsname{0.04}
\expandafter\def\csname hrnum@a_gen_d_meta_des\endcsname{0.045}
\expandafter\def\csname hrtwo@a_gen_d_meta_des\endcsname{0.04}
\expandafter\def\csname hrnum@gen_d_meta_des_eurosat\endcsname{\ensuremath{-}0.001}
\expandafter\def\csname hrci@gen_d_meta_des_eurosat\endcsname{[\ensuremath{-}0.006, 0.004]}
\expandafter\def\csname hrtwo@gen_d_meta_des_eurosat\endcsname{0.00}
\expandafter\def\csname hrnum@a_gen_d_meta_des_eurosat\endcsname{0.001}
\expandafter\def\csname hrtwo@a_gen_d_meta_des_eurosat\endcsname{0.00}
\expandafter\def\csname hrnum@gen_d_meta_des_dtd\endcsname{0.024}
\expandafter\def\csname hrci@gen_d_meta_des_dtd\endcsname{[0.017, 0.031]}
\expandafter\def\csname hrtwo@gen_d_meta_des_dtd\endcsname{0.02}
\expandafter\def\csname hrnum@a_gen_d_meta_des_dtd\endcsname{0.024}
\expandafter\def\csname hrtwo@a_gen_d_meta_des_dtd\endcsname{0.02}
\expandafter\def\csname hrnum@gen_d_modality_router_supervised\endcsname{0.006}
\expandafter\def\csname hrci@gen_d_modality_router_supervised\endcsname{[0.002, 0.010]}
\expandafter\def\csname hrtwo@gen_d_modality_router_supervised\endcsname{0.01}
\expandafter\def\csname hrnum@a_gen_d_modality_router_supervised\endcsname{0.006}
\expandafter\def\csname hrtwo@a_gen_d_modality_router_supervised\endcsname{0.01}
\expandafter\def\csname hrnum@gen_d_modality_router_supervised_eurosat\endcsname{0.000}
\expandafter\def\csname hrci@gen_d_modality_router_supervised_eurosat\endcsname{[\ensuremath{-}0.005, 0.005]}
\expandafter\def\csname hrtwo@gen_d_modality_router_supervised_eurosat\endcsname{0.00}
\expandafter\def\csname hrnum@a_gen_d_modality_router_supervised_eurosat\endcsname{0.000}
\expandafter\def\csname hrtwo@a_gen_d_modality_router_supervised_eurosat\endcsname{0.00}
\expandafter\def\csname hrnum@gen_d_modality_router_supervised_dtd\endcsname{\ensuremath{-}0.003}
\expandafter\def\csname hrci@gen_d_modality_router_supervised_dtd\endcsname{[\ensuremath{-}0.009, 0.002]}
\expandafter\def\csname hrtwo@gen_d_modality_router_supervised_dtd\endcsname{0.00}
\expandafter\def\csname hrnum@a_gen_d_modality_router_supervised_dtd\endcsname{0.003}
\expandafter\def\csname hrtwo@a_gen_d_modality_router_supervised_dtd\endcsname{0.00}
\expandafter\def\csname hrnum@gen_d_modality_router_supervised_oof\endcsname{0.004}
\expandafter\def\csname hrci@gen_d_modality_router_supervised_oof\endcsname{[0.001, 0.007]}
\expandafter\def\csname hrtwo@gen_d_modality_router_supervised_oof\endcsname{0.00}
\expandafter\def\csname hrnum@a_gen_d_modality_router_supervised_oof\endcsname{0.004}
\expandafter\def\csname hrtwo@a_gen_d_modality_router_supervised_oof\endcsname{0.00}
\expandafter\def\csname hrnum@gen_d_modality_router_supervised_oof_eurosat\endcsname{0.000}
\expandafter\def\csname hrci@gen_d_modality_router_supervised_oof_eurosat\endcsname{[\ensuremath{-}0.004, 0.005]}
\expandafter\def\csname hrtwo@gen_d_modality_router_supervised_oof_eurosat\endcsname{0.00}
\expandafter\def\csname hrnum@a_gen_d_modality_router_supervised_oof_eurosat\endcsname{0.000}
\expandafter\def\csname hrtwo@a_gen_d_modality_router_supervised_oof_eurosat\endcsname{0.00}
\expandafter\def\csname hrnum@gen_d_modality_router_supervised_oof_dtd\endcsname{\ensuremath{-}0.005}
\expandafter\def\csname hrci@gen_d_modality_router_supervised_oof_dtd\endcsname{[\ensuremath{-}0.011, 0.000]}
\expandafter\def\csname hrtwo@gen_d_modality_router_supervised_oof_dtd\endcsname{\ensuremath{-}0.01}
\expandafter\def\csname hrnum@a_gen_d_modality_router_supervised_oof_dtd\endcsname{0.005}
\expandafter\def\csname hrtwo@a_gen_d_modality_router_supervised_oof_dtd\endcsname{0.01}
\expandafter\def\csname hrnum@gen_d_modality_router_zeroshot_biomedclip\endcsname{0.007}
\expandafter\def\csname hrci@gen_d_modality_router_zeroshot_biomedclip\endcsname{[0.003, 0.012]}
\expandafter\def\csname hrtwo@gen_d_modality_router_zeroshot_biomedclip\endcsname{0.01}
\expandafter\def\csname hrnum@a_gen_d_modality_router_zeroshot_biomedclip\endcsname{0.007}
\expandafter\def\csname hrtwo@a_gen_d_modality_router_zeroshot_biomedclip\endcsname{0.01}
\expandafter\def\csname hrnum@gen_d_modality_router_zeroshot_biomedclip_eurosat\endcsname{0.002}
\expandafter\def\csname hrci@gen_d_modality_router_zeroshot_biomedclip_eurosat\endcsname{[\ensuremath{-}0.003, 0.007]}
\expandafter\def\csname hrtwo@gen_d_modality_router_zeroshot_biomedclip_eurosat\endcsname{0.00}
\expandafter\def\csname hrnum@a_gen_d_modality_router_zeroshot_biomedclip_eurosat\endcsname{0.002}
\expandafter\def\csname hrtwo@a_gen_d_modality_router_zeroshot_biomedclip_eurosat\endcsname{0.00}
\expandafter\def\csname hrnum@gen_d_modality_router_zeroshot_biomedclip_dtd\endcsname{0.000}
\expandafter\def\csname hrci@gen_d_modality_router_zeroshot_biomedclip_dtd\endcsname{[\ensuremath{-}0.006, 0.005]}
\expandafter\def\csname hrtwo@gen_d_modality_router_zeroshot_biomedclip_dtd\endcsname{0.00}
\expandafter\def\csname hrnum@a_gen_d_modality_router_zeroshot_biomedclip_dtd\endcsname{0.000}
\expandafter\def\csname hrtwo@a_gen_d_modality_router_zeroshot_biomedclip_dtd\endcsname{0.00}
\expandafter\def\csname hrnum@gen_d_oracle_single\endcsname{\ensuremath{-}0.089}
\expandafter\def\csname hrci@gen_d_oracle_single\endcsname{[\ensuremath{-}0.096, \ensuremath{-}0.082]}
\expandafter\def\csname hrtwo@gen_d_oracle_single\endcsname{\ensuremath{-}0.09}
\expandafter\def\csname hrnum@a_gen_d_oracle_single\endcsname{0.089}
\expandafter\def\csname hrtwo@a_gen_d_oracle_single\endcsname{0.09}
\expandafter\def\csname hrnum@gen_d_oracle_single_eurosat\endcsname{\ensuremath{-}0.035}
\expandafter\def\csname hrci@gen_d_oracle_single_eurosat\endcsname{[\ensuremath{-}0.042, \ensuremath{-}0.029]}
\expandafter\def\csname hrtwo@gen_d_oracle_single_eurosat\endcsname{\ensuremath{-}0.04}
\expandafter\def\csname hrnum@a_gen_d_oracle_single_eurosat\endcsname{0.035}
\expandafter\def\csname hrtwo@a_gen_d_oracle_single_eurosat\endcsname{0.04}
\expandafter\def\csname hrnum@gen_d_oracle_single_dtd\endcsname{\ensuremath{-}0.098}
\expandafter\def\csname hrci@gen_d_oracle_single_dtd\endcsname{[\ensuremath{-}0.107, \ensuremath{-}0.089]}
\expandafter\def\csname hrtwo@gen_d_oracle_single_dtd\endcsname{\ensuremath{-}0.10}
\expandafter\def\csname hrnum@a_gen_d_oracle_single_dtd\endcsname{0.098}
\expandafter\def\csname hrtwo@a_gen_d_oracle_single_dtd\endcsname{0.10}
\expandafter\def\csname hrnum@gen_d_routellm_mf\endcsname{0.006}
\expandafter\def\csname hrci@gen_d_routellm_mf\endcsname{[0.002, 0.012]}
\expandafter\def\csname hrtwo@gen_d_routellm_mf\endcsname{0.01}
\expandafter\def\csname hrnum@a_gen_d_routellm_mf\endcsname{0.006}
\expandafter\def\csname hrtwo@a_gen_d_routellm_mf\endcsname{0.01}
\expandafter\def\csname hrnum@gen_d_routellm_mf_eurosat\endcsname{0.002}
\expandafter\def\csname hrci@gen_d_routellm_mf_eurosat\endcsname{[\ensuremath{-}0.003, 0.008]}
\expandafter\def\csname hrtwo@gen_d_routellm_mf_eurosat\endcsname{0.00}
\expandafter\def\csname hrnum@a_gen_d_routellm_mf_eurosat\endcsname{0.002}
\expandafter\def\csname hrtwo@a_gen_d_routellm_mf_eurosat\endcsname{0.00}
\expandafter\def\csname hrnum@gen_d_routellm_mf_dtd\endcsname{0.004}
\expandafter\def\csname hrci@gen_d_routellm_mf_dtd\endcsname{[\ensuremath{-}0.002, 0.011]}
\expandafter\def\csname hrtwo@gen_d_routellm_mf_dtd\endcsname{0.00}
\expandafter\def\csname hrnum@a_gen_d_routellm_mf_dtd\endcsname{0.004}
\expandafter\def\csname hrtwo@a_gen_d_routellm_mf_dtd\endcsname{0.00}
\expandafter\def\csname hrnum@gen_d_routerbench_mlp\endcsname{0.008}
\expandafter\def\csname hrci@gen_d_routerbench_mlp\endcsname{[0.003, 0.012]}
\expandafter\def\csname hrtwo@gen_d_routerbench_mlp\endcsname{0.01}
\expandafter\def\csname hrnum@a_gen_d_routerbench_mlp\endcsname{0.008}
\expandafter\def\csname hrtwo@a_gen_d_routerbench_mlp\endcsname{0.01}
\expandafter\def\csname hrnum@gen_d_routerbench_mlp_eurosat\endcsname{\ensuremath{-}0.001}
\expandafter\def\csname hrci@gen_d_routerbench_mlp_eurosat\endcsname{[\ensuremath{-}0.006, 0.004]}
\expandafter\def\csname hrtwo@gen_d_routerbench_mlp_eurosat\endcsname{0.00}
\expandafter\def\csname hrnum@a_gen_d_routerbench_mlp_eurosat\endcsname{0.001}
\expandafter\def\csname hrtwo@a_gen_d_routerbench_mlp_eurosat\endcsname{0.00}
\expandafter\def\csname hrnum@gen_d_routerbench_mlp_dtd\endcsname{0.004}
\expandafter\def\csname hrci@gen_d_routerbench_mlp_dtd\endcsname{[\ensuremath{-}0.003, 0.010]}
\expandafter\def\csname hrtwo@gen_d_routerbench_mlp_dtd\endcsname{0.00}
\expandafter\def\csname hrnum@a_gen_d_routerbench_mlp_dtd\endcsname{0.004}
\expandafter\def\csname hrtwo@a_gen_d_routerbench_mlp_dtd\endcsname{0.00}
\expandafter\def\csname hrnum@gen_d_soft_moe\endcsname{0.010}
\expandafter\def\csname hrci@gen_d_soft_moe\endcsname{[0.006, 0.013]}
\expandafter\def\csname hrtwo@gen_d_soft_moe\endcsname{0.01}
\expandafter\def\csname hrnum@a_gen_d_soft_moe\endcsname{0.010}
\expandafter\def\csname hrtwo@a_gen_d_soft_moe\endcsname{0.01}
\expandafter\def\csname hrnum@gen_d_soft_moe_eurosat\endcsname{0.009}
\expandafter\def\csname hrci@gen_d_soft_moe_eurosat\endcsname{[0.004, 0.014]}
\expandafter\def\csname hrtwo@gen_d_soft_moe_eurosat\endcsname{0.01}
\expandafter\def\csname hrnum@a_gen_d_soft_moe_eurosat\endcsname{0.009}
\expandafter\def\csname hrtwo@a_gen_d_soft_moe_eurosat\endcsname{0.01}
\expandafter\def\csname hrnum@gen_d_soft_moe_dtd\endcsname{0.014}
\expandafter\def\csname hrci@gen_d_soft_moe_dtd\endcsname{[0.008, 0.020]}
\expandafter\def\csname hrtwo@gen_d_soft_moe_dtd\endcsname{0.01}
\expandafter\def\csname hrnum@a_gen_d_soft_moe_dtd\endcsname{0.014}
\expandafter\def\csname hrtwo@a_gen_d_soft_moe_dtd\endcsname{0.01}
\expandafter\def\csname hrnum@gen_d_sparse_topk_moe\endcsname{0.015}
\expandafter\def\csname hrci@gen_d_sparse_topk_moe\endcsname{[0.011, 0.019]}
\expandafter\def\csname hrtwo@gen_d_sparse_topk_moe\endcsname{0.02}
\expandafter\def\csname hrnum@a_gen_d_sparse_topk_moe\endcsname{0.015}
\expandafter\def\csname hrtwo@a_gen_d_sparse_topk_moe\endcsname{0.02}
\expandafter\def\csname hrnum@gen_d_sparse_topk_moe_eurosat\endcsname{0.013}
\expandafter\def\csname hrci@gen_d_sparse_topk_moe_eurosat\endcsname{[0.008, 0.018]}
\expandafter\def\csname hrtwo@gen_d_sparse_topk_moe_eurosat\endcsname{0.01}
\expandafter\def\csname hrnum@a_gen_d_sparse_topk_moe_eurosat\endcsname{0.013}
\expandafter\def\csname hrtwo@a_gen_d_sparse_topk_moe_eurosat\endcsname{0.01}
\expandafter\def\csname hrnum@gen_d_sparse_topk_moe_dtd\endcsname{0.021}
\expandafter\def\csname hrci@gen_d_sparse_topk_moe_dtd\endcsname{[0.014, 0.027]}
\expandafter\def\csname hrtwo@gen_d_sparse_topk_moe_dtd\endcsname{0.02}
\expandafter\def\csname hrnum@a_gen_d_sparse_topk_moe_dtd\endcsname{0.021}
\expandafter\def\csname hrtwo@a_gen_d_sparse_topk_moe_dtd\endcsname{0.02}
\expandafter\def\csname hrnum@gen_d_stacking\endcsname{0.005}
\expandafter\def\csname hrci@gen_d_stacking\endcsname{[0.001, 0.010]}
\expandafter\def\csname hrtwo@gen_d_stacking\endcsname{0.01}
\expandafter\def\csname hrnum@a_gen_d_stacking\endcsname{0.005}
\expandafter\def\csname hrtwo@a_gen_d_stacking\endcsname{0.01}
\expandafter\def\csname hrnum@gen_d_stacking_eurosat\endcsname{\ensuremath{-}0.006}
\expandafter\def\csname hrci@gen_d_stacking_eurosat\endcsname{[\ensuremath{-}0.012, 0.000]}
\expandafter\def\csname hrtwo@gen_d_stacking_eurosat\endcsname{\ensuremath{-}0.01}
\expandafter\def\csname hrnum@a_gen_d_stacking_eurosat\endcsname{0.006}
\expandafter\def\csname hrtwo@a_gen_d_stacking_eurosat\endcsname{0.01}
\expandafter\def\csname hrnum@gen_d_stacking_dtd\endcsname{0.025}
\expandafter\def\csname hrci@gen_d_stacking_dtd\endcsname{[0.015, 0.035]}
\expandafter\def\csname hrtwo@gen_d_stacking_dtd\endcsname{0.02}
\expandafter\def\csname hrnum@a_gen_d_stacking_dtd\endcsname{0.025}
\expandafter\def\csname hrtwo@a_gen_d_stacking_dtd\endcsname{0.02}
\expandafter\def\csname hrnum@gen_d_uniform_ensemble\endcsname{0.009}
\expandafter\def\csname hrci@gen_d_uniform_ensemble\endcsname{[0.005, 0.014]}
\expandafter\def\csname hrtwo@gen_d_uniform_ensemble\endcsname{0.01}
\expandafter\def\csname hrnum@a_gen_d_uniform_ensemble\endcsname{0.009}
\expandafter\def\csname hrtwo@a_gen_d_uniform_ensemble\endcsname{0.01}
\expandafter\def\csname hrnum@gen_d_uniform_ensemble_eurosat\endcsname{\ensuremath{-}0.003}
\expandafter\def\csname hrci@gen_d_uniform_ensemble_eurosat\endcsname{[\ensuremath{-}0.008, 0.003]}
\expandafter\def\csname hrtwo@gen_d_uniform_ensemble_eurosat\endcsname{0.00}
\expandafter\def\csname hrnum@a_gen_d_uniform_ensemble_eurosat\endcsname{0.003}
\expandafter\def\csname hrtwo@a_gen_d_uniform_ensemble_eurosat\endcsname{0.00}
\expandafter\def\csname hrnum@gen_d_uniform_ensemble_dtd\endcsname{0.006}
\expandafter\def\csname hrci@gen_d_uniform_ensemble_dtd\endcsname{[\ensuremath{-}0.002, 0.014]}
\expandafter\def\csname hrtwo@gen_d_uniform_ensemble_dtd\endcsname{0.01}
\expandafter\def\csname hrnum@a_gen_d_uniform_ensemble_dtd\endcsname{0.006}
\expandafter\def\csname hrtwo@a_gen_d_uniform_ensemble_dtd\endcsname{0.01}
\expandafter\def\csname hrnum@gen_best_single_overall_eurosat\endcsname{0.937}
\expandafter\def\csname hrci@gen_best_single_overall_eurosat\endcsname{[0.928, 0.945]}
\expandafter\def\csname hrtwo@gen_best_single_overall_eurosat\endcsname{0.94}
\expandafter\def\csname hrnum@gen_best_single_overall_dtd\endcsname{0.796}
\expandafter\def\csname hrci@gen_best_single_overall_dtd\endcsname{[0.782, 0.808]}
\expandafter\def\csname hrtwo@gen_best_single_overall_dtd\endcsname{0.80}
\expandafter\def\csname hrnum@gen_best_single_per_task_eurosat\endcsname{0.936}
\expandafter\def\csname hrci@gen_best_single_per_task_eurosat\endcsname{[0.927, 0.944]}
\expandafter\def\csname hrtwo@gen_best_single_per_task_eurosat\endcsname{0.94}
\expandafter\def\csname hrnum@gen_best_single_per_task_dtd\endcsname{0.806}
\expandafter\def\csname hrci@gen_best_single_per_task_dtd\endcsname{[0.793, 0.818]}
\expandafter\def\csname hrtwo@gen_best_single_per_task_dtd\endcsname{0.81}
\expandafter\def\csname hrnum@gen_best_single_per_task_oof_eurosat\endcsname{0.940}
\expandafter\def\csname hrci@gen_best_single_per_task_oof_eurosat\endcsname{[0.930, 0.949]}
\expandafter\def\csname hrtwo@gen_best_single_per_task_oof_eurosat\endcsname{0.94}
\expandafter\def\csname hrnum@gen_best_single_per_task_oof_dtd\endcsname{0.813}
\expandafter\def\csname hrci@gen_best_single_per_task_oof_dtd\endcsname{[0.799, 0.825]}
\expandafter\def\csname hrtwo@gen_best_single_per_task_oof_dtd\endcsname{0.81}
\expandafter\def\csname hrnum@gen_greedy_ensemble_selection_eurosat\endcsname{0.960}
\expandafter\def\csname hrci@gen_greedy_ensemble_selection_eurosat\endcsname{[0.952, 0.967]}
\expandafter\def\csname hrtwo@gen_greedy_ensemble_selection_eurosat\endcsname{0.96}
\expandafter\def\csname hrnum@gen_greedy_ensemble_selection_dtd\endcsname{0.830}
\expandafter\def\csname hrci@gen_greedy_ensemble_selection_dtd\endcsname{[0.817, 0.842]}
\expandafter\def\csname hrtwo@gen_greedy_ensemble_selection_dtd\endcsname{0.83}
\expandafter\def\csname hrnum@gen_healthrouter_eurosat\endcsname{0.960}
\expandafter\def\csname hrci@gen_healthrouter_eurosat\endcsname{[0.953, 0.967]}
\expandafter\def\csname hrtwo@gen_healthrouter_eurosat\endcsname{0.96}
\expandafter\def\csname hrnum@gen_healthrouter_dtd\endcsname{0.827}
\expandafter\def\csname hrci@gen_healthrouter_dtd\endcsname{[0.813, 0.839]}
\expandafter\def\csname hrtwo@gen_healthrouter_dtd\endcsname{0.83}
\expandafter\def\csname hrnum@gen_healthrouter_harness_eurosat\endcsname{0.958}
\expandafter\def\csname hrci@gen_healthrouter_harness_eurosat\endcsname{[0.951, 0.965]}
\expandafter\def\csname hrtwo@gen_healthrouter_harness_eurosat\endcsname{0.96}
\expandafter\def\csname hrnum@gen_healthrouter_harness_dtd\endcsname{0.829}
\expandafter\def\csname hrci@gen_healthrouter_harness_dtd\endcsname{[0.816, 0.841]}
\expandafter\def\csname hrtwo@gen_healthrouter_harness_dtd\endcsname{0.83}
\expandafter\def\csname hrnum@gen_knn_router_eurosat\endcsname{0.959}
\expandafter\def\csname hrci@gen_knn_router_eurosat\endcsname{[0.952, 0.966]}
\expandafter\def\csname hrtwo@gen_knn_router_eurosat\endcsname{0.96}
\expandafter\def\csname hrnum@gen_knn_router_dtd\endcsname{0.829}
\expandafter\def\csname hrci@gen_knn_router_dtd\endcsname{[0.816, 0.840]}
\expandafter\def\csname hrtwo@gen_knn_router_dtd\endcsname{0.83}
\expandafter\def\csname hrnum@gen_knora_e_eurosat\endcsname{0.945}
\expandafter\def\csname hrci@gen_knora_e_eurosat\endcsname{[0.936, 0.952]}
\expandafter\def\csname hrtwo@gen_knora_e_eurosat\endcsname{0.94}
\expandafter\def\csname hrnum@gen_knora_e_dtd\endcsname{0.774}
\expandafter\def\csname hrci@gen_knora_e_dtd\endcsname{[0.760, 0.787]}
\expandafter\def\csname hrtwo@gen_knora_e_dtd\endcsname{0.77}
\expandafter\def\csname hrnum@gen_knora_u_eurosat\endcsname{0.957}
\expandafter\def\csname hrci@gen_knora_u_eurosat\endcsname{[0.949, 0.965]}
\expandafter\def\csname hrtwo@gen_knora_u_eurosat\endcsname{0.96}
\expandafter\def\csname hrnum@gen_knora_u_dtd\endcsname{0.810}
\expandafter\def\csname hrci@gen_knora_u_dtd\endcsname{[0.796, 0.822]}
\expandafter\def\csname hrtwo@gen_knora_u_dtd\endcsname{0.81}
\expandafter\def\csname hrnum@gen_logme_selection_eurosat\endcsname{0.956}
\expandafter\def\csname hrci@gen_logme_selection_eurosat\endcsname{[0.948, 0.964]}
\expandafter\def\csname hrtwo@gen_logme_selection_eurosat\endcsname{0.96}
\expandafter\def\csname hrnum@gen_logme_selection_dtd\endcsname{0.831}
\expandafter\def\csname hrci@gen_logme_selection_dtd\endcsname{[0.817, 0.842]}
\expandafter\def\csname hrtwo@gen_logme_selection_dtd\endcsname{0.83}
\expandafter\def\csname hrnum@gen_meta_des_eurosat\endcsname{0.961}
\expandafter\def\csname hrci@gen_meta_des_eurosat\endcsname{[0.953, 0.968]}
\expandafter\def\csname hrtwo@gen_meta_des_eurosat\endcsname{0.96}
\expandafter\def\csname hrnum@gen_meta_des_dtd\endcsname{0.803}
\expandafter\def\csname hrci@gen_meta_des_dtd\endcsname{[0.789, 0.816]}
\expandafter\def\csname hrtwo@gen_meta_des_dtd\endcsname{0.80}
\expandafter\def\csname hrnum@gen_modality_router_supervised_eurosat\endcsname{0.960}
\expandafter\def\csname hrci@gen_modality_router_supervised_eurosat\endcsname{[0.952, 0.967]}
\expandafter\def\csname hrtwo@gen_modality_router_supervised_eurosat\endcsname{0.96}
\expandafter\def\csname hrnum@gen_modality_router_supervised_dtd\endcsname{0.830}
\expandafter\def\csname hrci@gen_modality_router_supervised_dtd\endcsname{[0.817, 0.842]}
\expandafter\def\csname hrtwo@gen_modality_router_supervised_dtd\endcsname{0.83}
\expandafter\def\csname hrnum@gen_modality_router_supervised_oof_eurosat\endcsname{0.960}
\expandafter\def\csname hrci@gen_modality_router_supervised_oof_eurosat\endcsname{[0.952, 0.967]}
\expandafter\def\csname hrtwo@gen_modality_router_supervised_oof_eurosat\endcsname{0.96}
\expandafter\def\csname hrnum@gen_modality_router_supervised_oof_dtd\endcsname{0.833}
\expandafter\def\csname hrci@gen_modality_router_supervised_oof_dtd\endcsname{[0.819, 0.844]}
\expandafter\def\csname hrtwo@gen_modality_router_supervised_oof_dtd\endcsname{0.83}
\expandafter\def\csname hrnum@gen_modality_router_zeroshot_biomedclip_eurosat\endcsname{0.958}
\expandafter\def\csname hrci@gen_modality_router_zeroshot_biomedclip_eurosat\endcsname{[0.950, 0.966]}
\expandafter\def\csname hrtwo@gen_modality_router_zeroshot_biomedclip_eurosat\endcsname{0.96}
\expandafter\def\csname hrnum@gen_modality_router_zeroshot_biomedclip_dtd\endcsname{0.827}
\expandafter\def\csname hrci@gen_modality_router_zeroshot_biomedclip_dtd\endcsname{[0.814, 0.839]}
\expandafter\def\csname hrtwo@gen_modality_router_zeroshot_biomedclip_dtd\endcsname{0.83}
\expandafter\def\csname hrnum@gen_oracle_single_eurosat\endcsname{0.995}
\expandafter\def\csname hrci@gen_oracle_single_eurosat\endcsname{[0.993, 0.998]}
\expandafter\def\csname hrtwo@gen_oracle_single_eurosat\endcsname{1.00}
\expandafter\def\csname hrnum@gen_oracle_single_dtd\endcsname{0.925}
\expandafter\def\csname hrci@gen_oracle_single_dtd\endcsname{[0.916, 0.934]}
\expandafter\def\csname hrtwo@gen_oracle_single_dtd\endcsname{0.93}
\expandafter\def\csname hrnum@gen_routellm_mf_eurosat\endcsname{0.958}
\expandafter\def\csname hrci@gen_routellm_mf_eurosat\endcsname{[0.950, 0.965]}
\expandafter\def\csname hrtwo@gen_routellm_mf_eurosat\endcsname{0.96}
\expandafter\def\csname hrnum@gen_routellm_mf_dtd\endcsname{0.823}
\expandafter\def\csname hrci@gen_routellm_mf_dtd\endcsname{[0.809, 0.835]}
\expandafter\def\csname hrtwo@gen_routellm_mf_dtd\endcsname{0.82}
\expandafter\def\csname hrnum@gen_routerbench_mlp_eurosat\endcsname{0.961}
\expandafter\def\csname hrci@gen_routerbench_mlp_eurosat\endcsname{[0.953, 0.968]}
\expandafter\def\csname hrtwo@gen_routerbench_mlp_eurosat\endcsname{0.96}
\expandafter\def\csname hrnum@gen_routerbench_mlp_dtd\endcsname{0.824}
\expandafter\def\csname hrci@gen_routerbench_mlp_dtd\endcsname{[0.810, 0.836]}
\expandafter\def\csname hrtwo@gen_routerbench_mlp_dtd\endcsname{0.82}
\expandafter\def\csname hrnum@gen_soft_moe_eurosat\endcsname{0.951}
\expandafter\def\csname hrci@gen_soft_moe_eurosat\endcsname{[0.943, 0.959]}
\expandafter\def\csname hrtwo@gen_soft_moe_eurosat\endcsname{0.95}
\expandafter\def\csname hrnum@gen_soft_moe_dtd\endcsname{0.813}
\expandafter\def\csname hrci@gen_soft_moe_dtd\endcsname{[0.800, 0.825]}
\expandafter\def\csname hrtwo@gen_soft_moe_dtd\endcsname{0.81}
\expandafter\def\csname hrnum@gen_sparse_topk_moe_eurosat\endcsname{0.947}
\expandafter\def\csname hrci@gen_sparse_topk_moe_eurosat\endcsname{[0.939, 0.955]}
\expandafter\def\csname hrtwo@gen_sparse_topk_moe_eurosat\endcsname{0.95}
\expandafter\def\csname hrnum@gen_sparse_topk_moe_dtd\endcsname{0.806}
\expandafter\def\csname hrci@gen_sparse_topk_moe_dtd\endcsname{[0.793, 0.818]}
\expandafter\def\csname hrtwo@gen_sparse_topk_moe_dtd\endcsname{0.81}
\expandafter\def\csname hrnum@gen_stacking_eurosat\endcsname{0.966}
\expandafter\def\csname hrci@gen_stacking_eurosat\endcsname{[0.959, 0.973]}
\expandafter\def\csname hrtwo@gen_stacking_eurosat\endcsname{0.97}
\expandafter\def\csname hrnum@gen_stacking_dtd\endcsname{0.802}
\expandafter\def\csname hrci@gen_stacking_dtd\endcsname{[0.788, 0.815]}
\expandafter\def\csname hrtwo@gen_stacking_dtd\endcsname{0.80}
\expandafter\def\csname hrnum@gen_uniform_ensemble_eurosat\endcsname{0.962}
\expandafter\def\csname hrci@gen_uniform_ensemble_eurosat\endcsname{[0.955, 0.969]}
\expandafter\def\csname hrtwo@gen_uniform_ensemble_eurosat\endcsname{0.96}
\expandafter\def\csname hrnum@gen_uniform_ensemble_dtd\endcsname{0.821}
\expandafter\def\csname hrci@gen_uniform_ensemble_dtd\endcsname{[0.807, 0.834]}
\expandafter\def\csname hrtwo@gen_uniform_ensemble_dtd\endcsname{0.82}
\expandafter\def\csname hrnum@gen_rank_hr\endcsname{1}
\expandafter\def\csname hrnum@bench_released_sources\endcsname{6}
\expandafter\def\csname hrnum@bench_sources_total\endcsname{10}
\expandafter\def\csname hrnum@bench_n_compared\endcsname{9}
\expandafter\def\csname hrnum@d_uniform_chest_xray\endcsname{+0.021}
\expandafter\def\csname hrci@d_uniform_chest_xray\endcsname{[0.011, 0.031]}
\expandafter\def\csname hrtwo@d_uniform_chest_xray\endcsname{+0.02}
\expandafter\def\csname hrnum@d_uniform_pathology\endcsname{+0.011}
\expandafter\def\csname hrci@d_uniform_pathology\endcsname{[0.007, 0.014]}
\expandafter\def\csname hrtwo@d_uniform_pathology\endcsname{+0.01}
\expandafter\def\csname hrnum@d_uniform_fundus\endcsname{+0.023}
\expandafter\def\csname hrci@d_uniform_fundus\endcsname{[0.005, 0.042]}
\expandafter\def\csname hrtwo@d_uniform_fundus\endcsname{+0.02}
\expandafter\def\csname hrnum@d_uniform_mammography\endcsname{\ensuremath{-}0.004}
\expandafter\def\csname hrci@d_uniform_mammography\endcsname{[\ensuremath{-}0.021, 0.013]}
\expandafter\def\csname hrtwo@d_uniform_mammography\endcsname{0.00}
\expandafter\def\csname hrnum@d_uniform_macro\endcsname{+0.013}
\expandafter\def\csname hrci@d_uniform_macro\endcsname{[0.006, 0.019]}
\expandafter\def\csname hrtwo@d_uniform_macro\endcsname{+0.01}
\expandafter\def\csname hrnum@hr_rank_chest_xray\endcsname{1}
\expandafter\def\csname hrnum@hr_rank_pathology\endcsname{3}
\expandafter\def\csname hrnum@hr_rank_fundus\endcsname{2}
\expandafter\def\csname hrnum@hr_rank_mammography\endcsname{3}
\expandafter\def\csname hrnum@hr_rank_worst_task\endcsname{3}
\expandafter\def\csname hrnum@m_macro_best_single_overall\endcsname{0.832}
\expandafter\def\csname hrtwo@m_macro_best_single_overall\endcsname{0.83}
\expandafter\def\csname hrnum@m_macro_best_single_per_task\endcsname{0.863}
\expandafter\def\csname hrtwo@m_macro_best_single_per_task\endcsname{0.86}
\expandafter\def\csname hrnum@m_macro_best_single_per_task_oof\endcsname{0.858}
\expandafter\def\csname hrtwo@m_macro_best_single_per_task_oof\endcsname{0.86}
\expandafter\def\csname hrnum@m_macro_uniform_ensemble\endcsname{0.867}
\expandafter\def\csname hrtwo@m_macro_uniform_ensemble\endcsname{0.87}
\expandafter\def\csname hrnum@m_macro_stacking\endcsname{0.874}
\expandafter\def\csname hrtwo@m_macro_stacking\endcsname{0.87}
\expandafter\def\csname hrnum@m_macro_greedy_ensemble_selection\endcsname{0.875}
\expandafter\def\csname hrtwo@m_macro_greedy_ensemble_selection\endcsname{0.87}
\expandafter\def\csname hrnum@m_macro_logme_selection\endcsname{0.866}
\expandafter\def\csname hrtwo@m_macro_logme_selection\endcsname{0.87}
\expandafter\def\csname hrnum@m_macro_modality_router_supervised\endcsname{0.870}
\expandafter\def\csname hrtwo@m_macro_modality_router_supervised\endcsname{0.87}
\expandafter\def\csname hrnum@m_macro_modality_router_supervised_oof\endcsname{0.873}
\expandafter\def\csname hrtwo@m_macro_modality_router_supervised_oof\endcsname{0.87}
\expandafter\def\csname hrnum@m_macro_modality_router_zeroshot_biomedclip\endcsname{0.870}
\expandafter\def\csname hrtwo@m_macro_modality_router_zeroshot_biomedclip\endcsname{0.87}
\expandafter\def\csname hrnum@m_macro_soft_moe\endcsname{0.869}
\expandafter\def\csname hrtwo@m_macro_soft_moe\endcsname{0.87}
\expandafter\def\csname hrnum@m_macro_sparse_topk_moe\endcsname{0.865}
\expandafter\def\csname hrtwo@m_macro_sparse_topk_moe\endcsname{0.86}
\expandafter\def\csname hrnum@m_macro_knora_u\endcsname{0.842}
\expandafter\def\csname hrtwo@m_macro_knora_u\endcsname{0.84}
\expandafter\def\csname hrnum@m_macro_knora_e\endcsname{0.806}
\expandafter\def\csname hrtwo@m_macro_knora_e\endcsname{0.81}
\expandafter\def\csname hrnum@m_macro_meta_des\endcsname{0.823}
\expandafter\def\csname hrtwo@m_macro_meta_des\endcsname{0.82}
\expandafter\def\csname hrnum@m_macro_knn_router\endcsname{0.876}
\expandafter\def\csname hrtwo@m_macro_knn_router\endcsname{0.88}
\expandafter\def\csname hrnum@m_macro_routerbench_mlp\endcsname{0.868}
\expandafter\def\csname hrtwo@m_macro_routerbench_mlp\endcsname{0.87}
\expandafter\def\csname hrnum@m_macro_routellm_mf\endcsname{0.870}
\expandafter\def\csname hrtwo@m_macro_routellm_mf\endcsname{0.87}
\expandafter\def\csname hrnum@m_macro_healthrouter\endcsname{0.880}
\expandafter\def\csname hrtwo@m_macro_healthrouter\endcsname{0.88}
\expandafter\def\csname hrnum@m_macro_healthrouter_harness\endcsname{0.877}
\expandafter\def\csname hrtwo@m_macro_healthrouter_harness\endcsname{0.88}
\expandafter\def\csname hrnum@sel_imagenet_convnext\endcsname{15\%}
\expandafter\def\csname hrnum@sel_phikon\endcsname{57\%}
\expandafter\def\csname hrnum@sel_mammo_clip\endcsname{10\%}
\expandafter\def\csname hrnum@sel_siglip2_base\endcsname{18\%}
\expandafter\def\csname hrnum@sel_rad_dino\endcsname{19\%}
\expandafter\def\csname hrnum@sel_dinov2_base\endcsname{16\%}
\expandafter\def\csname hrnum@sel_biomedclip\endcsname{16\%}
\expandafter\def\csname hrnum@sel_retfound\endcsname{23\%}
\expandafter\def\csname hrnum@sel_phikon_v2\endcsname{59\%}
\expandafter\def\csname hrnum@sel_dinov2_large\endcsname{23\%}
\expandafter\def\csname hrnum@fo_macro\endcsname{0.869}
\expandafter\def\csname hrci@fo_macro\endcsname{[0.857, 0.881]}
\expandafter\def\csname hrtwo@fo_macro\endcsname{0.87}
\expandafter\def\csname hrnum@fo_calls\endcsname{1.82}
\expandafter\def\csname hrnum@fo_ms\endcsname{38.2}
\expandafter\def\csname hrnum@fo_fewer_calls\endcsname{82\%}
\expandafter\def\csname hrnum@h_fixed\endcsname{0.008}
\expandafter\def\csname hrci@h_fixed\endcsname{[0.003, 0.014]}
\expandafter\def\csname hrtwo@h_fixed\endcsname{0.01}
\expandafter\def\csname hrnum@lf_in_distribution_healthrouter_labelfree\endcsname{0.880}
\expandafter\def\csname hrci@lf_in_distribution_healthrouter_labelfree\endcsname{[0.869, 0.891]}
\expandafter\def\csname hrtwo@lf_in_distribution_healthrouter_labelfree\endcsname{0.88}
\expandafter\def\csname hrnum@lf_in_distribution_harness_labelfree\endcsname{0.877}
\expandafter\def\csname hrci@lf_in_distribution_harness_labelfree\endcsname{[0.866, 0.889]}
\expandafter\def\csname hrtwo@lf_in_distribution_harness_labelfree\endcsname{0.88}
\expandafter\def\csname hrnum@lf_six_task_healthrouter_labelfree\endcsname{0.879}
\expandafter\def\csname hrci@lf_six_task_healthrouter_labelfree\endcsname{[0.871, 0.887]}
\expandafter\def\csname hrtwo@lf_six_task_healthrouter_labelfree\endcsname{0.88}
\expandafter\def\csname hrnum@lf_six_task_harness_labelfree\endcsname{0.876}
\expandafter\def\csname hrci@lf_six_task_harness_labelfree\endcsname{[0.867, 0.884]}
\expandafter\def\csname hrtwo@lf_six_task_harness_labelfree\endcsname{0.88}
\expandafter\def\csname hrnum@n_insource\endcsname{3{,}838}
\expandafter\def\csname hrnum@n_collections_eleven\endcsname{231}
\expandafter\def\csname hrnum@headroom_captured\endcsname{15\%}
\expandafter\def\csname hrnum@oracle_chest_xray\endcsname{0.999}
\expandafter\def\csname hrtwo@oracle_chest_xray\endcsname{1.00}
\expandafter\def\csname hrnum@bs_chest_xray\endcsname{0.959}
\expandafter\def\csname hrtwo@bs_chest_xray\endcsname{0.96}
\expandafter\def\csname hrnum@oracle_pathology\endcsname{1.000}
\expandafter\def\csname hrtwo@oracle_pathology\endcsname{1.00}
\expandafter\def\csname hrnum@bs_pathology\endcsname{0.987}
\expandafter\def\csname hrtwo@bs_pathology\endcsname{0.99}
\expandafter\def\csname hrnum@oracle_fundus\endcsname{0.925}
\expandafter\def\csname hrtwo@oracle_fundus\endcsname{0.93}
\expandafter\def\csname hrnum@bs_fundus\endcsname{0.841}
\expandafter\def\csname hrtwo@bs_fundus\endcsname{0.84}
\expandafter\def\csname hrnum@oracle_mammography\endcsname{0.995}
\expandafter\def\csname hrtwo@oracle_mammography\endcsname{0.99}
\expandafter\def\csname hrnum@bs_mammography\endcsname{0.663}
\expandafter\def\csname hrtwo@bs_mammography\endcsname{0.66}
\expandafter\def\csname hrnum@sf_chest_xray_imagenet_convnext\endcsname{10\%}
\expandafter\def\csname hrnum@sf_chest_xray_dinov2_base\endcsname{5\%}
\expandafter\def\csname hrnum@sf_chest_xray_dinov2_large\endcsname{9\%}
\expandafter\def\csname hrnum@sf_chest_xray_siglip2_base\endcsname{45\%}
\expandafter\def\csname hrnum@sf_chest_xray_biomedclip\endcsname{26\%}
\expandafter\def\csname hrnum@sf_chest_xray_rad_dino\endcsname{96\%}
\expandafter\def\csname hrnum@sf_chest_xray_phikon\endcsname{13\%}
\expandafter\def\csname hrnum@sf_chest_xray_phikon_v2\endcsname{30\%}
\expandafter\def\csname hrnum@sf_chest_xray_retfound\endcsname{27\%}
\expandafter\def\csname hrnum@sf_chest_xray_mammo_clip\endcsname{13\%}
\expandafter\def\csname hrnum@sf_pathology_imagenet_convnext\endcsname{7\%}
\expandafter\def\csname hrnum@sf_pathology_dinov2_base\endcsname{3\%}
\expandafter\def\csname hrnum@sf_pathology_dinov2_large\endcsname{20\%}
\expandafter\def\csname hrnum@sf_pathology_siglip2_base\endcsname{2\%}
\expandafter\def\csname hrnum@sf_pathology_biomedclip\endcsname{6\%}
\expandafter\def\csname hrnum@sf_pathology_rad_dino\endcsname{0\%}
\expandafter\def\csname hrnum@sf_pathology_phikon\endcsname{88\%}
\expandafter\def\csname hrnum@sf_pathology_phikon_v2\endcsname{88\%}
\expandafter\def\csname hrnum@sf_pathology_retfound\endcsname{14\%}
\expandafter\def\csname hrnum@sf_pathology_mammo_clip\endcsname{0\%}
\expandafter\def\csname hrnum@sf_fundus_imagenet_convnext\endcsname{30\%}
\expandafter\def\csname hrnum@sf_fundus_dinov2_base\endcsname{71\%}
\expandafter\def\csname hrnum@sf_fundus_dinov2_large\endcsname{61\%}
\expandafter\def\csname hrnum@sf_fundus_siglip2_base\endcsname{29\%}
\expandafter\def\csname hrnum@sf_fundus_biomedclip\endcsname{15\%}
\expandafter\def\csname hrnum@sf_fundus_rad_dino\endcsname{8\%}
\expandafter\def\csname hrnum@sf_fundus_phikon\endcsname{1\%}
\expandafter\def\csname hrnum@sf_fundus_phikon_v2\endcsname{18\%}
\expandafter\def\csname hrnum@sf_fundus_retfound\endcsname{57\%}
\expandafter\def\csname hrnum@sf_fundus_mammo_clip\endcsname{0\%}
\expandafter\def\csname hrnum@sf_mammography_imagenet_convnext\endcsname{30\%}
\expandafter\def\csname hrnum@sf_mammography_dinov2_base\endcsname{19\%}
\expandafter\def\csname hrnum@sf_mammography_dinov2_large\endcsname{14\%}
\expandafter\def\csname hrnum@sf_mammography_siglip2_base\endcsname{32\%}
\expandafter\def\csname hrnum@sf_mammography_biomedclip\endcsname{39\%}
\expandafter\def\csname hrnum@sf_mammography_rad_dino\endcsname{7\%}
\expandafter\def\csname hrnum@sf_mammography_phikon\endcsname{52\%}
\expandafter\def\csname hrnum@sf_mammography_phikon_v2\endcsname{32\%}
\expandafter\def\csname hrnum@sf_mammography_retfound\endcsname{16\%}
\expandafter\def\csname hrnum@sf_mammography_mammo_clip\endcsname{49\%}
\expandafter\def\csname hrnum@single_imagenet_convnext\endcsname{0.835}
\expandafter\def\csname hrci@single_imagenet_convnext\endcsname{[0.822, 0.849]}
\expandafter\def\csname hrtwo@single_imagenet_convnext\endcsname{0.84}
\expandafter\def\csname hrnum@single_imagenet_convnext_chest_xray\endcsname{0.911}
\expandafter\def\csname hrci@single_imagenet_convnext_chest_xray\endcsname{[0.889, 0.932]}
\expandafter\def\csname hrtwo@single_imagenet_convnext_chest_xray\endcsname{0.91}
\expandafter\def\csname hrnum@single_imagenet_convnext_pathology\endcsname{0.949}
\expandafter\def\csname hrci@single_imagenet_convnext_pathology\endcsname{[0.939, 0.957]}
\expandafter\def\csname hrtwo@single_imagenet_convnext_pathology\endcsname{0.95}
\expandafter\def\csname hrnum@single_imagenet_convnext_fundus\endcsname{0.821}
\expandafter\def\csname hrci@single_imagenet_convnext_fundus\endcsname{[0.790, 0.849]}
\expandafter\def\csname hrtwo@single_imagenet_convnext_fundus\endcsname{0.82}
\expandafter\def\csname hrnum@single_imagenet_convnext_mammography\endcsname{0.661}
\expandafter\def\csname hrci@single_imagenet_convnext_mammography\endcsname{[0.621, 0.701]}
\expandafter\def\csname hrtwo@single_imagenet_convnext_mammography\endcsname{0.66}
\expandafter\def\csname hrnum@single_dinov2_base\endcsname{0.835}
\expandafter\def\csname hrci@single_dinov2_base\endcsname{[0.820, 0.849]}
\expandafter\def\csname hrtwo@single_dinov2_base\endcsname{0.83}
\expandafter\def\csname hrnum@single_dinov2_base_chest_xray\endcsname{0.915}
\expandafter\def\csname hrci@single_dinov2_base_chest_xray\endcsname{[0.894, 0.936]}
\expandafter\def\csname hrtwo@single_dinov2_base_chest_xray\endcsname{0.92}
\expandafter\def\csname hrnum@single_dinov2_base_pathology\endcsname{0.942}
\expandafter\def\csname hrci@single_dinov2_base_pathology\endcsname{[0.932, 0.952]}
\expandafter\def\csname hrtwo@single_dinov2_base_pathology\endcsname{0.94}
\expandafter\def\csname hrnum@single_dinov2_base_fundus\endcsname{0.846}
\expandafter\def\csname hrci@single_dinov2_base_fundus\endcsname{[0.816, 0.875]}
\expandafter\def\csname hrtwo@single_dinov2_base_fundus\endcsname{0.85}
\expandafter\def\csname hrnum@single_dinov2_base_mammography\endcsname{0.634}
\expandafter\def\csname hrci@single_dinov2_base_mammography\endcsname{[0.591, 0.676]}
\expandafter\def\csname hrtwo@single_dinov2_base_mammography\endcsname{0.63}
\expandafter\def\csname hrnum@single_dinov2_large\endcsname{0.833}
\expandafter\def\csname hrci@single_dinov2_large\endcsname{[0.819, 0.847]}
\expandafter\def\csname hrtwo@single_dinov2_large\endcsname{0.83}
\expandafter\def\csname hrnum@single_dinov2_large_chest_xray\endcsname{0.907}
\expandafter\def\csname hrci@single_dinov2_large_chest_xray\endcsname{[0.884, 0.929]}
\expandafter\def\csname hrtwo@single_dinov2_large_chest_xray\endcsname{0.91}
\expandafter\def\csname hrnum@single_dinov2_large_pathology\endcsname{0.951}
\expandafter\def\csname hrci@single_dinov2_large_pathology\endcsname{[0.942, 0.959]}
\expandafter\def\csname hrtwo@single_dinov2_large_pathology\endcsname{0.95}
\expandafter\def\csname hrnum@single_dinov2_large_fundus\endcsname{0.837}
\expandafter\def\csname hrci@single_dinov2_large_fundus\endcsname{[0.808, 0.865]}
\expandafter\def\csname hrtwo@single_dinov2_large_fundus\endcsname{0.84}
\expandafter\def\csname hrnum@single_dinov2_large_mammography\endcsname{0.636}
\expandafter\def\csname hrci@single_dinov2_large_mammography\endcsname{[0.594, 0.677]}
\expandafter\def\csname hrtwo@single_dinov2_large_mammography\endcsname{0.64}
\expandafter\def\csname hrnum@single_siglip2_base\endcsname{0.824}
\expandafter\def\csname hrci@single_siglip2_base\endcsname{[0.811, 0.838]}
\expandafter\def\csname hrtwo@single_siglip2_base\endcsname{0.82}
\expandafter\def\csname hrnum@single_siglip2_base_chest_xray\endcsname{0.922}
\expandafter\def\csname hrci@single_siglip2_base_chest_xray\endcsname{[0.901, 0.942]}
\expandafter\def\csname hrtwo@single_siglip2_base_chest_xray\endcsname{0.92}
\expandafter\def\csname hrnum@single_siglip2_base_pathology\endcsname{0.932}
\expandafter\def\csname hrci@single_siglip2_base_pathology\endcsname{[0.921, 0.942]}
\expandafter\def\csname hrtwo@single_siglip2_base_pathology\endcsname{0.93}
\expandafter\def\csname hrnum@single_siglip2_base_fundus\endcsname{0.794}
\expandafter\def\csname hrci@single_siglip2_base_fundus\endcsname{[0.762, 0.824]}
\expandafter\def\csname hrtwo@single_siglip2_base_fundus\endcsname{0.79}
\expandafter\def\csname hrnum@single_siglip2_base_mammography\endcsname{0.650}
\expandafter\def\csname hrci@single_siglip2_base_mammography\endcsname{[0.610, 0.690]}
\expandafter\def\csname hrtwo@single_siglip2_base_mammography\endcsname{0.65}
\expandafter\def\csname hrnum@single_biomedclip\endcsname{0.826}
\expandafter\def\csname hrci@single_biomedclip\endcsname{[0.811, 0.841]}
\expandafter\def\csname hrtwo@single_biomedclip\endcsname{0.83}
\expandafter\def\csname hrnum@single_biomedclip_chest_xray\endcsname{0.923}
\expandafter\def\csname hrci@single_biomedclip_chest_xray\endcsname{[0.903, 0.942]}
\expandafter\def\csname hrtwo@single_biomedclip_chest_xray\endcsname{0.92}
\expandafter\def\csname hrnum@single_biomedclip_pathology\endcsname{0.944}
\expandafter\def\csname hrci@single_biomedclip_pathology\endcsname{[0.934, 0.953]}
\expandafter\def\csname hrtwo@single_biomedclip_pathology\endcsname{0.94}
\expandafter\def\csname hrnum@single_biomedclip_fundus\endcsname{0.781}
\expandafter\def\csname hrci@single_biomedclip_fundus\endcsname{[0.750, 0.811]}
\expandafter\def\csname hrtwo@single_biomedclip_fundus\endcsname{0.78}
\expandafter\def\csname hrnum@single_biomedclip_mammography\endcsname{0.657}
\expandafter\def\csname hrci@single_biomedclip_mammography\endcsname{[0.616, 0.698]}
\expandafter\def\csname hrtwo@single_biomedclip_mammography\endcsname{0.66}
\expandafter\def\csname hrnum@single_rad_dino\endcsname{0.798}
\expandafter\def\csname hrci@single_rad_dino\endcsname{[0.783, 0.812]}
\expandafter\def\csname hrtwo@single_rad_dino\endcsname{0.80}
\expandafter\def\csname hrnum@single_rad_dino_chest_xray\endcsname{0.964}
\expandafter\def\csname hrci@single_rad_dino_chest_xray\endcsname{[0.952, 0.975]}
\expandafter\def\csname hrtwo@single_rad_dino_chest_xray\endcsname{0.96}
\expandafter\def\csname hrnum@single_rad_dino_pathology\endcsname{0.910}
\expandafter\def\csname hrci@single_rad_dino_pathology\endcsname{[0.897, 0.921]}
\expandafter\def\csname hrtwo@single_rad_dino_pathology\endcsname{0.91}
\expandafter\def\csname hrnum@single_rad_dino_fundus\endcsname{0.725}
\expandafter\def\csname hrci@single_rad_dino_fundus\endcsname{[0.682, 0.762]}
\expandafter\def\csname hrtwo@single_rad_dino_fundus\endcsname{0.72}
\expandafter\def\csname hrnum@single_rad_dino_mammography\endcsname{0.594}
\expandafter\def\csname hrci@single_rad_dino_mammography\endcsname{[0.554, 0.635]}
\expandafter\def\csname hrtwo@single_rad_dino_mammography\endcsname{0.59}
\expandafter\def\csname hrnum@single_phikon\endcsname{0.838}
\expandafter\def\csname hrci@single_phikon\endcsname{[0.824, 0.852]}
\expandafter\def\csname hrtwo@single_phikon\endcsname{0.84}
\expandafter\def\csname hrnum@single_phikon_chest_xray\endcsname{0.920}
\expandafter\def\csname hrci@single_phikon_chest_xray\endcsname{[0.899, 0.939]}
\expandafter\def\csname hrtwo@single_phikon_chest_xray\endcsname{0.92}
\expandafter\def\csname hrnum@single_phikon_pathology\endcsname{0.986}
\expandafter\def\csname hrci@single_phikon_pathology\endcsname{[0.982, 0.990]}
\expandafter\def\csname hrtwo@single_phikon_pathology\endcsname{0.99}
\expandafter\def\csname hrnum@single_phikon_fundus\endcsname{0.777}
\expandafter\def\csname hrci@single_phikon_fundus\endcsname{[0.737, 0.812]}
\expandafter\def\csname hrtwo@single_phikon_fundus\endcsname{0.78}
\expandafter\def\csname hrnum@single_phikon_mammography\endcsname{0.668}
\expandafter\def\csname hrci@single_phikon_mammography\endcsname{[0.629, 0.705]}
\expandafter\def\csname hrtwo@single_phikon_mammography\endcsname{0.67}
\expandafter\def\csname hrnum@single_phikon_v2\endcsname{0.835}
\expandafter\def\csname hrci@single_phikon_v2\endcsname{[0.821, 0.850]}
\expandafter\def\csname hrtwo@single_phikon_v2\endcsname{0.84}
\expandafter\def\csname hrnum@single_phikon_v2_chest_xray\endcsname{0.921}
\expandafter\def\csname hrci@single_phikon_v2_chest_xray\endcsname{[0.900, 0.941]}
\expandafter\def\csname hrtwo@single_phikon_v2_chest_xray\endcsname{0.92}
\expandafter\def\csname hrnum@single_phikon_v2_pathology\endcsname{0.988}
\expandafter\def\csname hrci@single_phikon_v2_pathology\endcsname{[0.984, 0.992]}
\expandafter\def\csname hrtwo@single_phikon_v2_pathology\endcsname{0.99}
\expandafter\def\csname hrnum@single_phikon_v2_fundus\endcsname{0.771}
\expandafter\def\csname hrci@single_phikon_v2_fundus\endcsname{[0.734, 0.805]}
\expandafter\def\csname hrtwo@single_phikon_v2_fundus\endcsname{0.77}
\expandafter\def\csname hrnum@single_phikon_v2_mammography\endcsname{0.661}
\expandafter\def\csname hrci@single_phikon_v2_mammography\endcsname{[0.621, 0.703]}
\expandafter\def\csname hrtwo@single_phikon_v2_mammography\endcsname{0.66}
\expandafter\def\csname hrnum@single_retfound\endcsname{0.831}
\expandafter\def\csname hrci@single_retfound\endcsname{[0.817, 0.844]}
\expandafter\def\csname hrtwo@single_retfound\endcsname{0.83}
\expandafter\def\csname hrnum@single_retfound_chest_xray\endcsname{0.922}
\expandafter\def\csname hrci@single_retfound_chest_xray\endcsname{[0.901, 0.941]}
\expandafter\def\csname hrtwo@single_retfound_chest_xray\endcsname{0.92}
\expandafter\def\csname hrnum@single_retfound_pathology\endcsname{0.934}
\expandafter\def\csname hrci@single_retfound_pathology\endcsname{[0.924, 0.944]}
\expandafter\def\csname hrtwo@single_retfound_pathology\endcsname{0.93}
\expandafter\def\csname hrnum@single_retfound_fundus\endcsname{0.841}
\expandafter\def\csname hrci@single_retfound_fundus\endcsname{[0.814, 0.867]}
\expandafter\def\csname hrtwo@single_retfound_fundus\endcsname{0.84}
\expandafter\def\csname hrnum@single_retfound_mammography\endcsname{0.626}
\expandafter\def\csname hrci@single_retfound_mammography\endcsname{[0.586, 0.666]}
\expandafter\def\csname hrtwo@single_retfound_mammography\endcsname{0.63}
\expandafter\def\csname hrnum@single_mammo_clip\endcsname{0.606}
\expandafter\def\csname hrci@single_mammo_clip\endcsname{[0.594, 0.618]}
\expandafter\def\csname hrtwo@single_mammo_clip\endcsname{0.61}
\expandafter\def\csname hrnum@single_mammo_clip_chest_xray\endcsname{0.909}
\expandafter\def\csname hrci@single_mammo_clip_chest_xray\endcsname{[0.886, 0.931]}
\expandafter\def\csname hrtwo@single_mammo_clip_chest_xray\endcsname{0.91}
\expandafter\def\csname hrnum@single_mammo_clip_pathology\endcsname{0.840}
\expandafter\def\csname hrci@single_mammo_clip_pathology\endcsname{[0.824, 0.856]}
\expandafter\def\csname hrtwo@single_mammo_clip_pathology\endcsname{0.84}
\expandafter\def\csname hrnum@single_mammo_clip_fundus\endcsname{\ensuremath{-}0.001}
\expandafter\def\csname hrci@single_mammo_clip_fundus\endcsname{[\ensuremath{-}0.004, 0.000]}
\expandafter\def\csname hrtwo@single_mammo_clip_fundus\endcsname{0.00}
\expandafter\def\csname hrnum@single_mammo_clip_mammography\endcsname{0.676}
\expandafter\def\csname hrci@single_mammo_clip_mammography\endcsname{[0.636, 0.714]}
\expandafter\def\csname hrtwo@single_mammo_clip_mammography\endcsname{0.68}
\expandafter\def\csname hrnum@n_distinct_best\endcsname{four}
\expandafter\def\csname hrnum@other_better_chest_xray\endcsname{65\%}
\expandafter\def\csname hrnum@other_better_pathology\endcsname{62\%}
\expandafter\def\csname hrnum@other_better_fundus\endcsname{87\%}
\expandafter\def\csname hrnum@other_better_mammography\endcsname{90\%}
\expandafter\def\csname hrnum@other_better_all\endcsname{71\%}
\expandafter\def\csname hrnum@lf_mis_six\endcsname{313}
\expandafter\def\csname hrnum@lf_eval_six\endcsname{24{,}564}
\expandafter\def\csname hrnum@lf_mis_in\endcsname{2}
\expandafter\def\csname hrnum@lf_eval_in\endcsname{11{,}514}
\expandafter\def\csname hrnum@lf_acc_in_distribution\endcsname{100.0\%}
\expandafter\def\csname hrnum@lf_acc_in_distribution_chest_xray\endcsname{100.0\%}
\expandafter\def\csname hrnum@lf_acc_in_distribution_pathology\endcsname{100.0\%}
\expandafter\def\csname hrnum@lf_acc_in_distribution_fundus\endcsname{100.0\%}
\expandafter\def\csname hrnum@lf_acc_in_distribution_mammography\endcsname{100.0\%}
\expandafter\def\csname hrnum@lf_acc_in_distribution_all\endcsname{100.0\%}
\expandafter\def\csname hrnum@lf_d_in_distribution_healthrouter_labelfree\endcsname{0.000}
\expandafter\def\csname hrci@lf_d_in_distribution_healthrouter_labelfree\endcsname{[0.000, 0.000]}
\expandafter\def\csname hrtwo@lf_d_in_distribution_healthrouter_labelfree\endcsname{0.00}
\expandafter\def\csname hrnum@lf_d_in_distribution_harness_labelfree\endcsname{0.003}
\expandafter\def\csname hrci@lf_d_in_distribution_harness_labelfree\endcsname{[\ensuremath{-}0.002, 0.007]}
\expandafter\def\csname hrtwo@lf_d_in_distribution_harness_labelfree\endcsname{0.00}
\expandafter\def\csname hrnum@lf_acc_six_task\endcsname{98.7\%}
\expandafter\def\csname hrnum@lf_acc_six_task_chest_xray\endcsname{100.0\%}
\expandafter\def\csname hrnum@lf_acc_six_task_pathology\endcsname{99.4\%}
\expandafter\def\csname hrnum@lf_acc_six_task_fundus\endcsname{100.0\%}
\expandafter\def\csname hrnum@lf_acc_six_task_mammography\endcsname{100.0\%}
\expandafter\def\csname hrnum@lf_acc_six_task_eurosat\endcsname{99.7\%}
\expandafter\def\csname hrnum@lf_acc_six_task_dtd\endcsname{96.4\%}
\expandafter\def\csname hrnum@lf_acc_six_task_all\endcsname{98.7\%}
\expandafter\def\csname hrnum@lf_d_six_task_healthrouter_labelfree\endcsname{0.005}
\expandafter\def\csname hrci@lf_d_six_task_healthrouter_labelfree\endcsname{[0.004, 0.006]}
\expandafter\def\csname hrtwo@lf_d_six_task_healthrouter_labelfree\endcsname{0.01}
\expandafter\def\csname hrnum@lf_d_six_task_harness_labelfree\endcsname{0.009}
\expandafter\def\csname hrci@lf_d_six_task_harness_labelfree\endcsname{[0.005, 0.012]}
\expandafter\def\csname hrtwo@lf_d_six_task_harness_labelfree\endcsname{0.01}
\expandafter\def\csname hrnum@lf_acc_ext_standard\endcsname{99.9\%}
\expandafter\def\csname hrnum@lf_acc_ext_standard_chest\endcsname{98\%}
\expandafter\def\csname hrnum@lf_ext_standard\endcsname{0.768}
\expandafter\def\csname hrci@lf_ext_standard\endcsname{[0.746, 0.789]}
\expandafter\def\csname hrtwo@lf_ext_standard\endcsname{0.77}
\expandafter\def\csname hrnum@lf_acc_ext_grayscale\endcsname{99.6\%}
\expandafter\def\csname hrnum@lf_acc_ext_grayscale_chest\endcsname{98\%}
\expandafter\def\csname hrnum@lf_ext_grayscale\endcsname{0.722}
\expandafter\def\csname hrci@lf_ext_grayscale\endcsname{[0.700, 0.745]}
\expandafter\def\csname hrtwo@lf_ext_grayscale\endcsname{0.72}
\expandafter\def\csname hrnum@lf_acc_ext_blur\endcsname{99.1\%}
\expandafter\def\csname hrnum@lf_acc_ext_blur_chest\endcsname{87\%}
\expandafter\def\csname hrnum@lf_ext_blur\endcsname{0.689}
\expandafter\def\csname hrci@lf_ext_blur\endcsname{[0.661, 0.719]}
\expandafter\def\csname hrtwo@lf_ext_blur\endcsname{0.69}
\expandafter\def\csname hrnum@lf_acc_ext_low_resolution\endcsname{98.8\%}
\expandafter\def\csname hrnum@lf_acc_ext_low_resolution_chest\endcsname{83\%}
\expandafter\def\csname hrnum@lf_ext_low_resolution\endcsname{0.659}
\expandafter\def\csname hrci@lf_ext_low_resolution\endcsname{[0.629, 0.688]}
\expandafter\def\csname hrtwo@lf_ext_low_resolution\endcsname{0.66}
\expandafter\def\csname hrnum@lf_acc_ext_jpeg\endcsname{97.2\%}
\expandafter\def\csname hrnum@lf_acc_ext_jpeg_chest\endcsname{60\%}
\expandafter\def\csname hrnum@lf_ext_jpeg\endcsname{0.582}
\expandafter\def\csname hrci@lf_ext_jpeg\endcsname{[0.549, 0.615]}
\expandafter\def\csname hrtwo@lf_ext_jpeg\endcsname{0.58}
\expandafter\def\csname hrnum@lf_ext_maxdiff\endcsname{0.003}
\expandafter\def\csname hrtwo@lf_ext_maxdiff\endcsname{0.00}
\expandafter\def\csname hrnum@lf_acc_ext_min\endcsname{97.2\%}
\expandafter\def\csname hrnum@rho_chest_xray\endcsname{0.035}
\expandafter\def\csname hrci@rho_chest_xray\endcsname{[$-$0.019, 0.087]}
\expandafter\def\csname hrtwo@rho_chest_xray\endcsname{0.03}
\expandafter\def\csname hrnum@gain_chest_xray\endcsname{0.022}
\expandafter\def\csname hrci@gain_chest_xray\endcsname{[0.010, 0.035]}
\expandafter\def\csname hrtwo@gain_chest_xray\endcsname{0.02}
\expandafter\def\csname hrnum@rho_pathology\endcsname{$-$0.062}
\expandafter\def\csname hrci@rho_pathology\endcsname{[$-$0.091, $-$0.033]}
\expandafter\def\csname hrtwo@rho_pathology\endcsname{\ensuremath{-}0.06}
\expandafter\def\csname hrnum@gain_pathology\endcsname{0.006}
\expandafter\def\csname hrci@gain_pathology\endcsname{[0.000, 0.012]}
\expandafter\def\csname hrtwo@gain_pathology\endcsname{0.01}
\expandafter\def\csname hrnum@rho_fundus\endcsname{$-$0.009}
\expandafter\def\csname hrci@rho_fundus\endcsname{[$-$0.056, 0.040]}
\expandafter\def\csname hrtwo@rho_fundus\endcsname{\ensuremath{-}0.01}
\expandafter\def\csname hrnum@gain_fundus\endcsname{0.049}
\expandafter\def\csname hrci@gain_fundus\endcsname{[0.028, 0.071]}
\expandafter\def\csname hrtwo@gain_fundus\endcsname{0.05}
\expandafter\def\csname hrnum@rho_mammography\endcsname{0.053}
\expandafter\def\csname hrci@rho_mammography\endcsname{[$-$0.002, 0.098]}
\expandafter\def\csname hrtwo@rho_mammography\endcsname{0.05}
\expandafter\def\csname hrnum@gain_mammography\endcsname{0.019}
\expandafter\def\csname hrci@gain_mammography\endcsname{[0.008, 0.030]}
\expandafter\def\csname hrtwo@gain_mammography\endcsname{0.02}
\expandafter\def\csname hrnum@rho_pooled\endcsname{0.018}
\expandafter\def\csname hrci@rho_pooled\endcsname{[$-$0.003, 0.040]}
\expandafter\def\csname hrtwo@rho_pooled\endcsname{0.02}
\expandafter\def\csname hrnum@error_one_call_chest_xray\endcsname{6.1\%}
\expandafter\def\csname hrnum@error_multi_call_chest_xray\endcsname{19.9\%}
\expandafter\def\csname hrnum@rho_calls_chest_xray\endcsname{0.47}
\expandafter\def\csname hrci@rho_calls_chest_xray\endcsname{[0.431, 0.506]}
\expandafter\def\csname hrnum@error_one_call_pathology\endcsname{2.5\%}
\expandafter\def\csname hrnum@error_multi_call_pathology\endcsname{18.0\%}
\expandafter\def\csname hrnum@rho_calls_pathology\endcsname{0.36}
\expandafter\def\csname hrci@rho_calls_pathology\endcsname{[0.341, 0.389]}
\expandafter\def\csname hrnum@error_one_call_fundus\endcsname{7.4\%}
\expandafter\def\csname hrnum@error_multi_call_fundus\endcsname{38.6\%}
\expandafter\def\csname hrnum@rho_calls_fundus\endcsname{0.59}
\expandafter\def\csname hrci@rho_calls_fundus\endcsname{[0.554, 0.634]}
\expandafter\def\csname hrnum@error_one_call_mammography\endcsname{24.8\%}
\expandafter\def\csname hrnum@error_multi_call_mammography\endcsname{39.0\%}
\expandafter\def\csname hrnum@rho_calls_mammography\endcsname{0.14}
\expandafter\def\csname hrci@rho_calls_mammography\endcsname{[0.088, 0.186]}

%% file: sections/abstract.tex
\begin{abstract}
Medical imaging now offers dozens of generic, biomedical and specialist foundation models, and no single one is best on every modality, task or image. Existing routers pick one model per domain, or mix every expert through one fixed gate. We introduce HealthRouter, a router that decides for each image which collection of models to run and how to weight them, with no task or modality label at test time. HealthRouter scores candidate collections by their estimated likelihood on similar training images. A confidence-gated harness then calls models in score order and stops once the prediction is confident, so easy images use one model and hard images use several. We contribute (i) per-sample routing over model collections rather than single models or domains, (ii) the harness, which turns accuracy against compute into one dial, and (iii) a routing benchmark on one frozen pool of ten generic, biomedical and in-domain encoders. The benchmark compares HealthRouter with soft and sparse mixture-of-experts gates, dynamic ensemble selection (KNORA, META-DES), learned utility and matrix-factorisation routers, modality routers, stacking and ensembles. It spans chest radiography, histopathology, retinal grading and mammography, binary and ordinal tasks, and four external cohorts under four acquisition shifts. In distribution, HealthRouter achieves the highest or tied-highest average score of 20 routers and ensembles and significantly outperforms every mixture-of-experts gate, dynamic ensemble selector, learned utility router and modality router, beating soft mixture-of-experts by \score{d_soft_moe} and the best dynamic ensemble selector by \score{d_knora_u}. No method is significantly better on any task, and its harness beats the full ten-model ensemble while calling \pct{harness_fewer_calls} fewer models per image. On four external cohorts, HealthRouter's point estimate stays at or above both mixture-of-experts gates under every acquisition shift. We release the code and benchmark.\footnote{Code, results and data release: \url{https://github.com/Zangir/healthrouter}}
\end{abstract}

%% file: sections/introduction.tex
\section{Introduction}
\label{sec:intro}

\begin{figure}[t]
  \centering
  \includegraphics[width=\columnwidth]{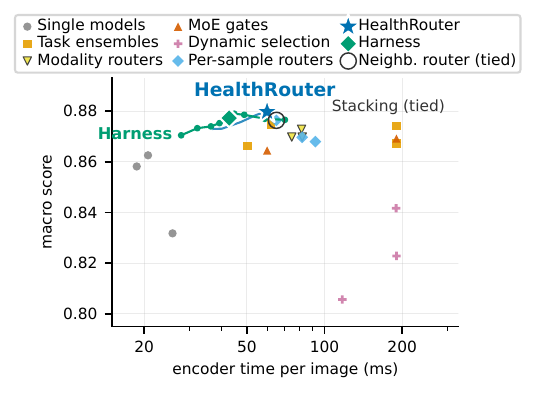}
  \caption{\textbf{Macro score against encoder time on the four pooled medical tasks} (in distribution). Small markers: the 18 baselines, one colour per family. Blue star and line: HealthRouter and its cost dial $\lambda$; green: the harness threshold sweep, diamond at the validation-chosen $\theta$. HealthRouter has the highest macro score (tied with stacking and the neighbourhood router, which run more models or are less accurate per call). Time includes the router encoder.}
  \label{fig:teaser}
\end{figure}

\begin{figure*}[t]
  \centering
  \includegraphics[width=\textwidth]{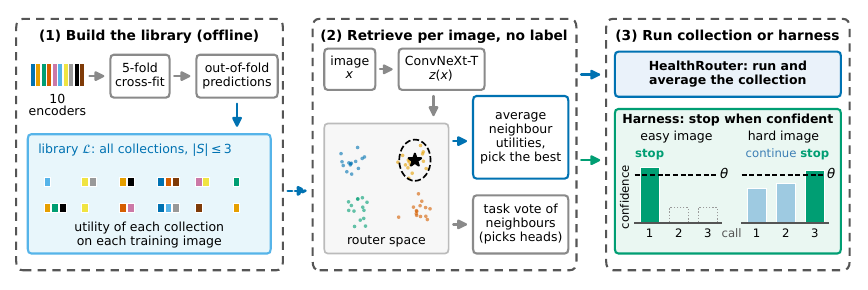}
  \caption{\textbf{HealthRouter in three stages.} (1)~\cref{sec:utility}: every candidate is cross-fitted, and the utility of every collection of up to three candidates is stored for every training image. (2)~\cref{sec:estimator}: a cheap encoder embeds the test image, and the utilities of its $K$ nearest training images are averaged to choose $S^\star(x)$. The same neighbours vote on the task, which selects the output heads. (3)~\cref{sec:harness}: HealthRouter averages the members of $S^\star(x)$, or the harness calls candidates in score order until the fused prediction is confident. In (3) the bars give the fused confidence after each call against the threshold $\theta$ (dashed): the easy image stops after one call, the hard image after three. The scatter in (2) and the bar heights in (3) are schematic.}
  \label{fig:method}
\end{figure*}

Clinical imaging groups can now pick from dozens of frozen foundation models: generic encoders such as DINOv2 and SigLIP~2 \citep{oquab2023dinov,tschannen2025siglip}, biomedical ones such as BiomedCLIP \citep{zhang2023biomedclip}, and in-domain ones such as RAD-DINO, Phikon, RETFound and Mammo-CLIP \citep{perezgarcia2024exploring,filiot2024phikon,zhou2023foundation,ghosh2024mammo}, with many more for pathology and radiology \citep{rj2024towards,vorontsov2023virchow,vorontsov2024foundation,zimmermann2024virchow,xu2024whole,d2025fully,wu2025towards,chen2024vision}. Benchmarks agree that none is best everywhere \citep{d2025understanding,campanella2025clinical,neidlinger2025benchmarking}, and so does our pool of ten: \score{n_distinct_best} different encoders are best on our four medical tasks (\supptext{tab:pool}{Tab.~S6}), and on \pct{other_better_all} of test images some other encoder puts more probability on the true label than the task's best encoder does. The best single model chosen per task still trails HealthRouter by \score{bs_task_gap} in macro score (\cref{tab:main}). We therefore ask: \emph{given a pool of frozen models, can a router choose for each image which collection of models to run, without being told the image's task or modality, and match or beat both fixed ensembles and learned gates?}

Current tools cover only part of this question. A modality router sends every image of a domain to one model and needs a domain label \citep{chiang2021automatic}. LLM routers choose one model per \emph{query} \citep{ong2024routellm,hu2024routerbench} and never combine models. A mixture-of-experts gate weights all experts through one gate learned from the fused likelihood \citep{jacobs1991adaptive,shazeer2017outrageously}. Dynamic ensemble selection keeps a subset per query but scores each classifier alone by 0/1 correctness \citep{ko2008dynamic,cruz2015meta}. Medical pools are harder still: mixed binary and ordinal tasks, a few hundred to two thousand labels per task, and acquisition differences between sites.

We introduce \textbf{HealthRouter}, which routes each image by the out-of-fold likelihood of the candidates on similar training images. Its general formulation is a \emph{library} of model collections, small sets of models whose predictions are averaged (\cref{fig:method}). Offline, cross-fitting gives every training image an out-of-fold prediction from every model, from which we score each of the \score{n_collections} collections of up to three models on each training image. The training images thus index the library. At test time a cheap encoder (\score{router_ms}\,ms per image) retrieves the nearest training images, and HealthRouter runs the collection with the best average utility among them.

One model is often not enough and several are wasteful on easy images, so the collection size is chosen per image. A confidence-gated harness calls the chosen models one at a time and stops once the fused prediction is confident: after one model on \pct{harness_one_pathology} of pathology patches but only \pct{harness_one_mammography} of mammograms, and on images that are measurably easier (\cref{sec:selection}). No step uses a task or modality label: the same neighbours vote on the task to select each candidate's output head, wrongly on \score{lf_mis_in} of \score{lf_eval_in} in-distribution image evaluations.

Our routing benchmark pairs one frozen pool of ten encoders (four generic, one biomedical, five in-domain) with 18 baselines from six families, four pooled medical tasks (\score{n_insource} images), four external cohorts (\score{n_external} images) under four synthetic shifts and two non-medical tasks, all under one frozen plan with three split seeds and paired bootstrap intervals. Of the nine benchmarks we compare (\cref{tab:bench}), ours is the only one that pairs per-image routing targets over model collections with medical images, measured encoder time and external cohorts.

Our experiments lead to three findings. \emph{First}, in distribution out-of-fold likelihood routing is significantly above every mixture-of-experts gate, the dynamic selectors with tuned neighbourhoods (by \score{d_knora_u} or more) and the learned utility routers. It is tied for the highest average score of the 20 routers and ensembles in \cref{tab:main} (\score{hr_macro}, highest at three decimals: \supptext{tab:supp_main3}{Tab.~S1}), statistically tied with the neighbourhood (kNN) router and, under the plan's non-inferiority rule (margin 0.01 macro, fixed before any test scoring), non-inferior to stacking while running \score{hr_calls} instead of 10 models per image (60 vs 190\,ms). No method is significantly better on any task. \emph{Second}, in distribution the harness reaches ensemble-level accuracy at \score{harness_calls} calls per image: it significantly beats the uniform ten-model ensemble, by \score{h_uniform}, while calling \pct{harness_fewer_calls} fewer models. \emph{Third}, externally its point estimate stays at or above both mixture-of-experts gates under every condition, but it ranks only \score{ext_rank_hr_standard} to \score{ext_rank_hr_jpeg} of 20.

Our contributions are:
\begin{itemize}[leftmargin=1.1em,topsep=2pt,itemsep=1pt]
  \item \textbf{Out-of-fold likelihood routing} (\cref{sec:method}): each image is routed by the cross-fitted likelihood of the candidates on its retrieved neighbours, without a domain label. It beats every gate and the tuned dynamic selectors. Its general formulation covers collections of models and a cost term.
  \item \textbf{A confidence-gated harness} (\cref{sec:harness}) with ensemble-level accuracy at about \score{harness_calls} calls per image, and one threshold that trades accuracy against compute.
  \item \textbf{A routing benchmark} (\cref{sec:benchmark}) under one frozen plan, with external cohorts under shift. We release the code, the plan and every result file.
\end{itemize}

%% file: sections/related_work.tex
\section{Related Work}
\label{sec:related}

\paragraph{Mixtures of experts.}
A mixture of experts learns a gate that weights expert outputs per input \citep{jacobs1991adaptive}. Sparse gates keep the top-$k$ experts so that compute grows slower than capacity \citep{shazeer2017outrageously,fedus2021switch}, and vision MoEs route tokens inside one network \citep{riquelme2021scaling,puigcerver2023sparse}. Medical variants mix domain experts inside one model \citep{jiang2024med,jiang2024m,zhu2024uni,doerrich2026mopet,manzari2026sparse} or combine generalist and specialist models \citep{he2024gsco,zhu2025med}, and agglomerative or multi-task models distil many encoders or tasks into one network \citep{ranzinger2024am,schafer2024overcoming}. These gates are trained with their experts; our candidates are independent, already-trained models.

\paragraph{Stacking and dynamic ensemble selection.}
Stacking fits one combiner for all inputs \citep{wolpert1992stacked}, and ensemble selection greedily builds a weighted subset \citep{caruana2004ensemble}. Dynamic ensemble selection chooses classifiers per query from their competence on its neighbours: KNORA keeps those that are correct on the neighbourhood \citep{ko2008dynamic}, and META-DES learns a meta-classifier of competence \citep{cruz2015meta,cruz2018dynamic}. Both judge each classifier separately by 0/1 correctness. HealthRouter instead scores whole collections by out-of-fold likelihood, so it can prefer two complementary models to either alone.

\paragraph{Routing among large models.}
LLM routers send each query to the model that best trades quality for cost. They predict per-model quality with a classifier or regressor \citep{ding2024hybrid,hu2024routerbench}, learn from preference data by matrix factorisation \citep{ong2024routellm}, call models in a cascade \citep{chen2023frugalgpt}, embed queries and models jointly \citep{chen2024routerdc,feng2024graphrouter,zhuang2024embedllm}, or allocate queries when value estimates are costly \citep{fisch2026pandora}. They work per query, not per domain, but most return a single model. We adapt the predictive and matrix-factorisation routers as baselines. The harness is a FrugalGPT-style cascade that calls models in the order of HealthRouter's per-image single-model estimates.

\paragraph{Routing benchmarks.}
RouterBench gave LLM routing a common log format, an Oracle bound and a cost--quality evaluation \citep{hu2024routerbench}. VL-RouterBench extended it to vision--language models, logging the correctness and price of every model on every sample and plotting accuracy--cost frontiers \citep{huang2026vl}. Both route each sample to one generative model (\cref{tab:bench}).

\paragraph{Model selection, expert retrieval and medical encoders.}
Transferability estimators such as LogME and Model Spider rank pretrained models for a whole task \citep{you2021logme,zhang2023model}, not per image, and better ImageNet models need not transfer better, least of all to medical images \citep{kornblith2018better,raghu2019transfusion}. SemLA retrieves and fuses LoRA adapters per input by the proximity of the image's CLIP embedding to each adapter's domain centroid \citep{qorbani2025semantic}. HealthRouter retrieves training images, not domain centroids, and averages their measured collection utilities. Generalist medical models are an alternative to routing among specialists \citep{moor2023foundation,tu2023towards,han2023multimodal,yang2024advancing,nath2024vila,bian2025artificial,l2026foundation}. HealthRouter thus sits between dynamic selection (per query, single classifiers) and mixtures of experts (one gate over all experts): it works per image and scores whole collections.

%% file: sections/method.tex
\section{Problem Formulation and HealthRouter}
\label{sec:method}

HealthRouter works in two stages: it builds a library of collection utilities offline (\cref{sec:utility}) and retrieves from it for each test image (\cref{sec:estimator}). A harness then runs the chosen models one at a time (\cref{sec:harness}).

\begin{table*}[t]
  \centering
  \caption{\textbf{Main results on the four pooled medical tasks.} Mean test score (AUROC, or QWK for fundus) over three split seeds. Calls: mean candidates run per image. ms: measured encoder time per image on a single GPU with 16 GB of memory, router encoder included. vs.\ HR: $\blacktriangledown$ the macro score is significantly below HealthRouter, $\approx$ statistically tied. Scores rounded to two decimals; bold: highest value in the column at this precision (ties all bold). Three-decimal scores and paired 95\% intervals: \supptext{tab:supp_main3}{Tab.~S1}. Shaded: ours. Per-task columns are the primary results; the macro score is a summary across different metrics (AUROC, QWK). No baseline is significantly above HealthRouter on any task, and it ranks in the top four of 20 on every task. The $\Delta$ row gives HealthRouter minus the uniform ensemble (green: HealthRouter higher). HealthRouter settings chosen on validation per fold. Every method uses the true task heads; HealthRouter with the voted task scores the same to three decimals (\supptext{tab:ablation,tab:supp_labelfree}{Tabs.~S3 and S9}). Differences are computed before rounding. The label-aware Oracle is in \supptext{tab:supp_candidates}{Tab.~S7}.}
  \label{tab:main}
  \footnotesize
  \setlength{\tabcolsep}{2.1pt}
  \begin{tabular}{@{}l|*{5}{c}rrc@{}}
    \toprule
    Method & Chest X-ray $\uparrow$ & Pathology $\uparrow$ & Fundus (QWK) $\uparrow$ & Mammography $\uparrow$ & \textbf{Macro} $\uparrow$ & Calls $\downarrow$ & ms $\downarrow$ & vs.\ HR\\
    \midrule
    \input{tables/router_main_body.tex} 
  \end{tabular}
\end{table*}

\subsection{Problem formulation}
\label{sec:formulation}
Let $\mathcal{D}=\{(x_i,y_i,t_i)\}_{i=1}^{N}$ be pooled images, where the task $t_i$ fixes the label space of $y_i$ and the metric, and is never shown to the router. The pool $\mathcal{M}=\{m_c\}_{c=1}^{C}$ holds $C{=}10$ candidates. A candidate is a frozen encoder with one linear head per task, so $p_c(y\mid x)$ needs a task to select the head. A \emph{collection} $S\subseteq\mathcal{M}$ predicts with the average of its members,
\begin{equation}
p_S(y\mid x)=\frac{1}{|S|}\sum_{c\in S}p_c(y\mid x),
\label{eq:collection}
\end{equation}
and costs $\kappa(S)=\sum_{c\in S}\kappa_c$. A per-sample collection router maps each image to a collection, $x\mapsto S(x)$, using only features $z(x)$ from one cheap encoder that every image passes through. In its label-free mode, HealthRouter selects the head by the task that it infers from the same features (\cref{sec:estimator}), so inference uses no task or modality label. Main-table numbers use the true task heads for every method. With the voted task, HealthRouter and its harness score the same to three decimals (\supptext{tab:ablation,tab:supp_labelfree}{Tabs.~S3 and S9}). The router seeks
\begin{equation}
\max_{S(\cdot)}\ \underbrace{\mathrm{Metric}\big(p_{S(x)}\big)}_{\text{task metric}}\;-\;\lambda\,\underbrace{\mathbb{E}\big[\bar\kappa(S(x))\big]}_{\text{expected cost}},
\label{eq:objective}
\end{equation}
where $\bar\kappa$ is the cost divided by the largest candidate cost and $\lambda\ge0$ sets the trade-off ($\lambda{=}0$ in the main results). AUROC and quadratic-weighted kappa are not per-image quantities, so the router optimises a per-image surrogate, the log-likelihood.

\paragraph{Metrics.}
We report (1)~the \textbf{macro score}, the mean of the four task metrics; (2)~\textbf{Calls}, the mean number of candidates run per image, $\frac{1}{N}\sum_x|S(x)|$; and (3)~\textbf{ms}, the mean measured encoder time per image, $\frac{1}{N}\sum_x\big(\kappa_{\mathrm{r}}+\kappa(S(x))\big)$, which includes the router encoder ($\kappa_{\mathrm r}{=}\score{router_ms}$\,ms) for every per-sample router. A method is better than another only when the 95\% paired bootstrap interval of their difference excludes zero, and statistically tied with it otherwise. The text reports point estimates. A signed difference is HealthRouter minus the named method, and the paired intervals of every in-distribution difference are in \supptext{tab:supp_diff}{Tab.~S2}.

\subsection{Building the collection library}
\label{sec:utility}
We score collection $S$ on a labelled training image $(x_i,y_i)$ by its out-of-fold log-likelihood,
\begin{equation}
u_S(x_i)=\log\frac{1}{|S|}\sum_{c\in S}p_c^{(-i)}(y_i\mid x_i),
\label{eq:utility}
\end{equation}
where $p_c^{(-i)}$ is candidate $c$ refit without the fold that holds $x_i$ (five-fold cross-fitting). Out-of-fold scoring matters because a head scored on its own training images is overconfident. The log-likelihood is defined for every task type and rewards calibrated agreement with the label. \Cref{eq:utility} also rewards \emph{complementarity}: two candidates that err on different images score higher together than either alone.

The library $\mathcal{L}$ holds every collection of at most $s$ candidates,
\begin{equation}
\mathcal{L}=\{S\subseteq\mathcal{M}:1\le|S|\le s\},\qquad |\mathcal{L}|=\textstyle\sum_{k\le s}\binom{C}{k},
\label{eq:library}
\end{equation}
which gives $\score{n_collections}$ collections for $C{=}10$ and $s{=}3$. The utility matrix $U\in\mathbb{R}^{N_{\mathrm{tr}}\times|\mathcal{L}|}$ is computed once. Adding a candidate (untested) means fitting its heads and scoring the new collections, \score{n_collections_eleven} in total for $C{=}11$.

\subsection{Per-image retrieval and selection}
\label{sec:estimator}
A test image $x$ is embedded by the router encoder, and its $K$ nearest training images $\mathcal{N}_K(x)$ are found by cosine similarity of the standardised features. Each collection's utility is estimated by its neighbourhood mean,
\begin{align}
\hat u_S(x)&=\frac{1}{K}\sum_{i\in\mathcal{N}_K(x)}u_S(x_i),\nonumber\\
S^\star(x)&=\arg\max_{S\in\mathcal{L}}\ \hat u_S(x)-\lambda\,\bar\kappa(S).
\label{eq:select}
\end{align}
HealthRouter either keeps the single best collection or averages the top three with weights $\mathrm{softmax}(\hat u_S/0.05)$. It then fuses the selected members by \cref{eq:collection}. The heads come from the majority task among the same $K$ neighbours, with ties broken by the nearest neighbour. The router learns neither a gate nor the domains: images of one modality are neighbours, so the neighbourhood recovers each domain's strongest collection, and the choice can still differ between images of one domain (\cref{fig:selection}a). The number of models, $|S^\star(x)|\in\{1,\dots,s\}$, varies per image. The settings $s\in\{2, 3\}$, $K\in\{25, 50, 100\}$ and the hard or soft pick are chosen on validation.

\subsection{The confidence-gated harness}
\label{sec:harness}
\Cref{eq:select} runs the whole collection at once. The harness runs models one by one. It ranks candidates by their single-model estimates $\hat u_{\{c\}}(x)$, calls the top one, and adds the next one, re-averaging, while the fused maximum probability stays below a threshold $\theta$, up to $k_{\max}$ models:
\begin{equation}
k(x)=\min\Big\{k\le k_{\max}:\ \max_y \tfrac1k\textstyle\sum_{j\le k}p_{c_{(j)}}(y\mid x)\ge\theta\Big\}.
\label{eq:harness}
\end{equation}
Like selective classification and risk control \citep{geifman2017selective,angelopoulos2021learn,angelopoulos2022conformal}, the rule thresholds a confidence and so assumes roughly calibrated candidates \citep{guo2017calibration}. The threshold has two limits. At $\theta{=}0.5$ a binary image always stops after the top-ranked model. Above $\theta{=}1$ every image runs a fixed top-$k_{\max}$ ensemble.

%% file: tables/router_main_body.tex
\multicolumn{9}{c}{\textit{Single models}}\\
Best single model (overall) & 0.92 & 0.97 & 0.80 & 0.64 & 0.83 & 1.00 & 26 & $\blacktriangledown$\\
Best single per task (val.\ ranked) & 0.96 & \textbf{0.99} & 0.84 & 0.66 & 0.86 & 1.00 & 21 & $\blacktriangledown$\\
Best single per task (OOF ranked) & 0.96 & \textbf{0.99} & 0.84 & 0.64 & 0.86 & 1.00 & 19 & $\blacktriangledown$\\
\midrule
\multicolumn{9}{c}{\textit{Task-level ensembles}}\\
Uniform ensemble (all 10) & 0.95 & 0.98 & 0.83 & \textbf{0.71} & 0.87 & 10.00 & 190 & $\blacktriangledown$\\
Stacking \citep{wolpert1992stacked} & \textbf{0.97} & \textbf{0.99} & 0.84 & 0.70 & 0.87 & 10.00 & 190 & $\approx$\\
Greedy ens.\ selection \citep{caruana2004ensemble} & \textbf{0.97} & \textbf{0.99} & 0.85 & 0.69 & 0.87 & 2.83 & 62 & $\blacktriangledown$\\
LogME top-$k$ \citep{you2021logme} & 0.96 & \textbf{0.99} & 0.85 & 0.67 & 0.87 & 2.40 & 50 & $\blacktriangledown$\\
\midrule
\multicolumn{9}{c}{\textit{Modality routers}}\\
Modality router, supervised & 0.96 & \textbf{0.99} & 0.84 & 0.68 & 0.87 & 3.13 & 75 & $\blacktriangledown$\\
Modality router, sup.\ (OOF ranked) & 0.96 & \textbf{0.99} & \textbf{0.86} & 0.68 & 0.87 & 3.60 & 82 & $\blacktriangledown$\\
Modality router, zero-shot BiomedCLIP & 0.96 & \textbf{0.99} & 0.84 & 0.68 & 0.87 & 3.13 & 82 & $\blacktriangledown$\\
\midrule
\multicolumn{9}{c}{\textit{Mixture-of-experts gates}}\\
Soft MoE gate \citep{jacobs1991adaptive} & 0.96 & \textbf{0.99} & 0.85 & 0.68 & 0.87 & 10.00 & 190 & $\blacktriangledown$\\
Sparse top-$k$ MoE \citep{shazeer2017outrageously} & 0.96 & \textbf{0.99} & 0.84 & 0.67 & 0.86 & 2.67 & 60 & $\blacktriangledown$\\
\midrule
\multicolumn{9}{c}{\textit{Dynamic ensemble selection}}\\
KNORA-U \citep{ko2008dynamic} & 0.94 & 0.98 & 0.84 & 0.61 & 0.84 & 9.96 & 190 & $\blacktriangledown$\\
KNORA-E \citep{ko2008dynamic} & 0.90 & 0.96 & 0.81 & 0.56 & 0.81 & 5.94 & 117 & $\blacktriangledown$\\
META-DES \citep{cruz2015meta} & 0.91 & 0.96 & 0.80 & 0.62 & 0.82 & 10.00 & 190 & $\blacktriangledown$\\
\midrule
\multicolumn{9}{c}{\textit{Non-parametric per-sample router}}\\
Neighbourhood router (single models) & 0.96 & \textbf{0.99} & 0.85 & 0.70 & \textbf{0.88} & 2.87 & 65 & $\approx$\\
\midrule
\multicolumn{9}{c}{\textit{Learned utility routers}}\\
Predictive router \citep{hu2024routerbench} & 0.95 & 0.98 & 0.84 & 0.70 & 0.87 & 4.47 & 92 & $\blacktriangledown$\\
Matrix-factorisation router \citep{ong2024routellm} & 0.96 & 0.98 & 0.84 & 0.70 & 0.87 & 4.07 & 82 & $\blacktriangledown$\\
\midrule
\multicolumn{9}{c}{\textit{Ours}}\\
\rowcolor{hrshade}\textbf{HealthRouter (ours)} & \textbf{0.97} & \textbf{0.99} & \textbf{0.86} & 0.70 & \textbf{0.88} & 2.55 & 60 & --\\
\rowcolor{hrshade}\quad{\footnotesize $\Delta$ vs.\ uniform ensemble} & \textcolor{dgreen}{+0.02} & \textcolor{dgreen}{+0.01} & \textcolor{dgreen}{+0.02} & \textcolor{black}{0.00} & \textcolor{dgreen}{+0.01} &&&\\
\rowcolor{hrshade}\textbf{HealthRouter harness (ours)} & 0.96 & \textbf{0.99} & 0.85 & \textbf{0.71} & \textbf{0.88} & 1.81 & 43 & $\approx$\\
\bottomrule

%% file: sections/setup.tex
\section{The HealthRouter Benchmark}
\label{sec:benchmark}
\label{sec:setup}

The benchmark is built so that routing has room to matter: tasks differ in organ, label type and size, candidates in pretraining domain and cost, and external cohorts in site.

\begin{figure*}[t]
  \centering
  \includegraphics[width=\textwidth]{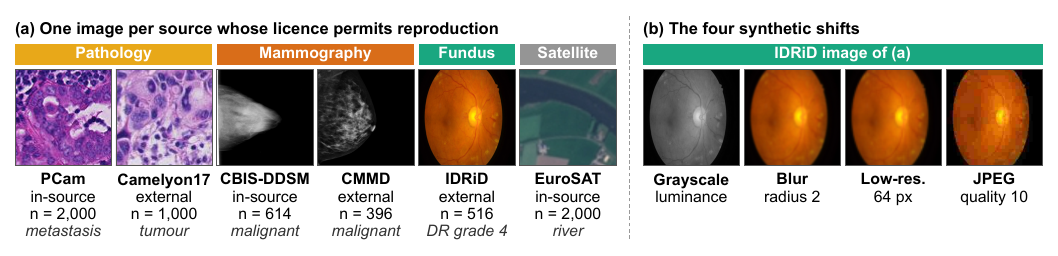}
  \caption{\textbf{Benchmark images as the encoders receive them.} (a)~One image per public source whose licence permits reproduction, with role, image count and label (PCam: PatchCamelyon). (b)~One external IDRiD image under the four shifts applied to every external cohort. Shenzhen, Montgomery, APTOS and DTD state no such licence and are not shown. Licences: PatchCamelyon (CC0 1.0) \citep{veeling2018rotation}, Camelyon17-WILDS (CC0) \citep{bandi2019detection,koh2020wilds}, CBIS-DDSM (CC BY 3.0, TCIA) \citep{lee2017curated}, CMMD (CC BY 4.0, TCIA) \citep{cai2023online}, IDRiD (CC BY 4.0) \citep{porwal2018indian}, EuroSAT (MIT) \citep{helber2019eurosat}.}
  \label{fig:samples}
\end{figure*}

\begin{table}[t]
  \centering
  \caption{\textbf{Comparison with existing benchmarks}, as stated in each paper. Sample: every candidate's outcome on every sample. Sets: routing targets are collections of models. Cost: API price or measured time. Med.: medical imaging modalities. Shift: external cohorts or acquisition shift. Out.: per-sample outputs released. \partialmark: partly (RouterArena logs its 42 LLMs per query for difficulty labels only; VL-RouterBench releases its construction toolchain; we release outputs for the \score{bench_released_sources} of \score{bench_sources_total} sources whose licence permits it).}
  \label{tab:bench}
  \scriptsize
  \setlength{\tabcolsep}{1.0pt}
  \begin{tabular}{@{}lrrcccccc@{}}
    \toprule
    Benchmark & Models & Tasks & Sample & Sets & Cost & Med. & Shift & Out.\\
    \midrule
    \input{tables/router_bench_body.tex} 
  \end{tabular}
\end{table}

\paragraph{Relation to existing benchmarks.}
Routing benchmarks log every model's outcome on every query but route to a single generative model, and medical foundation-model benchmarks score whole models per task (\cref{tab:bench}). We do not use VL-RouterBench as a testbed: it routes image--text queries among generative vision--language models and scores answer-level correctness against token price \citep{huang2026vl}, whereas we route images among frozen image encoders for medical classification and score collections by cross-fitted per-image utilities.

\paragraph{Tasks and cohorts.}
Four in-source medical tasks span four organs and two label types (\cref{fig:samples}). They are tuberculosis on Shenzhen chest radiographs (662 images, AUROC) \citep{s2014two}, metastasis on a balanced 2{,}000-patch PatchCamelyon subsample (AUROC) \citep{veeling2018rotation}, five-grade diabetic retinopathy on an APTOS holdout (562 images, quadratic-weighted kappa) and malignancy on a CBIS-DDSM test mirror (614 images, AUROC) \citep{lee2017curated}. They are pooled into one routing problem of \score{n_insource} images. The external cohorts are Montgomery (chest, 138), the out-of-distribution hospital of Camelyon17-WILDS (pathology, 1{,}000), IDRiD (fundus, 516) and CMMD (mammography, 396) \citep{bandi2019detection,koh2020wilds,porwal2018indian,cai2023online}. Each is scored on clean images and under four synthetic acquisition shifts (grayscale, Gaussian blur, $64$\,px down-and-up sampling, JPEG quality 10). EuroSAT (2{,}000 images, 10 classes) and DTD (2{,}350 images, 47 classes) \citep{helber2019eurosat,cimpoi2014describing} extend the pool to six tasks.

\paragraph{Candidate pool.}
We chose the pool to vary pretraining domain, architecture and cost (\supptext{tab:pool}{Tab.~S6}). Four encoders are generic: ImageNet ConvNeXt-T, DINOv2-B, DINOv2-L and SigLIP~2-B \citep{liu2022convnet,oquab2023dinov,tschannen2025siglip}. One is biomedical: BiomedCLIP \citep{zhang2023biomedclip}. Five are in-domain: RAD-DINO (radiographs), Phikon and Phikon-v2 (pathology), RETFound (retina) and Mammo-CLIP (mammography) \citep{perezgarcia2024exploring,filiot2023scaling,filiot2024phikon,zhou2023foundation,ghosh2024mammo}. Every encoder sees the same 224\,px input and has a standardised logistic-regression head per task. Costs are measured extraction times, from \score{costmin} to \score{costmax}\,ms. The router features are the ConvNeXt-T embedding, the cheapest candidate.

\paragraph{Routing methods.}
All 18 baselines share the candidates, router features, splits and selection rule. \textbf{Reference points}: the \emph{Oracle} runs, per image, the candidate with the highest probability on the true label, an upper bound (\supptext{tab:supp_candidates}{Tab.~S7}). \emph{Strongest} is the single candidate with the best validation score over all tasks, and \emph{Cheapest} is ConvNeXt-T alone. \textbf{Single models} also include the best candidate per task. \textbf{Task-level ensembles}: uniform, stacking \citep{wolpert1992stacked}, greedy selection \citep{caruana2004ensemble}, LogME top-$k$ \citep{you2021logme}. \textbf{Modality routers}: a supervised gate, with candidates ranked on validation or out-of-fold, and a zero-shot BiomedCLIP gate \citep{radford2021learning}, each sending the image to its predicted task's top-$k$ candidates, as in modality classifiers \citep{hassan2020developing,smidt2026automated}. \textbf{MoE gates}: soft and sparse top-$k$, trained on the fused log-likelihood \citep{jacobs1991adaptive,shazeer2017outrageously}. \textbf{Dynamic ensemble selection}: KNORA-U, KNORA-E and META-DES \citep{ko2008dynamic,cruz2015meta,cruz2018deslib}. \textbf{Per-sample routers}: a predictive utility regressor in the style of RouterBench \citep{hu2024routerbench} and a pairwise matrix-factorisation router in the style of RouteLLM \citep{ong2024routellm}, which we call the \emph{learned utility routers}, and a neighbourhood router that averages single-model log-likelihoods over neighbours. The neighbourhood router has no trained parameters, so we group it as \emph{non-parametric}. VL-RouterBench counts its kNN router as a learned feature-level router \citep{huang2026vl}, and under that grouping HealthRouter would not be above every learned router, since it ties the neighbourhood router.

\paragraph{Protocol.}
(1)~The evaluation plan was frozen before any result, and every amendment is logged with its time. (2)~Five stratified outer folds are repeated over three seeds. 20\% of each training part is held out for validation, and five-fold cross-fitting on the rest gives the out-of-fold predictions that every method trains on. (3)~Every method picks its configuration on validation (ties toward fewer models), and test folds are scored once. (4)~Amendment 3, the distance fallback, was added after the external results were seen, and amendments 4--6, the descriptive analyses, a duplicate audit, tuning of the dynamic selectors' neighbourhood size and a harness control, after all test scoring (\cref{sec:supp_router_details,sec:supp_postplan}). (5)~Intervals use 2{,}000 paired, class-stratified bootstrap replicates, averaged over seeds. (6)~Per-task scores are the primary results. The macro score averages AUROC and QWK and serves only as a summary.

%% file: tables/router_bench_body.tex
RouterBench \citep{hu2024routerbench} & 11 & 8 & \yes & \no & price & \no & \no & \yes\\
RouterEval \citep{huang2025routereval} & 8{,}576 & 12 & \yes & \no & \no & \no & \no & \yes\\
RouterArena \citep{lu2025routerarena} & 42 & 23 & \partialmark & \no & price & \no & \no & \no\\
VL-RouterBench \citep{huang2026vl} & 17 & 14 & \yes & \no & price & \no & \no & \partialmark\\
\midrule
Campanella et al. \citep{campanella2025clinical} & 11 & 22 & \no & \no & time & path. & \no & \no\\
Neidlinger et al. \citep{neidlinger2025benchmarking} & 19 & 31 & \no & \no & \no & path. & \yes & \no\\
Woerner \& Baumgartner \citep{woerner2024navigating} & 16 & 19 & \no & \no & \no & 10 mod. & \no & \no\\
Nguyen et al. \citep{nguyen2026benchmarking} & 15 & 3 & \no & \no & \no & mammo. & \yes & \no\\
\midrule
\rowcolor{hrshade}\textbf{Ours} & 10 & 4+2 & \yes & \yes & time & 4 mod. & \yes & \partialmark\\
\bottomrule

%% file: sections/results.tex
\section{Experiments}
\label{sec:results}

\subsection{Headroom: the Oracle against single models}
\label{sec:headroom}
No encoder is best on every task: RAD-DINO leads on chest radiographs, Phikon-v2 on pathology, DINOv2-B on fundus grading and Mammo-CLIP on mammography (\supptext{tab:pool}{Tab.~S6}). Mammo-CLIP alone is at chance on fundus grading (QWK $\score{single_mammo_clip_fundus}$). The best single model per task reaches a macro score of \score{bs_task_macro}. The label-aware Oracle reaches \score{oracle_macro} (\supptext{tab:supp_candidates}{Tab.~S7}, last row). An Oracle that sees the label is a loose bound for ranking metrics.

\subsection{Main results}
\label{sec:main}
\Cref{tab:main} compares all methods. HealthRouter is tied for the highest macro score in \cref{tab:main} (\score{hr_macro}, highest at three decimals: \supptext{tab:supp_main3}{Tab.~S1}), with \score{hr_calls} models per image. Paired on the same test images, it is significantly above every gate, dynamic selector and learned utility router, and statistically tied with stacking and the neighbourhood (kNN) router. The strongest task-level ensemble by three-decimal macro score is greedy ensemble selection (\score{m_macro_greedy_ensemble_selection}), which HealthRouter beats by \score{d_greedy}. It is also significantly above the RouteLLM-style matrix-factorisation router (by \score{d_routellm}), the soft mixture-of-experts gate (\score{d_soft_moe}), KNORA-U (\score{d_knora_u}) and every other gate, selector, modality router and single model (\supptext{tab:supp_diff}{Tab.~S2}). Two baselines are statistically tied with it: stacking (\score{d_stacking}), which runs all ten models in 190\,ms per image against HealthRouter's 60\,ms, and the non-parametric neighbourhood router (within 0.01), which routes to single models. Against stacking this is a non-inferiority result under the plan's margin of 0.01 macro, fixed before any test scoring: the paired 95\% interval of HealthRouter minus stacking lies above $-0.01$ (\supptext{tab:supp_diff}{Tab.~S2}), with \score{hr_calls} instead of 10 models per image. Over the neighbourhood router, HealthRouter adds collection scoring, a small non-significant gain on this pool (\cref{sec:ablation}), and the harness, which is statistically tied with HealthRouter at \score{harness_calls} calls and \score{harness_ms}\,ms per image. The gain over dynamic selection comes from scoring candidates by out-of-fold likelihood: the neighbourhood router, which shares this scoring with single models, is tied with HealthRouter, whereas KNORA-U, which scores 0/1 correctness on the same neighbourhoods, is \score{d_knora_u} below it.

\paragraph{Per task.}
HealthRouter is the best or statistically tied with the best on every task. On chest radiographs it is tied for the highest score in \cref{tab:main} (\score{hr_chest_xray}, highest at three decimals). On saturated pathology greedy selection and stacking, on fundus the OOF-ranked modality router, and on mammography the uniform ensemble are ahead by less than 0.01, all statistically tied. No candidate is strong on mammography, and averaging all ten may beat picking three.

\subsection{Accuracy against compute}
\label{sec:pareto}
At its validation-chosen threshold, the harness scores \score{harness_macro} with \score{harness_calls} calls per image. In distribution it is significantly above the uniform ten-model ensemble, by \score{h_uniform}, with \pct{harness_fewer_calls} fewer calls, and it needs \score{harness_ms}\,ms per image against \score{uniform_ms}\,ms (\pct{harness_less_time} less, router encoder included). It is statistically tied with stacking and with HealthRouter (both within 0.01). Against the single-model neighbourhood router, which also scores 0.88, it makes 37\% fewer calls and takes 34\% less time (\score{harness_ms} vs 65\,ms). A control that applies the same stop rule in a fixed per-task order needs \score{fo_calls} calls (\pct{fo_fewer_calls} fewer than the uniform ensemble) but scores \score{fo_macro}, significantly below the harness, by \score{h_fixed} (\supptext{tab:supp_sweeps}{Tab.~S8}): the call saving comes from early exit, and the per-image order adds accuracy. \Cref{fig:teaser} shows both dials (values in \supptext{tab:supp_sweeps}{Tab.~S8}). The cost term moves HealthRouter left: at $\lambda{=}1$ it runs \score{calls_cost_lam1.0} models in \score{ms_cost_lam1.0}\,ms and scores \score{m_cost_lam1.0}. The harness threshold gives a finer dial, with accuracy peaking near $\theta{=}0.9$.

\begin{figure*}[t]
  \centering
  \includegraphics[width=\textwidth]{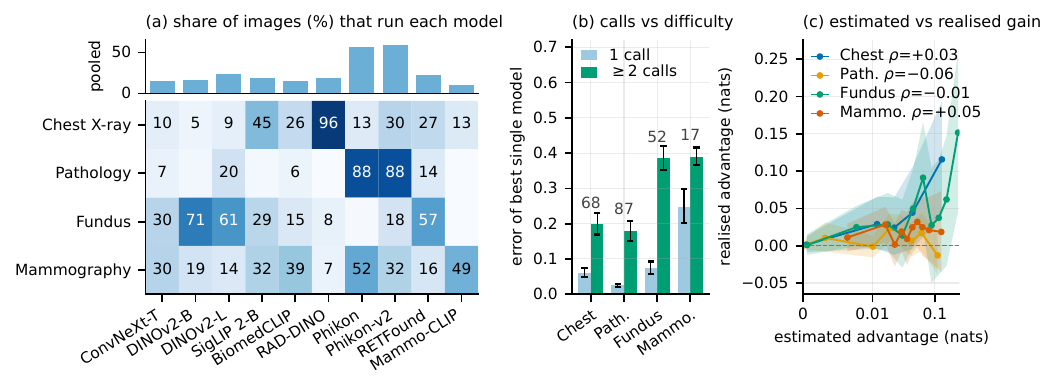}
  \caption{\textbf{What the router retrieves, when the harness stops, and whether the estimate predicts the gain.} (a)~Share of test images (\%) on which HealthRouter runs each candidate (values below 5 omitted); pooled share on top. (b)~Error of the task's best single model on images where the harness stops after one model or calls more (95\% intervals); numbers above bars: share (\%) stopped after one. (c)~Estimated vs realised log-likelihood advantage of HealthRouter's selection over the task's best single model, in deciles with 95\% bands; $\rho$: Spearman over images. (b, c): descriptive, plan amendment 4.}
  \label{fig:selection}
\end{figure*}

\subsection{What the router retrieves}
\label{sec:selection}
\Cref{fig:selection}a shows what the router learned without labels. It runs RAD-DINO on \pct{sf_chest_xray_rad_dino} of chest radiographs, Phikon and Phikon-v2 on \pct{sf_pathology_phikon} and \pct{sf_pathology_phikon_v2} of pathology patches, and a fundus collection of DINOv2-B (\pct{sf_fundus_dinov2_base}) and RETFound (\pct{sf_fundus_retfound}). Models from other domains are still retrieved. On mammography, where no candidate is strong, the pathology encoder Phikon is used on \pct{sf_mammography_phikon} of images and Mammo-CLIP on \pct{sf_mammography_mammo_clip}.

\paragraph{Task inference without labels.}
The neighbours' majority task vote is correct on all but \score{lf_mis_in} of \score{lf_eval_in} in-distribution image evaluations.

\paragraph{When the harness stops.}
The harness stops after one model on \pct{harness_one_chest_xray} of chest radiographs but \pct{harness_one_mammography} of mammograms, and those images are easy ones (\cref{fig:selection}b): on chest radiographs the best single model errs on \pct{error_one_call_chest_xray} of one-call images against \pct{error_multi_call_chest_xray} of the rest, and on fundus on \pct{error_one_call_fundus} against \pct{error_multi_call_fundus} (all tasks in \supptext{tab:supp_difficulty}{Tab.~S11}).

\paragraph{Does neighbourhood utility predict the gain?}
\label{sec:gain}
\emph{Does the estimated advantage over the task's best single model predict the realised one?} (\cref{fig:selection}c). On average it does: the realised log-likelihood gain is positive on every task, for example \score{gain_fundus} nats on fundus, and on chest and fundus the decile means rise with the estimate. Per image it does not: the Spearman correlation is \score{rho_pooled} pooled over tasks and \score{rho_pathology} on pathology (\supptext{fig:supp_gain}{Fig.~S1}). The estimate tells which collections help images of a kind, not which images gain most.

\input{sections/results_ablation}
\input{sections/results_robust}

%% file: sections/results_ablation.tex
\subsection{Ablations}
\label{sec:ablation}
Ablations of collection size, pick rule, fusion and router features are in \supptext{tab:ablation}{Tab.~S3}. On this pool, single-model scoring and true-task routing are within the interval of the full method.

%% file: sections/results_robust.tex
\subsection{External cohorts and acquisition shifts}
\label{sec:robust}

\begin{figure}[t]
  \centering
  \includegraphics[width=\columnwidth]{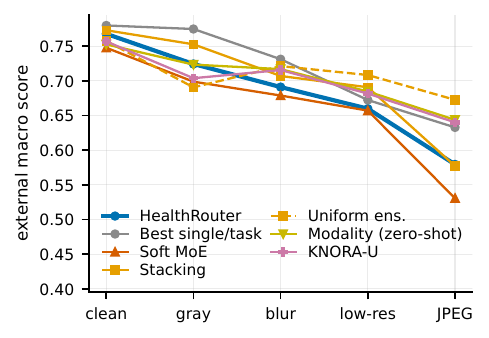}
  \caption{\textbf{External transfer across acquisition conditions.} Macro score over the four external cohorts (\score{n_external} images) for HealthRouter and six baselines, trained in-source and applied unchanged. All 20 methods, with HealthRouter's rank per condition, are in \supptext{tab:external}{Tab.~S13}.}
  \label{fig:robust}
\end{figure}

\paragraph{The in-distribution lead does not transfer.}
Models trained in-source are applied unchanged to unseen sites (\cref{fig:robust}; all methods in \supptext{tab:external}{Tab.~S13}). On clean images HealthRouter scores \score{ext_hr_standard}, ranked \score{ext_rank_hr_standard} of 20. It is statistically tied with the best methods (against the best single model per task, \score{ext_d_best_single_per_task_standard}) and significantly above soft MoE (by \score{ext_d_soft_moe_standard}). Under each shift it falls further, and at least one task-level ensemble or single model is significantly better. Under JPEG the uniform ensemble leads (\score{ext_d_uniform_ensemble_jpeg}), and HealthRouter's fundus QWK falls to \score{ext_hr_fundus_jpeg}. Its point estimate stays at or above both mixture-of-experts gates in every condition, and significantly above soft MoE on clean, grayscale and JPEG images. The harness loses its in-distribution advantage: externally it is below the uniform ensemble in every condition except grayscale.

\paragraph{Why, and a post-hoc fallback that does not fix it.}
Site and acquisition shift are a known failure mode of medical image classifiers \citep{subbaswamy2019development,matta2024systematic,geirhos2020shortcut,s2026cross}, and here the shifts move images in router-feature space. A distance flag, in the spirit of out-of-distribution detection \citep{hendrycks2016baseline}, marks an image as out of scope when its distance to its 50th nearest training image exceeds the 95th percentile on in-source validation. Under JPEG it flags \pct{flag_jpeg_chest_xray} of chest radiographs and \pct{flag_jpeg_mammography} of mammograms, but only \pct{flag_jpeg_fundus} of fundus images, and fundus is where HealthRouter fails. \emph{After seeing the external results} we added an ablation (plan amendment 3) that sends an image to the uniform ensemble when its mean distance to its 50 nearest training images exceeds a percentile chosen on in-source validation. It raises HealthRouter under low resolution and JPEG (to \score{ext_healthrouter_fallback_low_resolution} and \score{ext_healthrouter_fallback_jpeg}), but the uniform ensemble stays ahead. With EuroSAT and DTD added in distribution and the task heads given, HealthRouter keeps the highest six-task score at three decimals, tied with the neighbourhood router (\supptext{tab:general}{Tab.~S5}).

%% file: sections/limitations.tex
\section{Limitations}
\label{sec:limitations}

Our tasks have 562--2{,}000 images and the margins over the gates and learned routers are 0.01--0.02 macro, so a large-scale task is future work. Under acquisition shift, task-level ensembles do better, and a shift-aware utility is future work. HealthRouter is a retrospective research method, not a medical device, and a deployment would need local validation of the collections it chooses. We used public, de-identified data under their custodians' terms, collected no new data and contacted no patient (\cref{sec:app_ethics}).

%% file: sections/conclusion.tex
\section{Conclusion}
\label{sec:conclusion}

HealthRouter routes each image to a collection of frozen models by retrieving similar training images. Their task vote, which selects each model's output head, is wrong on \score{lf_mis_in} of \score{lf_eval_in} in-distribution image evaluations. In distribution it is non-inferior to stacking under the pre-stated 0.01 margin while running \score{hr_calls} instead of 10 models; its average score is the highest of 20 routers and ensembles at three decimals (tied at two), significantly above every gate, dynamic selector and learned utility router, and tied with stacking and the neighbourhood (kNN) router. In distribution its harness beats the uniform ensemble with \pct{harness_fewer_calls} fewer calls, stopping after one model on \pct{harness_one_pathology} of pathology patches but on only \pct{harness_one_mammography} of mammograms. Under shift task-level ensembles overtake it, and it captures only about \pct{headroom_captured} of the headroom to the Oracle. Among the compared benchmarks, only ours pairs per-image collection targets with medical images and external cohorts. Code, result files and the data release (per-image outputs for \score{bench_released_sources} of \score{bench_sources_total} sources) are available at \url{https://github.com/Zangir/healthrouter}.

%% file: sections/llm_usage.tex
\section*{LLM Usage Statement}
\label{sec:llm_usage}

Claude (Anthropic), used through the Claude Code tool, assisted the authors with writing and running experiment code, producing figures and tables, and drafting and editing the text, under author supervision. The authors designed the study, checked every reported number and reference, and take full responsibility for the content.

%% file: sections/supp_router_overview.tex
\section{Overview}
\label{sec:supp_router_overview}

\emph{Part A} documents the method paper in three sections. \Cref{sec:supp_router_details} gives the frozen evaluation plan and its five amendments, the grids, and how each baseline is implemented and costed. \Cref{sec:supp_router_results} gives the paired differences against HealthRouter, the per-cohort external results, the six-task table, and the descriptive analyses of amendment 4: every encoder alone, the cost and threshold sweeps, label-free inference, harness difficulty and gain calibration. All Part~A numbers come from the result files in the code release (folder \texttt{healthrouter/} of \url{https://github.com/Zangir/healthrouter}). \Cref{sec:supp_postplan}, placed at the end of this document so that no section, table or figure number changes, adds the post-plan analyses, each logged as a plan amendment before it was computed.

\emph{Part B} is the evaluation suite on which the candidate pool is built: a matched-resolution grid of the ten frozen encoders on the four medical pools, a five-lane routing registry on five external cohorts with the retained-skill metric, and a calibrated-abstention test (\cref{sec:supp_bench_method,sec:supp_bench_results,sec:discussion}, then \cref{sec:supp_overview} onward). It comes from the benchmark version of this project and is unchanged here apart from headings, captions that mark superseded protocols, and cross-references. It is context only: the paper's results are those of Part~A. Part~B calls its object ``the evaluation suite'' or ``the dispatch prototype''; ``HealthRouter'' always means the router of Part~A. Data sources and access terms are listed in \cref{sec:app_datasets}, and the data release is the folder \texttt{dataset/} of the repository.

%% file: sections/supp_router_details.tex
\section{HealthRouter: Implementation and Baseline Details}
\label{sec:supp_router_details}

\paragraph{Frozen plan and amendments.}
The evaluation plan was written before any candidate prediction existed. It fixes the tasks, splits, metrics, candidate pool, router features, baselines with their grids, the selection rule and the statistics. Six amendments followed, each logged with its time:
\begin{enumerate}[leftmargin=1.4em,topsep=2pt,itemsep=1pt]
  \item \emph{Before any test scoring, from validation only}: the collection-level neighbourhood estimator became the main method, the gate-based variants became ablations, and out-of-fold-ranked variants of two task-level baselines were added.
  \item \emph{Before any test scoring}: the confidence-gated harness, its threshold sweep, a non-inferiority margin of 0.01 macro for efficiency claims, and the I-JEPA router-feature ablation.
  \item \emph{After the external results were seen}: the distance fallback, with its threshold set on in-source validation only. It is reported as an ablation and marked with a dagger.
  \item \emph{After all test scoring} (2026-11-14): the descriptive analyses below, namely label-free inference by neighbour task vote, every encoder alone, gain calibration and harness difficulty. They use the stored validation-chosen configurations, change no reported configuration, and are reported whatever their outcome. An optional union-label-head analysis listed in the same amendment was not run.
  \item \emph{After all test scoring} (2026-11-14): the duplicate audit described below, descriptive only.
  \item \emph{After all test scoring} (2026-11-17, after an external review): KNORA-U, KNORA-E and META-DES choose their neighbourhood size on validation from $\{5, 7, 10, 25, 50, 100\}$ (before: seven), and are re-scored once on the test folds; and a harness control with the same stop rule in a fixed per-task order (descending validation score). Both are reported whatever their outcome.
\end{enumerate}
The times of amendments 1 and 2 were corrected from the guard log; their content is unchanged. During development we compared designs on validation by selecting each family's configuration on one half of each validation split and scoring it on the other half, so that families with larger grids were not favoured.

\paragraph{Not run.}
The I-JEPA router-feature ablation listed in the second amendment was not run, for compute reasons; the external, fallback and non-medical experiments were run first. Segmentation routing was not attempted, because the evaluation suite has only one segmentation model per image.

\paragraph{Candidates.}
Each candidate is a standardised logistic regression on one frozen encoder's pooled 224\,px features. The regularisation $C$ is chosen from $\{10^{-3},10^{-2},10^{-1},1\}$ by the out-of-fold log-loss of a five-fold split of the inner training part. The out-of-fold predictions of the chosen $C$ are the meta-training data. The head refit on the whole inner training part predicts the validation and test parts. Encoder costs are the per-image feature-extraction times logged when the features were computed on a single GPU with 16 GB of memory, averaged over the four pools.

\paragraph{HealthRouter.}
Router features are standardised with meta-training statistics and compared by cosine similarity. The library holds every collection of up to $s$ candidates. Utilities are clipped at $\log 10^{-4}$. The validation grid is $s\in\{2, 3\}$, $K\in\{25, 50, 100\}$ and selection by the single best collection or by a softmax-weighted average (temperature 0.05) of the top three. The cost-penalised variant scores $\hat u_S(x)-\lambda\bar\kappa(S)$, with $\bar\kappa$ the summed member cost divided by the largest single cost. The harness ranks candidates by neighbourhood single-model utility and uses $K\in\{25, 50, 100\}$, $k_{\max}\in\{2, 3, 5, 10\}$ and $\theta\in\{0.5, 0.6, 0.7, 0.8, 0.9, 0.95, 0.99, 1.01\}$.

\paragraph{Baselines.}
\emph{Best single per task} ranks candidates by the task metric on validation, or on the meta-training out-of-fold predictions. \emph{Stacking} fits a per-task multinomial logistic regression on the standardised log-probabilities of all candidates, $C\in\{0.01, 0.1, 1, 10\}$. \emph{Greedy ensemble selection} adds candidates with replacement for 20 steps, minimising meta-training log-loss. \emph{LogME} scores each encoder's inner-training features with the published evidence maximisation and averages the top $k\in\{1, 2, 3\}$. \emph{Modality routers} predict the task from the router features (logistic regression) or from BiomedCLIP image--text similarity with the prompts of the benchmark version, then average the predicted task's top $k\in\{1, 2, 3, 5\}$ candidates. \emph{Soft MoE} is a two-layer gate (hidden width 256, GELU, dropout 0.1, AdamW, learning rate $10^{-3}$, weight decay $10^{-4}$, 300 full-batch epochs) on the router features, trained on the negative log-likelihood of the gate-weighted mixture of candidate probabilities. Its test temperature is chosen from $\{0.5, 1, 2\}$. \emph{Sparse MoE} uses the same gate with top-$k$ masking ($k\in\{1, 2, 3\}$) in training and test. \emph{KNORA-U}, \emph{KNORA-E} and \emph{META-DES} are DESlib~0.3.7 with the neighbourhood size in the router-feature space chosen on validation from $\{5, 7, 10, 25, 50, 100\}$ (amendment 6) and the meta-training predictions as the dynamic selection set. The candidates are wrapped as fitted classifiers that return the cached probabilities. \emph{Neighbourhood router} averages each candidate's log-likelihood over $K\in\{5, 10, 25, 50\}$ neighbours and averages the top $k\in\{1, 2, 3, 5\}$. \emph{Predictive router} regresses each candidate's log-likelihood with the same two-layer network and averages the top $k$. \emph{Matrix-factorisation router} scores candidates by the inner product of a rank-64 projection of the router features with learned candidate embeddings, trained with a pairwise logistic loss on which candidate has the higher log-likelihood. It then averages the top $k$.

\paragraph{Label-free inference (amendment 4).}
Each candidate has one head per task, so a prediction needs the task's label space. For every test image, HealthRouter takes the majority task among the same $K$ neighbours that it uses to choose the collection, breaking ties by the nearest neighbour, and fuses the chosen members' heads for that task. An image whose task is voted wrongly receives the null output, the true task's meta-training class prior, which carries no information. The Part~B dispatch protocol uses the same convention. The vote uses the fold's validation-chosen $K$ (for the harness, the harness's $K$).

\paragraph{Descriptive analyses (amendment 4).}
\emph{Every encoder alone}: each candidate's test predictions for all four tasks, pooled over folds within a seed and averaged over seeds, with the same paired bootstrap as the main table. \emph{Gain calibration}: for each test image, $x$ is the neighbourhood estimate of the best collection's utility minus that of the task's validation-best single candidate, and $y$ is HealthRouter's realised log-likelihood minus that candidate's, both clipped at $\log 10^{-4}$. \emph{Harness difficulty}: the log-loss and 0/1 error of the task's validation-best single candidate on each test image, against the number of models the validation-chosen harness calls. Spearman intervals use a cluster bootstrap over images (400 replicates); mean intervals use 2{,}000 image replicates.

\paragraph{Duplicates within evaluation pools (amendment 5).}
While building the data release we found byte-identical images inside three evaluation pools: 33 duplicated patches in the PatchCamelyon subsample (none with conflicting labels), 4 in CBIS-DDSM (2 with conflicting labels) and 6 in IDRiD (3 with conflicting grades). Our exact-content audits removed only overlap between a source's training and test splits, not duplicates within a pool. In the cross-fitted pools a test image had a byte-identical copy in the same fold's training part in 142 seed-fold cases for PatchCamelyon and 22 for CBIS-DDSM. Removing every duplicated row changes any main method's per-task score by at most 0.0013 on pathology and 0.0025 on mammography (HealthRouter: $-$0.0007 and $-$0.0005), and any method's external fundus QWK by at most 0.011, well inside the reported intervals.

\paragraph{Compute accounting.}
``Calls'' counts the candidates whose outputs a method needs for an image. For the dynamic selectors we count the candidates selected by the region of competence (KNORA) or all candidates (META-DES, whose meta-features use every output). Encoder time adds the router encoder for every per-sample router. A candidate on the router encoder costs nothing extra.

%% file: sections/supp_router_results.tex
\section{HealthRouter: Additional Results}
\label{sec:supp_router_results}
The main text reports scores to two decimals; this appendix gives three decimals and intervals.

\begin{table*}[!tbp]
  \centering
  \caption{\textbf{Main results at three decimals}: the methods of Tab.~1 of the main text (which rounds to two decimals), mean test score over three split seeds (AUROC, or QWK for fundus) with 95\% stratified bootstrap intervals over images.}
  \label{tab:supp_main3}
  \scriptsize
  \setlength{\tabcolsep}{3pt}
  \begin{tabular}{@{}l*{5}{c}@{}}
    \toprule
    Method & Chest X-ray & Pathology & Fundus (QWK) & Mammography & Macro\\
    \midrule
    \input{tables/supp_main3_body.tex} 
  \end{tabular}
\end{table*}

\begin{table*}[!tbp]
  \centering
  \caption{\textbf{Paired differences, HealthRouter minus each baseline}, on the four pooled medical tasks, with 95\% paired bootstrap intervals. Differences are computed before rounding. An interval above zero means HealthRouter is significantly better. No interval lies below zero. The last column gives the harness minus each baseline on the macro score.}
  \label{tab:supp_diff}
  \scriptsize
  \setlength{\tabcolsep}{1.3pt}
  \begin{tabular}{@{}l*{6}{c}@{}}
    \toprule
    Baseline & Chest X-ray & Pathology & Fundus & Mammography & Macro & Harness, macro\\
    \midrule
    \input{tables/router_diff_body}
  \end{tabular}
\end{table*}

\paragraph{Reading the differences.}
\Cref{tab:supp_diff} is the basis for every ``significantly better'' statement in the main text. A positive interval means HealthRouter scores higher on the same test images in at least 97.5\% of bootstrap replicates. Per task, the intervals are wide on the three smaller pools (chest, fundus, mammography) and narrow on pathology, where every strong method is near ceiling.

\begin{table}[!htbp]
  \centering
  \caption{\textbf{Ablations} on the four pooled medical tasks. Other settings re-selected on validation, as in Tab.~1 of the main text. $\Delta$: variant minus HealthRouter; $\blacktriangledown$ significantly below, $\blacktriangle$ above, $\approx$ tied (95\% paired interval). Bold: highest macro score. Shaded: HealthRouter. $^\ddagger$Task inferred by the neighbours' vote (label-free heads, plan amendment 4). $^\dagger$Added after the external results (main text, Sec.~5.6).}
  \label{tab:ablation}
  \footnotesize
  \setlength{\tabcolsep}{1.6pt}
  \begin{tabular}{@{}l|cc|rr@{}}
    \toprule
    Variant & Macro $\uparrow$ & $\Delta$ & Calls $\downarrow$ & ms $\downarrow$\\
    \midrule
    \input{tables/router_ablation_body.tex} 
  \end{tabular}
\end{table}

\paragraph{Ablations.}
\Cref{tab:ablation} is the table behind the main text's ablation section. Every variant re-selects its other settings on validation, and its difference to HealthRouter carries the significance mark of the main table.

\begin{table*}[!tbp]
  \centering
  \caption{\textbf{External cohorts, per task}: AUROC (Montgomery chest, Camelyon17-WILDS pathology, CMMD mammography) and QWK (IDRiD fundus) with 95\% stratified bootstrap intervals over images, for each acquisition condition. Candidates and routers are trained on the in-source pools only. $^\dagger$Distance fallback, added after the external results were first seen; its threshold is set on in-source validation only (plan amendment 3).}
  \label{tab:supp_external}
  \scriptsize
  \setlength{\tabcolsep}{2.5pt}
  \begin{tabular}{@{}l*{4}{c}c@{}}
    \toprule
    Method & Chest (Montgomery) & Pathology (Camelyon17) & Fundus (IDRiD, QWK) & Mammography (CMMD) & Macro\\
    \midrule
    \input{tables/router_external_pertask_body}
  \end{tabular}
\end{table*}

\paragraph{External cohorts.}
\Cref{tab:supp_external} breaks the external macro scores of the main text down by cohort. HealthRouter's losses under shift are concentrated in fundus grading, where the out-of-scope flag rarely fires, and in chest radiographs under blur and low resolution. The CMMD mammography cohort is close to chance for every method, so it contributes little to any ranking. We keep it in every macro score rather than drop it after the fact.

\begin{table*}[!tbp]
  \centering
  \caption{\textbf{Two non-medical domains} pooled with the four medical tasks into one six-task routing problem. Every method is given the task heads, except the last row. Accuracy on EuroSAT (10 classes) and DTD (47 classes) and the six-task macro score, with 95\% intervals; bold: highest per column. vs.\ HR: $\blacktriangledown$ macro score significantly below HealthRouter, $\approx$ statistically tied (paired 95\% interval). $^\ddagger$Task inferred by the neighbours' vote (null output when wrong).}
  \label{tab:general}
  \scriptsize
  \setlength{\tabcolsep}{3pt}
  \begin{tabular}{@{}lccccc@{}}
    \toprule
    Method & EuroSAT & DTD & Macro (6) & Calls & vs.\ HR\\
    \midrule
    \input{tables/router_general_body}
  \end{tabular}
\end{table*}

\paragraph{Six tasks.}
\Cref{tab:general} is the table behind the main text's six-task paragraph. With the task heads given to every method, HealthRouter keeps the highest six-task macro score, is tied with the neighbourhood router and is significantly above the other 18 methods. Stacking is better on EuroSAT and weak on the 47-class DTD task. With the task voted by the neighbours, \pct{lf_acc_six_task_dtd} of DTD images are voted correctly, the rest get the null output, and the six-task score falls to the value in the last row.

\begin{table}[!htbp]
  \centering
  \caption{\textbf{Candidate pool}, sorted by measured encoder time (ms per image on a single GPU with 16 GB of memory). Type: G generic, B biomedical, D in-domain. Task columns: test score of the encoder used alone (descriptive, plan amendment 4; intervals in \cref{tab:supp_candidates}). Bold marks the best encoder per task. Sel.: share of test images (\%) on which HealthRouter runs the encoder.}
  \label{tab:pool}
  \scriptsize
  \setlength{\tabcolsep}{2.4pt}
  \begin{tabular}{@{}llr|cccc|r@{}}
    \toprule
    Encoder & Type & ms & Chest & Path. & Fundus & Mammo. & Sel.\\
    \midrule
    \input{tables/router_pool_body.tex} 
  \end{tabular}
\end{table}

\paragraph{The candidate pool.}
\Cref{tab:pool} lists the ten candidates of the main text's benchmark section with their measured cost, their score when used alone, and how often HealthRouter runs each of them. The best mammography encoder differs between the two protocols, Mammo-CLIP here and Phikon in the matched grid of Part B (\cref{tab:grid}), and neither is significantly best: in the grid Phikon's bootstrap probability of being best is 0.48, and no mammography contrast survives Holm adjustment.

\begin{table*}[!tbp]
  \centering
  \caption{\textbf{Every encoder used alone} on the four medical tasks (descriptive, amendment 4), with 95\% paired bootstrap intervals, sorted by measured encoder time. The second-last row gives the share of test images on which some other encoder puts more probability on the true label than the task's validation-best encoder. The last row is the label-aware Oracle, which runs, per image, the encoder with the highest probability on the true label. It is an upper bound and is not a usable method.}
  \label{tab:supp_candidates}
  \scriptsize
  \setlength{\tabcolsep}{3pt}
  \begin{tabular}{@{}lr*{5}{c}@{}}
    \toprule
    Encoder & ms & Chest X-ray & Pathology & Fundus (QWK) & Mammography & Macro\\
    \midrule
    \input{tables/supp_candidates_body}
  \end{tabular}
\end{table*}

\paragraph{No encoder wins everywhere.}
\Cref{tab:supp_candidates} is the full version of \cref{tab:pool}, with intervals. Four different encoders are best on the four tasks. Mammo-CLIP is the best mammography encoder but is at chance on fundus grading, which pulls its macro score far down. On most test images some other encoder assigns the true label more probability than the task's best encoder, so the best model changes from image to image. The Oracle that exploits this with the label reaches a macro score of \score{oracle_macro}, against \score{hr_macro} for HealthRouter (main text, Tab.~1).

\begin{table}[!htbp]
  \centering
  \caption{\textbf{Cost and threshold sweeps.} HealthRouter with cost penalty $\lambda$ (top) and the harness at fixed threshold $\theta$ (bottom), each re-selecting its other settings on validation. Last two rows: the validation-chosen harness with HealthRouter's per-image order, and a control with the same stop rule in a fixed per-task order (amendment 6), which needs no router encoder. Macro score with 95\% intervals, calls and ms per image; other settings as in the main table.}
  \label{tab:supp_sweeps}
  \scriptsize
  \setlength{\tabcolsep}{3pt}
  \begin{tabular}{@{}lcrr@{}}
    \toprule
    Setting & Macro & Calls & ms\\
    \midrule
    \input{tables/supp_sweeps_body}
  \end{tabular}
\end{table}

\paragraph{The two dials.}
\Cref{tab:supp_sweeps} lists every operating point drawn in the main text's teaser. Raising $\lambda$ lowers calls and time with a small loss of score. Raising $\theta$ adds calls monotonically, while the score peaks near $\theta{=}0.9$ to $0.95$ and then falls slightly.

\begin{table*}[!tbp]
  \centering
  \caption{\textbf{Label-free inference} (amendment 4). Task-vote accuracy (\%; in brackets, wrongly voted image evaluations over all evaluations), the score with the true task's heads, the score with the voted task's heads (null output when wrong), and the label-free minus task-head difference with its 95\% paired interval. External rows: four cohorts, one split.}
  \label{tab:supp_labelfree}
  \scriptsize
  \setlength{\tabcolsep}{3pt}
  \begin{tabular}{@{}llcccc@{}}
    \toprule
    Setting & Method & Vote accuracy & Task heads & Voted heads & Difference\\
    \midrule
    \input{tables/supp_labelfree_body}
  \end{tabular}
\end{table*}

\begin{table}[!htbp]
  \centering
  \caption{\textbf{Task-vote accuracy on the external cohorts} (\%), per cohort and condition.}
  \label{tab:supp_taskinf}
  \scriptsize
  \setlength{\tabcolsep}{3pt}
  \begin{tabular}{@{}lccccc@{}}
    \toprule
    Condition & Chest & Path. & Fundus & Mammo. & All\\
    \midrule
    \input{tables/supp_taskinf_body}
  \end{tabular}
\end{table}

\paragraph{The task is recovered without a label.}
\Cref{tab:supp_labelfree,tab:supp_taskinf} test the claim that HealthRouter needs no task label at test time. In distribution the vote errs on two pathology patch evaluations, and every reported digit is unchanged. With EuroSAT and DTD added, DTD textures are sometimes voted as another task, and the six-task score drops significantly but slightly. On the external cohorts the vote is weakest on the small Montgomery chest cohort, most of all under JPEG, but the external macro score moves by at most a few thousandths in either direction.

\begin{table*}[!tbp]
  \centering
  \caption{\textbf{When the harness stops} (amendment 4). Share of images on which the validation-chosen harness calls one model; error and log-loss of the task's validation-best single model on one-call and multi-call images (95\% intervals); Spearman correlation between calls and that model's log-loss (cluster-bootstrap interval).}
  \label{tab:supp_difficulty}
  \scriptsize
  \setlength{\tabcolsep}{3pt}
  \begin{tabular}{@{}lcccccc@{}}
    \toprule
    Task & One call (\%) & Error, 1 call & Error, $\geq$2 calls & Log-loss, 1 call & Log-loss, $\geq$2 calls & Spearman\\
    \midrule
    \input{tables/supp_difficulty_body}
  \end{tabular}
\end{table*}

\paragraph{Easy images stop early.}
On every task the images where the harness stops after one model are those on which the best single model is more often right (\cref{tab:supp_difficulty}). The separation is weakest on mammography, where few images are easy for any model.

\begin{figure*}[!tbp]
  \centering
  \includegraphics[width=\textwidth]{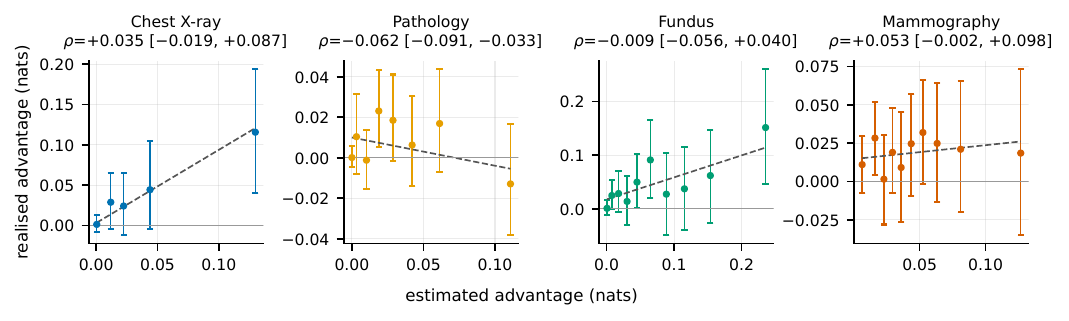}
  \caption{\textbf{Estimated against realised advantage per task} (amendment 4). Decile means of the realised log-likelihood advantage of HealthRouter's selection over the task's validation-best single model, with 95\% intervals, against the neighbourhood estimate; dashed: least-squares line over individual images; title: Spearman correlation over images with its cluster-bootstrap interval.}
  \label{fig:supp_gain}
\end{figure*}

\begin{table}[!htbp]
  \centering
  \caption{\textbf{Gain calibration summary} (amendment 4): image evaluations, mean realised advantage (nats) and Spearman correlation between estimated and realised advantage, with 95\% intervals.}
  \label{tab:supp_gain}
  \scriptsize
  \setlength{\tabcolsep}{3pt}
  \begin{tabular}{@{}lrcc@{}}
    \toprule
    Task & Images & Realised gain & Spearman\\
    \midrule
    \input{tables/supp_gain_body}
  \end{tabular}
\end{table}

\paragraph{The estimate helps on average, not per image.}
The realised advantage is positive on average on every task, and on chest radiographs and fundus the decile means rise with the estimate (\cref{fig:supp_gain,tab:supp_gain}). Per image, the rank correlation is close to zero and slightly negative on pathology, where almost every model is near ceiling. The neighbourhood estimate identifies collections that help images of a kind, but not which images will gain most.

\begin{table}[!htbp]
  \centering
  \caption{\textbf{External transfer.} Trained in-source, applied unchanged to four external cohorts (\score{n_external} images), clean and under four synthetic shifts, scored by the macro over cohorts. Bold: highest value per column (fallback rows not ranked). Shaded: HealthRouter. $^\ddagger$Task inferred by the neighbours' vote. $^\dagger$Added after these results were first seen, with the threshold set on in-source validation only.}
  \label{tab:external}
  \footnotesize
  \setlength{\tabcolsep}{1.6pt}
  \begin{tabular}{@{}l|ccccc|c@{}}
    \toprule
    Method & Clean & Gray & Blur & Low-res & JPEG & Mean\\
    \midrule
    \input{tables/router_external_body.tex} 
  \end{tabular}
\end{table}

\paragraph{Shift by shift.}
\Cref{tab:external} lists every method behind the main text's external figure, with HealthRouter's rank among the 20 methods per condition. HealthRouter is level with the task-level methods on clean images and falls below the uniform ensemble from blur onward.

%% file: tables/supp_main3_body.tex
\multicolumn{6}{@{}l}{\textit{Single models}}\\
Best single model (overall) & 0.917{\ivsize\,[0.897,\,0.936]} & 0.970{\ivsize\,[0.964,\,0.976]} & 0.796{\ivsize\,[0.764,\,0.825]} & 0.644{\ivsize\,[0.608,\,0.676]} & 0.832{\ivsize\,[0.819,\,0.844]}\\
Best single per task (val.\ ranked) & 0.959{\ivsize\,[0.947,\,0.970]} & 0.987{\ivsize\,[0.983,\,0.991]} & 0.841{\ivsize\,[0.816,\,0.867]} & 0.663{\ivsize\,[0.627,\,0.696]} & 0.863{\ivsize\,[0.851,\,0.874]}\\
Best single per task (OOF ranked) & 0.964{\ivsize\,[0.952,\,0.975]} & 0.987{\ivsize\,[0.983,\,0.991]} & 0.837{\ivsize\,[0.807,\,0.865]} & 0.645{\ivsize\,[0.612,\,0.676]} & 0.858{\ivsize\,[0.847,\,0.869]}\\
\multicolumn{6}{@{}l}{\textit{Task-level ensembles}}\\
Uniform ensemble (all 10) & 0.951{\ivsize\,[0.936,\,0.966]} & 0.978{\ivsize\,[0.972,\,0.983]} & 0.834{\ivsize\,[0.804,\,0.862]} & 0.707{\ivsize\,[0.666,\,0.746]} & 0.867{\ivsize\,[0.855,\,0.880]}\\
Stacking \citep{wolpert1992stacked} & 0.968{\ivsize\,[0.956,\,0.978]} & 0.989{\ivsize\,[0.985,\,0.992]} & 0.840{\ivsize\,[0.813,\,0.864]} & 0.701{\ivsize\,[0.663,\,0.738]} & 0.874{\ivsize\,[0.863,\,0.885]}\\
Greedy ens.\ selection \citep{caruana2004ensemble} & 0.969{\ivsize\,[0.957,\,0.978]} & 0.989{\ivsize\,[0.985,\,0.993]} & 0.853{\ivsize\,[0.825,\,0.881]} & 0.688{\ivsize\,[0.651,\,0.724]} & 0.875{\ivsize\,[0.863,\,0.886]}\\
LogME top-$k$ \citep{you2021logme} & 0.962{\ivsize\,[0.949,\,0.973]} & 0.987{\ivsize\,[0.983,\,0.991]} & 0.847{\ivsize\,[0.821,\,0.873]} & 0.670{\ivsize\,[0.631,\,0.708]} & 0.866{\ivsize\,[0.855,\,0.878]}\\
\multicolumn{6}{@{}l}{\textit{Modality routers}}\\
Modality router, supervised & 0.964{\ivsize\,[0.952,\,0.975]} & 0.988{\ivsize\,[0.983,\,0.991]} & 0.844{\ivsize\,[0.816,\,0.872]} & 0.684{\ivsize\,[0.644,\,0.720]} & 0.870{\ivsize\,[0.858,\,0.882]}\\
Modality router, sup.\ (OOF ranked) & 0.964{\ivsize\,[0.952,\,0.975]} & 0.986{\ivsize\,[0.981,\,0.990]} & 0.858{\ivsize\,[0.832,\,0.885]} & 0.683{\ivsize\,[0.645,\,0.720]} & 0.873{\ivsize\,[0.861,\,0.885]}\\
Modality router, zero-shot BiomedCLIP & 0.964{\ivsize\,[0.952,\,0.975]} & 0.988{\ivsize\,[0.983,\,0.991]} & 0.844{\ivsize\,[0.816,\,0.872]} & 0.684{\ivsize\,[0.644,\,0.720]} & 0.870{\ivsize\,[0.858,\,0.882]}\\
\multicolumn{6}{@{}l}{\textit{Mixture-of-experts gates}}\\
Soft MoE gate \citep{jacobs1991adaptive} & 0.962{\ivsize\,[0.949,\,0.973]} & 0.988{\ivsize\,[0.984,\,0.991]} & 0.848{\ivsize\,[0.824,\,0.873]} & 0.679{\ivsize\,[0.645,\,0.713]} & 0.869{\ivsize\,[0.858,\,0.880]}\\
Sparse top-$k$ MoE \citep{shazeer2017outrageously} & 0.962{\ivsize\,[0.950,\,0.973]} & 0.987{\ivsize\,[0.983,\,0.991]} & 0.839{\ivsize\,[0.815,\,0.862]} & 0.670{\ivsize\,[0.636,\,0.703]} & 0.865{\ivsize\,[0.853,\,0.875]}\\
\multicolumn{6}{@{}l}{\textit{Dynamic ensemble selection}}\\
KNORA-U \citep{ko2008dynamic} & 0.936{\ivsize\,[0.919,\,0.954]} & 0.975{\ivsize\,[0.969,\,0.981]} & 0.845{\ivsize\,[0.818,\,0.870]} & 0.610{\ivsize\,[0.574,\,0.645]} & 0.842{\ivsize\,[0.829,\,0.853]}\\
KNORA-E \citep{ko2008dynamic} & 0.896{\ivsize\,[0.872,\,0.918]} & 0.959{\ivsize\,[0.952,\,0.967]} & 0.808{\ivsize\,[0.779,\,0.836]} & 0.559{\ivsize\,[0.527,\,0.591]} & 0.806{\ivsize\,[0.792,\,0.818]}\\
META-DES \citep{cruz2015meta} & 0.906{\ivsize\,[0.883,\,0.928]} & 0.961{\ivsize\,[0.952,\,0.969]} & 0.804{\ivsize\,[0.774,\,0.833]} & 0.621{\ivsize\,[0.590,\,0.655]} & 0.823{\ivsize\,[0.811,\,0.835]}\\
\multicolumn{6}{@{}l}{\textit{Non-parametric per-sample router}}\\
Neighbourhood router (single models) & 0.964{\ivsize\,[0.952,\,0.976]} & 0.987{\ivsize\,[0.983,\,0.991]} & 0.852{\ivsize\,[0.824,\,0.877]} & 0.703{\ivsize\,[0.666,\,0.737]} & 0.876{\ivsize\,[0.864,\,0.888]}\\
\multicolumn{6}{@{}l}{\textit{Learned utility routers}}\\
Predictive router \citep{hu2024routerbench} & 0.951{\ivsize\,[0.936,\,0.966]} & 0.981{\ivsize\,[0.976,\,0.986]} & 0.841{\ivsize\,[0.813,\,0.867]} & 0.698{\ivsize\,[0.659,\,0.735]} & 0.868{\ivsize\,[0.856,\,0.880]}\\
Matrix-factorisation router \citep{ong2024routellm} & 0.956{\ivsize\,[0.942,\,0.969]} & 0.980{\ivsize\,[0.974,\,0.985]} & 0.844{\ivsize\,[0.816,\,0.870]} & 0.699{\ivsize\,[0.661,\,0.736]} & 0.870{\ivsize\,[0.858,\,0.881]}\\
\multicolumn{6}{@{}l}{\textit{Ours}}\\
\textbf{HealthRouter (ours)} & 0.972{\ivsize\,[0.961,\,0.981]} & 0.988{\ivsize\,[0.984,\,0.992]} & 0.857{\ivsize\,[0.832,\,0.880]} & 0.703{\ivsize\,[0.667,\,0.737]} & 0.880{\ivsize\,[0.869,\,0.891]}\\
\textbf{HealthRouter harness (ours)} & 0.962{\ivsize\,[0.950,\,0.973]} & 0.986{\ivsize\,[0.982,\,0.990]} & 0.853{\ivsize\,[0.828,\,0.879]} & 0.708{\ivsize\,[0.671,\,0.742]} & 0.877{\ivsize\,[0.866,\,0.889]}\\
\bottomrule

%% file: tables/router_diff_body.tex
Best single (overall) & +0.055{\ivsize\,[+0.040,\,+0.072]} & +0.018{\ivsize\,[+0.015,\,+0.022]} & +0.060{\ivsize\,[+0.036,\,+0.087]} & +0.059{\ivsize\,[+0.034,\,+0.083]} & +0.048{\ivsize\,[+0.038,\,+0.058]} & +0.045{\ivsize\,[+0.036,\,+0.055]}\\
Best single per task & +0.013{\ivsize\,[+0.007,\,+0.019]} & +0.001{\ivsize\,[$-$0.001,\,+0.002]} & +0.016{\ivsize\,[+0.000,\,+0.033]} & +0.039{\ivsize\,[+0.017,\,+0.063]} & +0.017{\ivsize\,[+0.010,\,+0.025]} & +0.015{\ivsize\,[+0.008,\,+0.022]}\\
Best single per task (OOF) & +0.008{\ivsize\,[+0.003,\,+0.013]} & +0.001{\ivsize\,[$-$0.001,\,+0.003]} & +0.020{\ivsize\,[+0.002,\,+0.039]} & +0.058{\ivsize\,[+0.038,\,+0.077]} & +0.022{\ivsize\,[+0.015,\,+0.029]} & +0.019{\ivsize\,[+0.012,\,+0.027]}\\
Uniform ensemble & +0.021{\ivsize\,[+0.011,\,+0.031]} & +0.011{\ivsize\,[+0.007,\,+0.014]} & +0.023{\ivsize\,[+0.005,\,+0.042]} & $-$0.004{\ivsize\,[$-$0.021,\,+0.013]} & +0.013{\ivsize\,[+0.006,\,+0.019]} & +0.010{\ivsize\,[+0.004,\,+0.016]}\\
Stacking & +0.004{\ivsize\,[$-$0.001,\,+0.009]} & $-$0.001{\ivsize\,[$-$0.002,\,+0.000]} & +0.017{\ivsize\,[+0.002,\,+0.034]} & +0.002{\ivsize\,[$-$0.015,\,+0.018]} & +0.006{\ivsize\,[0.000,\,+0.012]} & +0.003{\ivsize\,[$-$0.003,\,+0.009]}\\
Greedy ens. selection & +0.003{\ivsize\,[0.000,\,+0.007]} & $-$0.001{\ivsize\,[$-$0.002,\,+0.000]} & +0.004{\ivsize\,[$-$0.008,\,+0.017]} & +0.015{\ivsize\,[+0.000,\,+0.029]} & +0.005{\ivsize\,[+0.001,\,+0.010]} & +0.003{\ivsize\,[$-$0.003,\,+0.008]}\\
LogME top-$k$ & +0.010{\ivsize\,[+0.005,\,+0.015]} & +0.001{\ivsize\,[0.000,\,+0.002]} & +0.010{\ivsize\,[$-$0.004,\,+0.025]} & +0.033{\ivsize\,[+0.010,\,+0.056]} & +0.013{\ivsize\,[+0.006,\,+0.020]} & +0.011{\ivsize\,[+0.004,\,+0.017]}\\
Modality, supervised & +0.008{\ivsize\,[+0.003,\,+0.013]} & +0.001{\ivsize\,[$-$0.001,\,+0.002]} & +0.013{\ivsize\,[$-$0.003,\,+0.030]} & +0.019{\ivsize\,[$-$0.002,\,+0.038]} & +0.010{\ivsize\,[+0.003,\,+0.017]} & +0.007{\ivsize\,[+0.002,\,+0.013]}\\
Modality, sup. (OOF) & +0.008{\ivsize\,[+0.003,\,+0.014]} & +0.002{\ivsize\,[+0.001,\,+0.004]} & $-$0.001{\ivsize\,[$-$0.014,\,+0.012]} & +0.019{\ivsize\,[+0.004,\,+0.035]} & +0.007{\ivsize\,[+0.002,\,+0.012]} & +0.004{\ivsize\,[$-$0.001,\,+0.010]}\\
Modality, zero-shot & +0.008{\ivsize\,[+0.003,\,+0.013]} & +0.000{\ivsize\,[$-$0.001,\,+0.002]} & +0.013{\ivsize\,[$-$0.003,\,+0.030]} & +0.019{\ivsize\,[$-$0.002,\,+0.038]} & +0.010{\ivsize\,[+0.003,\,+0.017]} & +0.007{\ivsize\,[+0.002,\,+0.013]}\\
Soft MoE & +0.010{\ivsize\,[+0.006,\,+0.016]} & +0.000{\ivsize\,[$-$0.001,\,+0.001]} & +0.009{\ivsize\,[$-$0.004,\,+0.022]} & +0.023{\ivsize\,[+0.006,\,+0.039]} & +0.011{\ivsize\,[+0.005,\,+0.016]} & +0.008{\ivsize\,[+0.003,\,+0.014]}\\
Sparse MoE & +0.010{\ivsize\,[+0.005,\,+0.014]} & +0.001{\ivsize\,[$-$0.001,\,+0.002]} & +0.018{\ivsize\,[+0.003,\,+0.034]} & +0.033{\ivsize\,[+0.013,\,+0.053]} & +0.015{\ivsize\,[+0.009,\,+0.022]} & +0.013{\ivsize\,[+0.006,\,+0.019]}\\
KNORA-U & +0.036{\ivsize\,[+0.023,\,+0.049]} & +0.013{\ivsize\,[+0.009,\,+0.017]} & +0.012{\ivsize\,[$-$0.004,\,+0.029]} & +0.092{\ivsize\,[+0.057,\,+0.129]} & +0.038{\ivsize\,[+0.028,\,+0.049]} & +0.036{\ivsize\,[+0.025,\,+0.046]}\\
KNORA-E & +0.075{\ivsize\,[+0.058,\,+0.094]} & +0.029{\ivsize\,[+0.022,\,+0.035]} & +0.049{\ivsize\,[+0.027,\,+0.072]} & +0.144{\ivsize\,[+0.104,\,+0.183]} & +0.074{\ivsize\,[+0.062,\,+0.087]} & +0.072{\ivsize\,[+0.059,\,+0.084]}\\
META-DES & +0.066{\ivsize\,[+0.048,\,+0.084]} & +0.027{\ivsize\,[+0.020,\,+0.034]} & +0.053{\ivsize\,[+0.033,\,+0.073]} & +0.081{\ivsize\,[+0.047,\,+0.115]} & +0.057{\ivsize\,[+0.046,\,+0.068]} & +0.054{\ivsize\,[+0.044,\,+0.065]}\\
Neighbourhood router & +0.008{\ivsize\,[+0.003,\,+0.012]} & +0.001{\ivsize\,[$-$0.001,\,+0.003]} & +0.005{\ivsize\,[$-$0.007,\,+0.019]} & +0.000{\ivsize\,[$-$0.014,\,+0.014]} & +0.003{\ivsize\,[$-$0.001,\,+0.009]} & +0.001{\ivsize\,[$-$0.003,\,+0.005]}\\
Predictive router & +0.021{\ivsize\,[+0.012,\,+0.030]} & +0.007{\ivsize\,[+0.004,\,+0.009]} & +0.016{\ivsize\,[+0.000,\,+0.034]} & +0.004{\ivsize\,[$-$0.014,\,+0.022]} & +0.012{\ivsize\,[+0.005,\,+0.019]} & +0.009{\ivsize\,[+0.003,\,+0.015]}\\
MF router & +0.016{\ivsize\,[+0.008,\,+0.025]} & +0.008{\ivsize\,[+0.005,\,+0.011]} & +0.013{\ivsize\,[$-$0.003,\,+0.031]} & +0.003{\ivsize\,[$-$0.016,\,+0.023]} & +0.010{\ivsize\,[+0.004,\,+0.017]} & +0.008{\ivsize\,[+0.001,\,+0.014]}\\
\bottomrule

%% file: tables/router_ablation_body.tex
\rowcolor{hrshade}HealthRouter (full) & 0.880 & -- & 2.55 & 60\\
\midrule
Single models ($s{=}1$) & 0.878 & $-$0.002\,$\approx$ & 3.00 & 69\\
Up to two ($s{=}2$) & 0.876 & $-$0.004\,$\blacktriangledown$ & 2.48 & 58\\
Up to three ($s{=}3$) & 0.879 & $-$0.001\,$\approx$ & 2.73 & 64\\
Up to four ($s{=}4$) & 0.879 & $-$0.001\,$\approx$ & 2.87 & 67\\
\midrule
Hard pick only & 0.875 & $-$0.004\,$\blacktriangledown$ & 1.61 & 40\\
Soft top-3 only & \textbf{0.881} & +0.002\,$\approx$ & 2.94 & 68\\
Geometric fusion & 0.879 & $-$0.001\,$\approx$ & 2.44 & 58\\
\midrule
Features: BiomedCLIP & 0.878 & $-$0.002\,$\approx$ & 2.44 & 59\\
Features: DINOv2-L & 0.871 & $-$0.009\,$\blacktriangledown$ & 2.84 & 66\\
Task identity (oracle) & 0.875 & $-$0.005\,$\approx$ & 2.62 & 61\\
\midrule
\rowcolor{hrshade}Task inferred from neighbours$^\ddagger$ & 0.880 & +0.000\,$\approx$ & 2.55 & 60\\
\midrule
MLP gate, collections & 0.853 & $-$0.027\,$\blacktriangledown$ & 2.50 & 56\\
MLP gate, single models & 0.869 & $-$0.010\,$\blacktriangledown$ & 4.60 & 96\\
\midrule
Distance fallback$^\dagger$ & 0.880 & 0.000\,$\approx$ & 2.69 & 62\\
\bottomrule

%% file: tables/router_external_pertask_body.tex
\textit{Clean} &&&&&\\
\textbf{HealthRouter} & 0.947{\ivsize\,[0.909,\,0.976]} & 0.982{\ivsize\,[0.974,\,0.989]} & 0.659{\ivsize\,[0.604,\,0.709]} & 0.483{\ivsize\,[0.423,\,0.542]} & 0.768\\
\textbf{Harness} & 0.931{\ivsize\,[0.889,\,0.966]} & 0.982{\ivsize\,[0.974,\,0.989]} & 0.633{\ivsize\,[0.578,\,0.687]} & 0.476{\ivsize\,[0.417,\,0.534]} & 0.755\\
HealthRouter + fallback$^\dagger$ & 0.947{\ivsize\,[0.909,\,0.976]} & 0.981{\ivsize\,[0.972,\,0.988]} & 0.659{\ivsize\,[0.604,\,0.709]} & 0.483{\ivsize\,[0.424,\,0.541]} & 0.768\\
Harness + fallback$^\dagger$ & 0.931{\ivsize\,[0.889,\,0.966]} & 0.981{\ivsize\,[0.972,\,0.988]} & 0.633{\ivsize\,[0.578,\,0.687]} & 0.477{\ivsize\,[0.418,\,0.536]} & 0.755\\
Uniform ensemble & 0.938{\ivsize\,[0.892,\,0.974]} & 0.983{\ivsize\,[0.975,\,0.990]} & 0.635{\ivsize\,[0.582,\,0.683]} & 0.475{\ivsize\,[0.419,\,0.534]} & 0.757\\
Stacking & 0.954{\ivsize\,[0.916,\,0.983]} & 0.984{\ivsize\,[0.976,\,0.990]} & 0.664{\ivsize\,[0.616,\,0.706]} & 0.490{\ivsize\,[0.434,\,0.549]} & 0.773\\
Greedy ens. selection & 0.939{\ivsize\,[0.900,\,0.972]} & 0.982{\ivsize\,[0.973,\,0.988]} & 0.674{\ivsize\,[0.622,\,0.722]} & 0.505{\ivsize\,[0.449,\,0.564]} & 0.775\\
Best single per task & 0.936{\ivsize\,[0.894,\,0.969]} & 0.978{\ivsize\,[0.970,\,0.985]} & 0.689{\ivsize\,[0.642,\,0.731]} & 0.517{\ivsize\,[0.456,\,0.575]} & 0.780\\
Soft MoE & 0.914{\ivsize\,[0.863,\,0.953]} & 0.977{\ivsize\,[0.968,\,0.985]} & 0.632{\ivsize\,[0.575,\,0.685]} & 0.468{\ivsize\,[0.411,\,0.524]} & 0.748\\
Sparse MoE & 0.884{\ivsize\,[0.825,\,0.933]} & 0.978{\ivsize\,[0.969,\,0.985]} & 0.652{\ivsize\,[0.597,\,0.703]} & 0.516{\ivsize\,[0.458,\,0.573]} & 0.757\\
\midrule
\textit{Grayscale} &&&&&\\
\textbf{HealthRouter} & 0.947{\ivsize\,[0.909,\,0.976]} & 0.980{\ivsize\,[0.971,\,0.987]} & 0.488{\ivsize\,[0.428,\,0.547]} & 0.483{\ivsize\,[0.423,\,0.542]} & 0.724\\
\textbf{Harness} & 0.931{\ivsize\,[0.889,\,0.966]} & 0.977{\ivsize\,[0.968,\,0.986]} & 0.530{\ivsize\,[0.474,\,0.584]} & 0.476{\ivsize\,[0.417,\,0.534]} & 0.728\\
HealthRouter + fallback$^\dagger$ & 0.947{\ivsize\,[0.909,\,0.976]} & 0.974{\ivsize\,[0.962,\,0.984]} & 0.488{\ivsize\,[0.428,\,0.547]} & 0.483{\ivsize\,[0.424,\,0.541]} & 0.723\\
Harness + fallback$^\dagger$ & 0.931{\ivsize\,[0.889,\,0.966]} & 0.970{\ivsize\,[0.958,\,0.981]} & 0.530{\ivsize\,[0.474,\,0.584]} & 0.477{\ivsize\,[0.418,\,0.536]} & 0.727\\
Uniform ensemble & 0.938{\ivsize\,[0.892,\,0.974]} & 0.981{\ivsize\,[0.973,\,0.988]} & 0.369{\ivsize\,[0.317,\,0.422]} & 0.475{\ivsize\,[0.419,\,0.534]} & 0.691\\
Stacking & 0.954{\ivsize\,[0.916,\,0.983]} & 0.984{\ivsize\,[0.977,\,0.991]} & 0.582{\ivsize\,[0.528,\,0.634]} & 0.490{\ivsize\,[0.434,\,0.549]} & 0.753\\
Greedy ens. selection & 0.939{\ivsize\,[0.900,\,0.972]} & 0.981{\ivsize\,[0.972,\,0.989]} & 0.168{\ivsize\,[0.117,\,0.222]} & 0.505{\ivsize\,[0.449,\,0.564]} & 0.648\\
Best single per task & 0.936{\ivsize\,[0.894,\,0.969]} & 0.977{\ivsize\,[0.968,\,0.984]} & 0.670{\ivsize\,[0.624,\,0.714]} & 0.517{\ivsize\,[0.456,\,0.575]} & 0.775\\
Soft MoE & 0.914{\ivsize\,[0.863,\,0.953]} & 0.968{\ivsize\,[0.956,\,0.978]} & 0.445{\ivsize\,[0.389,\,0.498]} & 0.468{\ivsize\,[0.411,\,0.524]} & 0.699\\
Sparse MoE & 0.884{\ivsize\,[0.825,\,0.933]} & 0.964{\ivsize\,[0.951,\,0.974]} & 0.411{\ivsize\,[0.356,\,0.468]} & 0.516{\ivsize\,[0.458,\,0.573]} & 0.694\\
\midrule
\textit{Blur} &&&&&\\
\textbf{HealthRouter} & 0.836{\ivsize\,[0.762,\,0.899]} & 0.986{\ivsize\,[0.978,\,0.992]} & 0.463{\ivsize\,[0.399,\,0.525]} & 0.478{\ivsize\,[0.423,\,0.537]} & 0.691\\
\textbf{Harness} & 0.797{\ivsize\,[0.713,\,0.871]} & 0.983{\ivsize\,[0.975,\,0.990]} & 0.457{\ivsize\,[0.394,\,0.520]} & 0.484{\ivsize\,[0.426,\,0.544]} & 0.680\\
HealthRouter + fallback$^\dagger$ & 0.872{\ivsize\,[0.806,\,0.929]} & 0.984{\ivsize\,[0.977,\,0.990]} & 0.468{\ivsize\,[0.406,\,0.530]} & 0.483{\ivsize\,[0.426,\,0.542]} & 0.702\\
Harness + fallback$^\dagger$ & 0.853{\ivsize\,[0.785,\,0.912]} & 0.981{\ivsize\,[0.973,\,0.988]} & 0.459{\ivsize\,[0.396,\,0.522]} & 0.475{\ivsize\,[0.417,\,0.533]} & 0.692\\
Uniform ensemble & 0.880{\ivsize\,[0.815,\,0.932]} & 0.984{\ivsize\,[0.976,\,0.990]} & 0.539{\ivsize\,[0.480,\,0.599]} & 0.482{\ivsize\,[0.424,\,0.541]} & 0.721\\
Stacking & 0.870{\ivsize\,[0.803,\,0.923]} & 0.985{\ivsize\,[0.978,\,0.991]} & 0.491{\ivsize\,[0.423,\,0.559]} & 0.481{\ivsize\,[0.423,\,0.540]} & 0.707\\
Greedy ens. selection & 0.857{\ivsize\,[0.786,\,0.915]} & 0.985{\ivsize\,[0.977,\,0.990]} & 0.564{\ivsize\,[0.506,\,0.617]} & 0.506{\ivsize\,[0.450,\,0.564]} & 0.728\\
Best single per task & 0.856{\ivsize\,[0.786,\,0.914]} & 0.978{\ivsize\,[0.969,\,0.985]} & 0.578{\ivsize\,[0.518,\,0.631]} & 0.513{\ivsize\,[0.456,\,0.574]} & 0.731\\
Soft MoE & 0.857{\ivsize\,[0.787,\,0.915]} & 0.977{\ivsize\,[0.968,\,0.985]} & 0.384{\ivsize\,[0.317,\,0.453]} & 0.497{\ivsize\,[0.443,\,0.557]} & 0.679\\
Sparse MoE & 0.859{\ivsize\,[0.789,\,0.917]} & 0.977{\ivsize\,[0.968,\,0.985]} & 0.394{\ivsize\,[0.320,\,0.466]} & 0.493{\ivsize\,[0.436,\,0.552]} & 0.681\\
\midrule
\textit{Low resolution} &&&&&\\
\textbf{HealthRouter} & 0.752{\ivsize\,[0.659,\,0.831]} & 0.984{\ivsize\,[0.976,\,0.989]} & 0.420{\ivsize\,[0.355,\,0.486]} & 0.484{\ivsize\,[0.427,\,0.540]} & 0.660\\
\textbf{Harness} & 0.741{\ivsize\,[0.643,\,0.829]} & 0.983{\ivsize\,[0.976,\,0.990]} & 0.410{\ivsize\,[0.343,\,0.478]} & 0.476{\ivsize\,[0.417,\,0.533]} & 0.652\\
HealthRouter + fallback$^\dagger$ & 0.875{\ivsize\,[0.813,\,0.925]} & 0.984{\ivsize\,[0.976,\,0.989]} & 0.426{\ivsize\,[0.362,\,0.493]} & 0.475{\ivsize\,[0.417,\,0.532]} & 0.690\\
Harness + fallback$^\dagger$ & 0.875{\ivsize\,[0.813,\,0.925]} & 0.983{\ivsize\,[0.975,\,0.989]} & 0.410{\ivsize\,[0.343,\,0.478]} & 0.470{\ivsize\,[0.415,\,0.527]} & 0.684\\
Uniform ensemble & 0.875{\ivsize\,[0.813,\,0.925]} & 0.983{\ivsize\,[0.976,\,0.989]} & 0.509{\ivsize\,[0.442,\,0.571]} & 0.467{\ivsize\,[0.412,\,0.525]} & 0.708\\
Stacking & 0.826{\ivsize\,[0.752,\,0.890]} & 0.986{\ivsize\,[0.979,\,0.992]} & 0.464{\ivsize\,[0.396,\,0.535]} & 0.487{\ivsize\,[0.427,\,0.545]} & 0.691\\
Greedy ens. selection & 0.759{\ivsize\,[0.669,\,0.838]} & 0.982{\ivsize\,[0.974,\,0.988]} & 0.438{\ivsize\,[0.376,\,0.505]} & 0.494{\ivsize\,[0.434,\,0.550]} & 0.668\\
Best single per task & 0.757{\ivsize\,[0.668,\,0.836]} & 0.972{\ivsize\,[0.961,\,0.980]} & 0.463{\ivsize\,[0.392,\,0.538]} & 0.497{\ivsize\,[0.439,\,0.558]} & 0.672\\
Soft MoE & 0.759{\ivsize\,[0.670,\,0.838]} & 0.971{\ivsize\,[0.960,\,0.979]} & 0.375{\ivsize\,[0.309,\,0.441]} & 0.524{\ivsize\,[0.467,\,0.583]} & 0.657\\
Sparse MoE & 0.769{\ivsize\,[0.682,\,0.845]} & 0.971{\ivsize\,[0.960,\,0.979]} & 0.368{\ivsize\,[0.296,\,0.440]} & 0.497{\ivsize\,[0.442,\,0.558]} & 0.651\\
\midrule
\textit{JPEG} &&&&&\\
\textbf{HealthRouter} & 0.665{\ivsize\,[0.569,\,0.759]} & 0.968{\ivsize\,[0.958,\,0.977]} & 0.205{\ivsize\,[0.123,\,0.288]} & 0.479{\ivsize\,[0.424,\,0.537]} & 0.579\\
\textbf{Harness} & 0.634{\ivsize\,[0.535,\,0.732]} & 0.958{\ivsize\,[0.944,\,0.970]} & 0.086{\ivsize\,[0.001,\,0.177]} & 0.461{\ivsize\,[0.406,\,0.517]} & 0.535\\
HealthRouter + fallback$^\dagger$ & 0.810{\ivsize\,[0.735,\,0.876]} & 0.962{\ivsize\,[0.950,\,0.972]} & 0.228{\ivsize\,[0.149,\,0.310]} & 0.462{\ivsize\,[0.405,\,0.520]} & 0.616\\
Harness + fallback$^\dagger$ & 0.810{\ivsize\,[0.735,\,0.876]} & 0.953{\ivsize\,[0.937,\,0.966]} & 0.108{\ivsize\,[0.019,\,0.193]} & 0.457{\ivsize\,[0.399,\,0.515]} & 0.582\\
Uniform ensemble & 0.810{\ivsize\,[0.735,\,0.876]} & 0.973{\ivsize\,[0.963,\,0.981]} & 0.441{\ivsize\,[0.373,\,0.510]} & 0.467{\ivsize\,[0.411,\,0.526]} & 0.673\\
Stacking & 0.712{\ivsize\,[0.617,\,0.798]} & 0.972{\ivsize\,[0.962,\,0.980]} & 0.104{\ivsize\,[0.049,\,0.157]} & 0.521{\ivsize\,[0.458,\,0.582]} & 0.577\\
Greedy ens. selection & 0.710{\ivsize\,[0.615,\,0.797]} & 0.971{\ivsize\,[0.961,\,0.979]} & 0.409{\ivsize\,[0.340,\,0.480]} & 0.534{\ivsize\,[0.473,\,0.594]} & 0.656\\
Best single per task & 0.715{\ivsize\,[0.620,\,0.801]} & 0.961{\ivsize\,[0.949,\,0.971]} & 0.377{\ivsize\,[0.301,\,0.451]} & 0.479{\ivsize\,[0.424,\,0.537]} & 0.633\\
Soft MoE & 0.706{\ivsize\,[0.610,\,0.800]} & 0.957{\ivsize\,[0.944,\,0.967]} & 0.011{\ivsize\,[$-$0.055,\,0.078]} & 0.448{\ivsize\,[0.391,\,0.501]} & 0.531\\
Sparse MoE & 0.805{\ivsize\,[0.724,\,0.874]} & 0.955{\ivsize\,[0.942,\,0.966]} & 0.072{\ivsize\,[0.019,\,0.125]} & 0.436{\ivsize\,[0.379,\,0.493]} & 0.567\\
\bottomrule

%% file: tables/router_general_body.tex
Best single (overall) & 0.937{\ivsize\,[0.928,\,0.945]} & 0.796{\ivsize\,[0.782,\,0.808]} & 0.843{\ivsize\,[0.834,\,0.852]} & 1.00 & $\blacktriangledown$\\
Best single per task & 0.936{\ivsize\,[0.927,\,0.944]} & 0.806{\ivsize\,[0.793,\,0.818]} & 0.865{\ivsize\,[0.858,\,0.873]} & 1.00 & $\blacktriangledown$\\
Best single per task (OOF) & 0.940{\ivsize\,[0.930,\,0.949]} & 0.813{\ivsize\,[0.799,\,0.825]} & 0.864{\ivsize\,[0.856,\,0.872]} & 1.00 & $\blacktriangledown$\\
Uniform ensemble & 0.962{\ivsize\,[0.955,\,0.969]} & 0.821{\ivsize\,[0.807,\,0.834]} & 0.875{\ivsize\,[0.867,\,0.884]} & 10.00 & $\blacktriangledown$\\
Stacking & \textbf{0.966}{\ivsize\,[0.959,\,0.973]} & 0.802{\ivsize\,[0.788,\,0.815]} & 0.879{\ivsize\,[0.871,\,0.887]} & 10.00 & $\blacktriangledown$\\
Greedy ens. selection & 0.960{\ivsize\,[0.952,\,0.967]} & 0.830{\ivsize\,[0.817,\,0.842]} & 0.881{\ivsize\,[0.873,\,0.889]} & 3.15 & $\blacktriangledown$\\
LogME top-$k$ & 0.956{\ivsize\,[0.948,\,0.964]} & 0.831{\ivsize\,[0.817,\,0.842]} & 0.878{\ivsize\,[0.870,\,0.886]} & 2.93 & $\blacktriangledown$\\
Modality, supervised & 0.960{\ivsize\,[0.952,\,0.967]} & 0.830{\ivsize\,[0.817,\,0.842]} & 0.878{\ivsize\,[0.870,\,0.887]} & 3.40 & $\blacktriangledown$\\
Modality, sup. (OOF) & 0.960{\ivsize\,[0.952,\,0.967]} & \textbf{0.833}{\ivsize\,[0.819,\,0.844]} & 0.881{\ivsize\,[0.873,\,0.889]} & 3.73 & $\blacktriangledown$\\
Modality, zero-shot & 0.958{\ivsize\,[0.950,\,0.966]} & 0.827{\ivsize\,[0.814,\,0.839]} & 0.877{\ivsize\,[0.869,\,0.886]} & 3.40 & $\blacktriangledown$\\
Soft MoE & 0.951{\ivsize\,[0.943,\,0.959]} & 0.813{\ivsize\,[0.800,\,0.825]} & 0.875{\ivsize\,[0.867,\,0.882]} & 10.00 & $\blacktriangledown$\\
Sparse MoE & 0.947{\ivsize\,[0.939,\,0.955]} & 0.806{\ivsize\,[0.793,\,0.818]} & 0.869{\ivsize\,[0.861,\,0.877]} & 2.40 & $\blacktriangledown$\\
KNORA-U & 0.957{\ivsize\,[0.949,\,0.965]} & 0.810{\ivsize\,[0.796,\,0.822]} & 0.855{\ivsize\,[0.846,\,0.863]} & 9.71 & $\blacktriangledown$\\
KNORA-E & 0.945{\ivsize\,[0.936,\,0.952]} & 0.774{\ivsize\,[0.760,\,0.787]} & 0.824{\ivsize\,[0.815,\,0.832]} & 5.59 & $\blacktriangledown$\\
META-DES & 0.961{\ivsize\,[0.953,\,0.968]} & 0.803{\ivsize\,[0.789,\,0.816]} & 0.840{\ivsize\,[0.831,\,0.848]} & 10.00 & $\blacktriangledown$\\
Neighbourhood router & 0.959{\ivsize\,[0.952,\,0.966]} & 0.829{\ivsize\,[0.816,\,0.840]} & 0.881{\ivsize\,[0.873,\,0.889]} & 3.20 & $\approx$\\
Predictive router & 0.961{\ivsize\,[0.953,\,0.968]} & 0.824{\ivsize\,[0.810,\,0.836]} & 0.877{\ivsize\,[0.868,\,0.885]} & 4.73 & $\blacktriangledown$\\
MF router & 0.958{\ivsize\,[0.950,\,0.965]} & 0.823{\ivsize\,[0.809,\,0.835]} & 0.878{\ivsize\,[0.869,\,0.887]} & 4.73 & $\blacktriangledown$\\
\midrule
\textbf{HealthRouter} & 0.960{\ivsize\,[0.953,\,0.967]} & 0.827{\ivsize\,[0.813,\,0.839]} & \textbf{0.884}{\ivsize\,[0.876,\,0.892]} & 2.96 & --\\
\textbf{Harness} & 0.958{\ivsize\,[0.951,\,0.965]} & 0.829{\ivsize\,[0.816,\,0.841]} & 0.880{\ivsize\,[0.871,\,0.888]} & 2.05 & $\blacktriangledown$\\
HR, task voted$^\ddagger$ & 0.957{\ivsize\,[0.950,\,0.965]} & 0.800{\ivsize\,[0.785,\,0.812]} & 0.879{\ivsize\,[0.871,\,0.887]} & 2.96 & $\blacktriangledown$\\
\bottomrule

%% file: tables/router_pool_body.tex
ConvNeXt-T & G & 6.1 & 0.911 & 0.949 & 0.821 & 0.661 & 15\\
Phikon & D & 9.3 & 0.920 & 0.986 & 0.777 & 0.668 & 57\\
Mammo-CLIP & D & 9.8 & 0.909 & 0.840 & $-$0.001 & \textbf{0.676} & 10\\
SigLIP~2-B & G & 10.1 & 0.922 & 0.932 & 0.794 & 0.650 & 18\\
RAD-DINO & D & 12.1 & \textbf{0.964} & 0.910 & 0.725 & 0.594 & 19\\
DINOv2-B & G & 14.4 & 0.915 & 0.942 & \textbf{0.846} & 0.634 & 16\\
BiomedCLIP & B & 15.8 & 0.923 & 0.944 & 0.781 & 0.657 & 16\\
RETFound & D & 35.4 & 0.922 & 0.934 & 0.841 & 0.626 & 23\\
Phikon-v2 & D & 35.9 & 0.921 & \textbf{0.988} & 0.771 & 0.661 & 59\\
DINOv2-L & G & 41.1 & 0.907 & 0.951 & 0.837 & 0.636 & 23\\
\bottomrule

%% file: tables/supp_candidates_body.tex
ConvNeXt-T & 6.1 & 0.911{\ivsize\,[0.889,\,0.932]} & 0.949{\ivsize\,[0.939,\,0.957]} & 0.821{\ivsize\,[0.790,\,0.849]} & 0.661{\ivsize\,[0.621,\,0.701]} & 0.835{\ivsize\,[0.822,\,0.849]}\\
Phikon & 9.3 & 0.920{\ivsize\,[0.899,\,0.939]} & 0.986{\ivsize\,[0.982,\,0.990]} & 0.777{\ivsize\,[0.737,\,0.812]} & 0.668{\ivsize\,[0.629,\,0.705]} & 0.838{\ivsize\,[0.824,\,0.852]}\\
Mammo-CLIP & 9.8 & 0.909{\ivsize\,[0.886,\,0.931]} & 0.840{\ivsize\,[0.824,\,0.856]} & $-$0.001{\ivsize\,[$-$0.004,\,0.000]} & 0.676{\ivsize\,[0.636,\,0.714]} & 0.606{\ivsize\,[0.594,\,0.618]}\\
SigLIP~2-B & 10.1 & 0.922{\ivsize\,[0.901,\,0.942]} & 0.932{\ivsize\,[0.921,\,0.942]} & 0.794{\ivsize\,[0.762,\,0.824]} & 0.650{\ivsize\,[0.610,\,0.690]} & 0.824{\ivsize\,[0.811,\,0.838]}\\
RAD-DINO & 12.1 & 0.964{\ivsize\,[0.952,\,0.975]} & 0.910{\ivsize\,[0.897,\,0.921]} & 0.725{\ivsize\,[0.682,\,0.762]} & 0.594{\ivsize\,[0.554,\,0.635]} & 0.798{\ivsize\,[0.783,\,0.812]}\\
DINOv2-B & 14.4 & 0.915{\ivsize\,[0.894,\,0.936]} & 0.942{\ivsize\,[0.932,\,0.952]} & 0.846{\ivsize\,[0.816,\,0.875]} & 0.634{\ivsize\,[0.591,\,0.676]} & 0.835{\ivsize\,[0.820,\,0.849]}\\
BiomedCLIP & 15.8 & 0.923{\ivsize\,[0.903,\,0.942]} & 0.944{\ivsize\,[0.934,\,0.953]} & 0.781{\ivsize\,[0.750,\,0.811]} & 0.657{\ivsize\,[0.616,\,0.698]} & 0.826{\ivsize\,[0.811,\,0.841]}\\
RETFound & 35.4 & 0.922{\ivsize\,[0.901,\,0.941]} & 0.934{\ivsize\,[0.924,\,0.944]} & 0.841{\ivsize\,[0.814,\,0.867]} & 0.626{\ivsize\,[0.586,\,0.666]} & 0.831{\ivsize\,[0.817,\,0.844]}\\
Phikon-v2 & 35.9 & 0.921{\ivsize\,[0.900,\,0.941]} & 0.988{\ivsize\,[0.984,\,0.992]} & 0.771{\ivsize\,[0.734,\,0.805]} & 0.661{\ivsize\,[0.621,\,0.703]} & 0.835{\ivsize\,[0.821,\,0.850]}\\
DINOv2-L & 41.1 & 0.907{\ivsize\,[0.884,\,0.929]} & 0.951{\ivsize\,[0.942,\,0.959]} & 0.837{\ivsize\,[0.808,\,0.865]} & 0.636{\ivsize\,[0.594,\,0.677]} & 0.833{\ivsize\,[0.819,\,0.847]}\\
\midrule
\multicolumn{2}{@{}l}{Another candidate better on the image (\%)} & 64.8 & 62.5 & 87.0 & 89.7 & 70.8\\
\midrule
Oracle (uses the label) & 24 & 0.999{\ivsize\,[0.998,\,1.000]} & 1.000{\ivsize\,[0.999,\,1.000]} & 0.925{\ivsize\,[0.901,\,0.946]} & 0.995{\ivsize\,[0.992,\,0.997]} & 0.980{\ivsize\,[0.974,\,0.985]}\\
\bottomrule

%% file: tables/supp_sweeps_body.tex
$\lambda{=}0$ & 0.880{\ivsize\,[0.869,\,0.891]} & 2.55 & 60\\
$\lambda{=}0.05$ & 0.879{\ivsize\,[0.868,\,0.890]} & 2.71 & 62\\
$\lambda{=}0.1$ & 0.879{\ivsize\,[0.868,\,0.890]} & 2.46 & 56\\
$\lambda{=}0.2$ & 0.878{\ivsize\,[0.867,\,0.889]} & 2.51 & 54\\
$\lambda{=}0.5$ & 0.876{\ivsize\,[0.865,\,0.887]} & 2.31 & 47\\
$\lambda{=}1$ & 0.873{\ivsize\,[0.862,\,0.884]} & 1.95 & 40\\
$\lambda{=}2$ & 0.873{\ivsize\,[0.862,\,0.884]} & 1.96 & 37\\
\midrule
$\theta{=}0.5$ & 0.871{\ivsize\,[0.859,\,0.881]} & 1.04 & 28\\
$\theta{=}0.6$ & 0.873{\ivsize\,[0.862,\,0.884]} & 1.28 & 32\\
$\theta{=}0.7$ & 0.874{\ivsize\,[0.862,\,0.885]} & 1.50 & 36\\
$\theta{=}0.8$ & 0.875{\ivsize\,[0.864,\,0.887]} & 1.64 & 39\\
$\theta{=}0.9$ & 0.879{\ivsize\,[0.867,\,0.891]} & 1.92 & 45\\
$\theta{=}0.95$ & 0.879{\ivsize\,[0.867,\,0.890]} & 2.12 & 49\\
$\theta{=}0.99$ & 0.877{\ivsize\,[0.865,\,0.889]} & 2.59 & 59\\
$\theta{=}1.01$ & 0.877{\ivsize\,[0.865,\,0.888]} & 3.13 & 70\\
\midrule
Harness, per-image order & 0.877{\ivsize\,[0.866,\,0.889]} & 1.81 & 43\\
Harness, fixed per-task order & 0.869{\ivsize\,[0.857,\,0.881]} & 1.82 & 38\\
\bottomrule

%% file: tables/supp_labelfree_body.tex
In distribution (4 tasks) & HealthRouter & 99.98 (2/11514) & 0.880 & 0.880 & +0.000{\ivsize\,[+0.000,\,+0.000]}\\
In distribution (4 tasks) & Harness & 99.98 (2/11514) & 0.877 & 0.877 & +0.000\\
\midrule
Six tasks (+ EuroSAT, DTD) & HealthRouter & 98.73 (313/24564) & 0.884 & 0.879 & $-$0.005{\ivsize\,[$-$0.006,\,$-$0.004]}\\
Six tasks (+ EuroSAT, DTD) & Harness & 98.73 (313/24564) & 0.880 & 0.876 & $-$0.004\\
\midrule
External, Clean & HealthRouter & 99.85 & 0.768 & 0.768 & +0.000{\ivsize\,[+0.000,\,+0.001]}\\
External, Grayscale & HealthRouter & 99.61 & 0.724 & 0.722 & $-$0.002{\ivsize\,[$-$0.006,\,+0.001]}\\
External, Blur & HealthRouter & 99.12 & 0.691 & 0.689 & $-$0.002{\ivsize\,[$-$0.011,\,+0.008]}\\
External, Low resolution & HealthRouter & 98.83 & 0.660 & 0.659 & $-$0.001{\ivsize\,[$-$0.012,\,+0.011]}\\
External, JPEG & HealthRouter & 97.22 & 0.579 & 0.582 & +0.003{\ivsize\,[$-$0.018,\,+0.023]}\\
\bottomrule

%% file: tables/supp_taskinf_body.tex
Clean & 97.8 & 100.0 & 100.0 & 100.0 & 99.9\\
Grayscale & 97.8 & 99.7 & 99.6 & 100.0 & 99.6\\
Blur & 87.0 & 100.0 & 100.0 & 100.0 & 99.1\\
Low resolution & 82.6 & 100.0 & 100.0 & 100.0 & 98.8\\
JPEG & 60.1 & 99.9 & 100.0 & 99.7 & 97.2\\
\bottomrule

%% file: tables/supp_difficulty_body.tex
Chest X-ray & 68 & 0.061{\ivsize\,[0.048,\,0.074]} & 0.199{\ivsize\,[0.169,\,0.231]} & 0.174 & 0.438 & 0.469{\ivsize\,[0.431,\,0.506]}\\
Pathology & 87 & 0.025{\ivsize\,[0.021,\,0.029]} & 0.180{\ivsize\,[0.152,\,0.207]} & 0.097 & 0.394 & 0.363{\ivsize\,[0.341,\,0.389]}\\
Fundus & 52 & 0.074{\ivsize\,[0.057,\,0.093]} & 0.386{\ivsize\,[0.352,\,0.419]} & 0.278 & 0.998 & 0.594{\ivsize\,[0.554,\,0.634]}\\
Mammography & 17 & 0.248{\ivsize\,[0.203,\,0.298]} & 0.390{\ivsize\,[0.367,\,0.416]} & 0.542 & 0.656 & 0.136{\ivsize\,[0.088,\,0.186]}\\
\bottomrule

%% file: tables/supp_gain_body.tex
Chest X-ray & 1{,}986 & +0.022{\ivsize\,[+0.010,\,+0.035]} & +0.035{\ivsize\,[$-$0.019,\,+0.087]}\\
Pathology & 6{,}000 & +0.006{\ivsize\,[+0.000,\,+0.012]} & $-$0.062{\ivsize\,[$-$0.091,\,$-$0.033]}\\
Fundus & 1{,}686 & +0.049{\ivsize\,[+0.028,\,+0.071]} & $-$0.009{\ivsize\,[$-$0.056,\,+0.040]}\\
Mammography & 1{,}842 & +0.019{\ivsize\,[+0.008,\,+0.030]} & +0.053{\ivsize\,[$-$0.002,\,+0.098]}\\
\midrule
Pooled & 11{,}514 & -- & +0.018{\ivsize\,[$-$0.003,\,+0.040]}\\
\bottomrule

%% file: tables/router_external_body.tex
Best single (overall) & 0.644 & 0.648 & 0.548 & 0.517 & 0.487 & 0.569\\
Best single per task & \textbf{0.780} & \textbf{0.775} & 0.731 & 0.672 & 0.633 & \textbf{0.718}\\
Best single per task (OOF) & 0.750 & 0.608 & 0.658 & 0.626 & 0.580 & 0.644\\
Uniform ensemble & 0.757 & 0.691 & 0.721 & \textbf{0.708} & \textbf{0.673} & 0.710\\
Stacking & 0.773 & 0.753 & 0.707 & 0.691 & 0.577 & 0.700\\
Greedy ens. selection & 0.775 & 0.648 & 0.728 & 0.668 & 0.656 & 0.695\\
LogME top-$k$ & 0.771 & 0.684 & 0.718 & 0.681 & 0.637 & 0.698\\
Modality, supervised & 0.754 & 0.726 & 0.715 & 0.692 & 0.627 & 0.703\\
Modality, sup. (OOF) & 0.778 & 0.689 & \textbf{0.732} & 0.691 & 0.638 & 0.706\\
Modality, zero-shot & 0.753 & 0.723 & 0.717 & 0.685 & 0.644 & 0.704\\
Soft MoE & 0.748 & 0.699 & 0.679 & 0.657 & 0.531 & 0.663\\
Sparse MoE & 0.757 & 0.694 & 0.681 & 0.651 & 0.567 & 0.670\\
KNORA-U & 0.757 & 0.704 & 0.716 & 0.682 & 0.640 & 0.700\\
KNORA-E & 0.720 & 0.663 & 0.644 & 0.579 & 0.520 & 0.625\\
META-DES & 0.722 & 0.665 & 0.678 & 0.661 & 0.584 & 0.662\\
Neighbourhood router & 0.751 & 0.725 & 0.672 & 0.650 & 0.539 & 0.668\\
Predictive router & 0.759 & 0.683 & 0.682 & 0.610 & 0.553 & 0.657\\
MF router & 0.760 & 0.699 & 0.695 & 0.649 & 0.631 & 0.687\\
\midrule
\rowcolor{hrshade}\textbf{HealthRouter} & 0.768 & 0.724 & 0.691 & 0.660 & 0.579 & 0.684\\
\rowcolor{hrshade}\textbf{Harness} & 0.755 & 0.728 & 0.680 & 0.652 & 0.535 & 0.670\\
\rowcolor{hrshade}HealthRouter, task inferred$^\ddagger$ & 0.768 & 0.722 & 0.689 & 0.659 & 0.582 & 0.684\\
\rowcolor{hrshade}\quad{\footnotesize rank of HealthRouter (of 20)} & 6 & 6 & 11 & 11 & 12 & \\
\midrule
HealthRouter + fallback$^\dagger$ & 0.768 & 0.723 & 0.702 & 0.690 & 0.616 & 0.700\\
Harness + fallback$^\dagger$ & 0.755 & 0.727 & 0.692 & 0.684 & 0.582 & 0.688\\
\bottomrule

%% file: sections/supp_benchmark_method.tex
\section{Evaluation suite: Encoder Grid, Routing Registry and Abstention}
\label{sec:supp_bench_method}

This section documents the benchmark that preceded the router and that the main text reuses as an evaluation suite: a five-lane routing task, retained skill, the metric that prices a wrong route, and three protocols, one per question.

\begin{figure}[t]
  \centering
  \includegraphics[width=\columnwidth]{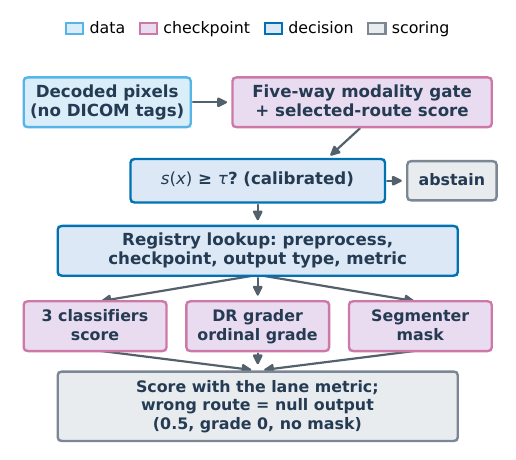}
  \caption{The routing path. The gate reads pixels. It abstains below a threshold $\tau$ chosen on a disjoint calibration half. Otherwise it sends the image to one independently trained checkpoint with its own preprocessing, output type $\mathcal{Y}$ and metric $\mu$. A wrong route yields a null output, which the lane's own metric then scores.}
  \label{fig:pipeline}
\end{figure}

\paragraph{Task: lane routing.}
A registry holds $K{=}5$ lanes: chest radiography, colonoscopy, histopathology, colour fundus and mammography. Lane $m$ is a tuple $\mathcal{E}[m]=(P_m,f_{\theta_m},\mathcal{Y}_m,\mu_m)$: preprocessing, an independently trained checkpoint, an output type (score, ordinal grade or pixel mask) and the lane's native metric. A router, which we call a gate, maps decoded pixels to probabilities $p(m\mid x)$. It dispatches $x$ to $\hat m(x)=\arg\max_m p(m\mid x)$ and may abstain when $s(x)=\max_m p(m\mid x)<\tau$. Lanes differ in $\mathcal{Y}_m$, so a wrong route does not degrade an output. It produces one in the wrong space, such as a malignancy score for a colonoscopy frame. \Cref{fig:pipeline} shows the path.

\paragraph{Retained skill: a new dispatch-aware metric.}
Gate accuracy and lane accuracy are usually reported apart. Retained skill, our new metric, scores the two together. For lane $m$ with external items $\mathcal{D}_m$, let $U_m(S)$ be the lane metric when the items in $S\subseteq\mathcal{D}_m$ get the specialist's output and all others get a null output (score $0.5$, grade $0$, empty mask). Then
\begin{equation}
R_m=\frac{U_m(S_{\text{gate}})-U_m(\varnothing)}{U_m(\mathcal{D}_m)-U_m(\varnothing)},\qquad
\bar R=\frac{1}{K}\sum_{m} R_m,
\label{eq:retained}
\end{equation}
where $S_{\text{gate}}$ holds the items the gate sends to lane $m$ without abstaining. $R_m{=}1$ means routing costs the lane nothing. $R_m{=}0$ means the lane might as well be switched off. $R_m$ is unitless, so it averages across AUROC, quadratic-weighted kappa (QWK) and Dice lanes. For Dice, $R_m$ is exactly the served fraction weighted by per-item quality. For AUROC and QWK it also depends on which items are lost, so it is not a restatement of gate accuracy.

\paragraph{Q1 encoder benchmark: one pixel budget for all ten encoders.}
For each of four classification pools we fix the items, the folds and the head, and change only a frozen encoder (\cref{tab:grid}). Every package gets the same square-resized pixels at $224$ or $448$\,px, with only its own channel normalisation. This removes the input-resolution confound of each package's released processor (RAD-DINO's uses 518\,px, DINOv2's 224\,px). The head is a standardised logistic regression. Its $C$ is chosen from $\{10^{-3},10^{-2},10^{-1},1\}$ by inner 3-fold cross-validation on the training folds only. Five stratified folds are repeated over three seeds, and the out-of-fold probabilities are averaged. The ten packages come from three families. Generic: ImageNet ConvNeXt-T, DINOv2-B/L and SigLIP\,2-B \citep{liu2022convnet,oquab2023dinov,tschannen2025siglip}. Universal biomedical: BiomedCLIP \citep{zhang2023biomedclip}. In-domain, one or two per pool: RAD-DINO for chest, Phikon and Phikon-v2 for pathology, RETFound for fundus, Mammo-CLIP for mammography \citep{perezgarcia2024exploring,filiot2023scaling,filiot2024phikon,zhou2023foundation,ghosh2024mammo}. The pools are Shenzhen TB (662 images) \citep{s2014two}, a balanced 2{,}000-patch subsample of the PatchCamelyon test split \citep{veeling2018rotation}, a 562-image APTOS holdout and a 614-image CBIS-DDSM test mirror \citep{lee2017curated}. The last two are exact-deduplicated against their training splits.

\paragraph{Q2 routing registry: five external cohorts, four shifts.}
Each lane is tested on a cohort outside its specialist's and the gate's training data. For four lanes this cohort comes from a different institution. For pathology, the WILDS release does not name its hospitals, so the held-out hospital may coincide with one of PatchCamelyon's two sources. The cohorts are Montgomery (138 radiographs) \citep{s2014two}, CVC-ClinicDB (612 frames) \citep{d2017benchmark}, 1{,}000 balanced patches from the out-of-distribution test hospital of Camelyon17-WILDS \citep{bandi2019detection,koh2020wilds}, IDRiD (516 graded fundus images) \citep{porwal2018indian}, and 396 biopsy-labelled MLO mammograms from CMMD \citep{cai2023online}. The five specialists are the supplied frozen checkpoints: ConvNeXt-T classifiers and a YOLOv8 segmenter, run at their native resolutions. We compare four gates. The supervised gate is the supplied ConvNeXt-T. The frozen probe is a logistic probe on frozen ImageNet features. The gray-augmented probe is the same probe trained with grayscale copies of its training images. Zero-shot BiomedCLIP uses one text prompt per lane and no routing labels at all. We perturb the gate input with four acquisition shifts: grayscale, Gaussian blur, $64$\,px down-and-up sampling, and JPEG quality 10. Only the gate input changes. The specialists stay byte-identical across conditions, so any change in $\bar R$ is caused by routing. Each specialist runs once on its own cohort, and the gate's decisions select which of those outputs are served. A misrouted item scores as the null output in its own lane. This gives the same $R_m$ as passing it through the wrong specialist, but we do not score what the wrong specialist returns.

\paragraph{Q3 abstention test: calibrated thresholds and out-of-scope inputs.}
We split the external items 50/50 into calibration and test halves by group (patient, breast, frame block or patch block) within each lane. On the calibration half we choose $\tau$ by Learn-then-Test \citep{angelopoulos2021learn}. Over a fixed grid of 100 thresholds, a value is certified when its one-sided Clopper--Pearson bound on the selective misroute rate is at most $\alpha{=}0.02$, at level $\delta{=}0.05$ Bonferroni-corrected over the grid. We use the lowest certified value. Coverage, risk and $\bar R$ are then read off the untouched test half. We calibrate on clean inputs or on the shifted condition, and deploy under clean, grayscale or JPEG inputs. Finally, we show three of the gates (supervised, frozen probe and zero-shot) images from two modalities that have no lane, breast ultrasound and dermoscopy. We compare softmax confidence with a $k$-nearest-neighbour feature-distance check.

\paragraph{Uncertainty.}
Intervals are stratified item bootstraps on fixed items (2{,}000 draws), paired when two arms share items. Grid contrasts carry Holm-adjusted $p$-values over the 28 contrasts at each resolution (seven per domain). Intervals cover evaluation-item noise only, not retraining or population variability.

%% file: sections/supp_benchmark_results.tex
\section{Evaluation suite: Results}
\label{sec:supp_bench_results}

Each track of the evaluation suite answers one question with a measured finding: no single encoder replaces the specialists (Q1), routing fails in single lanes that accuracy hides (Q2), and a calibrated threshold controls misroutes (Q3).

\begin{table*}[t]
\centering
\footnotesize
\setlength{\tabcolsep}{4.2pt}
\caption{One pixel budget, ten frozen encoders, four modalities. Every package sees the same square pixels at 224 or 448\,px. Items, folds (five, repeated over three seeds) and the tuned linear head are fixed, so only the encoder changes. Seed-averaged out-of-fold AUROC (chest, pathology, mammography) or QWK (fundus). \textbf{Bold}: best in column (ties at three decimals are all bold; comparisons use unrounded values). \underline{Underlined}: the in-domain foundation model of that column. Spreads, bootstrap probabilities of being best and every contrast are in \cref{sec:supp_matched_grid}.}
\label{tab:grid}
\input{tables/grid_tabular}
\end{table*}

\begin{table}[t]
\centering
\scriptsize
\setlength{\tabcolsep}{2.2pt}
\caption{Each in-domain encoder against its closest generic counterpart, in its home domain. Paired item-bootstrap difference [95\% CI]; $\star$: Holm-adjusted $p{<}0.05$ over the 28 contrasts at that resolution.}
\label{tab:contrast}
\begin{tabular}{@{}llll@{}}
\toprule
Domain & Contrast & 224\,px [95\% CI] & 448\,px \\
\midrule
\input{tables/contrast_body}
\end{tabular}
\end{table}

\subsection{Q1: In-domain encoders and their limits}
\label{sec:q1}

\Cref{tab:grid} changes only the encoder. \Cref{tab:contrast} pairs each in-domain model with its closest generic counterpart.

\paragraph{Home-domain lead.}
RAD-DINO is the best chest encoder at both resolutions, with bootstrap probability 1.0 of being best. DINOv2-B shares its ViT-B/14 backbone and self-distillation objective. Against it, RAD-DINO gains +0.050 AUROC [+0.030, +0.071] at 224\,px and +0.050 [+0.031, +0.069] at 448\,px (Holm $p{=}0.014$). In pathology both Phikon models beat every generic encoder. Phikon gains +0.041 [+0.033, +0.049] over DINOv2-B. Phikon-v2 gains +0.027 [+0.020, +0.034] over DINOv2-L, which matches its architecture and objective. Neither margin is a scale effect: DINOv2-L moves chest AUROC by 0.000 over DINOv2-B and pathology by +0.013.

\paragraph{Weak in-domain models.}
On fundus RETFound ties the generic encoders: RETFound $-$ DINOv2-L $=$ +0.008 [$-0.025$, +0.041] at 224\,px. The probability of being best is split between DINOv2-B (0.43) and RETFound (0.35). On mammography every encoder scores between 0.632 and 0.726 AUROC. Mammo-CLIP does not beat ImageNet ConvNeXt ($-0.002$ [$-0.050$, +0.047]). No package has a significant advantage after Holm correction.

\paragraph{Out-of-domain loss.}
RAD-DINO loses to DINOv2-B on pathology ($-0.032$) and fundus ($-0.087$). Phikon loses on fundus ($-0.067$), RETFound on pathology ($-0.020$) and Mammo-CLIP on fundus, all at Holm $p{\le}0.03$. Phikon-v2 is the exception, with no significant loss outside pathology. On mammography a pathology encoder scores highest at both resolutions (Phikon at 224\,px, Phikon-v2 at 448\,px), though no mammography contrast survives Holm correction. BiomedCLIP, trained on biomedical figures from every modality, leads in no column and never differs significantly from the generic SigLIP\,2. The best universal choice among the ten (RETFound) trails the per-domain best by 0.047 in its worst domain at 224\,px (0.052 at 448\,px). ImageNet ConvNeXt-T is a close second (0.047 and 0.055), and every other package trails by more. A lane selector that picks per domain pays nothing by construction.

\begin{table}[t]
\centering
\scriptsize
\setlength{\tabcolsep}{3pt}
\caption{The chest attribution under released processors (RAD-DINO 518\,px, DINOv2-B 224\,px) and at matched square resolutions (px). Shenzhen TB AUROC with the tuned, seed-repeated head; the released-preprocessing protocol with an untuned head reported +0.0769.}
\label{tab:chestres}
\begin{tabular}{@{}lccl@{}}
\toprule
Input & RAD-DINO & DINOv2-B & $\Delta$ [95\% CI] \\
\midrule
\input{tables/chest_compact_body}
\end{tabular}
\end{table}

\paragraph{Pretraining versus protocol.}
An earlier protocol (\cref{sec:app_grid}) fed each package through its own released processor, RAD-DINO at 518\,px and DINOv2-B at 224\,px, with an untuned head. It measured a RAD-DINO $-$ DINOv2-B gain of +0.0769. Our tuned, seed-repeated head on the same released inputs gives +0.058 [+0.040, +0.078]. With identical pixels for both encoders, the gain is +0.050, +0.044, +0.050 and +0.052 at 224, 336, 448 and 518\,px, and every interval excludes zero (\cref{tab:chestres}). Most of the shrinkage comes from tuning the head and the rest from equal pixel budgets. So about a third of the original contrast was protocol, not pretraining. The pretraining effect is real, and the matched protocol measures it without the inflation that an untuned head and unequal input resolution add.

\paragraph{Fine-tuning check.}
We fine-tune ImageNet ConvNeXt-T, DINOv2-B and RAD-DINO end to end on the same chest and fundus folds at 224\,px (one recipe for all, last epoch scored, \cref{sec:supp_finetune}). The conclusions hold. On chest radiographs RAD-DINO reaches 0.979 AUROC against 0.918 for DINOv2-B, a gain of +0.062 [+0.043, +0.081]. On fundus it trails DINOv2-B by $-0.073$ [$-0.116$, $-0.033$] QWK. On these two domains, with one recipe and one fold seed, the frozen-probe ranking is not an artefact of freezing.

\begin{table}[t]
\centering
\scriptsize
\setlength{\tabcolsep}{2.2pt}
\caption{Five-lane dispatch on 2{,}662 external items. Each cell: route accuracy / macro retained skill $\bar R$. Shifts change the gate input only, so the five specialists are byte-identical across columns. Blur is in \cref{tab:supp_dispatch_lanes}.}
\label{tab:dispatch}
\begin{tabular}{@{}lcccc@{}}
\toprule
Gate & Clean & Gray & Low-res & JPEG \\
\midrule
\input{tables/dispatch_body}
\end{tabular}
\end{table}

\begin{table}[t]
\centering
\scriptsize
\setlength{\tabcolsep}{2.4pt}
\caption{Abstention threshold chosen on a disjoint calibration half (Learn-then-Test, $\alpha{=}0.02$, $\delta{=}0.05$) and scored on the test half. Risk: misroute rate among dispatched test items.}
\label{tab:abstention}
\begin{tabular}{@{}lllrrrcrr@{}}
\toprule
Gate & Cal. & Dep. & $\tau$ & Cov. & Risk & ${\le}\alpha$ & $\bar R_0$ & $\bar R_\tau$ \\
\midrule
\input{tables/abstention_body}
\end{tabular}
\end{table}
\subsection{Q2: Retained skill and gate robustness}
\label{sec:q2}

\paragraph{Clean inputs.}
On the 2{,}662 external items every gate routes at least 0.998 of items correctly and keeps $\bar R\ge0.999$ (\cref{tab:dispatch}). The supervised gate makes one error. The specialists themselves transfer unevenly, from 0.991 AUROC on the Camelyon17 hospital to 0.601 on CMMD mammograms (\cref{tab:supp_cohorts}). That is the denominator of $R_m$, not a routing cost.

\begin{figure}[t]
\centering
\includegraphics[width=\columnwidth]{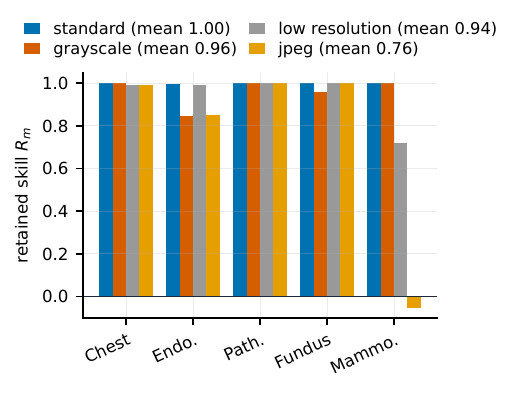}
\caption{Per-lane retained skill $R_m$ of the supervised gate (legend: condition and macro $\bar R$). Each shift empties a different lane. Grayscale costs colonoscopy, JPEG and down-sampling cost mammography, and chest and pathology are nearly untouched.}
\label{fig:lanes}
\end{figure}

\paragraph{Lane failures under shift.}
Under the four shifts the supervised gate keeps route accuracy between 0.817 and 0.964, yet the loss lands in single lanes. JPEG nearly empties the mammography lane. With no error raised, the gate sends 383 of 396 mammograms to the pathology lane, only 0.033 are served, and that lane's $R_m$ falls to $-0.055$. The few mammograms that reach the specialist score worse than no output at all, and $\bar R$ falls to 0.757 (\cref{fig:lanes}). Grayscale sends 92 colonoscopy frames to the mammography lane, as in the earlier two-lane protocol (\cref{sec:app_cascade}).

\paragraph{Retained skill versus accuracy.} The frozen probe is more accurate under grayscale than under JPEG (0.956 vs 0.946) but keeps less skill (0.941 vs 0.948). In the mammography lane, down-sampling serves 0.485 of items yet keeps 0.721 of the lane's skill, because for AUROC it matters which items are lost.

\paragraph{Augmentation trade-off.}
Training the frozen-feature probe with grayscale copies repairs grayscale routing (0.995 accuracy). But it lowers $\bar R$ under JPEG from 0.948 to 0.704, the worst value in the table. Robustness bought for one named shift did not carry over to another.

\paragraph{Label-free gate.}
Zero-shot BiomedCLIP only compares each image with five one-line text prompts. It keeps the highest $\bar R$ of the four gates under every shift, never below 0.995, and its accuracy never drops below 0.974. Under grayscale it is level with the gray-augmented probe (0.996 vs 0.995 $\bar R$), which routes more accurately there (0.995 vs 0.974). The supervised gate learned shortcuts of five source datasets (colour, borders, compression), and these are what each shift removes \citep{geirhos2020shortcut}. The language-aligned encoder routes on content it was never trained to separate here.

\subsection{Q3: Calibrated abstention}
\label{sec:q3}

\paragraph{Shift in the calibration data.}
Calibrated on grayscale inputs, the supervised gate's threshold of 0.98 keeps the test misroute rate at 0.007 with 0.699 coverage. Zero-shot BiomedCLIP reaches 0.013 at 0.965 coverage, and all four gates meet $\alpha$ (\cref{tab:abstention,tab:supp_abstention_all}).

\paragraph{Clean calibration misses shifted misroutes.}
On the clean calibration half (1{,}359 items), Learn-then-Test certifies $\tau{=}0$ for every gate, because clean routing is almost error-free. We deploy on the test half (1{,}303 items) under grayscale or JPEG. The supervised gate's misroute rate is then 0.033 and 0.183, far above $\alpha{=}0.02$ (\cref{tab:abstention}). Calibrated on clean data, every gate fails this way under at least one shift.

\paragraph{Abstention as a control.} Abstention turns silent wrong outputs into explicit deferrals. It does not recover the task: the supervised gate's $\bar R$ on the automated path falls from 0.965 to 0.608, because a deferred item gets no specialist output. It needs a human or fallback behind it. Scored on dispatched items only, as in the two-lane protocol of \cref{sec:app_cascade}, abstention seems to raise quality. That is a selection effect.

\paragraph{Distance check.}
We show the gates 300 breast-ultrasound images from BUSI \citep{aldhabyani2020dataset} and 300 dermoscopy images from HAM10000 \citep{tschandl2018ham}. Each of the three gates tested here (supervised, frozen probe and zero-shot) dispatches all 600 at its clean-calibrated threshold. The supervised gate sends 219 of 300 ultrasound images to the mammography lane, and zero-shot BiomedCLIP sends 283. A $k$-nearest-neighbour distance on frozen ImageNet features is thresholded to keep 95\% of in-scope calibration items. It rejects 0.553 of the ultrasound and 0.860 of the dermoscopy images, and keeps 0.947 of in-scope test items. Softmax confidence cannot tell a breast ultrasound from a mammogram. A distance to the training distribution partly can.

%% file: tables/grid_tabular.tex
\begin{tabular}{@{}lrcccccccc@{}}
\toprule
 & & \multicolumn{4}{c}{224\,px} & \multicolumn{4}{c}{448\,px} \\
\cmidrule(lr){3-6}\cmidrule(l){7-10}
Frozen encoder & Params (M) & Chest & Path. & Fundus & Mammo. & Chest & Path. & Fundus & Mammo. \\
\midrule
\multicolumn{10}{@{}l}{\emph{Generic}} \\
\quad ImageNet ConvNeXt-T & 28.6 & 0.922 & 0.952 & 0.824 & 0.687 & 0.923 & 0.956 & \textbf{0.852} & 0.707 \\
\quad DINOv2-B & 86.6 & 0.920 & 0.947 & \textbf{0.846} & 0.646 & 0.928 & 0.952 & 0.836 & 0.659 \\
\quad DINOv2-L & 304.4 & 0.920 & 0.961 & 0.837 & 0.662 & 0.929 & 0.961 & 0.839 & 0.670 \\
\quad SigLIP\,2-B & 92.9 & 0.931 & 0.937 & 0.826 & 0.657 & 0.928 & 0.917 & 0.816 & 0.678 \\
\multicolumn{10}{@{}l}{\emph{Universal biomedical}} \\
\quad BiomedCLIP & 86.2 & 0.930 & 0.945 & 0.801 & 0.646 & 0.932 & 0.917 & 0.810 & 0.633 \\
\multicolumn{10}{@{}l}{\emph{In-domain}} \\
\quad RAD-DINO (chest) & 86.6 & \underline{\textbf{0.970}} & 0.916 & 0.759 & 0.632 & \underline{\textbf{0.978}} & 0.911 & 0.765 & 0.659 \\
\quad Phikon (path.) & 86.4 & 0.924 & \underline{\textbf{0.988}} & 0.779 & \textbf{0.698} & 0.927 & \underline{\textbf{0.975}} & 0.793 & 0.694 \\
\quad Phikon-v2 (path.) & 303.4 & 0.928 & \underline{\textbf{0.988}} & 0.788 & 0.675 & 0.937 & \underline{0.973} & 0.773 & \textbf{0.726} \\
\quad RETFound (fundus) & 303.3 & 0.930 & 0.941 & \underline{0.845} & 0.661 & 0.926 & 0.939 & \underline{0.828} & 0.699 \\
\quad Mammo-CLIP (mammo.) & 9.1 & 0.917 & 0.862 & $-0.021$ & \underline{0.685} & 0.940 & 0.752 & 0.032 & \underline{0.697} \\
\bottomrule
\end{tabular}

%% file: tables/contrast_body.tex
Chest & RAD-DINO $-$ DINOv2-B & +0.050$^{\star}$ [+0.030, +0.071] & +0.050$^{\star}$ \\
Path. & Phikon-v2 $-$ DINOv2-L & +0.027$^{\star}$ [+0.020, +0.034] & +0.012$^{\star}$ \\
Path. & Phikon $-$ DINOv2-B & +0.041$^{\star}$ [+0.033, +0.049] & +0.023$^{\star}$ \\
Fundus & RETFound $-$ DINOv2-L & +0.008 [$-0.025$, +0.041] & $-0.012$ \\
Mammo. & Mammo-CLIP $-$ ConvNeXt-T & $-0.002$ [$-0.050$, +0.047] & $-0.009$ \\
\bottomrule

%% file: tables/chest_compact_body.tex
Released (518 / 224) & 0.980 & 0.922 & +0.058 [+0.040, +0.078] \\
Matched 224 & 0.970 & 0.920 & +0.050 [+0.030, +0.071] \\
Matched 336 & 0.972 & 0.927 & +0.044 [+0.026, +0.064] \\
Matched 448 & 0.978 & 0.928 & +0.050 [+0.031, +0.069] \\
Matched 518 & 0.981 & 0.930 & +0.052 [+0.034, +0.071] \\
\bottomrule

%% file: tables/dispatch_body.tex
Supervised & 1.000/1.000 & 0.964/0.961 & 0.920/0.940 & 0.817/0.757 \\
Frozen probe & 0.999/0.999 & 0.956/0.941 & 0.984/0.983 & 0.946/0.948 \\
Probe+gray & 0.999/0.999 & 0.995/0.995 & 0.949/0.960 & 0.865/0.704 \\
Zero-shot & 0.998/1.000 & 0.974/0.996 & 0.997/0.998 & 0.997/0.996 \\
\bottomrule

%% file: tables/abstention_body.tex
Supervised & clean & clean & 0.0000 & 1.000 & 0.000 & \yes & 1.000 & 1.000 \\
 & clean & gray & 0.0000 & 1.000 & 0.033 & \no & 0.965 & 0.965 \\
 & clean & JPEG & 0.0000 & 1.000 & 0.183 & \no & 0.767 & 0.767 \\
 & gray & gray & 0.9800 & 0.699 & 0.007 & \yes & 0.965 & 0.608 \\
\midrule
Zero-shot & clean & clean & 0.0000 & 1.000 & 0.002 & \yes & 1.000 & 1.000 \\
 & clean & gray & 0.0000 & 1.000 & 0.028 & \no & 0.995 & 0.995 \\
 & clean & JPEG & 0.0000 & 1.000 & 0.001 & \yes & 1.000 & 1.000 \\
 & gray & gray & 0.9400 & 0.965 & 0.013 & \yes & 0.995 & 0.991 \\
\bottomrule

%% file: sections/supp_benchmark_discussion.tex
\section{Evaluation suite: What It Means for Building a Medical Router}
\label{sec:discussion}

The evaluation suite's findings translate into four design rules.

\paragraph{Rule 1: lane encoders by domain.}
Adopt a domain-matched encoder where one has been trained at scale on the same acquisition process (radiographs, histopathology). Where none has, as for our fundus and mammography pools, a generic encoder is as good. Make the per-domain choice with intervals, not a leaderboard rank. When comparing encoders, fix the input resolution and tune the head. Otherwise part of the protocol difference is credited to pretraining.

\paragraph{Rule 2: per-lane reporting.}
Macro accuracy hides which lane a shift empties. Retained skill shows it. Because it is unitless, it can be averaged across score, grade and mask lanes. We recommend reporting it per lane, next to the specialist's own reference score, which bounds what routing can keep.

\paragraph{Rule 3: content-level gates.}
A gate trained on one dataset per lane learns dataset identity. The label-free BiomedCLIP gate was the most robust of the four, and augmenting a gate for one shift degraded it under another. A routing benchmark should therefore include several acquisition shifts, not one.

\paragraph{Rule 4: local calibration.}
A finite-sample threshold is only as good as the data used to calibrate it. Softmax confidence does not reject modalities that have no lane. Our measurements point to two complementary controls. Calibrate the threshold under the expected acquisition conditions. Check feature distance to catch inputs that belong to no lane, and send deferred items to a human. We did not evaluate the two together.

%% file: sections/supp_overview.tex
\section{Evaluation suite: Guide to the Remaining Sections}
\label{sec:supp_overview}

The sections below give the full detail of the evaluation suite summarised in \cref{sec:supp_bench_method,sec:supp_bench_results}. \Cref{sec:supp_matched_grid,sec:supp_resolution,sec:supp_finetune} give the full encoder study behind Q1: every package, both resolutions, every contrast with its Holm-adjusted $p$-value, the resolution sweep on the chest pool, and the fine-tuning check. \Cref{sec:supp_dispatch,sec:supp_abstention} give the five-lane dispatch behind Q2 and Q3: per-lane retained skill for every gate and acquisition condition, confusion matrices, and the calibrated-abstention results for every gate and scenario.

The remaining sections document the earlier protocol and the artifact audit on which this version builds. \Cref{sec:app_grid} is the released-preprocessing grid (each encoder with its own released processor and an untuned head), which the matched-resolution protocol of \cref{sec:supp_bench_method} supersedes. It is kept because its chest contrast is the one we show to be inflated by protocol, mostly the untuned head and partly input resolution. \Cref{sec:app_cascade} is the earlier two-lane executed dispatch with thresholds swept on the test items, which the calibrated five-lane protocol supersedes. \Cref{sec:app_datasets,sec:app_models,sec:app_statistics,sec:app_full_results,sec:app_router,sec:app_specialists} cover data provenance, model cards, statistics, complete per-fold results, the gate study and the checkpoint audit. \Cref{sec:app_comparisons} separates literature context from measurement, \cref{sec:app_reproducibility} gives commands and hashes, \cref{sec:app_ethics} covers licences and risks, and \cref{sec:app_failures} lists abandoned paths.

\paragraph{Provenance.}
Every number in this document is read from a committed JSON ledger of the code release. Numbers from the earlier protocol are labelled as such where they appear, and nothing from the earlier protocol is used for a claim in the main text. The main text's router results come only from the files listed in \cref{sec:supp_router_overview}.

%% file: sections/supp_matched_grid.tex
\section{Evaluation suite: Matched-resolution encoder grid, complete numbers}
\label{sec:supp_matched_grid}

\Cref{tab:supp_grid_full} lists every package at both resolutions with the spread of the out-of-fold score across the three fold seeds and the bootstrap probability that the package is the best in its domain (2{,}000 stratified item resamples of the seed-averaged out-of-fold predictions). \Cref{tab:supp_contrasts} lists every paired contrast with its percentile interval, its bootstrap $p$-value and its Holm-adjusted $p$-value over the 28 contrasts at that resolution (seven per domain).

\begin{figure*}[t]
\centering
\includegraphics[width=0.9\textwidth]{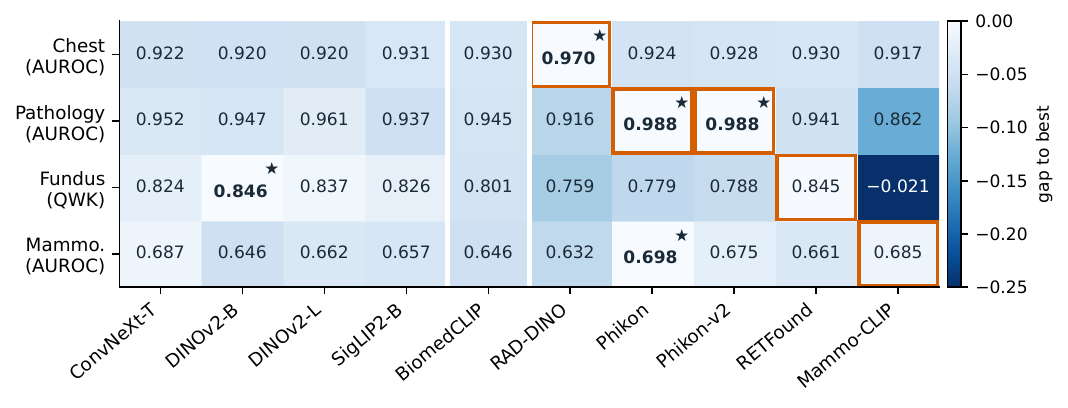}\\[2pt]
\includegraphics[width=0.9\textwidth]{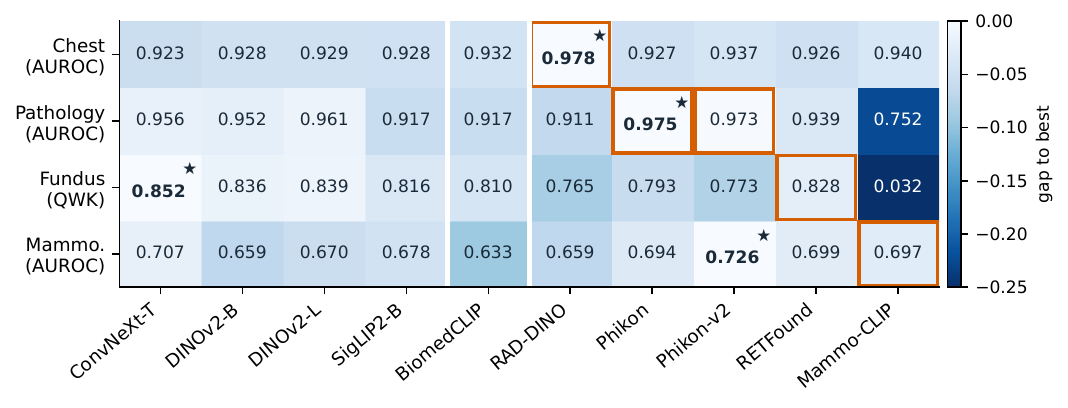}
\caption{Matched-resolution grid at 224\,px (top) and 448\,px (bottom): seed-averaged out-of-fold score, shaded by the gap to the best package in each row; $\star$ marks the best package and boxes mark each row's in-domain foundation model.}
\label{fig:supp_grid_heatmaps}
\end{figure*}

\Cref{fig:supp_grid_heatmaps} shows both resolutions as heatmaps.

\paragraph{Protocol details.}
Pixels are decoded once per image, converted to RGB and resized to a square with PIL bicubic resampling (antialiased on downscale), so no lesion is cropped away, and the same arrays feed every package. Each package applies only its own channel normalisation. Transformer packages use the representation that their model card or fine-tuning code uses: the pooled class token for DINOv2, RAD-DINO and SigLIP\,2 (attention-pooled), the class token for Phikon and Phikon-v2, the mean of patch tokens after the final layer norm for RETFound (its fine-tuning default), the image embedding for BiomedCLIP, and global average pooling of the last feature map for ConvNeXt and Mammo-CLIP. Positional embeddings are interpolated for $448$\,px. The head is \texttt{StandardScaler} followed by \texttt{LogisticRegression} (L-BFGS, 3{,}000 iterations), and $C$ is chosen per outer fold by inner 3-fold cross-validation on the domain metric. For fundus the predicted grade is the arg-max class.

\paragraph{A note on Mammo-CLIP outside mammography.}
On colour fundus inputs, Mammo-CLIP's pooled activations are two orders of magnitude larger than on its home domain and the probe scores at chance level. We report the value as measured: it is the clearest case of an in-domain encoder becoming a liability outside its domain.

\begin{table*}[t]
\centering
\scriptsize
\setlength{\tabcolsep}{3pt}
\caption{Every package, both resolutions: seed-averaged out-of-fold score $\pm$ standard deviation across three fold seeds, and $P(\text{best})$, the bootstrap probability of being the best package in the domain.}
\label{tab:supp_grid_full}
\input{tables/supp_grid_full_tabular}
\end{table*}

\begin{table*}[t]
\centering
\scriptsize
\setlength{\tabcolsep}{4pt}
\caption{Every paired contrast of the matched grid. Intervals are 95\% percentile intervals of the paired stratified bootstrap, and $p_{\text{Holm}}$ adjusts over the 28 contrasts at each resolution. The bootstrap $p$-value is floored at $1/2{,}000$, so the smallest attainable $p_{\text{Holm}}$ is 0.014.}
\label{tab:supp_contrasts}
\begin{tabular}{@{}rllrlrr@{}}
\toprule
px & Domain & Contrast & $\Delta$ & 95\% CI & $p_{\text{boot}}$ & $p_{\text{Holm}}$ \\
\midrule
\input{tables/supp_contrasts_body}
\end{tabular}
\end{table*}

\paragraph{Model sources.}
\Cref{tab:supp_models} lists the Hugging Face repository of every encoder. Hub revisions, licences as stated on each model card and SHA-256 hashes of the two non-standard checkpoint files are recorded in the code release. Parameter counts in \cref{tab:grid} are measured from the loaded vision towers. Gated releases (UNI, Virchow, H-optimus-0, MedSigLIP, the official RETFound repository) were not accessible with our account and are not evaluated.

\begin{table*}[t]
\centering
\scriptsize
\setlength{\tabcolsep}{3pt}
\caption{Encoder sources. Pretraining domain and objective as described by each model's authors.}
\label{tab:supp_models}
\begin{tabular}{@{}lll@{}}
\toprule
Package & Repository & Pretraining domain, objective \\
\midrule
ConvNeXt-T & torchvision ImageNet-1K weights & natural images, supervised \\
DINOv2-B / L & \path{facebook/dinov2-base}, \path{-large} & natural images, self-distillation \\
SigLIP\,2-B & \path{google/siglip2-base-patch16-224} & web image--text, sigmoid contrastive \\
BiomedCLIP & \path{microsoft/BiomedCLIP-PubMedBERT_256-vit_base_patch16_224} & PubMed Central figures, contrastive \\
RAD-DINO & \path{microsoft/rad-dino} & chest radiographs, self-distillation \\
Phikon & \path{owkin/phikon} & histopathology, iBOT \\
Phikon-v2 & \path{owkin/phikon-v2} & histopathology, self-distillation \\
RETFound & \path{bitfount/RETFound_MAE} (mirror of the CFP checkpoint) & retinal photographs, MAE \\
Mammo-CLIP & \path{shawn24/Mammo-CLIP}, EfficientNet-B2 checkpoint & mammograms, contrastive \\
\bottomrule
\end{tabular}
\end{table*}

Mammo-CLIP's released checkpoint is a pickled training state that also stores configuration objects. Instead of unrestricted unpickling, our loader rebuilds only tensors and plain containers with a restricted unpickler, so no code from the file is executed.

%% file: tables/supp_grid_full_tabular.tex
\begin{tabular}{@{}lcccccccc@{}}
\toprule
 & \multicolumn{2}{c}{Chest (AUROC)} & \multicolumn{2}{c}{Pathology (AUROC)} & \multicolumn{2}{c}{Fundus (QWK)} & \multicolumn{2}{c}{Mammo. (AUROC)} \\
Package & score & $P$(best) & score & $P$(best) & score & $P$(best) & score & $P$(best) \\
\midrule
\multicolumn{9}{@{}l}{\emph{224\,px}} \\
\quad ImageNet ConvNeXt-T & 0.922 $\pm$ 0.004 & 0.00 & 0.952 $\pm$ 0.001 & 0.00 & 0.824 $\pm$ 0.011 & 0.04 & 0.687 $\pm$ 0.019 & 0.21 \\
\quad DINOv2-B & 0.920 $\pm$ 0.002 & 0.00 & 0.947 $\pm$ 0.001 & 0.00 & 0.846 $\pm$ 0.009 & 0.43 & 0.646 $\pm$ 0.015 & 0.00 \\
\quad DINOv2-L & 0.920 $\pm$ 0.001 & 0.00 & 0.961 $\pm$ 0.001 & 0.00 & 0.837 $\pm$ 0.014 & 0.12 & 0.662 $\pm$ 0.010 & 0.02 \\
\quad SigLIP\,2-B & 0.931 $\pm$ 0.004 & 0.00 & 0.937 $\pm$ 0.000 & 0.00 & 0.826 $\pm$ 0.008 & 0.06 & 0.657 $\pm$ 0.013 & 0.01 \\
\quad BiomedCLIP & 0.930 $\pm$ 0.002 & 0.00 & 0.945 $\pm$ 0.001 & 0.00 & 0.801 $\pm$ 0.006 & 0.00 & 0.646 $\pm$ 0.014 & 0.00 \\
\quad RAD-DINO (chest) & 0.970 $\pm$ 0.003 & 1.00 & 0.916 $\pm$ 0.001 & 0.00 & 0.759 $\pm$ 0.008 & 0.00 & 0.632 $\pm$ 0.018 & 0.00 \\
\quad Phikon (path.) & 0.924 $\pm$ 0.002 & 0.00 & 0.988 $\pm$ 0.001 & 0.61 & 0.779 $\pm$ 0.010 & 0.00 & 0.698 $\pm$ 0.008 & 0.48 \\
\quad Phikon-v2 (path.) & 0.928 $\pm$ 0.004 & 0.00 & 0.988 $\pm$ 0.002 & 0.39 & 0.788 $\pm$ 0.007 & 0.00 & 0.675 $\pm$ 0.014 & 0.06 \\
\quad RETFound (fundus) & 0.930 $\pm$ 0.004 & 0.00 & 0.941 $\pm$ 0.002 & 0.00 & 0.845 $\pm$ 0.011 & 0.35 & 0.661 $\pm$ 0.007 & 0.01 \\
\quad Mammo-CLIP (mammo.) & 0.917 $\pm$ 0.002 & 0.00 & 0.862 $\pm$ 0.001 & 0.00 & $-0.021$ $\pm$ 0.014 & 0.00 & 0.685 $\pm$ 0.004 & 0.20 \\
\multicolumn{9}{@{}l}{\emph{448\,px}} \\
\quad ImageNet ConvNeXt-T & 0.923 $\pm$ 0.006 & 0.00 & 0.956 $\pm$ 0.001 & 0.00 & 0.852 $\pm$ 0.003 & 0.68 & 0.707 $\pm$ 0.021 & 0.12 \\
\quad DINOv2-B & 0.928 $\pm$ 0.006 & 0.00 & 0.952 $\pm$ 0.001 & 0.00 & 0.836 $\pm$ 0.015 & 0.08 & 0.659 $\pm$ 0.005 & 0.00 \\
\quad DINOv2-L & 0.929 $\pm$ 0.003 & 0.00 & 0.961 $\pm$ 0.000 & 0.00 & 0.839 $\pm$ 0.004 & 0.15 & 0.670 $\pm$ 0.016 & 0.01 \\
\quad SigLIP\,2-B & 0.928 $\pm$ 0.005 & 0.00 & 0.917 $\pm$ 0.003 & 0.00 & 0.816 $\pm$ 0.011 & 0.01 & 0.678 $\pm$ 0.010 & 0.01 \\
\quad BiomedCLIP & 0.932 $\pm$ 0.001 & 0.00 & 0.917 $\pm$ 0.001 & 0.00 & 0.810 $\pm$ 0.003 & 0.00 & 0.633 $\pm$ 0.009 & 0.00 \\
\quad RAD-DINO (chest) & 0.978 $\pm$ 0.001 & 1.00 & 0.911 $\pm$ 0.001 & 0.00 & 0.765 $\pm$ 0.009 & 0.00 & 0.659 $\pm$ 0.012 & 0.00 \\
\quad Phikon (path.) & 0.927 $\pm$ 0.008 & 0.00 & 0.975 $\pm$ 0.001 & 0.76 & 0.793 $\pm$ 0.002 & 0.00 & 0.694 $\pm$ 0.005 & 0.03 \\
\quad Phikon-v2 (path.) & 0.937 $\pm$ 0.004 & 0.00 & 0.973 $\pm$ 0.000 & 0.24 & 0.773 $\pm$ 0.005 & 0.00 & 0.726 $\pm$ 0.013 & 0.69 \\
\quad RETFound (fundus) & 0.926 $\pm$ 0.000 & 0.00 & 0.939 $\pm$ 0.002 & 0.00 & 0.828 $\pm$ 0.009 & 0.07 & 0.699 $\pm$ 0.006 & 0.08 \\
\quad Mammo-CLIP (mammo.) & 0.940 $\pm$ 0.003 & 0.00 & 0.752 $\pm$ 0.010 & 0.00 & 0.032 $\pm$ 0.025 & 0.00 & 0.697 $\pm$ 0.011 & 0.06 \\
\bottomrule
\end{tabular}

%% file: tables/supp_contrasts_body.tex
224 & Chest & BiomedCLIP $-$ SigLIP\,2-B & $-0.001$ & [$-0.020$, +0.018] & 0.9135 & 1.0000 \\
224 & Chest & DINOv2-L $-$ DINOv2-B & 0.000 & [$-0.014$, +0.014] & 0.9745 & 1.0000 \\
224 & Chest & Mammo-CLIP $-$ ImageNet ConvNeXt-T & $-0.005$ & [$-0.023$, +0.011] & 0.5255 & 1.0000 \\
224 & Chest & Phikon $-$ DINOv2-B & +0.004 & [$-0.010$, +0.019] & 0.6095 & 1.0000 \\
224 & Chest & Phikon-v2 $-$ DINOv2-L & +0.008 & [$-0.005$, +0.021] & 0.2125 & 1.0000 \\
224 & Chest & RAD-DINO $-$ DINOv2-B & +0.050 & [+0.030, +0.071] & 0.0005 & 0.0140 \\
224 & Chest & RETFound $-$ DINOv2-L & +0.010 & [$-0.004$, +0.023] & 0.1385 & 1.0000 \\
224 & Path. & BiomedCLIP $-$ SigLIP\,2-B & +0.008 & [$-0.001$, +0.017] & 0.0735 & 1.0000 \\
224 & Path. & DINOv2-L $-$ DINOv2-B & +0.013 & [+0.007, +0.020] & 0.0005 & 0.0140 \\
224 & Path. & Mammo-CLIP $-$ ImageNet ConvNeXt-T & $-0.090$ & [$-0.104$, $-0.076$] & 0.0005 & 0.0140 \\
224 & Path. & Phikon $-$ DINOv2-B & +0.041 & [+0.033, +0.049] & 0.0005 & 0.0140 \\
224 & Path. & Phikon-v2 $-$ DINOv2-L & +0.027 & [+0.020, +0.034] & 0.0005 & 0.0140 \\
224 & Path. & RAD-DINO $-$ DINOv2-B & $-0.032$ & [$-0.041$, $-0.022$] & 0.0005 & 0.0140 \\
224 & Path. & RETFound $-$ DINOv2-L & $-0.020$ & [$-0.029$, $-0.011$] & 0.0005 & 0.0140 \\
224 & Fundus & BiomedCLIP $-$ SigLIP\,2-B & $-0.026$ & [$-0.065$, +0.012] & 0.1945 & 1.0000 \\
224 & Fundus & DINOv2-L $-$ DINOv2-B & $-0.009$ & [$-0.040$, +0.022] & 0.5605 & 1.0000 \\
224 & Fundus & Mammo-CLIP $-$ ImageNet ConvNeXt-T & $-0.844$ & [$-0.896$, $-0.785$] & 0.0005 & 0.0140 \\
224 & Fundus & Phikon $-$ DINOv2-B & $-0.067$ & [$-0.109$, $-0.026$] & 0.0015 & 0.0285 \\
224 & Fundus & Phikon-v2 $-$ DINOv2-L & $-0.049$ & [$-0.094$, $-0.006$] & 0.0285 & 0.5130 \\
224 & Fundus & RAD-DINO $-$ DINOv2-B & $-0.087$ & [$-0.132$, $-0.044$] & 0.0005 & 0.0140 \\
224 & Fundus & RETFound $-$ DINOv2-L & +0.008 & [$-0.025$, +0.041] & 0.6505 & 1.0000 \\
224 & Mammo. & BiomedCLIP $-$ SigLIP\,2-B & $-0.010$ & [$-0.061$, +0.038] & 0.6665 & 1.0000 \\
224 & Mammo. & DINOv2-L $-$ DINOv2-B & +0.015 & [$-0.032$, +0.061] & 0.4855 & 1.0000 \\
224 & Mammo. & Mammo-CLIP $-$ ImageNet ConvNeXt-T & $-0.002$ & [$-0.050$, +0.047] & 0.9455 & 1.0000 \\
224 & Mammo. & Phikon $-$ DINOv2-B & +0.051 & [+0.001, +0.096] & 0.0415 & 0.7055 \\
224 & Mammo. & Phikon-v2 $-$ DINOv2-L & +0.014 & [$-0.035$, +0.061] & 0.6145 & 1.0000 \\
224 & Mammo. & RAD-DINO $-$ DINOv2-B & $-0.015$ & [$-0.070$, +0.041] & 0.5895 & 1.0000 \\
224 & Mammo. & RETFound $-$ DINOv2-L & 0.000 & [$-0.053$, +0.055] & 0.9725 & 1.0000 \\
448 & Chest & BiomedCLIP $-$ SigLIP\,2-B & +0.004 & [$-0.014$, +0.023] & 0.6795 & 1.0000 \\
448 & Chest & DINOv2-L $-$ DINOv2-B & +0.001 & [$-0.011$, +0.012] & 0.9565 & 1.0000 \\
448 & Chest & Mammo-CLIP $-$ ImageNet ConvNeXt-T & +0.017 & [+0.001, +0.032] & 0.0365 & 0.6205 \\
448 & Chest & Phikon $-$ DINOv2-B & $-0.001$ & [$-0.016$, +0.013] & 0.8325 & 1.0000 \\
448 & Chest & Phikon-v2 $-$ DINOv2-L & +0.008 & [$-0.007$, +0.023] & 0.2975 & 1.0000 \\
448 & Chest & RAD-DINO $-$ DINOv2-B & +0.050 & [+0.031, +0.069] & 0.0005 & 0.0140 \\
448 & Chest & RETFound $-$ DINOv2-L & $-0.003$ & [$-0.017$, +0.010] & 0.6625 & 1.0000 \\
448 & Path. & BiomedCLIP $-$ SigLIP\,2-B & +0.001 & [$-0.009$, +0.011] & 0.9015 & 1.0000 \\
448 & Path. & DINOv2-L $-$ DINOv2-B & +0.009 & [+0.003, +0.014] & 0.0065 & 0.1235 \\
448 & Path. & Mammo-CLIP $-$ ImageNet ConvNeXt-T & $-0.204$ & [$-0.224$, $-0.184$] & 0.0005 & 0.0140 \\
448 & Path. & Phikon $-$ DINOv2-B & +0.023 & [+0.016, +0.030] & 0.0005 & 0.0140 \\
448 & Path. & Phikon-v2 $-$ DINOv2-L & +0.012 & [+0.006, +0.020] & 0.0005 & 0.0140 \\
448 & Path. & RAD-DINO $-$ DINOv2-B & $-0.042$ & [$-0.052$, $-0.032$] & 0.0005 & 0.0140 \\
448 & Path. & RETFound $-$ DINOv2-L & $-0.023$ & [$-0.032$, $-0.014$] & 0.0005 & 0.0140 \\
448 & Fundus & BiomedCLIP $-$ SigLIP\,2-B & $-0.006$ & [$-0.043$, +0.031] & 0.7775 & 1.0000 \\
448 & Fundus & DINOv2-L $-$ DINOv2-B & +0.003 & [$-0.023$, +0.030] & 0.7915 & 1.0000 \\
448 & Fundus & Mammo-CLIP $-$ ImageNet ConvNeXt-T & $-0.820$ & [$-0.886$, $-0.753$] & 0.0005 & 0.0140 \\
448 & Fundus & Phikon $-$ DINOv2-B & $-0.043$ & [$-0.088$, $-0.003$] & 0.0385 & 0.6205 \\
448 & Fundus & Phikon-v2 $-$ DINOv2-L & $-0.066$ & [$-0.110$, $-0.024$] & 0.0035 & 0.0700 \\
448 & Fundus & RAD-DINO $-$ DINOv2-B & $-0.071$ & [$-0.118$, $-0.028$] & 0.0005 & 0.0140 \\
448 & Fundus & RETFound $-$ DINOv2-L & $-0.012$ & [$-0.053$, +0.028] & 0.5495 & 1.0000 \\
448 & Mammo. & BiomedCLIP $-$ SigLIP\,2-B & $-0.045$ & [$-0.096$, +0.006] & 0.0915 & 1.0000 \\
448 & Mammo. & DINOv2-L $-$ DINOv2-B & +0.010 & [$-0.037$, +0.055] & 0.6335 & 1.0000 \\
448 & Mammo. & Mammo-CLIP $-$ ImageNet ConvNeXt-T & $-0.009$ & [$-0.054$, +0.034] & 0.7075 & 1.0000 \\
448 & Mammo. & Phikon $-$ DINOv2-B & +0.034 & [$-0.015$, +0.086] & 0.1665 & 1.0000 \\
448 & Mammo. & Phikon-v2 $-$ DINOv2-L & +0.057 & [+0.006, +0.108] & 0.0285 & 0.5130 \\
448 & Mammo. & RAD-DINO $-$ DINOv2-B & 0.000 & [$-0.053$, +0.057] & 0.9795 & 1.0000 \\
448 & Mammo. & RETFound $-$ DINOv2-L & +0.029 & [$-0.026$, +0.087] & 0.3015 & 1.0000 \\
\bottomrule

%% file: sections/supp_resolution.tex
\section{Evaluation suite: The resolution confound in the chest attribution}
\label{sec:supp_resolution}

The released-preprocessing grid (\cref{sec:app_grid}) compares RAD-DINO at its released 518\,px input with DINOv2-B at its released 224\,px centre crop and reports the difference as a pretraining effect. \Cref{tab:supp_chest_resolution} re-scores the Shenzhen pool with the tuned, seed-repeated head of the matched grid (\cref{sec:supp_bench_method}) under the released processors and at four matched square resolutions.

\begin{table*}[t]
\centering
\scriptsize
\setlength{\tabcolsep}{4pt}
\caption{Shenzhen TB AUROC (seed-averaged out-of-fold) for four packages under their released processors and at matched square resolutions, with the paired RAD-DINO $-$ DINOv2-B contrast (95\% bootstrap interval) and the scale contrast DINOv2-L $-$ DINOv2-B.}
\label{tab:supp_chest_resolution}
\begin{tabular}{@{}lccccll@{}}
\toprule
Input & ConvNeXt-T & DINOv2-B & DINOv2-L & RAD-DINO & RAD-DINO $-$ DINOv2-B & DINOv2-L $-$ DINOv2-B \\
\midrule
\input{tables/chest_resolution_body}
\end{tabular}
\end{table*}

%% file: tables/chest_resolution_body.tex
Released processors & 0.926 & 0.922 & 0.912 & 0.980 & +0.058 [+0.040, +0.078] & $-0.010$ \\
Matched 224\,px & 0.922 & 0.920 & 0.920 & 0.970 & +0.050 [+0.030, +0.071] & 0.000 \\
Matched 336\,px & 0.915 & 0.927 & 0.927 & 0.972 & +0.044 [+0.026, +0.064] & 0.000 \\
Matched 448\,px & 0.923 & 0.928 & 0.929 & 0.978 & +0.050 [+0.031, +0.069] & +0.001 \\
Matched 518\,px & 0.921 & 0.930 & 0.926 & 0.981 & +0.052 [+0.034, +0.071] & $-0.004$ \\
\bottomrule

%% file: sections/supp_finetune.tex
\section{Evaluation suite: Fine-tuning check}
\label{sec:supp_finetune}

The linear-probe ranking could be an artefact of freezing. We therefore fine-tune three packages end to end on the two domains whose probe winners disagree most, chest radiography and fundus grading, with the same items, the same seed-42 folds and the same 224\,px pixels as the matched grid. One recipe is used for every package and fold: AdamW with weight decay 0.05, backbone learning rate $3\times10^{-5}$ and head learning rate $10^{-3}$ under a one-cycle schedule, 6 epochs, batch 16 (ConvNeXt-T in full batches, the two ViTs in micro-batches of 4 accumulated to 16, with activation checkpointing, to fit the 4.8\,GB accelerator-memory cap, and since none of the three networks uses batch normalisation the gradient is the same up to floating-point order), horizontal flip and a mild random-resized crop, cross-entropy on the native labels. The last epoch is scored and no checkpoint is selected on test folds.

\input{tables/finetune_table}

%% file: tables/finetune_table.tex
\begin{table}[h]
\centering
\scriptsize
\setlength{\tabcolsep}{1.5pt}
\caption{Frozen probe (matched 224\,px grid) versus end-to-end fine-tuning on the same items and seed-42 folds. Fine-tuned rows: pooled out-of-fold score (bold: best); italic rows: paired bootstrap contrasts of the fine-tuned models.}
\label{tab:supp_finetune}
\begin{tabular}{@{}llrl@{}}
\toprule
Domain & Package & Frozen & Fine-tuned \\
\midrule
Chest & ImageNet ConvNeXt-T & 0.922 & 0.929 \\
Chest & DINOv2-B & 0.920 & 0.918 \\
Chest & RAD-DINO & 0.970 & \textbf{0.979} \\
Chest & \emph{DINOv2-B $-$ ConvNeXt-T} & & $-0.011$ [$-0.025$, +0.001] \\
Chest & \emph{RAD-DINO $-$ DINOv2-B} & & +0.062 [+0.043, +0.081] \\
Chest & \emph{RAD-DINO $-$ ConvNeXt-T} & & +0.050 [+0.033, +0.069] \\
\midrule
Fundus & ImageNet ConvNeXt-T & 0.824 & 0.811 \\
Fundus & DINOv2-B & 0.846 & \textbf{0.849} \\
Fundus & RAD-DINO & 0.759 & 0.776 \\
Fundus & \emph{DINOv2-B $-$ ConvNeXt-T} & & +0.038 [+0.008, +0.071] \\
Fundus & \emph{RAD-DINO $-$ DINOv2-B} & & $-0.073$ [$-0.116$, $-0.033$] \\
Fundus & \emph{RAD-DINO $-$ ConvNeXt-T} & & $-0.035$ [$-0.071$, +0.003] \\
\bottomrule
\end{tabular}
\end{table}

%% file: sections/supp_dispatch.tex
\section{Evaluation suite: Five-lane dispatch, complete numbers}
\label{sec:supp_dispatch}

Per-item gate probabilities and lane outputs are cached outside the repository (they are derived from restricted images) and are regenerated by the released code.

\paragraph{Cohorts and specialists.}
\Cref{tab:supp_cohorts} lists the five external cohorts and each specialist's reference-routing score on its own cohort, which is the denominator of retained skill. IDRiD's grade counts in the mirror (168, 25, 168, 93, 62 for grades 0--4) match the published dataset description. CMMD rows are the MLO views joined to biopsy labels by the TOMPEI-CMMD release, of which we downloaded two of seven shards. Camelyon17-WILDS patches are a balanced random sample of the out-of-distribution test split, stored as JPEG in the mirror, so the pathology lane also sees a compression change relative to PatchCamelyon. The registered specialists were trained on Shenzhen, Kvasir-SEG, PatchCamelyon, the APTOS mirror and the CBIS-DDSM mirror, and none of the external cohorts was seen in training by any specialist or by the gate.

\begin{table}[h]
\centering
\scriptsize
\setlength{\tabcolsep}{3pt}
\caption{External cohorts and reference-routing scores (lane metric with 95\% bootstrap interval). Metrics: AUROC for chest, pathology and mammography, mean Dice for endoscopy, and QWK for fundus.}
\label{tab:supp_cohorts}
\begin{tabular}{@{}llrl@{}}
\toprule
Lane & Cohort & $n$ & Reference score \\
\midrule
\input{tables/supp_cohorts_body}
\end{tabular}
\end{table}

\paragraph{Per-lane retained skill.}
\Cref{tab:supp_dispatch_lanes} gives, for every gate and condition, the fraction of each lane's items that the gate serves and the lane's retained skill $R_m$ defined in \cref{sec:supp_bench_method}. \Cref{tab:supp_confusion} gives the supervised gate's confusion matrices: rows are true lanes, columns are predicted lanes.

\begin{table*}[t]
\centering
\scriptsize
\setlength{\tabcolsep}{3.5pt}
\caption{Served fraction / retained skill $R_m$ per lane, and macro $\bar R$, for every gate and acquisition condition (applied to the gate input only).}
\label{tab:supp_dispatch_lanes}
\begin{tabular}{@{}llcccccc@{}}
\toprule
Gate & Condition & Chest & Endo. & Path. & Fundus & Mammo. & $\bar R$ \\
\midrule
\input{tables/supp_dispatch_lanes_body}
\end{tabular}
\end{table*}

\begin{table}[h]
\centering
\scriptsize
\setlength{\tabcolsep}{3pt}
\caption{Supervised gate confusion matrices on the 2{,}662 external items. Columns: predicted chest, endoscopy, pathology, fundus, mammography.}
\label{tab:supp_confusion}
\begin{tabular}{@{}llrrrrr@{}}
\toprule
Condition & True & Ch. & En. & Pa. & Fu. & Ma. \\
\midrule
\input{tables/supp_confusion_body}
\end{tabular}
\end{table}

%% file: tables/supp_cohorts_body.tex
Chest & Montgomery County (USA) & 138 & 0.920 [0.864, 0.963] \\
Endo. & CVC-ClinicDB (Spain) & 612 & 0.801 [0.777, 0.823] \\
Path. & Camelyon17-WILDS OOD test hospital & 1000 & 0.991 [0.986, 0.995] \\
Fundus & IDRiD (India) & 516 & 0.741 [0.701, 0.776] \\
Mammo. & CMMD (China), MLO views & 396 & 0.601 [0.547, 0.657] \\
\bottomrule

%% file: tables/supp_dispatch_lanes_body.tex
Supervised ConvNeXt-T & Clean & 1.000 / 1.000 & 0.998 / 0.998 & 1.000 / 1.000 & 1.000 / 1.000 & 1.000 / 1.000 & 1.000 \\
 & Gray & 1.000 / 1.000 & 0.850 / 0.845 & 1.000 / 1.000 & 0.992 / 0.958 & 1.000 / 1.000 & 0.961 \\
 & Blur & 0.971 / 0.989 & 0.992 / 0.993 & 1.000 / 1.000 & 1.000 / 1.000 & 0.720 / 0.741 & 0.945 \\
 & Low-res & 0.971 / 0.989 & 0.993 / 0.993 & 1.000 / 1.000 & 1.000 / 1.000 & 0.485 / 0.721 & 0.940 \\
 & JPEG & 0.942 / 0.991 & 0.842 / 0.851 & 1.000 / 1.000 & 1.000 / 1.000 & 0.033 / $-0.055$ & 0.757 \\
\midrule
Frozen ImageNet probe & Clean & 0.986 / 0.997 & 0.998 / 0.998 & 1.000 / 1.000 & 1.000 / 1.000 & 1.000 / 1.000 & 0.999 \\
 & Gray & 0.986 / 0.997 & 0.835 / 0.830 & 1.000 / 1.000 & 0.971 / 0.875 & 1.000 / 1.000 & 0.941 \\
 & Blur & 0.971 / 0.989 & 0.982 / 0.984 & 1.000 / 1.000 & 0.998 / 0.987 & 0.990 / 1.011 & 0.994 \\
 & Low-res & 0.920 / 0.956 & 0.993 / 0.994 & 1.000 / 1.000 & 1.000 / 1.000 & 0.929 / 0.966 & 0.983 \\
 & JPEG & 0.674 / 0.810 & 0.967 / 0.972 & 1.000 / 1.000 & 1.000 / 1.000 & 0.798 / 0.961 & 0.948 \\
\midrule
Probe + grayscale aug. & Clean & 0.986 / 0.997 & 0.998 / 0.998 & 1.000 / 1.000 & 1.000 / 1.000 & 1.000 / 1.000 & 0.999 \\
 & Gray & 0.986 / 0.997 & 0.982 / 0.980 & 1.000 / 1.000 & 1.000 / 1.000 & 1.000 / 1.000 & 0.995 \\
 & Blur & 0.891 / 0.934 & 0.993 / 0.996 & 1.000 / 1.000 & 0.998 / 0.987 & 0.962 / 0.913 & 0.966 \\
 & Low-res & 0.783 / 0.863 & 0.992 / 0.994 & 1.000 / 1.000 & 1.000 / 1.000 & 0.745 / 0.945 & 0.960 \\
 & JPEG & 0.384 / 0.459 & 0.961 / 0.965 & 1.000 / 1.000 & 1.000 / 1.000 & 0.369 / 0.094 & 0.704 \\
\midrule
Zero-shot BiomedCLIP & Clean & 1.000 / 1.000 & 1.000 / 1.000 & 0.995 / 0.999 & 1.000 / 1.000 & 1.000 / 1.000 & 1.000 \\
 & Gray & 1.000 / 1.000 & 1.000 / 1.000 & 0.931 / 0.978 & 1.000 / 1.000 & 1.000 / 1.000 & 0.996 \\
 & Blur & 1.000 / 1.000 & 0.982 / 0.982 & 0.998 / 0.999 & 1.000 / 1.000 & 1.000 / 1.000 & 0.996 \\
 & Low-res & 1.000 / 1.000 & 0.992 / 0.990 & 0.998 / 0.999 & 1.000 / 1.000 & 1.000 / 1.000 & 0.998 \\
 & JPEG & 1.000 / 1.000 & 0.998 / 0.998 & 0.996 / 0.999 & 0.996 / 0.984 & 1.000 / 1.000 & 0.996 \\
\bottomrule

%% file: tables/supp_confusion_body.tex
Clean & Chest & 138 & 0 & 0 & 0 & 0 \\
 & Endo. & 0 & 611 & 0 & 1 & 0 \\
 & Path. & 0 & 0 & 1000 & 0 & 0 \\
 & Fundus & 0 & 0 & 0 & 516 & 0 \\
 & Mammo. & 0 & 0 & 0 & 0 & 396 \\
\midrule
Gray & Chest & 138 & 0 & 0 & 0 & 0 \\
 & Endo. & 0 & 520 & 0 & 0 & 92 \\
 & Path. & 0 & 0 & 1000 & 0 & 0 \\
 & Fundus & 0 & 0 & 0 & 512 & 4 \\
 & Mammo. & 0 & 0 & 0 & 0 & 396 \\
\midrule
Blur & Chest & 134 & 0 & 0 & 0 & 4 \\
 & Endo. & 0 & 607 & 0 & 5 & 0 \\
 & Path. & 0 & 0 & 1000 & 0 & 0 \\
 & Fundus & 0 & 0 & 0 & 516 & 0 \\
 & Mammo. & 0 & 0 & 111 & 0 & 285 \\
\midrule
Low-res & Chest & 134 & 0 & 1 & 0 & 3 \\
 & Endo. & 0 & 608 & 0 & 4 & 0 \\
 & Path. & 0 & 0 & 1000 & 0 & 0 \\
 & Fundus & 0 & 0 & 0 & 516 & 0 \\
 & Mammo. & 0 & 0 & 204 & 0 & 192 \\
\midrule
JPEG & Chest & 130 & 0 & 5 & 0 & 3 \\
 & Endo. & 0 & 515 & 86 & 11 & 0 \\
 & Path. & 0 & 0 & 1000 & 0 & 0 \\
 & Fundus & 0 & 0 & 0 & 516 & 0 \\
 & Mammo. & 0 & 0 & 383 & 0 & 13 \\
\bottomrule

%% file: sections/supp_abstention.tex
\section{Evaluation suite: Calibrated abstention, complete numbers}
\label{sec:supp_abstention}

\paragraph{Split.}
Within each lane, groups are assigned to the calibration or test half by a seeded permutation (seed 2026): one image per patient for Montgomery and IDRiD, one breast for CMMD (grouped by patient), blocks of 21 consecutive frame indices for CVC-ClinicDB (its frames are numbered in video order) and blocks of 200 consecutive patch indices for Camelyon17-WILDS. Blocks approximate, but do not guarantee, that frames of one video or patches of one slide fall on one side.

\paragraph{Threshold rule.}
Candidate thresholds are a fixed grid of 100 values between 0 and $1-10^{-6}$, dense near 1. A threshold is certified when the one-sided Clopper--Pearson upper bound on the misroute rate among dispatched calibration items, computed at level $\delta/100$ with $\delta=0.05$, is at most $\alpha=0.02$. The Bonferroni correction controls the probability that any certified threshold has true risk above $\alpha$, whatever the order of the grid. We first implemented the fixed-sequence variant that scans from the highest threshold downward, but at the top of the grid so few items are covered that no bound can pass, so the scan stops immediately and the gate abstains on everything; the family-wise correction avoids that. The lowest certified threshold is used. If none is certified, the gate abstains on everything. The post-hoc column applies the same rule to the test half itself, which is what a threshold swept on test items amounts to.

\begin{table*}[t]
\centering
\scriptsize
\setlength{\tabcolsep}{4pt}
\caption{Calibrated abstention for every gate and scenario, measured on the test half. Risk is the misroute rate among dispatched test items; \yes\ marks risk at or below $\alpha=0.02$. $\bar R$ is macro retained skill without abstention and with the calibrated threshold.}
\label{tab:supp_abstention_all}
\begin{tabular}{@{}lllrrrcrr@{}}
\toprule
Gate & Calib. & Deploy & $\tau$ & Coverage & Risk & $\le\alpha$ & $\bar R$ (no abst.) & $\bar R$ (calib.) \\
\midrule
\input{tables/abstention_all_body}
\end{tabular}
\end{table*}

%% file: tables/abstention_all_body.tex
Supervised ConvNeXt-T & clean & clean & 0.0000 & 1.000 & 0.000 & \yes & 1.000 & 1.000 \\
 & clean & gray & 0.0000 & 1.000 & 0.033 & \no & 0.965 & 0.965 \\
 & clean & JPEG & 0.0000 & 1.000 & 0.183 & \no & 0.767 & 0.767 \\
 & gray & gray & 0.9800 & 0.699 & 0.007 & \yes & 0.965 & 0.608 \\
\midrule
Frozen ImageNet probe & clean & clean & 0.0000 & 1.000 & 0.002 & \yes & 0.999 & 0.999 \\
 & clean & gray & 0.0000 & 1.000 & 0.040 & \no & 0.948 & 0.948 \\
 & clean & JPEG & 0.0000 & 1.000 & 0.059 & \no & 0.924 & 0.924 \\
 & gray & gray & 0.9300 & 0.873 & 0.007 & \yes & 0.948 & 0.844 \\
\midrule
Probe + grayscale aug. & clean & clean & 0.0000 & 1.000 & 0.002 & \yes & 0.999 & 0.999 \\
 & clean & gray & 0.0000 & 1.000 & 0.007 & \yes & 0.994 & 0.994 \\
 & clean & JPEG & 0.0000 & 1.000 & 0.131 & \no & 0.803 & 0.803 \\
 & gray & gray & 0.0000 & 1.000 & 0.007 & \yes & 0.994 & 0.994 \\
\midrule
Zero-shot BiomedCLIP & clean & clean & 0.0000 & 1.000 & 0.002 & \yes & 1.000 & 1.000 \\
 & clean & gray & 0.0000 & 1.000 & 0.028 & \no & 0.995 & 0.995 \\
 & clean & JPEG & 0.0000 & 1.000 & 0.001 & \yes & 1.000 & 1.000 \\
 & gray & gray & 0.9400 & 0.965 & 0.013 & \yes & 0.995 & 0.991 \\
\bottomrule

%% file: sections/app_grid.tex
\section{Evaluation suite: earlier protocol, released-preprocessing encoder grid}
\label{sec:app_grid}

This section reports the earlier version of the encoder study: four frozen representation packages, each fed through its own released processor, with an untuned logistic head and one fold seed. It is superseded by the matched-resolution protocol of \cref{sec:supp_bench_method,sec:supp_matched_grid}, which removes two confounds this version carries: input resolution differs across packages (RAD-DINO 518\,px, DINOv2 224\,px, ConvNeXt 384 or 512\,px), and the head is not tuned. \Cref{sec:supp_resolution} measures how much of this version's chest contrast was resolution.

\subsection{Protocol}

Within a domain, the evaluation pool, the seed-42 stratified fold assignment, and the downstream learner are held fixed; only the frozen feature extractor changes. The learner is scikit-learn's \texttt{LogisticRegression} with a 2{,}000-iteration cap and default regularization, fit on the four training folds and applied to the held-out fold. Binary domains use the same fold generator as the paired chest experiment of \cref{sec:app_statistics}, so the chest row of the grid reproduces the standalone chest probe exactly; the five-grade fundus domain uses a class-stratified generalization of that generator. Pooled out-of-fold predictions are concatenated across folds before scoring, which is why the pooled value is not the mean of the five fold values.

Features are extracted with each package's released preprocessing. ImageNet ConvNeXt-Tiny pools the final feature map after a fixed square resize and ImageNet normalization at the resolution listed in \cref{tab:grid_pools}. The three transformer packages use their upstream \texttt{AutoImageProcessor} and the pooled representation the model exposes (\texttt{pooler\_output} where available, otherwise the class token). RAD-DINO is pinned to revision \texttt{110cbc18d5133582e320b43d53bf5c44e410c936}.

\begin{table*}[t]
\centering
\footnotesize
\caption{\textbf{Superseded protocol} (earlier released-preprocessing grid; replaced by the matched-resolution grid of \cref{sec:supp_matched_grid}; not used for any claim). Evaluation pools for the encoder grid. No pool overlaps a registered checkpoint's role: the probes are fit fresh with cross-validation on the pool itself, so no supplied checkpoint participates.}
\label{tab:grid_pools}
\begin{tabular}{@{}llrl@{}}
\toprule
Domain & Pool & $n$ & ConvNeXt res. \\
\midrule
Chest & Shenzhen, all images & 662 & $384\!\times\!384$ \\
Pathology & PatchCamelyon official test, balanced 2000-patch subsample & 2,000 & $224\!\times\!224$ \\
Fundus & APTOS mirror holdout, exact-deduplicated & 562 & $384\!\times\!384$ \\
Mammo. & CBIS-DDSM local mirror test, exact-deduplicated & 614 & $512\!\times\!512$ \\
\bottomrule
\end{tabular}
\end{table*}

\subsection{Per-fold and pooled scores}

\begin{figure*}[t]
\centering
\includegraphics[width=0.8\textwidth]{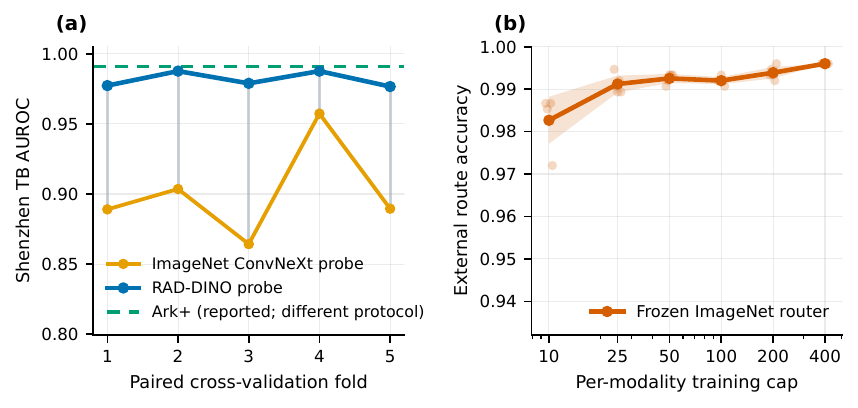}
\caption{Earlier released-preprocessing protocol (superseded). (a) Identical folds and untuned logistic heads compare frozen representation packages, each under its released processor: the RAD-DINO probe reaches 0.9816 mean AUROC versus 0.9008 with ImageNet ConvNeXt; the paired out-of-fold gain is 0.0803 (95\% item-bootstrap CI 0.0585--0.1035). The dashed Ark+ line is its reported 0.9907 Shenzhen result \citep{d2025fully} under a different protocol and is context, not a matched comparison. (b) Five repeated logistic heads on frozen ImageNet features show external routing as the per-modality training cap varies; points are repeats and the band is one standard deviation.}
\label{fig:chest_folds}
\end{figure*}

\Cref{tab:grid_full} lists, for each domain and package, the five fold scores, their mean and standard deviation, and the pooled out-of-fold score. \Cref{fig:chest_folds} plots the chest folds pairwise. Fold standard deviation is descriptive dispersion across the five partitions and is not a confidence interval; all inferential statements use the paired item bootstrap of \cref{tab:grid_contrasts}.

\begin{table*}[t]
\centering
\footnotesize
\setlength{\tabcolsep}{4pt}
\caption{\textbf{Superseded protocol} (earlier released-preprocessing grid; replaced by the matched-resolution grid of \cref{sec:supp_matched_grid}; not used for any claim). Complete encoder grid. Fold scores are in each domain's own metric. Pooled out-of-fold scores are computed on the concatenated held-out predictions.}
\label{tab:grid_full}
\begin{tabular}{@{}llccccccc@{}}
\toprule
Domain (metric) & Package & F1 & F2 & F3 & F4 & F5 & Mean $\pm$ SD & Pooled OOF \\
\midrule
Chest (AUROC) & ImageNet ConvNeXt-T & 0.889 & 0.904 & 0.864 & 0.957 & 0.890 & 0.9008 $\pm$ 0.0310 & 0.9001 \\
 & DINOv2-B & 0.888 & 0.918 & 0.892 & 0.911 & 0.916 & 0.9049 $\pm$ 0.0126 & 0.9034 \\
 & DINOv2-L & 0.889 & 0.913 & 0.880 & 0.936 & 0.891 & 0.9018 $\pm$ 0.0203 & 0.8985 \\
 & RAD-DINO & 0.977 & 0.988 & 0.979 & 0.988 & 0.977 & 0.9816 $\pm$ 0.0050 & 0.9804 \\
\midrule
Pathology (AUROC) & ImageNet ConvNeXt-T & 0.964 & 0.942 & 0.941 & 0.945 & 0.943 & 0.9468 $\pm$ 0.0085 & 0.9467 \\
 & DINOv2-B & 0.938 & 0.920 & 0.934 & 0.935 & 0.940 & 0.9337 $\pm$ 0.0070 & 0.9335 \\
 & DINOv2-L & 0.968 & 0.944 & 0.954 & 0.939 & 0.959 & 0.9526 $\pm$ 0.0104 & 0.9525 \\
 & RAD-DINO & 0.905 & 0.883 & 0.906 & 0.901 & 0.917 & 0.9024 $\pm$ 0.0112 & 0.9021 \\
\midrule
Fundus (QWK) & ImageNet ConvNeXt-T & 0.864 & 0.901 & 0.814 & 0.858 & 0.840 & 0.8554 $\pm$ 0.0286 & 0.8570 \\
 & DINOv2-B & 0.789 & 0.818 & 0.848 & 0.762 & 0.861 & 0.8157 $\pm$ 0.0367 & 0.8158 \\
 & DINOv2-L & 0.808 & 0.850 & 0.831 & 0.780 & 0.854 & 0.8244 $\pm$ 0.0276 & 0.8248 \\
 & RAD-DINO & 0.749 & 0.806 & 0.650 & 0.723 & 0.758 & 0.7373 $\pm$ 0.0512 & 0.7368 \\
\midrule
Mammo. (AUROC) & ImageNet ConvNeXt-T & 0.677 & 0.718 & 0.645 & 0.698 & 0.713 & 0.6902 $\pm$ 0.0269 & 0.6915 \\
 & DINOv2-B & 0.591 & 0.617 & 0.620 & 0.619 & 0.633 & 0.6158 $\pm$ 0.0139 & 0.6130 \\
 & DINOv2-L & 0.598 & 0.667 & 0.578 & 0.550 & 0.619 & 0.6025 $\pm$ 0.0393 & 0.6019 \\
 & RAD-DINO & 0.567 & 0.618 & 0.571 & 0.667 & 0.569 & 0.5985 $\pm$ 0.0394 & 0.5949 \\
\bottomrule
\end{tabular}
\end{table*}

\subsection{Paired contrasts}

Each contrast resamples the fixed evaluation items of one domain with the same indices applied to both out-of-fold prediction vectors, so the difference is paired at the item level. Classification and accuracy resamples are class-stratified; 10{,}000 draws at seed 2026 are used throughout, and percentile intervals are reported. \Cref{tab:grid_contrasts} gives all twelve.

\begin{table}[h]
\centering
\footnotesize
\setlength{\tabcolsep}{3pt}
\caption{\textbf{Superseded protocol} (earlier released-preprocessing grid; replaced by the matched-resolution grid of \cref{sec:supp_matched_grid}; not used for any claim). Paired item-bootstrap contrasts, 95\% percentile intervals. The first contrast changes backbone, objective, pretraining corpus, and preprocessing together. The second changes the pretraining corpus and the released preprocessing (518 versus 224\,px). The third changes only parameter count.}
\label{tab:grid_contrasts}
\begin{tabular}{@{}llc@{}}
\toprule
Domain & Contrast & Difference [95\% CI] \\
\midrule
Chest & RAD-DINO $-$ ImageNet & +0.0803 [+0.0585, +0.1035] \\
 & RAD-DINO $-$ DINOv2-B & +0.0769 [+0.0568, +0.0990] \\
 & DINOv2-L $-$ DINOv2-B & $-0.0050$ [$-0.0228$, +0.0127] \\
Pathology & RAD-DINO $-$ ImageNet & $-0.0447$ [$-0.0557$, $-0.0340$] \\
 & RAD-DINO $-$ DINOv2-B & $-0.0314$ [$-0.0441$, $-0.0186$] \\
 & DINOv2-L $-$ DINOv2-B & +0.0190 [+0.0098, +0.0285] \\
Fundus & RAD-DINO $-$ ImageNet & $-0.1203$ [$-0.1741$, $-0.0676$] \\
 & RAD-DINO $-$ DINOv2-B & $-0.0791$ [$-0.1344$, $-0.0246$] \\
 & DINOv2-L $-$ DINOv2-B & +0.0090 [$-0.0289$, +0.0477] \\
Mammo. & RAD-DINO $-$ ImageNet & $-0.0966$ [$-0.1474$, $-0.0454$] \\
 & RAD-DINO $-$ DINOv2-B & $-0.0182$ [$-0.0774$, +0.0406] \\
 & DINOv2-L $-$ DINOv2-B & $-0.0111$ [$-0.0648$, +0.0433] \\
\bottomrule
\end{tabular}
\end{table}

\subsection{Reading the grid}

Three patterns hold across the four domains.

\paragraph{Matched-domain advantage.}
The RAD-DINO minus DINOv2-B contrast on chest radiographs holds the backbone family, parameter count and self-distillation objective fixed and is +0.0769 [+0.0568, +0.0990]. Under this protocol it does not isolate the pretraining corpus, because RAD-DINO also sees 518\,px inputs and the head is untuned. \Cref{sec:supp_resolution} shows that with a tuned head and matched pixels the contrast is +0.044 to +0.052. The DINOv2-L minus DINOv2-B contrast isolates parameter count alone and is $-0.0050$ [$-0.0228$, +0.0127] on the same items. Capacity is not a substitute for corpus here.

\paragraph{No general ranking.}
On pathology, fundus, and mammography the radiology package is never the best choice and is the worst of the four on 3 of them. Its contrast against DINOv2-B is $-0.0314$ [$-0.0441$, $-0.0186$] on pathology, $-0.0791$ [$-0.1344$, $-0.0246$] on fundus, and $-0.0182$ [$-0.0774$, +0.0406] on mammography.

\paragraph{Generic self-supervision.}
The supervised ConvNeXt reference is the best package on 2 of the four domains, which means the grid contains no encoder that a single-lane system could adopt without losing on some modality. That is the condition under which explicit lane selection is not an architectural preference but a requirement.

\subsection{Scope of this grid}

The grid establishes which frozen package to reach for first under a linear-probe protocol. It does not test fine-tuning, adapters, prompt tuning, or nonlinear heads, and a package that trails under linear probing may lead after adaptation. It also does not include the pathology and retinal foundation models that exist for two of these domains \citep{rj2024towards,zhou2023foundation}, so the conclusion is that no encoder \emph{among these four} is universal (the matched grid of \cref{sec:supp_matched_grid} adds Phikon, Phikon-v2 and RETFound), which is sufficient for the routing argument but is not a complete survey. The fundus and mammography pools are incomplete local mirrors, and the pathology pool is a 2{,}000-patch balanced subsample of the official test split, chosen so that four encoders fit the compute budget of a single GPU with 16 GB of memory; \cref{sec:app_specialists} reports the registered pathology checkpoint on all 32{,}734 deduplicated patches. Finally, each package retains its released preprocessing, so weights and transforms are varied together by design.

A fuller sweep would extend along two axes we leave open. The first is medical encoder coverage: pathology foundation models are now a substantial family with their own surveys and scaling studies \citep{h2026pathology,vorontsov2024foundation}, general-purpose segmentation foundation models behave differently again on medical inputs \citep{shi2023generalist,ma2024segment}, concept-enhanced biomedical pretraining targets interpretability alongside transfer \citep{y2026explainable}, and reviews of medical image interpretation with foundation models catalogue many more candidates than four \citep{l2026foundation,chaves2025clinically,yang2024advancing}. The second is the head: within a single domain, comparisons of CNN and transformer backbones under full training routinely reorder the same encoders that a linear probe ranks \citep{j2026fusion,ma2026comparative,khandait2026comparative,shuvo2023comparative}, and hybrid or few-shot TB pipelines report competitive results from architectures absent here \citep{sa2024robust,pramana2024few,m2021deep}. Our claim is therefore deliberately narrow: under a fixed linear-probe protocol, these four packages contain no universal winner.

%% file: sections/app_cascade.tex
\section{Evaluation suite: earlier protocol, two-lane executed dispatch}
\label{sec:app_cascade}

This section reports the earlier, two-lane version of the executed dispatch (Montgomery and CVC-ClinicDB only, abstention thresholds swept on the same items that report the result). The five-lane protocol of \cref{sec:supp_bench_method} supersedes it with five external cohorts, four gates and thresholds calibrated on a disjoint half (\cref{sec:supp_dispatch,sec:supp_abstention}).

\subsection{What is executed, and what is scored}

The dispatch runs in three steps for each of the 750 held-out-institution items. First the saved five-way gate scores the decoded image at $224\!\times\!224$ and emits a predicted route together with its selected-route score. Second, if that score is at least $\tau$, the registry resolves the predicted route to one entry $(P_m, f_{\theta_m}, \mathcal{Y}_m, \mu_m)$ and the checkpoint $f_{\theta_m}$ is executed on $P_m(x)$. Third, the produced output is scored only when its type $\mathcal{Y}_{\hat m(x)}$ matches the type the reference task requires; otherwise the item is recorded as an invalid output.

The third step is the substantive design choice. In a homogeneous mixture-of-experts the wrong expert still emits the right kind of object and the damage is a numerical degradation. Here the lanes emit incompatible objects (a scalar malignancy score, a five-level ordinal grade, a binary pixel mask), so a misrouted colonoscopy frame arriving at the mammography lane yields a well-formed malignancy score and no mask at all. There is no meaningful way to average that into a Dice statistic, so an unserved frame is charged as Dice zero: the polyp region was required and nothing was produced for it. \Cref{tab:cascade_registry} lists the executable lanes.

\begin{table}[h]
\centering
\scriptsize
\setlength{\tabcolsep}{3pt}
\caption{\textbf{Superseded protocol} (earlier two-lane dispatch; replaced by the five-lane protocol of \cref{sec:supp_bench_method}; not used for any claim). Registry entries reachable by the gate. The two lanes with a held-out-institution cohort are the ones the dispatch can be scored on; the other three can receive a misrouted item but have no external reference set here.}
\label{tab:cascade_registry}
\begin{tabular}{@{}>{\raggedright\arraybackslash}p{1.45cm}>{\raggedright\arraybackslash}p{2.75cm}>{\raggedright\arraybackslash}p{1.25cm}>{\raggedright\arraybackslash}p{1.6cm}@{}}
\toprule
Route & Checkpoint & Output & Cohort \\
\midrule
chest X-ray & \texttt{tb\_convnext\_tiny} & score & Montgomery, 138 \\
endoscopy & \texttt{kvasir\_yolo\_seg} & pixel mask & CVC, 612 \\
pathology & \texttt{pcam\_convnext\_tiny} & score & none \\
fundus & \texttt{aptos\_convnext\_tiny} & grade (ordinal) & none \\
mammography & \texttt{cbis\_convnext\_tiny} & score & none \\
\bottomrule
\end{tabular}
\end{table}

Specialists are deterministic and independent of the routing decision, so lane outputs are computed once for every item and then composed under each routing condition and each threshold. This is exactly equivalent to re-invoking the checkpoint per condition and keeps the whole sweep inside the compute budget. Corruption is applied to the gate input only; the specialist always receives the original decoded image, which is what makes the resulting change in task quality attributable to the routing decision rather than to a degraded specialist input.

\subsection{Reference routing}

With every item delivered to its correct lane, the registered chest classifier reaches 0.9196 [0.8662, 0.9625] AUROC on all 138 Montgomery radiographs and the registered segmenter reaches 0.8011 [0.7782, 0.8235] mean Dice on all 612 CVC-ClinicDB frames. These are the ceilings against which every dispatch condition is measured. They are not clinical performance claims: Montgomery and CVC are distinct public benchmarks evaluated without target retraining.

\subsection{Full threshold sweep}

\Cref{tab:cascade_full} reports every threshold under both routing conditions. \emph{Coverage} is the fraction of the 750 items whose selected-route score reaches $\tau$. \emph{Route acc.} is routing accuracy among covered items, the selective-prediction quantity. \emph{Valid} is the fraction of all 750 items that reach a schema-compatible lane, which combines routing errors and abstentions. \emph{Served Dice} charges every unserved frame as zero and therefore falls as coverage falls. \emph{Dispatched Dice} conditions on frames that were both covered and correctly routed, and therefore rises as $\tau$ rises. The two Dice columns answer different questions and neither alone is the operating point.

\begin{table*}[t]
\centering
\footnotesize
\setlength{\tabcolsep}{4pt}
\caption{\textbf{Superseded protocol} (earlier two-lane dispatch; replaced by the five-lane protocol of \cref{sec:supp_bench_method}; not used for any claim). Complete selective-dispatch sweep on 750 held-out-institution items. Chest counts are dispatched/total Montgomery radiographs; endoscopy counts are dispatched/total CVC frames. At the highest threshold under grayscale no endoscopy frame is covered, so dispatched Dice is undefined.}
\label{tab:cascade_full}
\begin{tabular}{@{}llcccccccc@{}}
\toprule
Gate input & $\tau$ & Coverage & Route acc. & Valid & Chest & Endoscopy & Served Dice & Dispatched Dice \\
\midrule
Clean & 0 & 1.0000 & 0.9987 & 0.9987 & 138/138 & 611/612 & 0.7995 & 0.7995 \\
 & 0.5 & 0.9973 & 1.0000 & 0.9973 & 138/138 & 610/612 & 0.7979 & 0.8005 \\
 & 0.9 & 0.9827 & 1.0000 & 0.9827 & 135/138 & 602/612 & 0.7873 & 0.8004 \\
 & 0.99 & 0.8187 & 1.0000 & 0.8187 & 134/138 & 480/612 & 0.6375 & 0.8128 \\
 & 0.999 & 0.1133 & 1.0000 & 0.1133 & 57/138 & 28/612 & 0.0383 & 0.8370 \\
\midrule
Grayscale & 0 & 1.0000 & 0.8773 & 0.8773 & 138/138 & 520/612 & 0.6771 & 0.6771 \\
 & 0.5 & 0.9787 & 0.8828 & 0.8640 & 138/138 & 510/612 & 0.6619 & 0.6797 \\
 & 0.9 & 0.6853 & 0.9377 & 0.6427 & 135/138 & 347/612 & 0.4651 & 0.7511 \\
 & 0.99 & 0.2680 & 0.9851 & 0.2640 & 134/138 & 64/612 & 0.0897 & 0.8192 \\
 & 0.999 & 0.0760 & 1.0000 & 0.0760 & 57/138 & 0/612 & 0.0000 & --- \\
\bottomrule
\end{tabular}
\end{table*}

\subsection{Error structure}

Under clean inputs exactly 1 of 750 items is misrouted, and it is sent to the fundus lane. Its selected-route score is 0.4955 against a mean of 0.9897 for correctly routed items, which is why a threshold as low as 0.5 removes it while abstaining on only two items.

Under grayscale conversion 92 items are misrouted and every one of them lands in the mammography lane. All misrouted items are endoscopy frames; no chest radiograph is misrouted under either condition, which is consistent with grayscale conversion being close to a no-op for an already-grayscale radiograph and a large change for a colour endoscopy frame. Mean selected-route score is 0.9146 on correct routes and 0.7719 on misrouted ones. The separation is smaller than in the clean condition, which is why recovering accuracy under shift costs substantially more coverage.

\subsection{Route error versus gate accuracy}

The gate's own accuracy drops by 0.1213 under grayscale conversion. The end-to-end segmentation metric drops by 0.1240 over the same perturbation, so the two move close to one-for-one. That is not a coincidence and it is not an amplification: a misrouted frame does not lose a little Dice, it loses all of it. With 0.1503 of endoscopy frames misrouted and reference-routed mean Dice at 0.8011, the forfeit model predicts 0.1204 of loss against 0.1240 observed; the small residual says the misrouted frames were marginally easier than average, not that the failure was partial. Reporting gate accuracy alone therefore understates the deployment consequence of exactly the failures a practitioner cares about. Retained skill (\cref{sec:supp_bench_method}) reports this end-to-end loss directly.

\subsection{Scope}

The dispatch is scored on two of the five routes, because only chest radiography and endoscopy have a held-out institutional cohort in this artifact. The chest lane is never misrouted under either condition, so the measured cost is carried entirely by the endoscopy lane and a five-route cost estimate would require external cohorts for the remaining three modalities. Thresholds are swept post hoc on the same external items rather than calibrated on a separate development site, so the coverage/accuracy curve describes achievable trade-offs on these items and is not a calibrated operating point. Grayscale conversion is one synthetic acquisition change standing in for a class of channel-statistics shifts; it is not a model of any specific scanner or rendering pipeline. Finally, the cost model charges an unserved frame as zero, which is the correct accounting for a missing mask but assumes the wrong-lane output is discarded rather than acted upon. In a live system a plausible malignancy score returned for a colonoscopy frame could be worse than nothing, and no number here bounds that harm.

%% file: sections/app_datasets.tex
\section{Evaluation suite: Dataset Cards and Split Reconstruction}\label{sec:app_datasets}

This appendix documents the local data view consumed by the released evaluator.  It
describes a local, restricted experiment bundle, not a redistributed benchmark.  The
runner resolves a user-supplied root, indexes files in place, and fails when the Shenzhen
collection does not contain 662 images.  Raw images, labels, and third-party checkpoints
are excluded from the release.  This distinction matters because several lanes use local
mirrors whose bytes or split semantics cannot be reconstructed from a canonical download
alone.

\subsection{Dataset cards}

The chest collections were released by the U.S. National Library of Medicine and were
acquired in Shenzhen, China, and Montgomery County, Maryland, respectively
\citep{s2014two}.  Kvasir-SEG supplies physician-annotated, gastroenterologist-verified
polyp masks \citep{jha2019kvasir}; CVC-ClinicDB is used only as a distinct external
endoscopy source, following the cross-dataset evaluation convention used in prior polyp
work \citep{jha2021comprehensive,lou2022caranet}.  PatchCamelyon casts lymph-node
metastasis detection as tractable patch classification \citep{veeling2018rotation}.  CBIS-DDSM is a curated derivative of DDSM with standardized
images, lesion annotations, and pathology labels \citep{lee2017curated}.  The APTOS lane
uses the same five-grade fundus task studied in recent transfer and calibration work
\citep{m2026well,q2026order}, but the local directory is an incomplete mirror.

\begin{table*}[t]
\centering
\caption{Data actually indexed by the release. ``External'' means a dataset not used to
train the evaluated checkpoint; it does not imply prospective clinical validation.
Counts after exact-overlap exclusion are shown where the audit changes the evaluation
set.}
\label{tab:dataset_manifest}
\small
\begin{tabular}{@{}llllr@{}}
\toprule
Domain & Dataset or mirror & Role & Split reconstructed & Evaluated \($n$\) \\
\midrule
Chest & Shenzhen & probe source & paired five-fold OOF & 662 \\
Chest & Montgomery & external specialist/router & all indexed images & 138 \\
Endoscopy & Kvasir-SEG & segmenter source & 880 train / 120 val & 120 \\
Endoscopy & CVC-ClinicDB & external specialist/router & all indexed subsets & 612 \\
Pathology & PatchCamelyon & specialist & official test & 32,768 / 32,734 clean \\
Fundus & APTOS mirror & specialist & random image holdout & 586 / 562 clean \\
Mammography & CBIS-DDSM mirror & specialist & path-named test subset & 641 / 614 clean \\
\bottomrule
\end{tabular}
\end{table*}

\paragraph{Shenzhen and Montgomery.}
The Shenzhen index sorts every PNG below
\path{ChinaSet_AllFiles/CXR_png}.  The suffix after the last underscore provides the
binary label: 0 for normal and 1 for tuberculosis.  The index contains 326 normal
and 336 tuberculosis images.  The primary probe uses all 662 images, never a single
80/20 split.  Montgomery is indexed analogously from
\path{MontgomerySet/CXR_png}; all 138 images form the external test set for the saved
Shenzhen-trained classifier and the chest portion of the router shift test.  No
Montgomery image enters a fitting operation.

\paragraph{Kvasir-SEG and CVC-ClinicDB.}
The supplied segmentation checkpoint was selected on the 120-image Kvasir validation
partition created by the earlier pipeline from a documented 880/120 split.  Consequently,
the Kvasir score is a model-selection validation result, not a fresh test estimate.  The
refreshed CVC iterator sorts every image below each immediate split directory and pairs
it with a same-named mask.  This includes all 612 images.  The preliminary
notebook reported 551 images; Section~\ref{sec:app_specialists} explains the omitted-subset and mask-geometry
corrections.  Prior polyp systems differ materially in split construction, supervision,
and cross-dataset direction \citep{jha2019resunet,fan2020pranet,jha2021real}; raw Dice
values therefore are not automatically comparable.

\paragraph{PatchCamelyon.}
The release reads the official HDF5 train and test arrays.  The data bundle records
262,144 training patches and 32,768 test patches.  Images remain at their native patch
geometry during re-evaluation.  A streamed content-hash pass finds 34 test patches that
are byte-identical to a training patch, leaving 32,734 items in the clean estimate.  The
test labels are not modified.  PatchCamelyon is deliberately a patch-level task; the
result does not establish whole-slide performance, for which current foundation-model
studies use different aggregation and clinical endpoints
\citep{rj2024towards,xu2024whole,vorontsov2024foundation}.

\paragraph{APTOS mirror.}
Files are sorted from grade-named directories below \texttt{aptos\_img}; the
parent-directory name is
the five-class grade.  A seeded permutation assigns 80\% of the local mirror to training
and 20\% to testing, yielding 2,343 and 586 images in the supplied bundle.  This is an
image-level random split, not the official APTOS competition partition and not a
patient-level split.  Exact content matching removes 24 test images that also occur in
the training subset, leaving 562.  Because the acquisition and patient identifiers of
the mirror are unavailable, the release neither claims patient-level separation nor
external retinal validation.  External APTOS-to-MESSIDOR studies show why those missing
properties matter \citep{m2026well,q2026order,gr2026two}.

\paragraph{CBIS-DDSM mirror.}
The index recursively gathers PNG files below \texttt{cbis\_ddsm\_1024}; path components
containing ``train'' or ``test'' determine the split and the directory name determines
the binary malignancy label.  The supplied mirror contains 2,445 training and 641 test
images.  Exact matching removes 27 test images, leaving 614.  We call this an
``official-style'' split because it preserves the mirror's train/test naming, not because
the local PNG conversion has been verified byte-for-byte against the canonical
CBIS-DDSM release.  Its acquisition and preprocessing lineage is incomplete.  This is a
serious limitation for mammography, where sensor and population shift can reverse model
rankings \citep{s2026cross,zafari2025mammoclean,liu2026unsupervised}.

\subsection{Five-source router reconstruction}

The in-source routing pool is constructed from Shenzhen, Kvasir-SEG, a temporary PCam
image export, the APTOS mirror, and the CBIS-DDSM mirror.  The ordered class vocabulary is
\{chest X-ray, endoscopy, pathology, fundus, mammography\}.  For every class, the code
shuffles available paths using a NumPy random state seeded at 42 and retains the first
500.  The pre-shuffle path order follows the evaluated local filesystem and was not
persisted, so membership is not claimed invariant across filesystems.  A second permutation
of the resulting 2,500 files produces an 80/20 random split:
2,000 fit images and 500 test images.  Thus, the nominally perfect in-source score is a
source-recognition diagnostic over five visually distinct datasets.  It is not evidence
that the gate distinguishes multiple tasks within one modality.

\begin{algorithm}[t]
\caption{Seeded reconstruction of the evaluated local source pool.}
\label{alg:router_split}
\begin{algorithmic}[1]
\Require Ordered source maps $S_m$, seed 42
\State Initialize one random-state object $g$
\For{each modality $m$ in registry order}
  \State Shuffle file paths $S_m$ with $g$; retain the first 500
  \State Append retained paths and modality index $m$
\EndFor
\State Permute all 2,500 indices with the same $g$
\State Return the first 80\% for fitting and the remainder for in-source evaluation
\end{algorithmic}
\end{algorithm}

The external route set contains 138 Montgomery chest radiographs followed by all 612
CVC-ClinicDB endoscopy frames, for 750 inputs.  These institutions are unseen by the
learned gate, but only two of its five output classes are represented.  The protocol
therefore measures source-shifted recognition for chest and endoscopy, not universal
five-domain routing.  Source and modality remain partly entangled, a known risk whenever
medical models move between equipment, populations, and acquisition protocols
\citep{subbaswamy2019development,matta2024systematic}.

\subsection{Exact-content audit}

For file-backed datasets, each complete file is streamed through SHA-256 in one-megabyte
blocks.  Training digests form a set; a test item is retained only if its digest is absent
from that set.  For PCam arrays, the train HDF5 dataset is streamed in blocks of 4,096
patches and each raw byte array is mapped to a 16-byte BLAKE2b digest.  The same mapping is
applied to test arrays.  These procedures detect exact byte equality only.  They do not
identify near duplicates, images derived from the same patient, differently encoded
copies, or overlapping regions from one whole slide.

\begin{table}[t]
\centering
\caption{Exact cross-split overlap ledger. The audit excludes test copies but never
changes a label or training checkpoint.}
\label{tab:duplicate_ledger}
\small
\begin{tabular}{@{}lrrr@{}}
\toprule
Evaluation & Raw test & Exact overlaps & Clean test \\
\midrule
Router, in source & 500 & 1 & 499 \\
APTOS mirror & 586 & 24 & 562 \\
CBIS-DDSM mirror & 641 & 27 & 614 \\
PatchCamelyon & 32,768 & 34 & 32,734 \\
\bottomrule
\end{tabular}
\end{table}

The clean and raw estimates are both retained in the JSON ledger.  This makes the audit
reversible and separates a data-integrity question from checkpoint performance.  It also
prevents a reassuringly small score change from being mistaken for proof that the split
is patient-independent.  The remaining requirements for a clinical replication are a
canonical data manifest, patient identifiers, source metadata, and an independently
locked split.

\subsection{Access and non-redistribution}

Every full command reads the restricted bundle at
\texttt{HEALTHROUTER\_DATA\_ROOT}.  The repository contains neither a copy nor a symlink
to the images.  Users must obtain each public dataset from its upstream host, review its
current terms, and document any conversion or mirror substitution.  The MIT license
covers original code of this release only.  It does not relicense datasets, supplied
checkpoints, or package dependencies.  A fresh canonical download that differs from the
local mirror is a new evaluation condition and must be recorded as such.

%% file: sections/app_models.tex
\section{Evaluation suite: Model Cards and Implementation Details}\label{sec:app_models}

The evaluation suite of Part~B is an orchestration and audit harness around existing checkpoints, not a newly
pretrained universal model.  Its released experiments combine a saved five-class ConvNeXt gate, frozen feature
probes, four supplied classifier checkpoints, and one segmentation checkpoint.  ConvNeXt was
chosen as the common convolutional family because it offers a modern hierarchical
backbone while retaining conventional convolutional operations \citep{liu2022convnet}.
Two public generic encoders, \path{facebook/dinov2-base} and \path{facebook/dinov2-large}, serve as the architecture and scale controls; both are self-distillation models over natural images and share RAD-DINO's ViT-B/14 or ViT-L/14 backbone family \citep{oquab2023dinov}.  RAD-DINO supplies the radiology-aligned representation for the controlled chest
experiment \citep{perezgarcia2024exploring}.

\subsection{Component inventory}

\begin{table*}[t]
\centering
\caption{Executable component cards. ``Frozen'' describes evaluation in this release;
it does not reconstruct the upstream training schedule.}
\label{tab:model_cards}
\small
\begin{tabular}{@{}>{\raggedright\arraybackslash}p{0.20\textwidth}>{\raggedright\arraybackslash}p{0.22\textwidth}>{\raggedright\arraybackslash}p{0.20\textwidth}>{\raggedright\arraybackslash}p{0.25\textwidth}@{}}
\toprule
Component & Backbone / head & Input handling & Released role \\
\midrule
Learned router & ConvNeXt-Tiny, 5 logits & 224-square RGB normalization & frozen saved checkpoint \\
Frozen router & ImageNet ConvNeXt-Tiny pooled features, logistic head & 224-square RGB normalization & fitted routing baseline \\
Statistics router & RGB moments, quantiles, gradients, aspect ratio; logistic head & 64-pixel thumbnail & superficial baseline \\
Generic TB probe & ImageNet ConvNeXt-Tiny pooled features, logistic head & 384-square RGB normalization & paired encoder control \\
Radiology-aligned probe & pinned RAD-DINO representation (ViT-B/14, 86.6M), logistic head & upstream image processor & paired experimental lane, all four modalities \\
Architecture control & DINOv2-B representation (ViT-B/14, 86.6M), logistic head & upstream image processor & isolates pretraining corpus from backbone and objective \\
Scale control & DINOv2-L representation (ViT-L/14, 304.4M), logistic head & upstream image processor & isolates parameter count \\
Chest specialist & ConvNeXt-Tiny, 1 logit & 384-square RGB normalization & Shenzhen to Montgomery \\
Fundus specialist & ConvNeXt-Tiny, 5 logits & 384-square RGB normalization & APTOS random holdout \\
Mammography specialist & ConvNeXt-Tiny, 1 logit & 512-square RGB normalization & CBIS mirror test \\
Pathology specialist & ConvNeXt-Tiny, 1 logit & native PCam patch, RGB normalization & official PCam test \\
Polyp specialist & YOLOv8s-Seg & model-native inference; original-coordinate masks & Kvasir and CVC masks \\
\bottomrule
\end{tabular}
\end{table*}

The generic ConvNeXt constructor instantiates a Tiny backbone and replaces its final
classifier with a linear layer from 768 features to the required number of outputs.
Saved state dictionaries are loaded on CPU with weights-only deserialization, then moved
to the selected inference device and put in evaluation mode.  Binary heads are passed
through a sigmoid; multiclass heads through softmax.  The release does not fine-tune any
of these neural checkpoints.  That is why all re-evaluated classification and
segmentation results are conditional on the supplied weights.

The ImageNet feature path removes the task classifier operationally by applying the
ConvNeXt feature trunk, global average pooling, and flattening.  A logistic regression
head is then fit to those pooled vectors.  The frozen router standardizes each feature
dimension and uses regularization parameter $C=0.1$ with a maximum of 2,000 optimizer
iterations.  The paired TB probes use the same fold indices and the same logistic-head
implementation for each encoder, with the maximum also set to 2,000 iterations.  This
controlled head and split are what make the encoder comparison interpretable.  The
experiment does not imply that a logistic head is optimal for either representation.

\paragraph{RAD-DINO lane.}
The upstream identifier is \texttt{microsoft/rad-dino}; both processor and weights are
pinned to revision
\texttt{110cbc18d5133582e320b43d53bf5c44e410c936}.  Images are opened as RGB and passed
through the upstream processor in batches of eight.  The evaluator uses
\texttt{pooler\_output} when present and otherwise the first token of the last hidden
state.  No RAD-DINO parameter is updated.  This realizes a narrow claim about
radiology-aligned frozen features.  It does not compare every medical foundation model,
and it does not show that domain-specific pretraining always transfers; retinal and
mammography studies report important counterexamples under source shift
\citep{m2026well,s2026cross}.

\paragraph{ImageNet lane.}
The generic encoder uses torchvision's
\path{ConvNeXt_Tiny_Weights.IMAGENET1K_V1}.  It is a strong, widely available
natural-image baseline, but it is not a medical foundation model.  DINOv2 provides a
separate example of scalable self-supervised visual features \citep{oquab2023dinov}; it
is discussed as related context and was not run in the paired chest experiment.  The
release therefore attributes the observed difference specifically to the two executed
representation packages, not to an exhaustive natural-versus-medical pretraining comparison.

\paragraph{Segmentation lane.}
The supplied \texttt{best.pt} checkpoint is loaded through the documented Ultralytics
YOLOv8 segmentation interface \citep{terven2023yolo}.\footnote{Official interface documentation:
\url{https://docs.ultralytics.com/models/yolov8/}}
Inference uses confidence threshold 0.25 and requests \texttt{retina\_masks=True}.  Every
predicted instance mask is resized to the ground-truth width and height, thresholded at
0.5, and unioned into one binary prediction before Dice is computed.  This evaluator
addresses a coordinate error in the preliminary notebook; it does not retrain or
reselect the checkpoint.  U-Net, nnU-Net, PraNet, and task-specific attention systems
illustrate alternative segmentation design families
\citep{ronneberger2015u,f2021nnu,fan2020pranet,lou2022caranet}.  Their reported scores use
different protocols and are not treated as executed baselines.

\subsection{Preprocessing contract}

\begin{table*}[t]
\centering
\caption{Deterministic image operations in released inference. All ConvNeXt normalization
uses ImageNet channel means $(0.485,0.456,0.406)$ and standard deviations
$(0.229,0.224,0.225)$.}
\label{tab:preprocessing}
\small
\begin{tabular}{@{}llll@{}}
\toprule
Path & Spatial operation & Channels & Batch \\
\midrule
Learned/frozen router & resize $224\times224$ & RGB & 64 \\
TB ImageNet probe & resize $384\times384$ & RGB & 32 \\
TB RAD-DINO probe & upstream processor & RGB & 8 \\
Montgomery specialist & resize $384\times384$ & RGB & 32 \\
APTOS specialist & resize $384\times384$ & RGB & 32 \\
CBIS specialist & resize $512\times512$ & RGB & 20 \\
PCam specialist & no explicit resize & RGB & 384 \\
Polyp specialist & Ultralytics inference & source image & one image \\
\bottomrule
\end{tabular}
\end{table*}

The router stress transformations are similarly explicit.  Grayscale conversion emits
three equal channels before normalization.  Blur applies a Gaussian kernel of size seven
with standard deviation 2.0.  The low-resolution condition first resizes to
$64\times64$ and then back to $224\times224$.  These are acquisition-style stress tests,
not calibrated simulations of a particular scanner.  They isolate visible reliance on
color, local detail, and blur, while leaving many clinically relevant shifts untested.

The simple routing baseline intentionally uses no neural representation.  It extracts
per-channel means and standard deviations, the 0.1, 0.5, and 0.9 per-channel quantiles,
mean absolute horizontal and vertical grayscale differences, and image aspect ratio from
a thumbnail.  A standard scaler and logistic regression map these statistics to five
modalities.  Its high in-source and low external accuracy provide a direct test of how
far source style alone can appear to solve the task.

\subsection{Checkpoint provenance and missing metadata}

\begin{table*}[t]
\centering
\caption{Checkpoint provenance status. A filename is not a model card or a cryptographic
identity. The release deliberately leaves unavailable metadata visible.}
\label{tab:checkpoint_provenance}
\small
\begin{tabular}{@{}p{0.29\textwidth}p{0.31\textwidth}p{0.28\textwidth}@{}}
\toprule
Artifact & Evidence available & Missing or limiting evidence \\
\midrule
\path{router_convnext_tiny.pt} & supplied five-output state dictionary & training seed, epoch trace, digest \\
\path{tb_convnext_tiny_full.pt} & supplied one-output state dictionary & complete training/model card, digest \\
\path{aptos_convnext_tiny.pt} & supplied five-output state dictionary & patient split, canonical mirror lineage, digest \\
\path{cbis_convnext_tiny.pt} & supplied one-output state dictionary & PNG conversion lineage, digest \\
\path{pcam_convnext_tiny_full.pt} & supplied final-epoch state dictionary & logged best checkpoint, selection trace, digest \\
\path{kvasir_seg/weights/best.pt} & supplied validation-selected segmenter & independent selection set, digest \\
RAD-DINO & immutable upstream revision \path{110cbc18} recorded & local file digest not recorded \\
DINOv2-B, \path{facebook/dinov2-base} & public Hub weights; parameter count measured from the loaded model & upstream revision not pinned here \\
DINOv2-L, \path{facebook/dinov2-large} & public Hub weights; parameter count measured from the loaded model & upstream revision not pinned here \\
\bottomrule
\end{tabular}
\end{table*}

No SHA-256 checksum for a supplied neural checkpoint is persisted in the release ledger.
A distribution-grade revision should
add a byte manifest beside the authorized checkpoint files, record their training seeds
and selection epochs, distinguish a final checkpoint from a best-validation
checkpoint, and pin an explicit Hub revision for the two DINOv2 control encoders as we
already do for RAD-DINO.  The missing PCam best checkpoint is already outcome-relevant: the released
final state scores below the preliminary best-test entry, as detailed in
Section~\ref{sec:app_specialists}.

\subsection{Device and determinism behavior}

The device resolver selects an available GPU backend, CUDA otherwise, and CPU as the
fallback.  Data loaders use zero worker processes.  The command-line seed initializes
Python, NumPy, and PyTorch and controls the main routing-baseline fits.  Router subset
sampling and bootstrap routines use the separately recorded fixed seed 2026.  Neural checkpoints are not
retrained, so these controls do not estimate optimization variability.  The frozen
router data-scale study repeats subset selection and head fitting, whereas the primary
TB comparison holds one deterministic fold construction fixed.

Several components are intentionally absent.  No CT, MRI, signal, genomic, or text lane is executable,
and the release never passes a misrouted image to the wrong specialist: routing is scored by applying gate decisions to specialist outputs computed on each lane's own cohort.
Generalist medical models and universal segmentation systems motivate those longer-term
directions \citep{moor2023foundation,tu2023towards,ma2024segment,butoi2023universeg}, but
their capabilities are not evidence for an unimplemented branch of the evaluation suite.

%% file: sections/app_statistics.tex
\section{Evaluation suite: Metrics and Statistical Protocol}\label{sec:app_statistics}

The statistical design separates three kinds of variation that are often conflated:
variation across fixed cross-validation folds, uncertainty from a finite evaluation set,
and variation from retraining.  The evaluation suite reports the first descriptively and the
second with an item bootstrap.  It does not estimate the third because supplied neural
checkpoints are evaluated without retraining.  This boundary is important in medical AI,
where discrimination, calibration, and robustness are distinct evidentiary gates
\citep{raposo2026accuracy,m2026well}.

\subsection{Notation and task-specific metrics}

Let $y_i$ be the reference label for item $i$.  For binary tasks, $p_i$ is a continuous
positive-class score.  For multiclass grading, $\hat y_i$ is the predicted grade.  Router
labels and predictions are $m_i$ and $\hat m_i$.  For segmentation, $P_i$ and $G_i$ are
predicted and reference foreground pixel sets.  Router
accuracy and task metrics are never pooled across domains.

\paragraph{AUROC.}
For positive index set $\mathcal P$ and negative index set $\mathcal N$, the empirical
area under the receiver operating characteristic curve is computed by scikit-learn and
can be written, with standard tie handling, as
\begin{equation}
\widehat{\mathrm{AUROC}} =
\frac{1}{|\mathcal P||\mathcal N|}
\sum_{i\in\mathcal P}\sum_{j\in\mathcal N}
\left[\mathbb{1}(p_i>p_j)+\tfrac{1}{2}\mathbb{1}(p_i=p_j)\right].
\end{equation}
AUROC is used for Shenzhen, Montgomery, PatchCamelyon, and CBIS-DDSM.  It evaluates
ranking rather than a deployment operating point.  It does not establish sensitivity at a
clinically chosen specificity, calibration, or net benefit.  Field TB studies illustrate
why those endpoints cannot be inferred from a curated-dataset AUROC
\citep{zz2021tuberculosis,aj2021independent}.

\paragraph{Routing accuracy.}
For $n$ route labels,
\begin{equation}
\widehat{\mathrm{Acc}} = \frac{1}{n}\sum_{i=1}^{n}
\mathbb{1}\{\hat m_i=m_i\}.
\end{equation}
Replacing route labels by grades gives the auxiliary APTOS accuracy, but quadratic weighted kappa is
the primary APTOS metric because the five grades are ordered and class agreement is not
equally costly across grade distances.

\paragraph{Quadratic weighted kappa.}
Let $O_{ab}$ be the observed count of items with reference grade $a$ and predicted grade
$b$, and let $E_{ab}$ be the expected count under the product of the observed marginals.
For $K$ ordered grades, $w_{ab}=(a-b)^2/(K-1)^2$ and
\begin{equation}
\widehat\kappa_{\mathrm{QW}} = 1-
\frac{\sum_{a=0}^{K-1}\sum_{b=0}^{K-1}w_{ab}O_{ab}}
     {\sum_{a=0}^{K-1}\sum_{b=0}^{K-1}w_{ab}E_{ab}}.
\end{equation}
The implementation calls \texttt{cohen\_kappa\_score} with quadratic weights.  Kappa
depends on the class distribution and split construction, so the incomplete random
APTOS mirror cannot be ranked directly against official or external protocols.  Recent
APTOS studies document sizable external shifts in both grade agreement and calibration
\citep{q2026order,gr2026two}.

\paragraph{Dice.}
After all predicted instances are unioned, the item-level overlap is
\begin{equation}
D_i = \frac{2|P_i\cap G_i|}{|P_i|+|G_i|}.
\end{equation}
If both foreground sets are empty, the implementation assigns $D_i=1$.  It reports the
arithmetic mean and median over images.  The mean is accompanied by an item-resampling
interval.  The median is descriptive.  Since polyp studies use different splits,
architectures, resolutions, and post-processing, identical metric names do not guarantee
matched protocols \citep{jha2019resunet,fan2020pranet,jha2021comprehensive}.

\subsection{Paired five-fold chest protocol}

The Shenzhen labels are divided with a deterministic class-stratified construction.
Within each class, indices are permuted with seed 42.  Fold $k$ receives positions
$k,k+5,k+10,\ldots$ from the positive permutation and the same positions from the
negative permutation.  All remaining items train the logistic head.  Thus, every image
receives exactly one out-of-fold score from each encoder.

Let $p_i^{(\mathrm{RAD})}$ denote the RAD-DINO score and $p_i^{(\mathrm{IN})}$ the ImageNet ConvNeXt score for the
same held-out image.  The primary statistic is
\begin{equation}
\Delta_{\mathrm{AUROC}} =
\widehat{\mathrm{AUROC}}(\mathbf y,\mathbf p^{(\mathrm{RAD})})-
\widehat{\mathrm{AUROC}}(\mathbf y,\mathbf p^{(\mathrm{IN})}).
\end{equation}
The pairing is at the item level, not merely a subtraction of independently reported
fold means.  Both encoders see identical train/test indices and both use the same
logistic-head code.  Consequently, a bootstrap draw evaluates both out-of-fold score
vectors on the same resampled items.  This is the central inferential comparison.

For descriptive reporting, fold mean and standard deviation are
\begin{equation}
\bar A=\frac{1}{5}\sum_{k=1}^{5}A_k, \qquad
s_{\mathrm{fold}}=\sqrt{\frac{1}{5}\sum_{k=1}^{5}(A_k-\bar A)^2}.
\end{equation}
The implementation uses NumPy's population standard deviation.  This five-fold spread is
not a 95\% confidence interval and should not be interpreted as retraining uncertainty.

\subsection{Fixed-item bootstrap}

Classification intervals use 10,000 bootstrap samples and random seed 2026 unless a
smaller count is explicitly recorded for a computationally heavier diagnostic.  For
each classification draw, the implementation resamples items with replacement within
each observed class and concatenates the class-specific samples.  Stratification
preserves the observed number of examples per class and avoids single-class AUROC draws.
For a paired difference, the same concatenated index vector is applied to both methods.
For segmentation means, the vector of per-image Dice values is resampled without label
strata.  The point estimate is computed once on the original evaluation items.  Interval
endpoints are the 2.5th and 97.5th empirical percentiles.

\begin{algorithm}[t]
\caption{Stratified fixed-item interval for a metric $T$.}
\label{alg:item_bootstrap}
\begin{algorithmic}[1]
\Require Labels $\mathbf y$, predictions $\mathbf p$, resamples $B=10{,}000$, seed 2026
\For{$b=1,\ldots,B$}
  \State For every observed class, sample its member indices with replacement
  \State Concatenate the class-specific samples into $I_b$
  \State $v_b\gets T(\mathbf y[I_b],\mathbf p[I_b])$
\EndFor
\State Return $T(\mathbf y,\mathbf p)$ and percentiles $(2.5,97.5)$ of $\{v_b\}$
\end{algorithmic}
\end{algorithm}

PCam uses 1,000 resamples because each draw evaluates 32,768 raw patches.  Routing
corruptions use 2,000.  All other released classification and mean-Dice intervals use
10,000.  These counts are part of the executable protocol, not evidence of convergence
of every interval endpoint.  The random seed makes the committed JSON reproducible for a
fixed software stack.

\subsection{Boundary behavior and interpretation}

An empirical bootstrap cannot reveal errors absent from the observed evaluation set.  In
particular, when every in-source route is correct, every resample is also correct and the
percentile interval collapses to $[1,1]$.  That interval describes resampling of the fixed
set.  It is not proof that future images are routed without error.  The same limitation
applies to a heavily imbalanced source set, an incomplete mirror, or a test set selected
after checkpoint inspection.

Duplicate exclusion changes the evaluation population.  Raw and clean values are
therefore reported side by side rather than treating one as a bootstrap replicate of the
other.  The clean interval conditions on the retained items and on the already-trained
checkpoint.  It does not include uncertainty in the duplicate-detection procedure, and
exact hashes do not detect patient overlap or near duplication.

Segmentation intervals resample images, not pixels.  This preserves the image as the unit
of analysis and prevents large-resolution frames from dominating uncertainty solely by
pixel count.  It does not model correlation between frames from one patient because
patient identifiers are unavailable.  Analogously, the APTOS image bootstrap cannot
substitute for a patient-clustered analysis.  Retinal transfer studies explicitly use
cluster-aware procedures when bilateral images are identifiable \citep{m2026well}.

\subsection{Multiplicity, calibration, and scope}

The paired representation-package effect was designated the primary comparison after the audit reframed
the earlier claims.  Its confidence interval excludes zero.  Router corruptions, data-scale
curves, exact-duplicate comparisons, and specialist intervals are secondary diagnostics.
No family-wise or false-discovery adjustment is applied.  Their intervals should support
effect-size reading, not a collection of independent declarations of significance.

The evaluation suite does not report calibration error, decision-curve utility, subgroup
fairness, or uncertainty under retraining.  It also does not estimate site-clustered
variance because the public fixed sets do not expose a suitable multi-site sampling
frame.  Reviews of medical dataset shift emphasize that equipment, demographics, and
practice patterns can dominate apparent generalization
\citep{subbaswamy2019development,matta2024systematic}.  Those missing axes motivate the
prospective and source-held-out tests in Section~\ref{sec:app_failures}.  They cannot be
recovered by adding decimal precision to the present bootstrap.

%% file: sections/app_full_results.tex
\section{Evaluation suite: Complete Numerical Results}\label{sec:app_full_results}

This section transcribes the complete released result ledger.  Values labeled
\emph{run} were recomputed on a single GPU with 16 GB of memory from the restricted bundle.  Values
marked \emph{reported} come from a cited external source.  Values marked
\emph{preliminary} come from an earlier notebook and were not rerun.  No result is
approximated, and no table cell is unresolved.  Metrics are presented within
tasks because an AUROC, a quadratic weighted kappa, an accuracy, and a Dice coefficient
are not interchangeable measures of one latent notion of quality.

\subsection{Paired frozen-encoder experiment}

\begin{table}[t]
\centering
\caption{\textbf{Superseded protocol} (earlier released-preprocessing grid; replaced by the matched-resolution grid of \cref{sec:supp_matched_grid}; not used for any claim). Every fold of the paired Shenzhen experiment. The difference column is
RAD-DINO minus ImageNet ConvNeXt on the identical held-out fold. The primary confidence
interval is computed from paired out-of-fold item resampling, not from these five
differences.}
\label{tab:all_tb_folds}
\small
\begin{tabular}{@{}rrrr@{}}
\toprule
Fold & ImageNet ConvNeXt & RAD-DINO & Difference \\
\midrule
1 & 0.88904 & 0.97727 & 0.08823 \\
2 & 0.90356 & 0.98760 & 0.08404 \\
3 & 0.86429 & 0.97887 & 0.11458 \\
4 & 0.95729 & 0.98760 & 0.03031 \\
5 & 0.88955 & 0.97658 & 0.08703 \\
\midrule
Mean & 0.90075 & 0.98159 & -- \\
Fold SD & 0.03097 & 0.00497 & -- \\
\bottomrule
\end{tabular}
\end{table}

RAD-DINO improves all five folds.  The improvement is smallest in fold 4, where the
generic representation is itself strongest, and largest in fold 3, where the generic
probe is weakest.  This pattern supports a representation effect without hiding fold
heterogeneity.  It does not establish that the effect would have the same magnitude
under a new training seed or institution.

\begin{table}[t]
\centering
\caption{\textbf{Superseded protocol} (earlier released-preprocessing grid; replaced by the matched-resolution grid of \cref{sec:supp_matched_grid}; not used for any claim). Out-of-fold (OOF) results on all 662 Shenzhen images. Brackets are 95\% fixed-item
bootstrap intervals. The last row is the prespecified paired effect; its interval excludes
zero.}
\label{tab:tb_oof_full}
\footnotesize
\setlength{\tabcolsep}{3pt}
\begin{tabular}{@{}p{3.4cm}rl@{}}
\toprule
Quantity & Point & 95\% interval \\
\midrule
ImageNet ConvNeXt OOF AUROC & 0.90007 & [0.87600, 0.92345] \\
RAD-DINO OOF AUROC & 0.98036 & [0.97196, 0.98774] \\
Paired OOF AUROC difference & 0.08029 & [0.05845, 0.10347] \\
\bottomrule
\end{tabular}
\end{table}

The fold-mean RAD-DINO value, 0.98159, differs from the pooled OOF value, 0.98036,
because fold AUROCs are averaged with equal fold weight whereas the pooled statistic ranks
all OOF scores together.  The paper's headline states the fold mean and the paired pooled
difference, each under its proper definition.  Ark+ is included only as reported
same-task context: its authors report $0.9907\pm0.0006$ on Shenzhen under their own
multi-dataset pretraining and evaluation protocol \citep{d2025fully}.  Shenzhen is among
the tasks used in Ark+ pretraining, so that number is not a matched baseline for this
five-fold frozen-probe experiment.

\subsection{Routing results}

\begin{table*}[t]
\centering
\caption{\textbf{Superseded protocol} (earlier two-cohort gate study; replaced by the five-lane protocol of \cref{sec:supp_bench_method}; not used for any claim). Complete router summary. External evaluation contains 138 Montgomery and 612
CVC-ClinicDB images, and therefore covers only chest X-ray and endoscopy.}
\label{tab:router_complete}
\small
\begin{tabular}{@{}p{0.40\textwidth}rrl@{}}
\toprule
Evaluation & Correct / $n$ & Accuracy & 95\% interval \\
\midrule
Learned gate, in source & 500/500 & 1.00000 & [1.00000, 1.00000] \\
Learned gate, in source exact-dedup & 499/499 & 1.00000 & [1.00000, 1.00000] \\
Frozen ImageNet gate, in source & 500/500 & 1.00000 & [1.00000, 1.00000] \\
Statistics gate, in source & 496/500 & 0.99200 & [0.98400, 0.99800] \\
Learned gate, external two modalities & 749/750 & 0.99867 & [0.99600, 1.00000] \\
Frozen ImageNet gate, external two modalities & 747/750 & 0.99600 & [0.99067, 1.00000] \\
Statistics gate, external two modalities & 437/750 & 0.58267 & [0.54667, 0.61867] \\
\bottomrule
\end{tabular}
\end{table*}

The exact-dedup row removes one in-source test file that is byte-identical to a router
training file.  Its perfect empirical interval is a consequence of resampling a fixed set
with no observed errors; it does not guarantee error-free routing.  The external learned
gate makes one error among 750 inputs.  The strong frozen-feature result and the collapse
of the statistics baseline indicate that transferable visual features suffice for this
two-modality test, while source-level appearance remains a viable shortcut in the
in-source split.  Full data-scale repeats, stress transformations, and traces appear in
Section~\ref{sec:app_router}.

\begin{table*}[t]
\centering
\caption{\textbf{Superseded protocol} (earlier two-cohort gate study; replaced by the five-lane protocol of \cref{sec:supp_bench_method}; not used for any claim). Acquisition-style router stress tests on the same 750 external inputs.}
\label{tab:router_corruptions_full}
\small
\begin{tabular}{@{}lrrl@{}}
\toprule
Condition & Correct / $n$ & Accuracy & 95\% interval \\
\midrule
Unmodified & 749/750 & 0.99867 & [0.99600, 1.00000] \\
Gaussian blur & 743/750 & 0.99067 & [0.98267, 0.99733] \\
Low-resolution resampling & 742/750 & 0.98933 & [0.98133, 0.99600] \\
Grayscale & 658/750 & 0.87733 & [0.85333, 0.90000] \\
\bottomrule
\end{tabular}
\end{table*}

\subsection{Specialist checkpoint results}

\begin{table*}[t]
\centering
\caption{Classification specialist audit. ``Clean'' excludes exact train/test content
matches. Brackets are 95\% fixed-item bootstrap intervals; APTOS accuracy is auxiliary
and has no interval in the persisted ledger.}
\label{tab:classification_specialists_full}
\small
\begin{tabular}{@{}p{0.24\textwidth}p{0.18\textwidth}rrl@{}}
\toprule
Lane & Metric / set & $n$ & Point & 95\% interval \\
\midrule
Chest to Montgomery & AUROC, external & 138 & 0.91961 & [0.86616, 0.96250] \\
APTOS mirror & QWK, raw & 586 & 0.90031 & [0.87280, 0.92475] \\
APTOS mirror & QWK, clean & 562 & 0.90130 & [0.87239, 0.92755] \\
APTOS mirror & accuracy, raw & 586 & 0.85666 & -- \\
APTOS mirror & accuracy, clean & 562 & 0.86299 & -- \\
CBIS mirror & AUROC, raw & 641 & 0.81462 & [0.78161, 0.84586] \\
CBIS mirror & AUROC, clean & 614 & 0.81203 & [0.77680, 0.84447] \\
PatchCamelyon & AUROC, raw & 32,768 & 0.95796 & [0.95595, 0.95996] \\
PatchCamelyon & AUROC, clean & 32,734 & 0.95788 & [0.95588, 0.95999] \\
\bottomrule
\end{tabular}
\end{table*}

Exact exclusion changes APTOS QWK by $+0.00099$, CBIS AUROC by $-0.00259$, and PCam
AUROC by $-0.00008$.  The direction is not uniform, which is consistent with a content
integrity correction rather than a device for improving scores.  The conclusion is
narrow: exact duplicates do not explain the reported checkpoint performance on these
fixed mirrors.  Near duplicates, patient overlap, and selection bias remain unmeasured.

\begin{table*}[t]
\centering
\caption{Segmentation specialist audit after original-coordinate mask handling. Mean
Dice receives an item-bootstrap interval; medians are descriptive.}
\label{tab:segmentation_specialists_full}
\small
\begin{tabular}{@{}llrrl@{}}
\toprule
Training/evaluation role & Dataset & $n$ & Dice & 95\% interval \\
\midrule
Model-selection validation & Kvasir-SEG & 120 & mean 0.88770 & [0.85329, 0.91851] \\
Model-selection validation & Kvasir-SEG & 120 & median 0.95555 & -- \\
External, no target retraining & CVC-ClinicDB & 612 & mean 0.80108 & [0.77816, 0.82353] \\
External, no target retraining & CVC-ClinicDB & 612 & median 0.92517 & -- \\
\bottomrule
\end{tabular}
\end{table*}

The gap between mean and median reveals a heavy lower tail of hard or missed cases.  It
should not be summarized by the median alone.  The CVC estimate includes all indexed
subsets and is lower than the validation estimate without target adaptation.  That is a
useful stress result, not evidence of clinical equivalence or a matched rank against
models trained on CVC.  Cross-dataset polyp literature likewise treats the direction of
transfer and source/target protocol as central \citep{jha2021comprehensive,park2022swine,
r2026mbrsnet}.

\subsection{Runtime and provenance ledger}

\begin{table}[t]
\centering
\caption{Wall-clock time recorded by each refreshed main method. The total is the sum of
the three persisted runtimes. Figure generation and the procedural smoke test are not
included.}
\label{tab:runtimes_full}
\small
\begin{tabular}{@{}lr@{}}
\toprule
Method & Seconds \\
\midrule
Router, baselines, scale, and corruptions & 270.83 \\
Paired TB feature probes & 166.65 \\
Specialist checkpoint audit & 171.77 \\
\midrule
Total refreshed main suite & 609.25 \\
\bottomrule
\end{tabular}
\end{table}

\begin{table*}[t]
\centering
\caption{Non-run values retained solely for provenance. They are not substituted into
the refreshed tables.}
\label{tab:preliminary_ledger}
\small
\begin{tabular}{@{}p{0.30\textwidth}p{0.15\textwidth}p{0.15\textwidth}p{0.30\textwidth}@{}}
\toprule
Earlier setting & Metric & Value & Status \\
\midrule
ConvNeXt TB full fine-tune, five folds & mean AUROC & $0.9545\pm0.012$ & preliminary; not retrained and fold checkpoints absent \\
PCam, 100,000-patch run & best test AUROC & 0.9636 & preliminary; official test evaluated each epoch \\
\bottomrule
\end{tabular}
\end{table*}

The release makes no claim based on a scaled-down approximation and contains no pending
unresolved numerical cell.  The preliminary values are useful for explaining the seed
project's history, but checkpoint absence and test-set model selection prevent treating
them as equivalent to the refreshed inference ledger.  Section~\ref{sec:app_specialists}
provides the corresponding discrepancy audit.

%% file: sections/app_router.tex
\section{Evaluation suite: Routing Ablations and Traces}\label{sec:app_router}

The routing experiments ask a narrower question than universal medical-data triage:
can a five-label image gate recognize the source modality represented by the local
registry, and do those decisions survive two unseen institutions?  Three gates separate
capacity from shortcut use.  The learned gate is a saved ConvNeXt-Tiny classifier.  The
frozen gate fits a standardized logistic head on pooled ImageNet ConvNeXt features.  The
statistics gate fits the same class vocabulary using only color, texture, and aspect
features.  Related systems have routed modalities or expert capacity in different
settings \citep{smidt2026automated,m2026radioai,jiang2024med,zhu2024uni}; the contribution
here is the local-source audit and persisted route traces, not the invention of routing.

\subsection{Source shift separates representations from shortcuts}

\begin{table*}[t]
\centering
\caption{\textbf{Superseded protocol} (earlier two-cohort gate study; replaced by the five-lane protocol of \cref{sec:supp_bench_method}; not used for any claim). Pipeline-ordered gate comparison. External data contain Montgomery chest
radiographs and CVC-ClinicDB endoscopy images only. Intervals resample fixed evaluation
items.}
\label{tab:router_gate_comparison}
\small
\begin{tabular}{@{}p{0.29\textwidth}lllr@{}}
\toprule
Gate & Representation & Fit & In source & External \\
\midrule
Statistics & RGB/texture geometry & logistic & 0.99200 & 0.58267 \\
Frozen & ImageNet ConvNeXt & logistic & 1.00000 & 0.99600 \\
Learned & ConvNeXt checkpoint & neural head & 1.00000 & \textbf{0.99867} \\
\bottomrule
\end{tabular}
\end{table*}

The statistics gate nearly solves the random in-source split yet loses most of that
advantage on the external set.  This is direct evidence that the five-source split can be
recognized from dataset appearance.  The frozen and learned ConvNeXt gates retain high
accuracy under the two observed source shifts, suggesting that their modality cues are
more transferable for chest and endoscopy.  The external set cannot evaluate pathology,
fundus, or mammography transfer, and it cannot distinguish two tasks within one modality.
Medical shift can arise from equipment, demographics, prevalence, and local practice;
two source substitutions do not span that space
\citep{subbaswamy2019development,matta2024systematic}.

\subsection{Label budget for a frozen gate}

At each training size, the evaluator draws without replacement up to the stated number
of items from each of five in-source modality classes.  Five independent subset draws
are fit with standardized logistic heads on the already extracted ImageNet features.
Every head is evaluated on the same 750-image external set.  This experiment varies only
the labeled source subset and logistic fit; it does not retrain ConvNeXt.

\begin{table*}[t]
\centering
\caption{\textbf{Superseded protocol} (earlier two-cohort gate study; replaced by the five-lane protocol of \cref{sec:supp_bench_method}; not used for any claim). All frozen-router external-accuracy repeats. ``Cap per class'' is the maximum
source training count for each of five modalities. At the 400 cap, available counts are
400, 387, 384, 400, and 400. SD is the population standard deviation over five subset repeats.}
\label{tab:router_scale_repeats}
\small
\begin{tabular}{@{}rrrrrrrr@{}}
\toprule
Cap per class & R1 & R2 & R3 & R4 & R5 & Mean & SD \\
\midrule
10  & 0.98667 & 0.98533 & 0.98267 & 0.98667 & 0.97200 & 0.98267 & 0.00553 \\
25  & 0.99467 & 0.99067 & 0.98933 & 0.99200 & 0.98933 & 0.99120 & 0.00200 \\
50  & 0.99067 & 0.99200 & 0.99333 & 0.99333 & 0.99333 & 0.99253 & 0.00107 \\
100 & 0.99200 & 0.99200 & 0.99333 & 0.99200 & 0.99067 & 0.99200 & 0.00084 \\
200 & 0.99333 & 0.99467 & 0.99333 & 0.99200 & 0.99600 & 0.99387 & 0.00136 \\
400 & 0.99600 & 0.99600 & 0.99600 & 0.99600 & 0.99600 & 0.99600 & 0.00000 \\
\bottomrule
\end{tabular}
\end{table*}

The frozen representation has high aggregate accuracy with ten labeled images per class
on the two covered external classes, but
the curve is not monotone at every adjacent size.  The 25-image mean exceeds the 50- and
100-image means only slightly, and the 200-image mean lies between the 100- and 400-image
means.  Subset variation and the two-class composition of the external test are enough
to make small steps non-monotonic.  We therefore do not fit a sample-complexity law or
claim that routing is solved at a universal label count.  Broad few-shot benchmarks also
find that the preferred pretrained representation changes with the available labeled
data \citep{woerner2024navigating}.

For completeness, the same subsets were passed to the statistics gate.  Its persisted
ledger records means and SDs, but not individual repeats.

\begin{table}[t]
\centering
\caption{\textbf{Superseded protocol} (earlier two-cohort gate study; replaced by the five-lane protocol of \cref{sec:supp_bench_method}; not used for any claim). Image-statistics baseline under the same external data-scale schedule.}
\label{tab:simple_router_scale}
\small
\begin{tabular}{@{}rrr@{}}
\toprule
Cap per class & Mean external accuracy & SD \\
\midrule
10  & 0.56800 & 0.08034 \\
25  & 0.58453 & 0.02533 \\
50  & 0.62267 & 0.05503 \\
100 & 0.59573 & 0.02680 \\
200 & 0.62160 & 0.02409 \\
400 & 0.58347 & 0.00275 \\
\bottomrule
\end{tabular}
\end{table}

More source labels do not repair the superficial baseline.  This negative result is
valuable because it separates the source-pool split from the external test: a model can
approach perfect in-source accuracy by learning source appearance yet remain poor after
the source changes.

\subsection{Acquisition transformations}

The corruption study uses the learned gate and the same external labels.  Blur applies a
seven-pixel Gaussian kernel with standard deviation 2.0.  Low resolution resizes each
image to $64\times64$ and back to the gate's $224\times224$ input.  Grayscale conversion
replicates one intensity channel into three.  The transformations are deterministic and
do not alter the reference modality.

\begin{table}[t]
\centering
\caption{\textbf{Superseded protocol} (earlier two-cohort gate study; replaced by the five-lane protocol of \cref{sec:supp_bench_method}; not used for any claim). Full corruption ledger. Brackets are 95\% item-bootstrap intervals.}
\label{tab:router_corruption_ledger}
\small
\begin{tabular}{@{}lrrl@{}}
\toprule
Input & Correct / $n$ & Accuracy & 95\% interval \\
\midrule
Unmodified & 749/750 & 0.99867 & [0.99600, 1.00000] \\
Gaussian blur & 743/750 & 0.99067 & [0.98267, 0.99733] \\
Low resolution & 742/750 & 0.98933 & [0.98133, 0.99600] \\
Grayscale & 658/750 & 0.87733 & [0.85333, 0.90000] \\
\bottomrule
\end{tabular}
\end{table}

Blur and low resolution preserve most observed decisions, whereas grayscale produces the
largest measured regression.  The aggregate ledger cannot distinguish loss of color from
other channel-statistic changes, and it does not persist errors by route.  A production
gate should demonstrate within-modality task discrimination, per-route robustness, and
unknown-input rejection rather than rely on broad source separation.

\subsection{Auditable route traces}

Each trace stores the basename, reference route, predicted route, and selected-class
softmax confidence.  Five evenly spaced items from the external file order are persisted.
They are examples of the output schema, not a random qualitative sample and not an error
analysis sample.

\begin{table*}[t]
\centering
\caption{\textbf{Superseded protocol} (earlier two-cohort gate study; replaced by the five-lane protocol of \cref{sec:supp_bench_method}; not used for any claim). All persisted external route traces. Confidence is the learned gate's softmax
score for the selected route and is not calibrated probability.}
\label{tab:route_traces_all}
\small
\begin{tabular}{@{}llllr@{}}
\toprule
File & Reference & Selected & Correct & Confidence \\
\midrule
\texttt{MCUCXR\_0001\_0.png} & chest X-ray & chest X-ray & yes & 0.99924 \\
\texttt{481.png} & endoscopy & endoscopy & yes & 0.99761 \\
\texttt{294.png} & endoscopy & endoscopy & yes & 0.99707 \\
\texttt{509.png} & endoscopy & endoscopy & yes & 0.99558 \\
\texttt{80.png} & endoscopy & endoscopy & yes & 0.98488 \\
\bottomrule
\end{tabular}
\end{table*}

The schema deliberately omits patient identifiers and absolute source paths.  It also
does not include a rejection score, calibration flag, or specialist output.  The current
runner evaluates router and specialist modules through one interface but does not
automatically invoke any specialist from any gate prediction.  Generalist-specialist collaboration,
medical mixtures of experts, and parameter-efficient routed adapters solve related but
different composition problems
\citep{he2024gsco,nath2024vila,jiang2024m,doerrich2026mopet,manzari2026sparse}.

\subsection{Duplicate and failure analysis}

One of the 500 in-source test files is byte-identical to a training file.  Removing it
leaves 499 correct routes out of 499, so the overlap does not explain the nominally
perfect score.  It does not follow that the split is leakage-free: images from one source
can share acquisition signatures, and exact hashing cannot detect related images or
near-duplicates.

The external set contains 612 endoscopy images and 138 chest radiographs.  Aggregate
accuracy is consequently weighted toward endoscopy, and the result cannot expose errors
on the three absent modalities.  It also gives no evidence for CT, MRI, waveforms, text,
or genomics.  Before clinical use, the gate needs a source-held-out evaluation spanning
every claimed route, a within-modality task test, calibrated abstention for unknown or
low-quality inputs, and an end-to-end safety check that prevents an unsupported specialist
from being called.  These are requirements, not results of the current release.

%% file: sections/app_specialists.tex
\section{Evaluation suite: Specialist Audit and Corrected Evaluators}\label{sec:app_specialists}

The specialist study is an inference audit of supplied checkpoints.  It does not recreate
their training runs.  That distinction protects the paper from promoting preliminary
best-epoch notebook entries when only a final checkpoint is available, and it allows data
and evaluator defects to be corrected without silently changing model weights.  The five
lanes cover chest classification, polyp segmentation, pathology patch classification,
fundus grading, and mammography classification.  They share a harness, not a common
metric.

\subsection{Audit contract}

Every checkpoint is loaded once in evaluation mode.  The evaluator reconstructs the
local split, produces item-level scores, runs the applicable metric, and persists the
applicable estimates. Duplicate-audited classifiers retain both raw and clean views.  A correction is permitted only when it repairs test-set
membership or score geometry without fitting the model on the corrected test set.  The
release applies two such classes of correction: exact train/test content exclusion for
classification and original-coordinate mask handling plus complete subset enumeration
for segmentation.

\begin{table*}[t]
\centering
\caption{Specialist audit map. ``Selection relationship'' identifies information that
limits interpretation even after evaluator correction.}
\label{tab:specialist_audit_map}
\small
\begin{tabular}{@{}p{0.19\textwidth}p{0.20\textwidth}p{0.25\textwidth}p{0.27\textwidth}@{}}
\toprule
Lane & Evaluation set & Correction & Selection relationship \\
\midrule
Chest & Montgomery & none; external fixed set & checkpoint trained on all Shenzhen images \\
Endoscopy & Kvasir validation & original-coordinate masks & same validation split selected checkpoint \\
Endoscopy & CVC-ClinicDB & all indexed subsets and mask geometry & no CVC target retraining \\
Pathology & PCam official test & 34 exact overlaps removed & supplied state is final, not logged best \\
Fundus & APTOS mirror holdout & 24 exact overlaps removed & random incomplete-mirror split \\
Mammography & CBIS mirror test & 27 exact overlaps removed & mirror lineage incompletely recorded \\
\bottomrule
\end{tabular}
\end{table*}

\begin{figure*}[t]
\centering
\includegraphics[width=\textwidth]{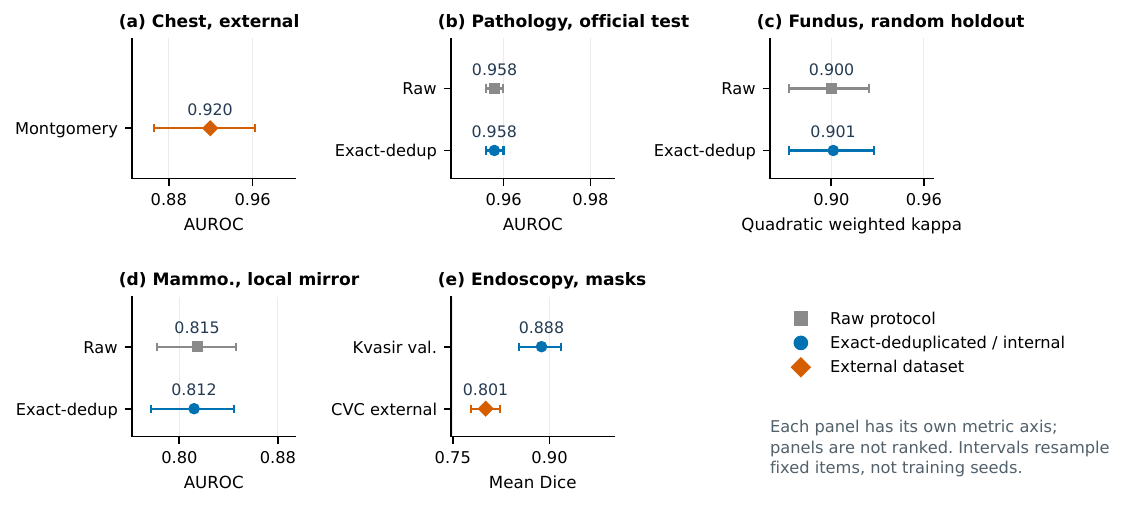}
\caption{Five-domain diagnostic scorecard. Every panel uses its own task metric and fixed-set uncertainty axis, and values should be read within panels rather than ranked across domains. Exact cross-split duplicate exclusion leaves the APTOS, CBIS-DDSM, and PatchCamelyon conclusions nearly unchanged. Diamonds denote evaluation on a distinct dataset: the Shenzhen-trained chest specialist reaches 0.9196 AUROC on Montgomery, and the Kvasir-trained segmenter reaches 0.8011 mean Dice on CVC-ClinicDB. Evaluation sizes are 138 Montgomery images, 32,734 deduplicated PCam patches, 562 deduplicated APTOS images, 614 deduplicated CBIS-DDSM images, 120 Kvasir validation images, and 612 CVC images. These are public benchmark stress tests, not prospective clinical validation.}
\label{fig:scorecard}
\end{figure*}

\subsection{Exact-duplicate classification audit}
\Cref{fig:scorecard} summarizes every registered lane on its own metric axis.

For APTOS and CBIS-DDSM, complete file bytes are hashed against the reconstructed
training split.  For PCam, raw patch arrays are hashed while streaming the train HDF5
file.  A test item with an exact training match is excluded from the clean view; labels
and predictions for all other items are untouched.

\begin{table}[t]
\centering
\caption{Effect of exact-overlap exclusion. The score change is clean minus raw and is
shown to expose direction rather than to reward a correction.}
\label{tab:duplicate_effects}
\footnotesize
\setlength{\tabcolsep}{4pt}
\begin{tabular}{@{}llrrrr@{}}
\toprule
Dataset & Metric & Raw $n$ & Overlap & Raw & Clean \\
\midrule
APTOS mirror & QWK & 586 & 24 & 0.90031 & 0.90130 \\
CBIS mirror & AUROC & 641 & 27 & 0.81462 & 0.81203 \\
PatchCamelyon & AUROC & 32,768 & 34 & 0.95796 & 0.95788 \\
\bottomrule
\end{tabular}
\end{table}

The APTOS clean estimate is based on 562 items, CBIS on 614, and PCam on 32,734.  Exact
exclusion slightly raises APTOS QWK and slightly lowers the other two scores.  This
nonuniform direction is useful: the audit is identifying content overlap rather than
choosing a filter that makes every number better.  However, exact bytes are only the
easiest form of leakage.  The mirrors lack sufficient identifiers to rule out patient
overlap, transformed duplicates, or multiple views from a shared case.

The APTOS audit retains a second limitation.  The original folder is an incomplete mirror
split by a seeded random image permutation.  The raw checkpoint reaches 0.85666 accuracy
and 0.90031 QWK, while the clean view reaches 0.86299 and 0.90130.  Neither should be called an
official-competition result.  Recent studies use APTOS as a development set and show
large losses on MESSIDOR-2 even when internal discrimination is high
\citep{m2026well,q2026order,gr2026two}.  Those external results reinforce, rather than
substitute for, the missing external test here.

The CBIS audit likewise respects its mirror boundary.  The supplied PNG tree preserves
train/test directory names, but its exact conversion lineage is unrecorded.  CBIS-DDSM
was designed to improve reproducibility by standardizing curated mammography data
\citep{lee2017curated}. Using an undocumented derivative forfeits part of that benefit.
Transparent CBIS pipelines and cross-sensor benchmarks show why subset and preprocessing
details are load-bearing \citep{liao2024transparency,s2026cross}.  We therefore report
0.81203 clean AUROC as a local-mirror checkpoint audit, not a canonical CBIS leaderboard
entry.

\subsection{PatchCamelyon final-versus-best discrepancy}

The supplied file \texttt{pcam\_convnext\_tiny\_full.pt} is the final checkpoint from the
full-data earlier run.  Re-evaluation produces 0.95796 raw and 0.95788 after removing 34
exact train/test duplicates.  The preliminary notebook instead records 0.9628 for the all-data
run and 0.9636 as the best test AUROC in a 100,000-patch run.  No corresponding best
checkpoint is present in the release bundle, so neither preliminary number can be
reproduced from the supplied state dictionary.  In addition, the 100,000-patch run
evaluated the official test set after every epoch, making the reported best value a
test-selected result.

This discrepancy is not evidence of data saturation or of a pathology representation
ceiling.  It demonstrates that checkpoint selection metadata is necessary.  PCam is a
tractable patch benchmark \citep{veeling2018rotation}; current
pathology foundation models evaluate richer patch and whole-slide tasks with different
encoders and aggregation \citep{rj2024towards,xu2024whole,vorontsov2023virchow,
zimmermann2024virchow}.  The release makes no rank claim across those endpoints.  A proper
PCam replication should choose checkpoints on a validation split, preserve the selected
state, and evaluate the official test set once.

\subsection{Original-coordinate segmentation correction}

The refreshed segmentation path requests original-coordinate predictions through
\texttt{retina\_masks=True}.  For each image, it reads the reference mask at its native
height and width, thresholds the reference at 127, resizes each predicted instance mask
to that exact geometry, thresholds predictions at 0.5, and takes their pixel-wise union.
Dice is then computed between this union and the reference.  The preliminary evaluator
instead resized masks produced in a letterboxed inference coordinate system as though
they were already aligned to the original image.  That geometry path could move the
predicted boundary independently of model quality.

On the 120-image Kvasir validation set, the corrected evaluator yields mean Dice 0.88770
with interval [0.85329, 0.91851] and median 0.95555.  The preliminary ledger recorded
mean 0.8795 and median 0.9465 at the default confidence setting.  The correction improves
both summaries, but the validation set was used to select \texttt{best.pt}; this is not
independent evidence.  Kvasir-SEG itself provides manually annotated and expert-verified
masks \citep{jha2019kvasir}.  Boundary ambiguity and small-polyps remain difficult even
for purpose-built systems \citep{fan2020pranet,lou2022caranet,y2026bar,r2026mbrsnet}.

\subsection{Complete CVC-ClinicDB enumeration}

The preliminary transfer notebook reported mean Dice 0.805 on 551 CVC images.  Inspection
showed that the earlier path enumeration omitted the directory named
\texttt{validation}.  The refreshed iterator uses one wildcard level for every split
directory and evaluates all 612 image-mask pairs.  Together with original-coordinate mask
handling, this yields mean Dice 0.80108 with interval [0.77816, 0.82353] and median
0.92517.  The corrected value is slightly lower because it covers the full indexed
dataset and a repaired evaluator.  It supersedes the 551-image notebook entry.

The Kvasir checkpoint receives no CVC labels or updates.  This makes the result a genuine
source-to-target stress test, but not a comparison with methods trained on CVC.  Prior
work evaluates polyp architectures in several directions and with heterogeneous
splits \citep{jha2021comprehensive,sharma2022li,park2022swine,g2026sam}.  A matched
comparison would lock the same training images, target items, resizing, post-processing,
and metric code for every method.

\subsection{Chest external checkpoint}

The binary ConvNeXt checkpoint trained on all Shenzhen images is evaluated on all 138
Montgomery images, producing AUROC 0.91961 with interval [0.86616, 0.96250].  The two
collections come from different institutions and countries \citep{s2014two}.  No
Montgomery item is used for fitting or selection in the released evaluator.  The interval
is wider than the in-source TB probe interval because Montgomery is small.  Commercial
field evaluations further show that TB performance depends on equipment, age, and prior
disease history \citep{zz2021tuberculosis,aj2021independent}; this single external public
set does not cover those deployment axes.

\subsection{Earlier-to-released discrepancy ledger}

\begin{table*}[t]
\centering
\caption{Earlier ledger entries and their disposition. Preliminary values from earlier notebooks
are historical context, not substitutes for released runs; raw-run values are measured.}
\label{tab:specialist_discrepancies}
\small
\begin{tabular}{@{}p{0.24\textwidth}p{0.18\textwidth}p{0.17\textwidth}p{0.30\textwidth}@{}}
\toprule
Setting & Earlier ledger & Released & Disposition \\
\midrule
TB ConvNeXt, five folds & preliminary $0.9545\pm0.012$ AUROC & not retrained & fold states absent; historical only \\
PCam, 100k training patches & preliminary 0.9636 best-test AUROC & not rerun & test inspected each epoch \\
PCam, all training patches & preliminary 0.9628 best-test AUROC & 0.95796 raw, 0.95788 clean & best state absent; final state evaluated \\
Kvasir validation & preliminary 0.8795 mean Dice & 0.88770 & mask geometry corrected; selection set \\
CVC transfer & preliminary 0.805 mean Dice on 551 & 0.80108 on 612 & omitted subset and geometry corrected \\
APTOS mirror & raw run: 0.9003 QWK & 0.90130 clean & exact duplicates excluded \\
CBIS mirror & raw run: 0.8146 AUROC & 0.81203 clean & exact duplicates excluded \\
\bottomrule
\end{tabular}
\end{table*}

The governing rule is simple: a score that cannot be regenerated from an available
checkpoint and documented evaluator remains preliminary.  A corrected value may be lower
or higher; the direction is immaterial.  This policy is the specialist registry's main
safety property because it prevents an attractive notebook maximum from silently becoming
a release claim.

Finally, the classification lanes use ImageNet or RAD-DINO components, and the segmenter starts from
the supplied YOLO/COCO lineage \citep{terven2023yolo}.  The
release contains no live router-to-specialist invocation.

%% file: sections/app_comparisons.tex
\section{Evaluation suite: Open, Closed, and Commercial Comparison Audit}\label{sec:app_comparisons}

The evaluation suite uses three comparison tiers.  A \emph{matched run} uses the same items,
folds, head, metric implementation, and uncertainty procedure.  \emph{Reported
same-task context} shares a dataset and target but differs in training or evaluation
protocol.  \emph{Capability context} concerns a different output, cohort, or clinical
endpoint and cannot support a numerical rank.  Only the ImageNet-versus-RAD-DINO probe is
a matched model comparison in this paper.

\subsection{Chest radiography: reported Ark+ context}

Ark+ is reported at $0.9907\pm0.0006$ on Shenzhen in Supplementary Table 4 of its paper, and
the same source reports $0.9643\pm0.0072$ for the ImageNet fine-tuning baseline
\citep{d2025fully}.
The evaluation suite's RAD-DINO probe's 0.98159 fold mean and Ark+'s reported value are numerically adjacent, but
Ark+ cyclically accrues heterogeneous chest-radiograph supervision and includes Shenzhen
among its pretraining tasks, while the evaluation suite fits frozen logistic probes under a
five-fold OOF protocol.  The reported numbers are not a head-to-head experiment, so no
ranking follows from their numerical order.

\begin{table*}[t]
\centering
\caption{Shenzhen comparison classes. Only the first two rows share every evaluation
item, fold, and logistic head. Ark+ rows are reported by \citet{d2025fully} under that
paper's protocol.}
\label{tab:ark_correction}
\small
\begin{tabular}{@{}p{0.31\textwidth}p{0.22\textwidth}lp{0.24\textwidth}@{}}
\toprule
Method & Shenzhen AUROC & Provenance & Comparison status \\
\midrule
Frozen ImageNet ConvNeXt & 0.90075 fold mean & run & matched encoder control \\
Frozen RAD-DINO & 0.98159 fold mean & run & matched experimental lane \\
Ark+ & reported $0.9907\pm0.0006$ \citep{d2025fully} & reported & same task, different protocol \\
ImageNet fine-tuning in Ark+ table & reported $0.9643\pm0.0072$ \citep{d2025fully} & reported & same task, different protocol \\
\bottomrule
\end{tabular}
\end{table*}

The paired evidence of the evaluation suite remains strong without a state-of-the-art claim: pooled
OOF AUROC improves by 0.08029 with a paired interval of [0.05845, 0.10347].  The proper
conclusion is that radiology-aligned frozen features decisively outperform this generic
frozen baseline under a controlled protocol.  RAD-DINO and Ark+ represent distinct open
foundation-model strategies \citep{perezgarcia2024exploring,d2025fully}; neither result
licenses a claim about prospective TB screening.

\subsection{Open same-task context beyond chest}

\begin{table*}[t]
\centering
\caption{Protocol audit for open academic context. Reported values are quoted only when
present in a verified source. A row sharing a metric is still not matched unless the
split, training data, selection rule, and evaluator agree.}
\label{tab:open_context_audit}
\small
\begin{tabular}{@{}p{0.13\textwidth}p{0.25\textwidth}p{0.20\textwidth}p{0.31\textwidth}@{}}
\toprule
Task & Evaluation-suite run & Reported context & Why no rank follows \\
\midrule
PCam & 0.95788 clean AUROC & reported ensemble AUC 0.9565 \citep{silva2023metastasis} & duplicate rule, training budget, and checkpoint selection differ \\
Kvasir & 0.88770 mean Dice & reported BAR-UNet $0.8798\pm0.0024$ \citep{y2026bar}; reported SAM2-RFANet 0.923 \citep{g2026sam} & different splits, seeds, architectures, and training \\
CVC & 0.80108 mean Dice, external & reported Li-SegPNet 0.9372 \citep{sharma2022li} & reported model is trained/validated under another protocol \\
APTOS & 0.90130 clean QWK & reported ORDER-DR $0.8960\pm0.0049$ \citep{q2026order} & incomplete random mirror versus locked held-out splits \\
CBIS & 0.81203 clean AUROC & reported Mammo-Clustering 0.805 \citep{yang2024mammo}; reported transparent pipeline 0.863 \citep{liao2024transparency} & local PNG lineage, subsets, and model targets differ \\
\bottomrule
\end{tabular}
\end{table*}

\paragraph{PatchCamelyon.}
PCam was designed as an accessible metastasis-patch benchmark
\citep{veeling2018rotation}.  The released final checkpoint's
clean AUROC is numerically close to a reported VGG-based ensemble result
\citep{silva2023metastasis}, but the protocols are not reconstructed side by side.  More
recent pathology foundation models target multiple tissues, biomarkers, or whole-slide
aggregation \citep{rj2024towards,xu2024whole,vorontsov2024foundation,
zimmermann2024virchow}.  Those broader endpoints are relevant design context, not PCam
baselines.  Comparative pathology studies also find that the best encoder depends on the
downstream task and deployment cost \citep{campanella2025clinical,d2025understanding}.

\paragraph{Polyp segmentation.}
Kvasir-SEG enables direct mask evaluation \citep{jha2019kvasir}, but its literature uses
many split and cross-dataset conventions.  ResUNet++, PraNet, ColonSegNet, CaraNet, and
hybrid transformer methods emphasize different combinations of overlap, boundary
quality, speed, and transfer
\citep{jha2019resunet,fan2020pranet,jha2021real,lou2022caranet,park2022swine}.  The evaluation suite uses a 120-image model-selection validation set for Kvasir and an unretrained 612-image
CVC external set.  A reported CVC value from a model fitted on CVC is therefore not a
measure of retained source-to-target performance.  The corrected evaluator strengthens
provenance but cannot harmonize training data after the fact.

\paragraph{Fundus grading.}
The APTOS clean QWK is measured on an incomplete local mirror with a random image split.
ORDER-DR reports a similar internal metric under a locked validation-selected protocol
and then substantially lower external agreement on MESSIDOR-2 \citep{q2026order}.
Frozen-encoder benchmarking likewise finds that internal AUC can conceal large external
and calibration failures \citep{m2026well}, while RETFound motivates retina-specific
pretraining at far larger scale \citep{zhou2023foundation}.  These studies show why a
decimal comparison on APTOS alone is insufficient.

\paragraph{Mammography.}
CBIS-DDSM was released precisely to address non-replicable subsets
\citep{lee2017curated}.  The evaluation suite's mirror does not retain enough conversion metadata
to claim canonical equivalence.  Reported CBIS systems range from transparent
classification pipelines to multiview, multi-scale, and foundation-feature approaches
\citep{liao2024transparency,yang2024mammo,jovisic2026mil,y2026visualizing}.  Controlled
cross-country evidence finds that architecture rankings and calibration change across
sensors and populations \citep{s2026cross}; harmonization and domain-adaptation studies
make the same point from different interventions
\citep{zafari2025mammoclean,liu2026unsupervised}.  The dispatch prototype's mammography lane is therefore a checkpoint
audit on one local mirror, not a claim of best mammography performance.  The wider
mammography literature reinforces the point that protocol, not architecture alone, sets
the achievable number: region-of-interest hybrids, topological conditioning, staged
divide-and-conquer training, and joint segmentation--classification networks all report
results on differently constructed CBIS-DDSM subsets
\citep{asad2026hybrid,fanning2025topological,jaamour2023divide,noor2026bilog}.  Fundus and
pathology show the same pattern, with automated-screening platforms and optimizer or
backbone variations moving reported scores independently of the frozen-feature question we
study \citep{t2026auto,wan2021densenet}.

\subsection{Commercial systems as capability context}

No commercial product or closed API was run on the evaluation suite's fixed images.  Their
published studies answer different questions and must remain in a separate table.

\begin{table*}[t]
\centering
\caption{Capability-only context. No numerical ranking against the evaluation suite is made.}
\label{tab:commercial_capability}
\small
\begin{tabular}{@{}p{0.19\textwidth}p{0.27\textwidth}p{0.23\textwidth}p{0.21\textwidth}@{}}
\toprule
System class & Published endpoint & Evaluation-suite endpoint & Missing bridge \\
\midrule
Commercial TB CAD & triage against Xpert in field cohorts \citep{zz2021tuberculosis,aj2021independent} & AUROC on public Shenzhen/Montgomery & same patients, reference standard, threshold, field workflow \\
GI Genius CADe & real-time detection and adenoma detection rate in a randomized trial \citep{a2020efficacy} & still-image pixel Dice & prospective video workflow and matched detection endpoint \\
Closed multimodal endoscopy models & video-level lesion identification \citep{hassan2025accuracy} & mask overlap on still frames & same videos, temporal protocol, mask output \\
General multimodal X-ray service & image interpretation text \citep{pg2025accuracy} & binary TB score & same target, scoring rubric, and cohort \\
Chest report foundation model & report drafting and reader workflow \citep{chen2024vision} & modality routing and binary scores & report endpoint, reader study, same cases \\
Pathology foundation systems & patch, biomarker, or specimen endpoints \citep{vorontsov2023virchow,vorontsov2024foundation} & PCam patch AUROC & identical patch task, data, and head \\
\bottomrule
\end{tabular}
\end{table*}

Independent TB studies are more clinically informative than a public-benchmark
leaderboard because they use microbiological reference testing and document performance
variation with age, prior TB, and equipment \citep{zz2021tuberculosis,
aj2021independent}.  They do not make the evaluation suite numerically better or worse: Shenzhen
and a field screening cohort have different prevalence, case mix, reference standards,
and operating points.

GI Genius offers the converse example.  Its randomized evidence concerns real-time
computer-aided detection and patient-level adenoma detection, not pixel segmentation
\citep{a2020efficacy}.  The dispatch prototype's colonoscopy lane emits a binary mask on benchmark frames.  A mask is a
different output, not automatically a stronger clinical capability.  Similarly,
commercial CADe and general multimodal models can be compared on video-level detection
\citep{hassan2025accuracy}, but those results cannot be converted into Dice without
ground-truth masks and a matched frame protocol.

Closed or general-purpose multimodal systems often emit free text rather than a calibrated
task score.  Report-generation and chest interpretation studies provide useful workflow
and safety evidence \citep{chen2024vision,pg2025accuracy}, while negative transfer results
show that broad vision-language pretraining need not produce a strong dense medical
classifier \citep{fisher2025vision}.  The evaluation suite does not claim feature parity,
regulatory equivalence, or superiority over those services.

\subsection{Requirements for a fair head-to-head study}

A future open-versus-closed comparison would require one authorized, de-identified item
set; identical target definitions; the same unit of analysis; prespecified operating
points; a common output parser; and uncertainty clustered at the patient or site level
when appropriate.  For masks, every system would need to return a mask in the original
coordinate frame.  For TB triage, every system would need the same microbiological
reference.  For reports, blinded clinicians would need a shared rubric and workflow.
Latency, availability, abstention, licensing, and failure handling should be reported
alongside task quality.

Until such a study exists, the strongest defensible comparison is internal and paired:
with images, folds, and logistic heads held fixed, RAD-DINO improves paired OOF AUROC over
the ImageNet ConvNeXt probe by 0.08029, with interval [0.05845, 0.10347].  Every other
external number in this appendix is either explicitly reported context or an independently
measured but protocol-specific specialist result.

%% file: sections/app_reproducibility.tex
\section{Evaluation suite: Reproducibility Checklist and Repository Guide}\label{sec:app_reproducibility}

The release is designed around one command-line entry point and JSON-first provenance.
Scientific runs read medical data and supplied checkpoints in place.  The smoke path uses
generated labels and downloads nothing.  This separation allows a user to validate
basic bootstrap and result-writing plumbing without receiving
medical images, while preventing a procedural smoke result from being presented as a
benchmark result.

\subsection{Recorded environment}

The refreshed suite ran on a single GPU with 16 GB of memory and Python 3.13.7.  No LLM query is made by an experiment.
The recorded wall time for the router, paired probes, and specialist audit together is
609.25 seconds.  Device selection prefers an available GPU, then CPU.  This is a portability
rule, not a claim that runtimes match across devices.

\begin{table}[t]
\centering
\caption{Direct-dependency snapshot used for the committed result refresh. Transitive
packages remain platform-specific.}
\label{tab:dependency_lock}
\small
\begin{tabular}{@{}llll@{}}
\toprule
Package & Version & Package & Version \\
\midrule
certifi & 2025.8.3 & h5py & 3.16.0 \\
matplotlib & 3.10.8 & numpy & 2.3.5 \\
opencv-python & 5.0.0.93 & pillow & 12.0.0 \\
scikit-learn & 1.8.0 & torch & 2.13.0 \\
torchvision & 0.28.0 & transformers & 5.8.0 \\
ultralytics & 8.4.120 & & \\
\bottomrule
\end{tabular}
\end{table}

The portable \texttt{requirements.txt} specifies lower bounds.  The lock snapshot records
the direct versions above.  Reproducing JSON bytes most closely requires the recorded
versions, architecture, seeds, data bytes, and checkpoint bytes.  A different compatible
environment may reproduce the conclusion while changing low-order floating-point digits.

\subsection{Installation and smoke test}

From the repository root:
{\scriptsize
\begin{verbatim}
python3 -m venv .venv
source .venv/bin/activate
python -m pip install --upgrade pip
pip install -r requirements-lock.txt
export SSL_CERT_FILE="$(python -m certifi)"
python run_experiment.py --smoke \
  --out /tmp/healthrouter-smoke
\end{verbatim}
}

The smoke command creates ten procedural route labels, copies them as predictions,
exercises deterministic seeding and the bootstrap function, and writes
\texttt{smoke.json}.  Its expected fields include
\texttt{provenance="procedural smoke only"}, \texttt{n\_samples=10},
\texttt{smoke\_pass=1}, and a routing-accuracy block.  Perfect smoke accuracy only confirms
the plumbing of a generated identity task.  It is not part of any scientific table.

\subsection{Full evaluation commands}

The environment variable must point to a directory containing both the expected
\texttt{data/} tree and supplied checkpoint files:
{\scriptsize
\begin{verbatim}
export HEALTHROUTER_DATA_ROOT="/path/to/experiments"

python run_experiment.py --method router \
  --seed 0 --data-root "$HR_ROOT" --out results
python run_experiment.py --method tb_probes \
  --seed 0 --data-root "$HR_ROOT" --out results
python run_experiment.py --method encoder_grid \
  --seed 0 --data-root "$HR_ROOT" --out results
python run_experiment.py --method cascade \
  --seed 0 --data-root "$HR_ROOT" --out results
python run_experiment.py --method specialists \
  --seed 0 --data-root "$HR_ROOT" --out results
python run_experiment.py --method aggregate \
  --out results
python scripts/make_figures.py
\end{verbatim}
}

Here \texttt{HR\_ROOT} abbreviates \texttt{HEALTHROUTER\_DATA\_ROOT}.  The order matters
only for aggregation: \texttt{aggregate} requires \texttt{router.json},
\texttt{tb\_probes.json}, and \texttt{specialists.json} to exist, and then writes
\texttt{main\_results.json} and \texttt{ablations.json}.  \texttt{encoder\_grid} and
\texttt{cascade} are independent of that order.  The figure script reads committed JSON and
never inspects medical images or reruns inference.  It writes six figure stems, each in PDF
and 300-dpi PNG, plus a caption and takeaway manifest.

\subsection{Expected data layout}

{\scriptsize
\begin{verbatim}
data/
  ChinaSet_AllFiles/CXR_png/
  MontgomerySet/CXR_png/
  Kvasir-SEG/
  kvasir_yolo/
  cvc_clinicdb/*/{images,masks}/
  aptos_img/grade/
  cbis_ddsm_1024/**
  camelyonpatch_level_2_split_{train,test}_{x,y}.h5
  router_pcam_tmp/
router_convnext_tiny.pt
tb_convnext_tiny_full.pt
aptos_convnext_tiny.pt
cbis_convnext_tiny.pt
pcam_convnext_tiny_full.pt
runs/segment/runs/kvasir_seg/weights/best.pt
\end{verbatim}
}

The Shenzhen loader validates its count and stops if it is not 662.  Other loaders expose
their observed counts through persisted results and the protocol ledger.  APTOS and CBIS
are local mirrors with explicit lineage caveats.  Substituting canonical or alternate
mirrors creates a new run condition.  Dataset origin papers should be cited with any
derived evaluation \citep{s2014two,jha2019kvasir,veeling2018rotation,
lee2017curated}.

\subsection{Seeds, revisions, and fixed constants}

\begin{table*}[t]
\centering
\caption{Persisted controls needed to interpret repeatability.}
\label{tab:repro_controls}
\small
\begin{tabular}{@{}p{0.34\textwidth}p{0.25\textwidth}p{0.30\textwidth}@{}}
\toprule
Control & Value & Scope \\
\midrule
Data-split seed & 42 & Shenzhen folds, router pool, APTOS holdout \\
CLI seed & 0 & Python, NumPy, PyTorch, routing heads \\
Bootstrap seed & 2026 & fixed-item interval draws \\
Router subset seed & 2026 & data-scale subset sequence \\
Default bootstrap draws & 10,000 & most classification and Dice intervals \\
Router-corruption draws & 2,000 & corruption accuracy intervals \\
PCam bootstrap draws & 1,000 & raw and clean test AUROC \\
RAD-DINO revision & \texttt{110cbc18\allowbreak d5133582\allowbreak e320b43d\allowbreak53bf5c44\allowbreak e410c936} & processor and model \\
Segmentation thresholds & confidence 0.25, mask 0.5 & Kvasir and CVC \\
\bottomrule
\end{tabular}
\end{table*}

The five TB folds have test sizes 134, 132, 132, 132, and 132.  Corresponding train sizes
are 528, 530, 530, 530, and 530.  Router scale uses per-modality caps of 10, 25, 50, 100,
200, and 400, with five subset repeats at every cap.  At the largest cap, the local split
provides 400, 387, 384, 400, and 400 items across the five classes.  The release records fold
and subset variation but not neural retraining variation.

\subsection{Result schemas}

\begin{table*}[t]
\centering
\caption{Canonical JSON ledgers and their contract.}
\label{tab:json_contracts}
\small
\begin{tabular}{@{}p{0.24\textwidth}p{0.66\textwidth}@{}}
\toprule
File & Required interpretation \\
\midrule
\texttt{router.json} & class order, seed, in-source and external blocks, baselines, corruption blocks, scale repeats, traces, runtime \\
\texttt{tb\_probes.json} & paired fold scores, OOF blocks, paired difference, encoder revision, runtime \\
\texttt{specialists.json} & raw/clean classification blocks, exact-overlap counts, external chest, segmentation means/medians, runtime \\
\texttt{protocol.json} & hardware, seeds, resample counts, local index counts, resolutions, thresholds, hash algorithms \\
\path{reported_context.json} & externally reported values, source identity and location, protocol warning \\
\texttt{main\_results.json} & aggregation of run ledgers plus separately marked preliminary seed entries \\
\texttt{ablations.json} & compact views of the paired representation-package, source-shift, corruption, scale, and duplicate analyses \\
\texttt{smoke.json} & procedural ten-item import, bootstrap, seed, and JSON-writing check; not a scientific result \\
\path{release_metadata.json} & artifact name and typed node/edge specification used by the pipeline schematic \\
\path{figures/figures.json} & output filenames, draft captions, and intended figure takeaway \\
\bottomrule
\end{tabular}
\end{table*}

Interval-bearing scientific point-estimate blocks use \texttt{value}, \texttt{ci\_low}, and
\texttt{ci\_high}; accuracy blocks in that subset also include \texttt{correct} and
\texttt{n}.  Scale summaries store \texttt{mean} and \texttt{std}; frozen-ImageNet-ConvNeXt
router summaries additionally store \texttt{replicates}, while descriptive accuracy and median-Dice fields may be scalars.
A route trace contains
\texttt{file}, \texttt{true\_route}, \texttt{predicted\_route}, and
\texttt{confidence}.  The aggregation function refuses to continue when a required run
ledger is missing.  Reported Ark+ context is kept in a different JSON object from run
results, which prevents a literature value from acquiring run provenance during figure
generation.

\subsection{Fresh-copy verification}

A fresh-copy check should proceed in four layers.  First, install the locked direct
dependencies and run the procedural smoke test without a data root.  Second, run figure
generation from the committed ledgers and compare the set of expected PDF/PNG filenames.
Third, after separately obtaining authorized data and checkpoints, verify the directory
manifest and run each scientific method into a new output directory.  Fourth, aggregate
only that new directory and compare its scientific fields against the committed ledger.
Differences may reflect documented floating-point effects or different router membership
when local path enumeration changes.  Exact router-split replay would require the original
ordered path manifest, which is not persisted in this release.

A fresh-copy user should also verify negative properties: no image or checkpoint is
bundled, no full method can run without an explicit data root, the reported-context file
is not treated as a run, and the smoke output labels itself procedural.  Reproducibility
work in mammography and pathology likewise emphasizes that transparent preprocessing,
split definitions, and callable benchmark code are part of the scientific result
\citep{liao2024transparency,campanella2025clinical}.

\subsection{Artifact checklist}

The repository contains an MIT license for original code, third-party notices, portable
and locked requirements, one CLI, modular indexing/metrics/model code, committed JSON
ledgers, a procedural sample-data description, and regenerable figures.  The full suite
requires restricted data and supplied checkpoints and therefore is not a
standalone-data package.  Checkpoint byte hashes, complete training seeds, canonical
APTOS/CBIS mirror manifests, patient identifiers, and an independent Kvasir selection set
remain missing.  These omissions are declared so that successful execution is not
mistaken for complete experimental replication.

%% file: sections/app_ethics.tex
\section{Evaluation suite: Ethics, Licenses, and Intended Use}\label{sec:app_ethics}

This release is intended for retrospective research on public benchmark images and
authorized local checkpoints.  It is not a medical device, does not provide medical
advice, and must not be used to diagnose, triage, treat, or exclude disease.  Strong
benchmark discrimination is only one gate in clinical evidence; calibration, subgroup
performance, distributional robustness, workflow integration, and governance require
separate validation \citep{raposo2026accuracy,subbaswamy2019development}.

\subsection{Intended and prohibited use}

Permitted research uses include reproducing the fixed-set audits, testing alternative
open encoders under identical Shenzhen folds, adding a properly licensed specialist to
the registry, and studying source-held-out or unknown-input routing.  Appropriate outputs
are aggregate benchmark metrics, de-identified route traces, corrected evaluation code,
and hypotheses for subsequent validation.

Prohibited uses include connecting the current gate to patient care, presenting softmax
confidence as calibrated clinical probability, using a router decision to suppress
human review, marketing a checkpoint as clinically superior, or extending the results to
CT, MRI, video, signals, genomics, or text.  The artifact neither
implements these lanes nor tests prospective consequences of a wrong route.

\subsection{Risk register}

\begin{table*}[t]
\centering
\caption{Foreseeable harms and evidence boundaries. ``Required mitigation'' describes a
precondition for deployment, not a feature already implemented.}
\label{tab:ethics_risks}
\small
\begin{tabular}{@{}p{0.20\textwidth}p{0.27\textwidth}p{0.22\textwidth}p{0.22\textwidth}@{}}
\toprule
Failure & Potential harm & Current evidence & Required mitigation \\
\midrule
Wrong route & unsupported specialist produces plausible output & five-lane external test, four gates, five conditions & calibrated abstention, compatibility checks, human-visible route \\
Unknown input & forced assignment to known class & 600 out-of-scope images, all dispatched; partial $k$-NN rejection & out-of-distribution detector and safe default \\
Miscalibration & confidence interpreted as risk & Learn-then-Test threshold, valid only for shifts seen at calibration & target-site calibration and operating-point study \\
Site shift & degraded ranking or masks & Montgomery and CVC stress tests & multi-site, source-held-out validation \\
Subgroup error & unequal missed disease burden & subgroup labels unavailable & prespecified demographic and equipment audit \\
Mirror leakage & inflated internal score & exact-byte audit only & patient-level manifest and canonical split \\
Mask misregistration & false boundary confidence & evaluator corrected retrospectively & geometry tests and visual quality control \\
Automation bias & clinician over-trusts routed output & no reader study & interface warnings and prospective human-factors study \\
\bottomrule
\end{tabular}
\end{table*}

The largest system risk is cascading failure.  A classifier error ordinarily
changes one prediction; a gate error may invoke a model whose output space is unrelated
to the input.  The release scores routing by applying gate decisions to specialist outputs computed on
each lane's own cohort; it never passes a misrouted image to the wrong specialist, so what
that specialist would return, and its end-to-end safety, are not measured.  A future
system must verify route-specialist compatibility, expose the selected route and its
evidence, and abstain when the input is unsupported or confidence is unreliable.

\subsection{Distribution shift and subgroup blind spots}

The random five-source split entangles modality with dataset.  Its nominally perfect
accuracy could encourage overconfidence if read without the external and corruption
studies.  In the earlier protocol (\cref{sec:app_router}), the statistics gate's fall from 0.99200 in source to 0.58267 externally and the
learned gate's grayscale accuracy of 0.87733 reveal source-style sensitivity and a
grayscale stress-test regression.  The latter does not isolate color as its mechanism.
Neither result measures performance by age, sex, race, disease
severity, scanner vendor, or prior disease history.

Independent TB evaluations find that commercial algorithms can vary with older age,
prior tuberculosis, and radiography equipment
\citep{zz2021tuberculosis,aj2021independent}.  Cross-country mammography work similarly
finds substantial degradation under sensor and population transfer
\citep{s2026cross,zafari2025mammoclean}.  Retinal studies report both discrimination and
calibration failure after an external dataset change \citep{m2026well,q2026order}.
These sources do not predict the evaluation suite's subgroup performance; they establish why the
unmeasured axes must remain explicit.

\subsection{Patient safety and human oversight}

The repository exposes research metrics, not a clinical recommendation.  A patient-care
version would need a defined intended population, prespecified thresholds, prospective
site validation, reader or workflow testing, incident monitoring, and a pathway for
clinicians to override or ignore the system.  It would also need to report errors at the
patient and site level rather than relying solely on item bootstrap intervals.

Clinical evidence can differ sharply from benchmark evidence.  A randomized study of
real-time colonoscopy CADe evaluates adenoma detection and workflow
\citep{a2020efficacy}; the dispatch prototype evaluates mask overlap on stored frames.  A chest
report model has been studied through radiologist workflow and editing time
\citep{chen2024vision}; the evaluation suite does not generate reports.  These examples show that
a clinically meaningful endpoint cannot be inferred from a technically richer output.

The system must also guard against automation bias.  A visually precise segmentation or
a high softmax score may appear authoritative even when the input is out of distribution.
Interface design should show the route, model identity, validation scope, and abstention
state, and should never suppress the original image.  Prospective human-factors work is
required to learn whether such disclosures are understood in time-constrained practice.

\subsection{Data governance and privacy}

The experiment bundle contains public, de-identified benchmark material but remains
restricted to read-in-place analysis.  No raw image, label file, checkpoint, or symlink is
copied into the publishable repository.  Route traces persist only a basename, reference
route, predicted route, and confidence; they omit absolute local paths and patient
identifiers.  This minimizes disclosure in the released ledger, but a basename can still
be linkable to a public dataset.  Applications should avoid exporting item-level traces
when local policy treats such identifiers as sensitive.

Public availability does not erase dataset governance.  Users must obtain Shenzhen and
Montgomery, Kvasir-SEG, CVC-ClinicDB, PatchCamelyon, APTOS, CBIS-DDSM, IDRiD, CMMD,
Camelyon17, BUSI and HAM10000 from authorized sources and comply with current upstream terms.  Dataset papers document their scientific
origin \citep{s2014two,jha2019kvasir,d2017benchmark,veeling2018rotation,lee2017curated}; they do not
grant this release authority to redistribute local copies.  Canonical patient-level
metadata are also needed before a fairness or privacy analysis can be considered
complete.

\subsection{Human-subjects review and consent}

Every image in this study comes from a publicly released, de-identified dataset used under
its custodian's terms of access. The work is a retrospective secondary analysis: we collected
no new data, had no interaction with patients and no access to identifying information.
No new informed consent was obtained. Ethics approval and consent for the original collections rest with
the original data custodians (dataset publications
\citep{s2014two,jha2019kvasir,d2017benchmark,veeling2018rotation,lee2017curated,porwal2018indian,cai2023online,bandi2019detection,aldhabyani2020dataset,tschandl2018ham}).

\subsection{Licenses and model-card obligations}

The repository's MIT license applies only to original code of this release.  It does not
relicense datasets, pretrained weights, fine-tuned checkpoints, or dependencies.
The executed Ultralytics YOLOv8 family is identified by \citet{terven2023yolo} and the
official interface documentation. Ultralytics states that its software and YOLO-derived weights use AGPL-3.0 by default,
with a separate license for proprietary use.\footnote{Current upstream terms:
\url{https://www.ultralytics.com/license}}  The RAD-DINO repository identifies an MIT
license, while its model card describes research use and excludes clinical practice.\footnote{
Pinned model card and files: \href{https://huggingface.co/microsoft/rad-dino/tree/110cbc18d5133582e320b43d53bf5c44e410c936}{RAD-DINO pinned revision}.}
Upstream terms can change, so users must review the controlling notices at the time of use.

The supplied local checkpoints have incomplete model cards: training seeds, full
selection traces, some mirror lineage, and byte hashes are missing.  A compliant model
registry should require, at minimum, an immutable checkpoint identity, data and label
provenance, intended population, metric and split definition, known subgroup results,
license, and prohibited uses.  A missing field should block clinical registration rather
than be inferred from an architecture name.

\subsection{Broader-impact boundary}

Routing can reduce redundant computation and make specialist provenance visible, but it
can also centralize failure and create false confidence in a single entry point.
Generalist medical AI proposals highlight the value of flexible multimodal systems and
the corresponding regulatory challenges \citep{moor2023foundation,tu2023towards}.
Mixture-of-experts and generalist-specialist systems offer technical mechanisms for
composition \citep{he2024gsco,jiang2024med,nath2024vila}, yet none removes the need to
validate the deployed route, expert, cohort, and workflow together.

The release's appropriate near-term impact is methodological: make split leakage,
source shortcuts, checkpoint provenance, evaluator geometry, and incompatible comparison
classes hard to hide.  The release should be judged by that auditability and by its paired
encoder result, not by an unsupported promise of one model for every patient or modality.

%% file: sections/app_failures.tex
\section{Evaluation suite: Failure Cases and Research Roadmap}\label{sec:app_failures}

This section lists the claims and artifacts of the earlier evaluation suite that did not pass
audit, with the evidence, the correction, and a bounded next test for each.  Small effects are
kept because source shortcuts, checkpoint selection, and coordinate errors can recur on larger
deployment sets.

\subsection{Claim and artifact failures}

\begin{table*}[t]
\centering
\caption{Audit failures, their measured evidence, and bounded next tests. Scores are from
the released or preliminary ledgers as labeled.}
\label{tab:failure_ledger}
\small
\begin{tabular}{@{}p{0.18\textwidth}p{0.25\textwidth}p{0.25\textwidth}p{0.23\textwidth}@{}}
\toprule
Failed claim or path & Evidence & Correction & Bounded next test \\
\midrule
Perfect gate implied universal routing & 500/500 in-source with sources and modalities entangled & call it a source-recognition diagnostic & hold out every source and test multiple tasks within one modality \\
External gate covered five modalities & 749/750 external items, but only chest and endoscopy & scope result to two modalities & acquire independent pathology, fundus, and mammography sources \\
Color was unimportant & grayscale accuracy is 0.87733 & expose the aggregate regression without assigning a mechanism & train source-balanced color ablations and test per modality \\
PCam best score was reproducible & final checkpoint gives 0.95796 raw and best checkpoint is absent & release final-state 0.95788 clean & select on validation and evaluate test once \\
Old masks used correct geometry & corrected Kvasir mean/median are 0.88770/0.95555 & request original-coordinate masks & add synthetic geometry unit tests \\
CVC transfer covered the full set & preliminary notebook entry used 551 while the refreshed path has 612 & report 0.80108 on all items & freeze an explicit file manifest \\
Exact duplicates were harmless by assumption & 24 APTOS, 27 CBIS, 34 PCam overlaps & retain raw and clean views & add perceptual and patient-level audits \\
Non-image routing existed & no CT/MRI, signal, genomic, or text lane runs & remove universal-input diagram claims & add one typed lane only after an executable evaluation exists \\
\bottomrule
\end{tabular}
\end{table*}

\paragraph{Dataset recognition masquerading as routing.}
The five modalities are drawn from five visually distinct source datasets.  Both learned
and frozen gates reach perfect in-source accuracy, while a shallow image-statistics gate
reaches 0.99200.  That result is too high to establish semantic task reasoning because
source signatures alone are predictive.  On Montgomery plus CVC, the statistics gate
falls to 0.58267 while the learned gate reaches 0.99867.  This is useful evidence for two
source-shifted modalities, but source and task are still not disentangled.  Prior modality
classifiers and gatekeepers address related recognition problems
\citep{smidt2026automated,m2026radioai}. The dispatch prototype's next test must be harder, not
merely larger.

\paragraph{Grayscale exposes the shortcut boundary.}
Blur and low-resolution resampling leave external accuracy near 0.99, but grayscale
conversion lowers it to 0.87733.  This intervention changes color and channel statistics
simultaneously, and the aggregate ledger does not localize errors by route.  It therefore
establishes a regression without identifying its mechanism.  A follow-up should report a
confusion matrix by modality, use source-
balanced color augmentation, and test whether improvements transfer to absent external
modalities.

\paragraph{Missing best checkpoint.}
The preliminary PCam notebook records 0.9628 for the full-data run and 0.9636 for a 100,000-patch
best-test epoch.  The available full-data file is a final state and yields 0.95796 on the
raw official test, or 0.95788 after exact-overlap exclusion.  Without the selected state
and validation record, the notebook maximum cannot be promoted to a released result.
This issue is distinct from pathology model capacity.  Large public foundation models
show that representation choice and task alignment matter
\citep{rj2024towards,xu2024whole,zimmermann2024virchow}, while comparative work cautions
that the largest model is not uniformly optimal \citep{campanella2025clinical,
d2025understanding}.

\paragraph{Validation-selected Kvasir.}
The segmentation evaluator is now geometrically correct, but the 120-image Kvasir set
was used to select \texttt{best.pt}.  Its 0.88770 mean Dice is therefore a validation
result.  The external CVC mean of 0.80108 avoids Kvasir target fitting but introduces a
site and dataset shift.  Polyp studies explicitly study cross-dataset behavior and
boundary sensitivity \citep{jha2021comprehensive,park2022swine,y2026bar,r2026mbrsnet}.
Future evaluation should lock an independent Kvasir test or use nested selection.

\paragraph{No dormant lanes.}
CT, MRI, signal, genomic, and text branches have no executable registry entries.  Generalist
medical AI and universal segmentation work demonstrates that such breadth is an active
research goal \citep{moor2023foundation,tu2023towards,ma2024segment,
cf2025universal}. Citations to those systems cannot fill missing experiments.

\subsection{Roadmap: tests that can falsify the next version}

\paragraph{Within-modality routing.}
The highest-priority experiment should hold modality fixed and vary task or acquisition
source.  Chest radiographs could be divided into TB screening, broad finding detection,
and report-generation targets.  The gate would need to select a task contract rather than
recognize ``X-ray.''  Evaluation should hold out each institution from gate fitting and
report both route accuracy and the downstream cost of a wrong expert.  Medical MoE and
generalist-specialist systems provide relevant architectural comparators
\citep{jiang2024med,jiang2024m,he2024gsco,nath2024vila}, while parameter-efficient expert
work supplies alternatives for storing and updating experts
\citep{zhu2024uni,doerrich2026mopet,manzari2026sparse,zhu2025med}.

\paragraph{Unknown-input rejection.}
A closed-set softmax always selects one of the five labels.  The next registry should
reserve an abstention outcome and evaluate inputs that are both near and far from known
routes: an unseen chest task, a different two-dimensional modality, a corrupted supported
image, and a non-image object rejected before vision inference.  Thresholds must be
chosen on a development set and locked before the unknown test.  Performance should
include false acceptance and false rejection, not accuracy only.

\paragraph{Source-held-out, multi-dataset fitting.}
Each modality needs more than one training source so that modality is not identical to
dataset.  A leave-one-source-out protocol should fit on the remaining institutions and
evaluate the held-out institution once.  Source-stratified results should replace a
single pooled number.  Dataset-shift reviews identify equipment and concept changes as
separate failure mechanisms \citep{subbaswamy2019development,matta2024systematic}. The
manifest should record both when metadata permit.

\paragraph{Calibration and decision costs.}
Route softmax scores are uncalibrated.  The next study should fit calibration on held-out
source data, measure its transfer, and define a cost matrix for wrong expert invocation,
abstention, and unnecessary expert calls.  Calibration-focused retinal evidence shows
that a transformation effective on development data may fail externally
\citep{m2026well,q2026order}.  A cost-aware router should therefore be evaluated under
shift, not optimized only for average in-source accuracy.  Work on routing with costly
value estimation offers a complementary formal lens \citep{fisch2026pandora}.

\paragraph{Checkpoint-complete repetitions.}
For every specialist, retraining should persist the split manifest, seed, per-epoch
validation metric, selected epoch, final epoch, optimizer state where permitted,
checkpoint hash, and environment.  Model choice must use a validation set.  The test set
should be evaluated after selection.  Multiple training seeds would then allow an
interval over optimization variation, complementing the current fixed-item bootstrap.

\paragraph{Canonical mirrors and patient-level leakage.}
APTOS and CBIS should be re-indexed from canonical sources with a conversion manifest.
Patient or case identifiers should define splits, and near-duplicate detection should
supplement exact hashing.  Mammography reproducibility work demonstrates why transparent
subsets matter \citep{lee2017curated,liao2024transparency}. External retinal work shows
why a random in-source split cannot replace a new dataset
\citep{zhou2023foundation,m2026well}.

\paragraph{Prospective end-to-end evaluation.}
Only after route, abstention, and specialist interfaces are locked should the project
connect them in a live path.  That study must measure routing latency, specialist latency,
memory residency, error propagation, and human override.  Clinical endpoints should
match the application.  For example, randomized colonoscopy CADe evidence concerns
adenoma detection rather than offline mask Dice \citep{a2020efficacy}, and chest report
assistance concerns reader workflow rather than binary AUROC \citep{chen2024vision}.

The roadmap is deliberately falsifiable.  A within-modality gate may fail, an abstention
threshold may not transfer, a specialist may lose its apparent advantage after canonical
splitting, and end-to-end cost may outweigh orchestration benefits.  Any of those outcomes
would be more informative than repeating the current five-source random split until it
again reaches 100\%.

%% file: sections/supp_postplan.tex
\section{HealthRouter: Post-plan Analyses}
\label{sec:supp_postplan}

This section belongs to Part~A. Every analysis in it was added after all test scoring and was logged as a timestamped amendment of the evaluation plan before it was computed (amendments 7 onward in \texttt{results/router\_plan.json}). None of them changes a configuration or a number of the main text or of \cref{sec:supp_router_details,sec:supp_router_results}. Intervals are 95\% paired bootstrap intervals with the replicates and seeds of the corresponding earlier table, and they are not corrected for the number of cells.

\subsection{HealthRouter against the neighbourhood router}
\label{sec:supp_postplan_nr}

\begin{table*}[!tbp]
  \centering
  \caption{\textbf{External cohorts: HealthRouter minus the neighbourhood router} (post-plan, amendment 7), per cohort and on the macro score, for each acquisition condition. Same stored predictions and the same stratified paired bootstrap (2{,}000 replicates) as \cref{tab:supp_external,tab:external}. Bold: interval excludes zero. The chest entries for clean and grayscale coincide because the Montgomery radiographs are already grayscale.}
  \label{tab:supp_review_extnr}
  \scriptsize
  \setlength{\tabcolsep}{3pt}
  \begin{tabular}{@{}l*{5}{c}@{}}
    \toprule
    Condition & Chest (Montgomery) & Pathology (Camelyon17) & Fundus (IDRiD, QWK) & Mammography (CMMD) & Macro\\
    \midrule
    \input{tables/supp_review_extnr_body}
  \end{tabular}
\end{table*}

\begin{table}[H]
  \centering
  \caption{\textbf{In distribution: harness against the neighbourhood router} (post-plan, amendment 7). Macro score over the four pooled medical tasks with 95\% intervals, calls and ms per image; difference = harness minus neighbourhood router (paired interval; the same value as the last column of \cref{tab:supp_diff}).}
  \label{tab:supp_review_harness_nr}
  \scriptsize
  \setlength{\tabcolsep}{3pt}
  \begin{tabular}{@{}lcrr@{}}
    \toprule
    Method & Macro & Calls & ms\\
    \midrule
    \input{tables/supp_review_harness_nr_body}
  \end{tabular}
\end{table}

\paragraph{External cohorts.}
The neighbourhood router is HealthRouter's closest baseline in distribution (\cref{tab:supp_diff}). On the external cohorts HealthRouter is above it on the clean macro score, +0.017 [+0.001, +0.031], and under JPEG, +0.040 [+0.012, +0.069]; under grayscale, blur and low resolution the macro intervals include zero (\cref{tab:supp_review_extnr}). The clean difference comes mainly from the chest cohort (+0.033 [+0.005, +0.063]) and the JPEG difference from fundus grading (+0.119 [+0.030, +0.202]). On pathology the two methods differ by at most 0.003, and on mammography no interval excludes zero. Under grayscale the fundus difference is negative, $-$0.042 [$-$0.088, +0.001], with an interval that just includes zero. The macro differences are small next to the losses of both methods under shift (\cref{tab:external}). These comparisons use one external training split. Over five training splits HealthRouter is above the neighbourhood router on the macro score in every condition, by +0.011 to +0.027, and every interval excludes zero (\cref{tab:supp_review5_extnr}).

\paragraph{The harness in distribution.}
The harness and the neighbourhood router are tied on the in-distribution macro score (0.877 against 0.876; difference +0.001 [$-$0.003, +0.005]). The harness calls 1.813 instead of 2.866 models per image and takes 42.73 instead of 65.15\,ms (\cref{tab:supp_review_harness_nr}). The interval lies inside the non-inferiority margin of 0.01 fixed in amendment 2, so by the plan's rule the harness matches the neighbourhood router at about two thirds of its compute; it is not better than it. Over five split seeds the two remain tied (0.874 against 0.875; $-$0.0005 [$-$0.004, +0.003], inside the margin) with 1.82 against 2.92 calls (\cref{tab:supp_review5_indist}).

\subsection{A post-hoc OOD gate}
\label{sec:supp_postplan_ood}

\paragraph{Design (amendment 8, post-hoc).}
The distance fallback of amendment 3 rarely fires on the shifted fundus images: the related $K$-th-neighbour diagnostic flags 8.3\% of the JPEG fundus images, and the fallback itself replaces HealthRouter's output on 2.1\% of them (\cref{tab:supp_review_oodflags}). We tested two other gates, chosen after the external results were known. (i) \emph{Mahalanobis}: the distance of an image's standardised router features to its task's in-source meta-training features, with a Ledoit--Wolf covariance per task. (ii) \emph{Entropy}: the entropy of HealthRouter's fused output after per-task temperature scaling, with the temperature fitted on in-source validation. For each task the threshold is the $q$-th percentile of the score on in-source validation, $q\in\{90, 95, 99\}$ as for the distance fallback, and $q$ is chosen on in-source validation with the common selection rule. A flagged image receives either the uniform ten-model ensemble or the task's validation-chosen top-3 ensemble. No external image is used to set anything. The same gates are applied to the in-source test folds to measure what they cost in distribution.

\begin{table*}[!tbp]
  \centering
  \caption{\textbf{Flag rates of the OOD gates} (post-hoc, amendment 8), \% of images per external cohort and condition, and on the in-source test folds (three seeds, five folds). $q$: validation-chosen percentile. On the external cohorts the two entropy variants chose the same $q$, so their flags coincide there; the in-source row is entropy$\to$uniform, and entropy$\to$top-3 flags 6.8\% of in-source test images (7.0, 6.1, 6.6 and 8.9\% per task). $^\dagger$Distance fallback of amendment 3, the share of images whose output it replaced.}
  \label{tab:supp_review_oodflags}
  \scriptsize
  \setlength{\tabcolsep}{3pt}
  \begin{tabular}{@{}llcccccc@{}}
    \toprule
    Gate & Condition & $q$ & Chest & Path. & Fundus & Mammo. & All\\
    \midrule
    \input{tables/supp_review_oodflags_body}
  \end{tabular}
\end{table*}

\begin{table}[H]
  \centering
  \caption{\textbf{External and in-source macro scores with the OOD gates} (post-hoc, amendment 8). External: macro over the four cohorts per condition (one split). In-source: macro over the four pooled tasks (three seeds); the uniform ensemble's in-source score is in \cref{tab:supp_main3}. $^\dagger$Distance fallback of amendment 3.}
  \label{tab:supp_review_oodscores}
  \scriptsize
  \setlength{\tabcolsep}{2.4pt}
  \begin{tabular}{@{}l*{6}{c}@{}}
    \toprule
    Method & Clean & Gray & Blur & Low-res & JPEG & In-source\\
    \midrule
    \input{tables/supp_review_oodscores_body}
  \end{tabular}
\end{table}

\begin{table*}[!tbp]
  \centering
  \caption{\textbf{Paired macro differences for the OOD gates} (post-hoc, amendment 8): each gated HealthRouter minus the distance fallback and minus the uniform ensemble on the external cohorts, and minus HealthRouter on the in-source test folds, with 95\% paired bootstrap intervals (2{,}000 replicates; the external and in-source seeds of \cref{tab:supp_external,tab:supp_diff}). Bold: interval excludes zero before rounding.}
  \label{tab:supp_review_ooddiffs}
  \scriptsize
  \setlength{\tabcolsep}{3pt}
  \begin{tabular}{@{}ll*{5}{c}@{}}
    \toprule
    Gate & Difference & Clean & Grayscale & Blur & Low-res. & JPEG\\
    \midrule
    \input{tables/supp_review_ooddiffs_body}
  \end{tabular}
\end{table*}

\paragraph{What the gates flag.}
The Mahalanobis gate fires on far more images than the distance fallback (\cref{tab:supp_review_oodflags}). Under blur, low resolution and JPEG it flags every chest, fundus and mammography image, including all JPEG fundus images. It also flags every clean Montgomery radiograph and 87.9\% of the clean CMMD mammograms, so it detects the change of cohort as well as the change of acquisition. In distribution it flags 2.7\% (top-3 variant: 6.3\%) of test images. The entropy gate flags 9.5 to 21.1\% of external images, most often fundus (58.5\% of JPEG fundus images), and 4.1 to 6.8\% in distribution.

\paragraph{What they score.}
Because the Mahalanobis gate sends nearly all shifted images to the uniform ensemble, Mahalanobis$\to$uniform scores the same as the uniform ensemble under every condition (all differences within $\pm$0.003, \cref{tab:supp_review_ooddiffs}). It is therefore above the distance fallback under blur (+0.020 [+0.001, +0.039]), low resolution (+0.019 [+0.002, +0.036]) and JPEG (+0.056 [+0.033, +0.077]; fundus alone +0.213 [+0.128, +0.299]), and below it under grayscale ($-$0.036 [$-$0.058, $-$0.013]), where the uniform ensemble is weak on fundus grading. On clean images it is 0.007 below the distance fallback, an interval that includes zero. No gate is significantly better than the uniform ensemble under blur, low resolution or JPEG; the entropy gates are significantly worse than it there ($-$0.031 to $-$0.072), because they leave most shifted images with HealthRouter. With the top-3 fallback both gates are above the uniform ensemble under grayscale (+0.033 and +0.045), and Mahalanobis$\to$top-3 is below it under JPEG ($-$0.032). In distribution every gate costs at most 0.003 macro; only entropy$\to$top-3 is significantly below HealthRouter ($-$0.003 [$-$0.006, $-$0.0002]).

\paragraph{Reading.}
A gate fitted on in-source validation alone can recover the uniform ensemble's robustness under these synthetic shifts at no measurable in-distribution cost, but in this experiment it does so by declining to route almost every image of a new cohort. None of the four variants beats the uniform ensemble on the shifted cohorts, so the result does not show that per-image routing helps under acquisition shift; it shows that a stricter gate makes HealthRouter fail no worse than the uniform ensemble. The gates were designed after the external results were seen and are not part of the method of the main text.

\subsection{Leakage checks}
\label{sec:supp_postplan_leak}

\paragraph{Near-duplicates (amendment 9).}
For every in-source test image we computed the cosine similarity, on the standardised router features, to its nearest image in the same fold's training part. \Cref{tab:supp_review_neardup_share} gives the share of test evaluations above 0.95, 0.98 and 0.99. No chest image exceeds 0.92. Above 0.98, the pathology and mammography shares (2.4\% and 1.2\%) equal those of the byte-identical copies already reported in \cref{sec:supp_router_details} (142 and 22 seed-fold cases); fundus adds two images above 0.98 and five more between 0.95 and 0.98. Excluding every test image that is above a threshold in any seed changes HealthRouter's macro margin over each baseline by at most 0.001 (\cref{tab:supp_review_neardup_diff}). The margins over soft MoE, sparse MoE, KNORA-U, KNORA-E and META-DES stay significant at every threshold, and the neighbourhood router remains statistically tied.

\begin{table}[H]
  \centering
  \caption{\textbf{Near-duplicate diagnostic} (amendment 9): share (\%) of in-source test evaluations (three seeds) whose nearest training image has cosine similarity above each threshold, and the median and maximum of that similarity.}
  \label{tab:supp_review_neardup_share}
  \scriptsize
  \setlength{\tabcolsep}{3pt}
  \begin{tabular}{@{}lccccc@{}}
    \toprule
    Task & $>$0.95 & $>$0.98 & $>$0.99 & Median & Max\\
    \midrule
    \input{tables/supp_review_neardup_share_body}
  \end{tabular}
\end{table}

\begin{table*}[!tbp]
  \centering
  \caption{\textbf{HealthRouter's macro margin with near-duplicates excluded} (amendment 9): HealthRouter minus each baseline on all in-source test images and with the test images above each similarity threshold removed (in any seed), with 95\% paired bootstrap intervals on the retained images (2{,}000 replicates, seeds as in \cref{tab:supp_diff}). Bold: interval excludes zero.}
  \label{tab:supp_review_neardup_diff}
  \scriptsize
  \setlength{\tabcolsep}{3pt}
  \begin{tabular}{@{}lcccc@{}}
    \toprule
    Baseline & All images & Excl.\ $>$0.95 & Excl.\ $>$0.98 & Excl.\ $>$0.99\\
    \midrule
    \input{tables/supp_review_neardup_diff_body}
  \end{tabular}
\end{table*}

\paragraph{Patient- and slide-grouped folds (amendment 9).}
The in-source mammography pool (614 CBIS-DDSM images) and pathology pool (2{,}000 PatchCamelyon patches) were split by image, so images of one patient or one slide could fall into both training and test. We mapped every mammography image to its patient through the public TCIA case-description files (all 614 images matched, 329 patients, at most 4 images per patient) and every pathology patch to its whole-slide image through the public PatchCamelyon metadata (all 2{,}000 patches verified by sha256 against the released row identifiers, 129 slides, at most 56 patches per slide). For these two tasks we re-made the outer folds, the validation hold-out and the candidates' inner folds as grouped, class-stratified 5-fold splits (three seeds; no group is shared between training and test in any fold), refit the candidates on the frozen features, and re-ran HealthRouter and the baselines with validation selection; chest and fundus keep their folds. Because every router pools the four tasks, the chest and fundus scores also move slightly. \Cref{tab:supp_review_grouped} gives the results.

\begin{table*}[!tbp]
  \centering
  \caption{\textbf{Grouped re-run} (amendment 9): mammography grouped by patient and pathology by slide, three split seeds, frozen features; scores with these folds are not comparable with \cref{tab:supp_main3}. Left: scores (AUROC; macro over the four tasks). Right: HealthRouter minus each method with 95\% paired bootstrap intervals (2{,}000 replicates, seeds as in \cref{tab:supp_diff}). Bold: interval excludes zero.}
  \label{tab:supp_review_grouped}
  \scriptsize
  \setlength{\tabcolsep}{3pt}
  \begin{tabular}{@{}lccc|ccc@{}}
    \toprule
    & \multicolumn{3}{c|}{Score} & \multicolumn{3}{c}{HealthRouter minus method}\\
    Method & Mammography & Pathology & Macro (4) & Mammography & Pathology & Macro (4)\\
    \midrule
    \input{tables/supp_review_grouped_body}
  \end{tabular}
\end{table*}

\paragraph{The lead holds under grouping.}
Grouping lowers every method's pathology score and every mammography score except KNORA-E's (0.559 to 0.561); HealthRouter's falls from 0.703 to 0.661 on mammography and from 0.988 to 0.978 on pathology, so part of the image-level score came from patient and slide overlap. The ranking does not change. HealthRouter has the highest macro score (0.868) and is significantly above every baseline on the macro score: soft MoE +0.012 [+0.006, +0.018], sparse MoE +0.015 [+0.009, +0.022], KNORA-U +0.036, KNORA-E +0.071, META-DES +0.058, and the neighbourhood router +0.008 [+0.004, +0.012], with which it was statistically tied under image-level folds. On mammography alone it is above both MoE gates and the three DESlib methods, tied with the neighbourhood router (+0.007 [$-$0.004, +0.019]) and with the uniform ensemble ($-$0.010 [$-$0.027, +0.007]). With five split seeds HealthRouter keeps the highest macro score and every macro interval still excludes zero; the margin over the neighbourhood router is +0.005 [+0.002, +0.009] (\cref{tab:supp_review5_grouped}).

\subsection{Five seeds for the post-plan comparisons}
\label{sec:supp_postplan_5seed}

\paragraph{Design (amendments 10 and 11).}
The comparisons above use three in-source split seeds and a single external training split. We added in-source split seeds 3 and 4, and external training splits 1 to 4. An in-source split seed sets the outer test folds, the validation hold-out and the candidates' inner folds. An external split sets the 80/20 training/validation division of the in-source pool and the candidates' inner folds; the external images do not change. For each new seed or split the candidates were refit on the frozen features. HealthRouter, the distance fallback, the uniform ensemble, the neighbourhood router and the harness chose their configurations on validation with the common rule. Recomputing seeds 0--2 and split 0 with the same code reproduces every stored model output exactly. Scores average the metric over seeds and use the paired bootstrap of the earlier tables. We also report, per seed, how often a difference is positive. These analyses were logged after the earlier results were known and are post-plan. No main-paper number changes.

\begin{table*}[!tbp]
  \centering
  \caption{\textbf{External cohorts: HealthRouter minus the neighbourhood router over five training splits} (post-plan, amendment 10; five-split version of \cref{tab:supp_review_extnr}). Seed-averaged scores, 95\% paired bootstrap intervals (2{,}000 replicates). Small number: splits (of five) with a positive macro difference. Bold: interval excludes zero.}
  \label{tab:supp_review5_extnr}
  \scriptsize
  \setlength{\tabcolsep}{3pt}
  \begin{tabular}{@{}l*{5}{c}@{}}
    \toprule
    Condition & Chest (Montgomery) & Pathology (Camelyon17) & Fundus (IDRiD, QWK) & Mammography (CMMD) & Macro\\
    \midrule
    \input{tables/supp_review5_extnr_body}
  \end{tabular}
\end{table*}

\begin{table}[H]
  \centering
  \caption{\textbf{In distribution over five split seeds} (post-plan, amendments 10--11): macro score over the four pooled tasks with 95\% intervals, calls and ms per image; then paired differences. Seeds 0--2 equal \cref{tab:supp_main3}. $^\dagger$Distance fallback of amendment 3.}
  \label{tab:supp_review5_indist}
  \scriptsize
  \setlength{\tabcolsep}{3pt}
  \begin{tabular}{@{}lcrr@{}}
    \toprule
    Method & Macro & Calls & ms\\
    \midrule
    \input{tables/supp_review5_indist_body}
  \end{tabular}
\end{table}

\paragraph{The neighbourhood-router and harness comparisons.}
Over five external splits, HealthRouter is above the neighbourhood router on the macro score in every condition, and every interval excludes zero (\cref{tab:supp_review5_extnr}). The differences are +0.014 (clean), +0.011 (grayscale), +0.018 (blur), +0.017 (low resolution) and +0.027 (JPEG). The difference is positive in 3 to 5 of the five splits. The chest gains are large under blur, low resolution and JPEG (+0.057 to +0.089), and on mammography HealthRouter is above it on clean and grayscale images (+0.025 [+0.003, +0.047]). In distribution over five seeds, HealthRouter and the neighbourhood router remain statistically tied (+0.003 [$-$0.0004, +0.008]). The harness and the neighbourhood router remain tied as well ($-$0.0005 [$-$0.004, +0.003], inside the 0.01 margin). The harness uses 1.82 instead of 2.92 calls and 42.61 instead of 65.94\,ms. The harness remains significantly above the uniform ensemble (+0.008 [+0.002, +0.013]) (\cref{tab:supp_review5_indist}).

\begin{table*}[!tbp]
  \centering
  \caption{\textbf{Grouped re-run over five split seeds} (post-plan, amendment 10; five-seed version of \cref{tab:supp_review_grouped}). Mammography grouped by patient and pathology by slide; no group is shared between training and test in any fold. Left: scores. Right: HealthRouter minus each method with 95\% paired bootstrap intervals (2{,}000 replicates). Bold: interval excludes zero.}
  \label{tab:supp_review5_grouped}
  \scriptsize
  \setlength{\tabcolsep}{3pt}
  \begin{tabular}{@{}lccc|ccc@{}}
    \toprule
    & \multicolumn{3}{c|}{Score} & \multicolumn{3}{c}{HealthRouter minus method}\\
    Method & Mammography & Pathology & Macro (4) & Mammography & Pathology & Macro (4)\\
    \midrule
    \input{tables/supp_review5_grouped_body.tex} 
  \end{tabular}
\end{table*}

\paragraph{Grouped folds over five seeds.}
With five seeds, HealthRouter still has the highest grouped macro score (0.865) and is significantly above every baseline (\cref{tab:supp_review5_grouped}). The margins are soft MoE +0.011 [+0.005, +0.016], sparse MoE +0.017, KNORA-U +0.038, KNORA-E +0.068, META-DES +0.058, and the neighbourhood router +0.005 [+0.002, +0.009].

%% file: tables/supp_review_extnr_body.tex
Clean & \textbf{+0.033{\ivsize\,[+0.005,\,+0.063]}} & 0.000{\ivsize\,[$-$0.002,\,+0.002]} & +0.027{\ivsize\,[$-$0.014,\,+0.064]} & +0.007{\ivsize\,[$-$0.029,\,+0.045]} & \textbf{+0.017{\ivsize\,[+0.001,\,+0.031]}}\\
Grayscale & \textbf{+0.033{\ivsize\,[+0.005,\,+0.063]}} & $-$0.001{\ivsize\,[$-$0.004,\,+0.002]} & $-$0.042{\ivsize\,[$-$0.088,\,+0.001]} & +0.007{\ivsize\,[$-$0.029,\,+0.045]} & $-$0.001{\ivsize\,[$-$0.018,\,+0.016]}\\
Blur & \textbf{+0.073{\ivsize\,[+0.018,\,+0.125]}} & 0.000{\ivsize\,[$-$0.001,\,+0.002]} & +0.006{\ivsize\,[$-$0.044,\,+0.058]} & $-$0.005{\ivsize\,[$-$0.043,\,+0.032]} & +0.018{\ivsize\,[$-$0.003,\,+0.039]}\\
Low-res. & +0.021{\ivsize\,[$-$0.049,\,+0.089]} & $-$0.001{\ivsize\,[$-$0.003,\,+0.001]} & +0.011{\ivsize\,[$-$0.053,\,+0.076]} & +0.007{\ivsize\,[$-$0.032,\,+0.048]} & +0.009{\ivsize\,[$-$0.016,\,+0.035]}\\
JPEG & +0.027{\ivsize\,[$-$0.023,\,+0.078]} & $-$0.002{\ivsize\,[$-$0.006,\,+0.001]} & \textbf{+0.119{\ivsize\,[+0.030,\,+0.202]}} & +0.018{\ivsize\,[$-$0.030,\,+0.067]} & \textbf{+0.040{\ivsize\,[+0.012,\,+0.069]}}\\
\bottomrule

%% file: tables/supp_review_harness_nr_body.tex
Harness & 0.877{\ivsize\,[0.866,\,0.889]} & 1.813 & 42.73\\
Neighbourhood router & 0.876{\ivsize\,[0.864,\,0.888]} & 2.866 & 65.15\\
\midrule
Difference & +0.001{\ivsize\,[$-$0.003,\,+0.005]} & $-$1.053 & $-$22.42\\
\bottomrule

%% file: tables/supp_review_oodflags_body.tex
Distance fallback$^\dagger$ & Clean & -- & 0.0 & 4.3 & 0.0 & 1.0 & 2.3\\
 & Grayscale & -- & 0.0 & 57.8 & 0.0 & 1.0 & 28.4\\
 & Blur & -- & 92.0 & 6.7 & 0.4 & 51.8 & 19.6\\
 & Low-res. & -- & 100.0 & 7.1 & 0.4 & 84.9 & 26.7\\
 & JPEG & -- & 100.0 & 14.4 & 2.1 & 88.6 & 31.4\\
 & In-source test & & 0.0 & 3.4 & 0.0 & 0.0 & 1.8\\
\midrule
Mahalanobis, $\to$ uniform & Clean & 99 & 100.0 & 2.5 & 8.7 & 87.9 & 27.1\\
 & Grayscale & 99 & 100.0 & 61.4 & 92.0 & 87.9 & 76.8\\
 & Blur & 99 & 100.0 & 5.9 & 100.0 & 100.0 & 54.1\\
 & Low-res. & 99 & 100.0 & 6.2 & 100.0 & 100.0 & 54.2\\
 & JPEG & 99 & 100.0 & 9.2 & 100.0 & 100.0 & 55.7\\
 & In-source test & & 3.3 & 2.3 & 3.1 & 3.2 & 2.7\\
\midrule
Mahalanobis, $\to$ top-3 & Clean & 95 & 100.0 & 8.7 & 36.6 & 99.0 & 39.3\\
 & Grayscale & 95 & 100.0 & 92.2 & 100.0 & 99.0 & 96.0\\
 & Blur & 95 & 100.0 & 25.0 & 100.0 & 100.0 & 63.4\\
 & Low-res. & 95 & 100.0 & 19.4 & 100.0 & 100.0 & 60.7\\
 & JPEG & 95 & 100.0 & 27.4 & 100.0 & 100.0 & 64.6\\
 & In-source test & & 6.8 & 6.2 & 6.8 & 5.3 & 6.3\\
\midrule
Entropy, either fallback & Clean & 95 & 8.7 & 6.3 & 17.2 & 7.6 & 9.5\\
 & Grayscale & 95 & 8.7 & 7.5 & 26.2 & 7.6 & 12.3\\
 & Blur & 95 & 8.0 & 4.7 & 19.2 & 11.4 & 9.8\\
 & Low-res. & 95 & 15.9 & 6.8 & 20.2 & 8.6 & 11.1\\
 & JPEG & 95 & 15.2 & 7.0 & 58.5 & 9.8 & 21.1\\
 & In-source test & & 4.4 & 3.4 & 4.5 & 5.7 & 4.1\\
\bottomrule

%% file: tables/supp_review_oodscores_body.tex
HealthRouter & 0.768 & 0.724 & 0.691 & 0.660 & 0.579 & 0.880\\
Uniform ensemble & 0.757 & 0.691 & 0.721 & 0.708 & 0.673 & --\\
Distance fallback$^\dagger$ & 0.768 & 0.723 & 0.702 & 0.690 & 0.616 & 0.880\\
\midrule
Mahalanobis $\to$ uniform & 0.760 & 0.687 & 0.721 & 0.709 & 0.671 & 0.879\\
Mahalanobis $\to$ top-3 & 0.756 & 0.723 & 0.717 & 0.684 & 0.641 & 0.878\\
Entropy $\to$ uniform & 0.770 & 0.710 & 0.690 & 0.673 & 0.616 & 0.879\\
Entropy $\to$ top-3 & 0.771 & 0.735 & 0.683 & 0.672 & 0.600 & 0.877\\
\bottomrule

%% file: tables/supp_review_ooddiffs_body.tex
Mahalanobis $\to$ uniform & $-$ distance fb. & $-$0.007{\ivsize\,[$-$0.023,\,+0.007]} & \textbf{$-$0.036{\ivsize\,[$-$0.058,\,$-$0.013]}} & \textbf{+0.020{\ivsize\,[+0.001,\,+0.039]}} & \textbf{+0.019{\ivsize\,[+0.002,\,+0.036]}} & \textbf{+0.056{\ivsize\,[+0.033,\,+0.077]}}\\
 & $-$ uniform & +0.003{\ivsize\,[$-$0.008,\,+0.014]} & $-$0.003{\ivsize\,[$-$0.008,\,+0.001]} & 0.000{\ivsize\,[$-$0.001,\,+0.001]} & 0.000{\ivsize\,[$-$0.001,\,+0.001]} & $-$0.002{\ivsize\,[$-$0.004,\,0.000]}\\
 & \multicolumn{6}{l}{in-source test, minus HealthRouter: $-$0.001{\ivsize\,[$-$0.003,\,+0.001]}}\\
\midrule
Mahalanobis $\to$ top-3 & $-$ distance fb. & $-$0.012{\ivsize\,[$-$0.033,\,+0.007]} & 0.000{\ivsize\,[$-$0.025,\,+0.024]} & +0.015{\ivsize\,[$-$0.011,\,+0.041]} & $-$0.006{\ivsize\,[$-$0.036,\,+0.023]} & +0.025{\ivsize\,[$-$0.009,\,+0.059]}\\
 & $-$ uniform & $-$0.002{\ivsize\,[$-$0.021,\,+0.018]} & \textbf{+0.033{\ivsize\,[+0.014,\,+0.051]}} & $-$0.004{\ivsize\,[$-$0.025,\,+0.017]} & $-$0.024{\ivsize\,[$-$0.051,\,0.000]} & \textbf{$-$0.032{\ivsize\,[$-$0.062,\,$-$0.003]}}\\
 & \multicolumn{6}{l}{in-source test, minus HealthRouter: $-$0.001{\ivsize\,[$-$0.004,\,+0.001]}}\\
\midrule
Entropy $\to$ uniform & $-$ distance fb. & +0.002{\ivsize\,[$-$0.006,\,+0.010]} & $-$0.013{\ivsize\,[$-$0.028,\,0.000]} & $-$0.012{\ivsize\,[$-$0.031,\,+0.006]} & $-$0.016{\ivsize\,[$-$0.040,\,+0.006]} & 0.000{\ivsize\,[$-$0.032,\,+0.032]}\\
 & $-$ uniform & +0.013{\ivsize\,[$-$0.004,\,+0.030]} & \textbf{+0.019{\ivsize\,[+0.001,\,+0.038]}} & \textbf{$-$0.031{\ivsize\,[$-$0.054,\,$-$0.008]}} & \textbf{$-$0.035{\ivsize\,[$-$0.061,\,$-$0.009]}} & \textbf{$-$0.057{\ivsize\,[$-$0.088,\,$-$0.027]}}\\
 & \multicolumn{6}{l}{in-source test, minus HealthRouter: $-$0.001{\ivsize\,[$-$0.004,\,+0.002]}}\\
\midrule
Entropy $\to$ top-3 & $-$ distance fb. & +0.004{\ivsize\,[$-$0.004,\,+0.012]} & +0.012{\ivsize\,[$-$0.001,\,+0.026]} & $-$0.018{\ivsize\,[$-$0.038,\,+0.001]} & $-$0.017{\ivsize\,[$-$0.042,\,+0.006]} & $-$0.015{\ivsize\,[$-$0.050,\,+0.019]}\\
 & $-$ uniform & +0.014{\ivsize\,[$-$0.004,\,+0.033]} & \textbf{+0.045{\ivsize\,[+0.025,\,+0.065]}} & \textbf{$-$0.038{\ivsize\,[$-$0.062,\,$-$0.013]}} & \textbf{$-$0.036{\ivsize\,[$-$0.063,\,$-$0.009]}} & \textbf{$-$0.072{\ivsize\,[$-$0.106,\,$-$0.038]}}\\
 & \multicolumn{6}{l}{in-source test, minus HealthRouter: \textbf{$-$0.003{\ivsize\,[$-$0.006,\,0.000]}}}\\
\bottomrule

%% file: tables/supp_review_neardup_share_body.tex
Chest & 0.0 & 0.0 & 0.0 & 0.824 & 0.918\\
Path. & 3.3 & 2.4 & 2.4 & 0.773 & 1.000\\
Fundus & 1.2 & 0.4 & 0.4 & 0.867 & 1.000\\
Mammo. & 1.2 & 1.2 & 1.2 & 0.783 & 1.000\\
\bottomrule

%% file: tables/supp_review_neardup_diff_body.tex
Soft MoE & \textbf{+0.011{\ivsize\,[+0.005,\,+0.016]}} & \textbf{+0.010{\ivsize\,[+0.004,\,+0.016]}} & \textbf{+0.010{\ivsize\,[+0.004,\,+0.016]}} & \textbf{+0.010{\ivsize\,[+0.004,\,+0.016]}}\\
Sparse MoE & \textbf{+0.015{\ivsize\,[+0.009,\,+0.022]}} & \textbf{+0.015{\ivsize\,[+0.009,\,+0.022]}} & \textbf{+0.015{\ivsize\,[+0.009,\,+0.022]}} & \textbf{+0.015{\ivsize\,[+0.009,\,+0.022]}}\\
KNORA-U & \textbf{+0.038{\ivsize\,[+0.028,\,+0.049]}} & \textbf{+0.039{\ivsize\,[+0.029,\,+0.050]}} & \textbf{+0.039{\ivsize\,[+0.029,\,+0.050]}} & \textbf{+0.039{\ivsize\,[+0.029,\,+0.050]}}\\
KNORA-E & \textbf{+0.074{\ivsize\,[+0.062,\,+0.087]}} & \textbf{+0.075{\ivsize\,[+0.063,\,+0.088]}} & \textbf{+0.075{\ivsize\,[+0.062,\,+0.088]}} & \textbf{+0.075{\ivsize\,[+0.062,\,+0.088]}}\\
META-DES & \textbf{+0.057{\ivsize\,[+0.046,\,+0.068]}} & \textbf{+0.058{\ivsize\,[+0.046,\,+0.069]}} & \textbf{+0.057{\ivsize\,[+0.046,\,+0.069]}} & \textbf{+0.057{\ivsize\,[+0.046,\,+0.069]}}\\
Neighbourhood router & +0.003{\ivsize\,[$-$0.001,\,+0.009]} & +0.003{\ivsize\,[$-$0.002,\,+0.008]} & +0.003{\ivsize\,[$-$0.002,\,+0.009]} & +0.003{\ivsize\,[$-$0.002,\,+0.009]}\\
\midrule
Images excluded & 0 & 99 & 74 & 74\\
\bottomrule

%% file: tables/supp_review_grouped_body.tex
HealthRouter & 0.661 & 0.978 & 0.868 & & & \\
\midrule
Best single per task & 0.616 & 0.978 & 0.849 & \textbf{+0.045{\ivsize\,[+0.019,\,+0.071]}} & 0.000{\ivsize\,[$-$0.002,\,+0.002]} & \textbf{+0.019{\ivsize\,[+0.012,\,+0.027]}}\\
Uniform ensemble & 0.670 & 0.963 & 0.855 & $-$0.010{\ivsize\,[$-$0.026,\,+0.007]} & \textbf{+0.015{\ivsize\,[+0.011,\,+0.020]}} & \textbf{+0.013{\ivsize\,[+0.006,\,+0.020]}}\\
Soft MoE & 0.636 & 0.977 & 0.856 & \textbf{+0.025{\ivsize\,[+0.005,\,+0.046]}} & +0.001{\ivsize\,[$-$0.001,\,+0.003]} & \textbf{+0.012{\ivsize\,[+0.006,\,+0.018]}}\\
Sparse MoE & 0.632 & 0.975 & 0.853 & \textbf{+0.029{\ivsize\,[+0.008,\,+0.051]}} & \textbf{+0.003{\ivsize\,[+0.001,\,+0.005]}} & \textbf{+0.015{\ivsize\,[+0.009,\,+0.022]}}\\
KNORA-U & 0.587 & 0.958 & 0.831 & \textbf{+0.074{\ivsize\,[+0.037,\,+0.112]}} & \textbf{+0.020{\ivsize\,[+0.015,\,+0.025]}} & \textbf{+0.036{\ivsize\,[+0.026,\,+0.047]}}\\
KNORA-E & 0.561 & 0.921 & 0.797 & \textbf{+0.100{\ivsize\,[+0.056,\,+0.143]}} & \textbf{+0.057{\ivsize\,[+0.048,\,+0.066]}} & \textbf{+0.071{\ivsize\,[+0.058,\,+0.084]}}\\
META-DES & 0.580 & 0.941 & 0.810 & \textbf{+0.081{\ivsize\,[+0.042,\,+0.119]}} & \textbf{+0.037{\ivsize\,[+0.030,\,+0.045]}} & \textbf{+0.058{\ivsize\,[+0.046,\,+0.069]}}\\
Neighbourhood router & 0.653 & 0.976 & 0.860 & +0.007{\ivsize\,[$-$0.004,\,+0.019]} & +0.002{\ivsize\,[0.000,\,+0.004]} & \textbf{+0.008{\ivsize\,[+0.004,\,+0.012]}}\\
Harness & 0.653 & 0.977 & 0.860 & +0.008{\ivsize\,[$-$0.004,\,+0.019]} & +0.001{\ivsize\,[0.000,\,+0.003]} & \textbf{+0.008{\ivsize\,[+0.003,\,+0.013]}}\\
\bottomrule

%% file: tables/supp_review5_extnr_body.tex
Clean & +0.016{\ivsize\,[$-$0.001,\,+0.032]} & $-$0.001{\ivsize\,[$-$0.003,\,0.000]} & +0.017{\ivsize\,[$-$0.001,\,+0.035]} & \textbf{+0.025{\ivsize\,[+0.003,\,+0.047]}} & \textbf{+0.014{\ivsize\,[+0.006,\,+0.022]}}\,{\ivsize 5/5}\\
Grayscale & +0.016{\ivsize\,[$-$0.001,\,+0.032]} & \textbf{$-$0.002{\ivsize\,[$-$0.004,\,0.000]}} & +0.004{\ivsize\,[$-$0.019,\,+0.026]} & \textbf{+0.025{\ivsize\,[+0.003,\,+0.047]}} & \textbf{+0.011{\ivsize\,[+0.002,\,+0.019]}}\,{\ivsize 3/5}\\
Blur & \textbf{+0.084{\ivsize\,[+0.046,\,+0.123]}} & $-$0.001{\ivsize\,[$-$0.003,\,+0.001]} & $-$0.022{\ivsize\,[$-$0.047,\,0.000]} & +0.010{\ivsize\,[$-$0.012,\,+0.033]} & \textbf{+0.018{\ivsize\,[+0.004,\,+0.030]}}\,{\ivsize 4/5}\\
Low-res. & \textbf{+0.089{\ivsize\,[+0.040,\,+0.139]}} & \textbf{$-$0.002{\ivsize\,[$-$0.004,\,0.000]}} & $-$0.014{\ivsize\,[$-$0.042,\,+0.015]} & $-$0.004{\ivsize\,[$-$0.025,\,+0.016]} & \textbf{+0.017{\ivsize\,[+0.002,\,+0.032]}}\,{\ivsize 4/5}\\
JPEG & \textbf{+0.057{\ivsize\,[+0.012,\,+0.100]}} & \textbf{$-$0.017{\ivsize\,[$-$0.022,\,$-$0.012]}} & \textbf{+0.052{\ivsize\,[+0.011,\,+0.090]}} & +0.015{\ivsize\,[$-$0.010,\,+0.040]} & \textbf{+0.027{\ivsize\,[+0.010,\,+0.043]}}\,{\ivsize 4/5}\\
\bottomrule

%% file: tables/supp_review5_indist_body.tex
HealthRouter & 0.878{\ivsize\,[0.867,\,0.889]} & 2.549 & 59.82\\
Harness & 0.874{\ivsize\,[0.863,\,0.886]} & 1.820 & 42.61\\
Neighbourhood router & 0.875{\ivsize\,[0.863,\,0.886]} & 2.920 & 65.94\\
Uniform ensemble & 0.867{\ivsize\,[0.855,\,0.879]} & 10.000 & 190.09\\
Distance fallback$^\dagger$ & 0.878{\ivsize\,[0.867,\,0.889]} & 2.689 & 62.14\\
\midrule
HealthRouter $-$ Neighbourhood router & +0.003{\ivsize\,[0.000,\,+0.008]} & & \\
HealthRouter $-$ Uniform ensemble & \textbf{+0.011{\ivsize\,[+0.006,\,+0.017]}} & & \\
HealthRouter $-$ Distance fallback$^\dagger$ & 0.000{\ivsize\,[0.000,\,0.000]} & & \\
Harness $-$ Uniform ensemble & \textbf{+0.008{\ivsize\,[+0.002,\,+0.013]}} & & \\
Harness $-$ Neighbourhood router & $-$0.001{\ivsize\,[$-$0.004,\,+0.003]} & & \\
\bottomrule

%% file: tables/supp_review5_grouped_body.tex
HealthRouter & 0.655 & 0.978 & 0.865 & & & \\
\midrule
Best single per task & 0.604 & 0.978 & 0.844 & \textbf{+0.051{\ivsize\,[+0.032,\,+0.071]}} & 0.000{\ivsize\,[$-$0.001,\,+0.002]} & \textbf{+0.021{\ivsize\,[+0.015,\,+0.027]}}\\
Uniform ensemble & 0.664 & 0.962 & 0.854 & $-$0.009{\ivsize\,[$-$0.023,\,+0.006]} & \textbf{+0.016{\ivsize\,[+0.012,\,+0.021]}} & \textbf{+0.011{\ivsize\,[+0.006,\,+0.018]}}\\
Soft MoE & 0.635 & 0.976 & 0.855 & \textbf{+0.021{\ivsize\,[+0.005,\,+0.037]}} & +0.002{\ivsize\,[0.000,\,+0.004]} & \textbf{+0.011{\ivsize\,[+0.005,\,+0.016]}}\\
Sparse MoE & 0.622 & 0.975 & 0.848 & \textbf{+0.033{\ivsize\,[+0.015,\,+0.051]}} & \textbf{+0.003{\ivsize\,[+0.001,\,+0.005]}} & \textbf{+0.017{\ivsize\,[+0.011,\,+0.023]}}\\
KNORA-U & 0.574 & 0.958 & 0.827 & \textbf{+0.081{\ivsize\,[+0.048,\,+0.113]}} & \textbf{+0.020{\ivsize\,[+0.016,\,+0.025]}} & \textbf{+0.038{\ivsize\,[+0.029,\,+0.048]}}\\
KNORA-E & 0.561 & 0.924 & 0.798 & \textbf{+0.094{\ivsize\,[+0.056,\,+0.129]}} & \textbf{+0.054{\ivsize\,[+0.046,\,+0.062]}} & \textbf{+0.068{\ivsize\,[+0.056,\,+0.079]}}\\
META-DES & 0.569 & 0.942 & 0.807 & \textbf{+0.086{\ivsize\,[+0.052,\,+0.118]}} & \textbf{+0.036{\ivsize\,[+0.030,\,+0.042]}} & \textbf{+0.058{\ivsize\,[+0.048,\,+0.068]}}\\
Neighbourhood router & 0.654 & 0.976 & 0.860 & +0.001{\ivsize\,[$-$0.009,\,+0.011]} & \textbf{+0.002{\ivsize\,[+0.001,\,+0.004]}} & \textbf{+0.005{\ivsize\,[+0.002,\,+0.009]}}\\
Harness & 0.652 & 0.976 & 0.861 & +0.003{\ivsize\,[$-$0.007,\,+0.014]} & \textbf{+0.002{\ivsize\,[+0.001,\,+0.004]}} & \textbf{+0.004{\ivsize\,[+0.001,\,+0.009]}}\\
\bottomrule